\documentclass[onecolumn]{IEEEtran}

\usepackage{amsmath,amssymb,amsthm}
\usepackage{bm}
\usepackage{mathtools}

\usepackage{graphicx}
\usepackage[caption=false,font=normalsize,labelfont=sf,textfont=sf]{subfig}
\usepackage{booktabs}

\usepackage{algorithm}
\usepackage{algpseudocode}

\usepackage{cite}
\usepackage{url}
\usepackage[
    colorlinks=true,
    citecolor=blue,
    linkcolor=blue,
    urlcolor=blue
]{hyperref}

\newtheorem{theorem}{Theorem}
\newtheorem{lemma}{Lemma}

\newtheorem{condition}{Condition}

\newcommand{\E}{\mathbb{E}}
\newcommand{\Prb}{\operatorname{Pr}}
\newcommand{\CV}{\mathrm{CV}}
\newcommand{\W}{\mathcal{W}}

\newcommand{\ind}{\mathbf{1}}

\DeclareMathOperator*{\argmin}{argmin}

\title{Model Averaging for Density-Convoluted Support Vector Machines}

\author{Jiale~Liu, Rong~Zhu, Sheng~Fu, Jiahui Zou, and Guohua~Zou%
\thanks{Jiale Liu and Rong Zhu (Corresponding author) are with the School of Mathematics
and Statistics, Beijing Institute of Technology, Beijing 100081,
China (e-mail: rzhu@bit.edu.cn).}%
\thanks{Sheng Fu is with the School of Statistics and Data Science, LPMC, AAIS, and KLMDASR, Nankai University, Tianjin 300071, China.}%
\thanks{Jiahui Zou is with the School of Statistics and Data Science, Capital University of Economics and Business, Beijing 100070, China.}
\thanks{Guohua Zou is with the School of Mathematical Sciences,
Capital Normal University, Beijing 100048, China.}%
}

\begin{document}

\maketitle

\begin{abstract}
The density-convoluted support vector machine (DCSVM) replaces the non-smooth
hinge loss with a smooth kernel-convoluted loss, facilitating efficient
optimization while retaining strong classification performance.
However, as a single-model approach, its predictive performance may
still be affected by model selection uncertainty. To address this
issue, we propose a model averaging framework for density-convoluted
support vector machines (DCSVMMA). The solution path of an $\ell_1$-penalized
DCSVM is used to screen and rank
covariates, based on which a nested sequence of sparse candidate models
is constructed. The candidate models are then combined using
data-driven weights selected by minimizing a cross-validation
criterion based on the density-convoluted hinge loss. Due to the
smoothness and the twice-differentiable structure of the loss function,
the resulting weight optimization can be carried out using standard
smooth optimization methods. Under suitable regularity conditions,
we establish the asymptotic optimality of the proposed DCSVMMA method,
showing that its out-of-sample risk is asymptotically equivalent to
that of the infeasible optimal model average. We further establish
the consistency of the weight estimator when correctly specified
candidate models are present. Extensive simulation studies and a
real-data application demonstrate that the proposed DCSVMMA method
outperforms the considered model selection and model averaging
methods and offers a clear computational advantage in runtime.
\end{abstract}


\section{Introduction}
\label{sec:intro}

\IEEEPARstart{S}{upport} vector machines (SVMs) have been widely used
in machine learning, bioinformatics, finance, and many other fields
due to their strong classification performance and solid
theoretical foundations~\cite{Cortes1995,Guyon2002,Kim2003}.
The classical SVM is based on the hinge loss, whose
non-differentiability may create difficulties for optimization and
theoretical analysis. To address this issue,
Wang et al.~\cite{Wang2023} proposed the density-convoluted support
vector machine (DCSVM), which replaces the original hinge loss with
a kernel-smoothed loss. The resulting objective function is smooth
and convex, while retaining desirable statistical properties of the
classical SVM. However, although the smoothing strategy improves
the optimization properties of the SVM estimation, it does not address the uncertainty arising from the choice among competing candidate models. When several candidate models have similar predictive
performance, relying on a single selected model may discard useful
information contained in the remaining candidates and lead to
unstable predictions.

Model selection provides a conventional approach to handle
multiple candidate models. Common criteria include the Akaike
information criterion (AIC)~\cite{Akaike1973},
Mallows' $C_p$~\cite{Mallows1973},
cross-validation (CV)~\cite{Allen1974,Stone1974},
and the Bayesian information criterion (BIC)~\cite{Schwarz1978}.
Their asymptotic properties have been studied in different model
settings. Shibata~\cite{Shibata1983} established the asymptotic mean
efficiency of AIC and $C_p$ when the number of regression variables
is infinite or increases with the sample size.
Li~\cite{Li1987} established the asymptotic optimality of $C_p$ and
leave-one-out CV under suitable conditions in homoscedastic
regression, while Andrews~\cite{Andrews1991} extended related
optimality results to regression with heteroscedastic errors.
Shao~\cite{Shao1997} developed a general asymptotic theory for the selection of linear models, distinguishing settings with and without
fixed-dimensional correct models. Nevertheless, selecting a single
model does not combine the estimators or predictions from other
candidates and may inadequately account for model uncertainty when
several models have similar predictive performance.

Model averaging addresses model uncertainty by combining estimators
or predictions from multiple candidate models. Bayesian model
averaging (BMA) uses posterior model probabilities as
weights~\cite{Raftery1997,Hoeting1999}, while frequentist model
averaging (FMA) determines weights using frequentist criteria.
Yuan and Yang~\cite{Yuan2005} investigated when and how combining
linear regression models can improve estimation.
Hansen~\cite{Hansen2007} proposed Mallows model averaging (MMA) and
established its asymptotic optimality for nested linear regression
models over a discrete weight set.
Wan et al.~\cite{Wan2010} extended the optimality result to
non-nested models with continuous weights, and
Zhang~\cite{Zhang2021} further developed the theory under a more
general weight set and more interpretable conditions.
Hansen and Racine~\cite{Hansen2012} proposed the jackknife model
averaging (JMA), using the leave-one-out CV to select weights and
establishing asymptotic optimality in heteroscedastic regression.
Subsequent jackknife-based developments cover dependent
data~\cite{Zhang2013}, high-dimensional quantile
regression~\cite{wang2023jackknife}, and robust
estimation~\cite{you2025robust}.
Other extensions include heteroscedasticity-robust $C_p$
averaging~\cite{Liu2013}, high-dimensional linear and generalized
linear regression with relaxed weight
constraints~\cite{Ando2014,Ando2017}, multivariate multiple
regression~\cite{zhu2018MMMA}, and varying-coefficient partially
linear models~\cite{zhu2019mallows}.
More recent developments include AdaBoost-based model averaging
for multicategory prediction~\cite{Li2022}, optimally weighted
random forests for regression~\cite{Chen2024}, tensor
regression~\cite{Bu2025}, and ultra-high-dimensional
multicategorical response models~\cite{Lv2026}.
For nested linear models, Peng and Yang~\cite{Peng2021} and
Xu and Zhang~\cite{Xu2025} established conditions under which model
averaging can achieve substantially lower estimate risk than the
best single candidate model. These developments motivate a careful
construction of candidate models and averaging criteria. The
present study follows the FMA framework and determines the model
weights by minimizing a cross-validation criterion.

Of particular relevance to the present study is model averaging
for support vector classification. Zou et al.~\cite{Zou2023}
introduced model averaging into support vector classification and
proposed a cross-validation-based support vector classification
model averaging method, referred to as SVCMA. They established
its asymptotic optimality by showing that the hinge risk of the
resulting estimator is asymptotically equivalent to that of the
infeasible optimal model average. This work demonstrates that
model averaging can be effectively incorporated into SVM
classification. However, SVCMA remains based on the original
hinge loss. Consequently, the criterion used to determine the
model averaging weights inherits the non-differentiability of the
hinge loss and leads to a non-smooth weight optimization problem.
In contrast, the density-convoluted hinge loss used in DCSVM is
smooth and twice differentiable. This provides a natural
opportunity to combine the predictive benefits of model averaging
with the smooth optimization structure of DCSVM.

Motivated by this insight, we propose a model averaging framework
for density-convoluted support vector machines, referred to as
DCSVMMA. The proposed method consists of two main components.
First, when the original feature dimension is large, directly
considering all possible predictor subsets is computationally
infeasible. We therefore use the solution path of an
$\ell_1$-penalized DCSVM to screen and rank predictors and
construct a nested sequence of candidate models. Then, the
coefficients within each candidate model are estimated using an
$\ell_2$-penalized DCSVM. Second, rather than selecting a single
candidate model, DCSVMMA determines non-negative averaging weights
by minimizing a cross-validation criterion based on the
density-convoluted hinge loss. Because this loss is smooth and
twice differentiable, the resulting weight-selection problem can
be handled using standard smooth optimization methods, thereby
avoiding the non-differentiability encountered in hinge-loss-based
model averaging.

The main contributions of this paper are threefold. First, we
introduce model averaging into the DCSVM framework and develop a
complete procedure that combines solution path based
candidate-model construction with cross-validated model averaging.
In this way, the proposed method retains the smooth-loss structure
of DCSVM while accounting for the uncertainty arising from the selection of a single candidate model. Second, we establish the consistency of
the coefficient estimators and the asymptotic optimality of the
proposed model averaging method. We further establish consistency
of the weight estimators: when correctly specified candidate
models are present, the total weight assigned to these models
converges to one, and when the correctly specified candidate model
is unique, its weight estimator converges to one. 
Third, extensive simulation studies and a real-data application are
conducted to evaluate the finite-sample performance of DCSVMMA.
The numerical results examine its predictive accuracy, robustness
to model misspecification, and computational efficiency relative
to several model selection and model averaging alternatives.

The remainder of the paper is organized as follows.
Section~\ref{sec:model} introduces the model setup and the model
averaging estimation method.
Section~\ref{sec:theory} presents the theoretical properties and
the proposed algorithms.
Section~\ref{sec:simulation} reports the simulation studies.
Section~\ref{sec:realdata} illustrates the application of the proposed method on a real dataset.
Section~\ref{sec:conclusion} concludes the paper.
Technical proofs and additional simulation results are provided
in the Appendix.

\section{Model Setup and Model Averaging Method}
\label{sec:model}

\subsection{DCSVM and Model Averaging}

Consider a random sample $\mathcal{D}_n = \{(\mathbf{x}_i, y_i)\}_{i=1}^n$, where $y_i \in \{-1, +1\}$ and each $(\mathbf{x}_i, y_i)$ is independently drawn from an identical distribution. Denote $\mathbf{x}_i = (1, x_{i1}, \ldots, x_{ip})^\top \in \mathbb{R}^{p+1}$ and let $\mathbf{x}_i^+ = (x_{i1}, \ldots, x_{ip})^\top$. Write $\boldsymbol{\beta} = (\beta_0, \beta_1, \ldots, \beta_p)^\top \in \mathbb{R}^{p+1}$ and $\boldsymbol{\beta}^+ = (\beta_1, \ldots, \beta_p)^\top \in \mathbb{R}^p$, where $\boldsymbol{\beta}^+$ corresponds to the covariates.

The standard SVM is a binary linear classifier that seeks an optimal separating hyperplane by minimizing the regularized empirical risk, that is, the SVM solves
\begin{equation}
\label{eq1}
\frac{1}{n} \sum_{i=1}^n L(y_i \mathbf{x}_i^\top \boldsymbol{\beta}),
\end{equation}
where $L(v) = (1-v)_+ = \max(0, 1-v)$ is the hinge loss.
The hinge loss is convex and penalizes observations with small or negative signed decision values, thereby contributing to the good generalization performance of the SVM. However, it is non-differentiable at \(v=1\): the subgradient jumps from \(-1\) to 0 at this point. This kink poses computational challenges, where smooth first- and second-order optimization methods cannot be applied directly, and subgradient-based solvers may converge slowly or produce unstable solution paths.

To resolve this, Wang et al.~\cite{Wang2023} proposed the DCSVM, which replaces the hinge loss with a smoothed version constructed via kernel density estimation. The key observation is that the empirical risk in \eqref{eq1} can be viewed as taking the expectation of the hinge loss with respect to the empirical distribution of the random variable $y_i \mathbf{x}_i^\top \boldsymbol{\beta}$. To obtain a smooth objective, the empirical distribution is replaced by a kernel density estimation. Let $\widehat{F}_n(t; \boldsymbol{\beta})$ be the kernel-smoothed cumulative distribution function
\begin{equation*}
\widehat{F}_n(t; \boldsymbol{\beta}) = \frac{1}{n} \sum_{i=1}^n \int_{-\infty}^t \frac{1}{h} K\left(\frac{u - y_i \mathbf{x}_i^\top \boldsymbol{\beta}}{h}\right)\,du,
\end{equation*}
where $K(\cdot)$ is a symmetric kernel density function, $h > 0$ is a bandwidth. Then the smoothed risk becomes
\begin{align*}
\int_{-\infty}^{\infty} L(t)\,d\widehat{F}_n(t; \boldsymbol{\beta})
&= \frac{1}{n} \sum_{i=1}^n \int_{-\infty}^{\infty} L(t) \frac{1}{h} K\left(\frac{t - y_i \mathbf{x}_i^\top \boldsymbol{\beta}}{h}\right)\,dt = \frac{1}{n} \sum_{i=1}^n L_h(y_i \mathbf{x}_i^\top \boldsymbol{\beta}),
\end{align*}
defining the smoothed hinge loss as the convolution
\begin{align}
L_h(v) &= (L * K_h)(v) = \int_{-\infty}^{\infty} L(t) K_h(t-v)\,dt = \int_{-\infty}^{\infty} (1-t)_+ \frac{1}{h} K\left(\frac{t-v}{h}\right)\,dt,
\end{align}
where $K_h(u) = h^{-1}K(u/h)$. This convolution yields a smooth and convex loss function that retains the essential properties of the hinge loss. As \(h \to 0\), \(L_h(v) \to L(v)\) pointwise, that is the smoothed objective recovers the standard SVM in the limit.

Two common choices for the kernel $K(\cdot)$ are the Gaussian kernel and the Epanechnikov kernel. For the Gaussian kernel $K(u) = \frac{1}{\sqrt{2\pi}} e^{-u^2/2}$, the smoothed hinge loss is
\begin{equation*}
L_h^G(v) = (1-v)\Phi\left(\frac{1-v}{h}\right) + \frac{h}{\sqrt{2\pi}} \exp\left(-\frac{(1-v)^2}{2h^2}\right),
\end{equation*}
where $\Phi(\cdot)$ is the standard normal cumulative distribution function.
For the Epanechnikov kernel $K(u) = \frac{3}{4}(1-u^2)I_{[-1,1]}(u)$, the smoothed hinge loss is
\begin{equation*}
L_h^E(v) =
\begin{cases}
1-v, & v \leq 1-h, \\[4pt]
\dfrac{(1-v+h)^3(3h-(1-v))}{16h^3}, & 1-h < v \leq 1+h, \\[6pt]
0, & v > 1+h.
\end{cases}
\end{equation*}
In both cases, \(L_h(\cdot)\) is twice continuously differentiable with a Lipschitz-continuous derivative; see Appendix~\ref{sec:A.1}. The closed-form expression renders the smoothed hinge loss especially amenable to gradient-based optimization. Such smoothness further facilitates the numerical optimization of the model-averaging weights.

Let there be $S_n$ candidate models, each containing a different subset of covariates. Assume that each model includes at least one covariate in addition to the intercept, so that at most $2^p - 1$ models are possible. After possibly screening out uninformative features, we consider $S_n \leq 2^p - 1$ models. For the $s$th model, let $\mathcal{M}_s = \{j_1, \ldots, j_{p_s}\} \subset \{1, \ldots, p\}$ denote the index set of selected covariates with cardinality $p_s$, and let $\mathbf{x}_{(s),i} = (1, x_{(s),i,j_1}, \ldots, x_{(s),i,j_{p_s}})^\top$ be the corresponding predictor vector. Here, $x_{(s),i,j_k}$ represents the observed value of the $j_k$th original covariate for the $i$th observation under the $s$th candidate model. When the observation index $i$ is omitted, $\mathbf{x}_{(s)} = (1, x_{(s),j_1}, \ldots, x_{(s),j_{p_s}})^\top$ denotes the generic random vector of covariates for the $s$th model, where $x_{(s),j_k}$ are the corresponding random variables. The coefficient vector for this model is $\boldsymbol{\beta}_{(s)} = (\beta_{(s)0}, \beta_{(s)j_1}, \ldots, \beta_{(s)j_{p_s}})^\top$. We estimate $\boldsymbol{\beta}_{(s)}$ by minimizing the penalized smoothed hinge loss:
\begin{align}
\widehat{\boldsymbol{\beta}}_{(s)}
&= \arg\min_{\boldsymbol{\beta}_{(s)} \in \mathbb{R}^{p_s+1}} \frac{1}{n} \sum_{i=1}^n L_h\left(y_i \mathbf{x}_{(s),i}^\top \boldsymbol{\beta}_{(s)}\right)  + \frac{\lambda_n}{2}\|\boldsymbol{\beta}_{(s)}^+\|_2^2, \quad s = 1, 2, \ldots, S_n,
\end{align}
where $\lambda_n$ is a tuning parameter and $\boldsymbol{\beta}_{(s)}^+$ denotes the part of $\boldsymbol{\beta}_{(s)}$ corresponding to the covariates.

Following Zou et al.~\cite{Zou2023}, we define the ``quasi-true'' parameter $\boldsymbol{\beta}_{(s)}^*$ as the minimizer of the population smoothed hinge loss:
\begin{align}
\boldsymbol{\beta}_{(s)}^*
&= \arg\min_{\boldsymbol{\beta}_{(s)} \in \mathbb{R}^{p_s+1}} \mathbb{E}\left[L_h\left(y \mathbf{x}_{(s)}^\top \boldsymbol{\beta}_{(s)}\right)\right], \quad s = 1, 2, \ldots, S_n.
\end{align}

To facilitate aggregation across models, let $\Pi_s$ be a $(p+1) \times (p_s+1)$ selection matrix mapping $\boldsymbol{\beta}_{(s)}$ to the full-dimensional space, $\widehat{\boldsymbol{\beta}}_s = \Pi_s \widehat{\boldsymbol{\beta}}_{(s)}$. The model average estimator of $\boldsymbol{\beta}$ is then defined as
\begin{equation}
\widehat{\boldsymbol{\beta}}(\mathbf{w}) = \sum_{s=1}^{S_n} w_s \widehat{\boldsymbol{\beta}}_s, \quad s = 1, 2, \ldots, S_n,
\end{equation}
where $\mathbf{w} = (w_1, \ldots, w_{S_n})^\top$ belongs to the weight set $\mathcal{W} = \{\mathbf{w} \in [0,1]^{S_n}: \sum_{s=1}^{S_n} w_s = 1\}$. We refer to this estimator as the DCSVM model average (DCSVMMA) estimator.

\subsection{Weight Choice Criterion}

For any weight vector $\mathbf{w} \in \mathcal{W}$, define the in-sample prediction loss as
\begin{equation}
L_n(\mathbf{w}) = \frac{1}{n} \sum_{i=1}^n L_h\left(y_i \mathbf{x}_i^\top \widehat{\boldsymbol{\beta}}(\mathbf{w})\right).
\end{equation}

However, directly minimizing $L_n(\mathbf{w})$ may lead to overfitting. Therefore, we consider the out-of-sample prediction risk. Let $(\widetilde{y}, \widetilde{\mathbf{x}})$ be an independent copy from the same distribution. The conditional risk of $\widehat{\boldsymbol{\beta}}(\mathbf{w})$ is
\begin{equation}
R_n(\mathbf{w}) = \mathbb{E}\left[L_h\left(\widetilde{y} \widetilde{\mathbf{x}}^\top \widehat{\boldsymbol{\beta}}(\mathbf{w})\right) \mid \mathcal{D}_n\right].
\end{equation}

We use $J$-fold cross-validation to split the data into training and test sets for estimating $R_n(\mathbf{w})$. Partition the data into $J$ blocks of roughly equal size, and let $M=\lfloor n/J\rfloor$. For $j=1,\ldots,J-1$, define $\mathcal{A}(j)=\{(j-1)M+1,(j-1)M+2,\ldots,jM\}$, and let $\mathcal{A}(J)=\{(J-1)M+1,\ldots,n\}$, so that the remaining observations are included in the last block. Define $\mathcal{B}(j)=\{1,2,\ldots,n\}\cap\mathcal{A}(j)^c$ for $j=1,\ldots,J$. Denote $|\mathcal{A}(j)|$ and $|\mathcal{B}(j)|$ as the numbers of observations in $\mathcal{A}(j)$ and $\mathcal{B}(j)$, respectively.
For each candidate model $s$, compute $\widetilde{\boldsymbol{\beta}}_{(s)}^{[-j]}$ by minimizing the smoothed loss in the training set $\mathcal{B}(j)$:
\begin{align}
\widetilde{\boldsymbol{\beta}}_{(s)}^{[-j]}
&= \arg\min_{\boldsymbol{\beta}_{(s)} \in \mathbb{R}^{p_s+1}} \frac{1}{|\mathcal{B}(j)|} \sum_{i \in \mathcal{B}(j)} L_h\left(y_i \mathbf{x}_{(s),i}^\top \boldsymbol{\beta}_{(s)}\right) + \frac{\lambda_n}{2}\|\boldsymbol{\beta}_{(s)}^+\|_2^2, \quad s = 1, 2, \ldots, S_n,\quad j = 1, 2, \ldots, J.
\end{align}

Then, for a given weight vector $\mathbf{w}$, define the cross-validated model average predictor as $\widetilde{\boldsymbol{\beta}}^{[-j]}(\mathbf{w}) = \sum_{s=1}^{S_n} w_s \Pi_s \widetilde{\boldsymbol{\beta}}_{(s)}^{[-j]}$. The cross-validation criterion is
\begin{equation}
\mathrm{CV}_n(\mathbf{w}) = \frac{1}{n} \sum_{j=1}^J \sum_{i \in \mathcal{A}(j)} L_h\left(y_i \mathbf{x}_i^\top \widetilde{\boldsymbol{\beta}}^{[-j]}(\mathbf{w})\right).
\end{equation}
The optimal weight vector is chosen to minimize $\mathrm{CV}_n(\mathbf{w})$ over $\mathcal{W}$:
\begin{equation}
\label{eq:cv_weight}
\widehat{\mathbf{w}} = \arg\min_{\mathbf{w} \in \mathcal{W}} \mathrm{CV}_n(\mathbf{w}).
\end{equation}

\section{Theoretical Properties and Algorithms}
\label{sec:theory}

\subsection{Conditions and Theoretical Results}

We assume regularity conditions similar to those in the DCSVM and model averaging literature, including bounded design and smoothness of the loss. For each candidate model $s$, define

\begin{equation*}
\mathbf{H}_s(\boldsymbol{\beta}_{(s)}) = \mathbb{E}[L_h''(y_i \mathbf{x}_{(s),i}^\top \boldsymbol{\beta}_{(s)}) \mathbf{x}_{(s),i} \mathbf{x}_{(s),i}^\top],
\end{equation*}
where $L_h''$ denotes the second derivative of the density-convoluted loss function $L_h$. This matrix plays the role of the Hessian of the population loss, as discussed in Wang et al.~\cite{Wang2023}.

\begin{condition}
The kernel $K$ is a symmetric probability density satisfying $\int_{\mathbb R}|u|K(u)\,du<\infty$. There exist constants $C_K,D_K>0$ such that $\sup_{u\in\mathbb R}K(u)\leq C_K$ and $|K(u)-K(v)|\leq D_K|u-v|$ for all $u,v\in\mathbb R$.
\end{condition}

\begin{condition}
There exists a constant $C_1 > 0$ such that $\max_{1 \leq i \leq n} \max_{1 \leq j \leq p} |x_{ij}| < C_1$.
\end{condition}

\begin{condition}
For $s = 1, 2, \ldots, S_n$, the $s$th candidate model has a unique quasi-true parameter $\boldsymbol{\beta}_{(s)}^*$, and there exists a constant $C_2 > 0$ such that $\|\boldsymbol{\beta}_{(s)}^*\|_2 \leq C_2 \sqrt{p_s+1}$.
\end{condition}

\begin{condition}
For $s = 1, 2, \ldots, S_n$, there exists a positive constant $c_0$ such that $\min_{1 \leq s \leq S_n} \lambda_{\min}\{\mathbf{H}_s(\boldsymbol{\beta}_{(s)}^*)\} \geq c_0>0$, where $\lambda_{\min}(\cdot)$ denotes the smallest eigenvalue of a matrix.
\end{condition}

\begin{condition}
$p_{\max} = O(n^\kappa)$ and $S_n = O(n^\tau)$ for constants $\kappa \in (0, 1/4)$ and $\tau \in (0, 1-2\kappa)$, where $p_{\max} = \max_{1 \leq s \leq S_n} (p_s + 1)$.
\end{condition}

\begin{condition}
$\lambda_n = O\left(\sqrt{{\log(p_{\max})}/{n}}\right)$.
\end{condition}

\begin{condition}
There exists a constant $\xi_0 > 0$ such that $\liminf_{n \to \infty} \xi_n \geq \xi_0$,
where $\xi_n = \inf_{\mathbf{w} \in \mathcal{W}} R_n(\mathbf{w})$.
\end{condition}

Condition 1 imposes regularity conditions on the smoothing kernel. The finite first absolute moment ensures that the density-convoluted loss is well defined, while the boundedness and Lipschitz continuity of the kernel ensure that $L_h''$ is bounded and Lipschitz continuous for each fixed $h>0$. These properties facilitate uniform control of the empirical Hessian under local parameter perturbations.A similar Lipschitz condition on the kernel is imposed in Proposition 4.2 of He et al.~\cite{He2023} to control local fluctuations of the empirical Hessian. Both the Gaussian and the Epanechnikov kernels satisfy Condition 1. Condition 2 assumes that the covariates are uniformly bounded, which facilitates uniform control of the stochastic terms in the estimation; similar conditions are used in Zou et al.~\cite{Zou2023}. Condition 3 requires each candidate model to have a unique quasi-true parameter and allows $\|\boldsymbol{\beta}_{(s)}^*\|_2$ to grow at most at the order of $\sqrt{p_s+1}$. This controls the growth of the parameter space as the candidate-model dimension increases; related assumptions and discussions concerning population minimizers and quasi-true parameters can be found in Zhang et al.~\cite{Zhang2016}, Ando and Li~\cite{Ando2017}, and Zou et al.~\cite{Zou2023}. Condition 4 requires the population Hessian $\mathbf{H}_s(\boldsymbol{\beta}_{(s)}^*)$ to be uniformly positive definite, providing the local curvature needed for the asymptotic analysis. Compared with the hinge-loss-based framework of Zou et al.~\cite{Zou2023}, the twice-differentiable density-convoluted hinge loss avoids the additional treatment of non-differentiable hinge points; see also Wang et al.~\cite{Wang2023}. Condition 5 specifies the allowable growth rates of the maximal candidate model dimension $p_{\max}$ and the number of candidate models $S_n$; related conditions are considered in Zou et al.~\cite{Zou2023}. Condition 6 controls the order of the $\ell_2$ regularization parameter $\lambda_n$, ensuring that the penalty term does not dominate the estimation error rates asymptotically; a condition of the same order is used in Zou et al.~\cite{Zou2023}. Finally, Condition 7 requires the minimum out-of-sample risk over the weight space to be bounded away from zero, preventing the denominator in the relative-risk criterion from degenerating. Similar conditions controlling the size of the minimum risk are used in model averaging; see, for example, Hansen and Racine~\cite{Hansen2012}, Ando and Li~\cite{Ando2017} and Zou et al.~\cite{Zou2023}.

We next introduce the notation required to study the consistency of the model weight estimator. For any weight vector $\mathbf{w}\in\mathcal{W}$, define $\boldsymbol{\beta}^*(\mathbf{w})=\sum_{s=1}^{S_n}w_s\Pi_s\boldsymbol{\beta}_{(s)}^*$ as the weighted average of the quasi-true coefficient vectors, where $\Pi_s$ embeds $\boldsymbol{\beta}_{(s)}^*$ into the full $(p+1)$-dimensional coefficient space. The corresponding population smoothed hinge risk is
\begin{equation}
\label{eq:quasi_true_risk}
R_n^*(\mathbf{w}) = \mathbb{E}\left[L_h\left(y\mathbf{x}^{\top}\boldsymbol{\beta}^*(\mathbf{w})\right)\right].
\end{equation}
Let $\mathcal{D}\subseteq\{1,2,\ldots,S_n\}$ denote the nonempty index set of correctly specified candidate models. These models have the same population-optimal decision function after their quasi-true parameters are embedded into the full-dimensional space. Define $\mathcal{W}_{\mathcal{D}}=\{\mathbf{w}\in\mathcal{W}:\sum_{s\in\mathcal{D}}w_s=1\}$ as the set of weight vectors assigning all weight to correctly specified models, and let $\rho(\mathbf{w})=\sum_{s\in\mathcal{D}}w_s$ denote the total weight assigned to these models. Define the infimum of the population smoothed hinge risk over $\mathcal{W}$ by
\begin{equation}
\label{eq:correct_weight_notation}
R_{0n}^* = \inf_{\mathbf{w}\in\mathcal{W}}R_n^*(\mathbf{w}).
\end{equation}

\begin{condition}
For every $\mathbf{w}\in\mathcal{W}_{\mathcal{D}}$, $R_n^*(\mathbf{w})=R_{0n}^*$. Moreover, for every fixed $\epsilon\in(0,1)$, there exists a constant $c_{\epsilon}>0$ such that $\liminf_{n\to\infty}\Delta_n(\epsilon) \geq c_{\epsilon}$,
where $\Delta_n(\epsilon)=\inf_{\substack{\mathbf{w}\in\mathcal{W}\\ \rho(\mathbf{w})\leq 1-\epsilon}}\left\{R_n^*(\mathbf{w})-R_{0n}^*\right\}$.
\end{condition}

Condition 8 is an identification condition for the model weights. Its first part states that any weight vector supported entirely on the correctly specified models attains the minimum population smoothed hinge risk. Its second part requires that a weight vector assigning at least $\epsilon$ total weight to the misspecified models has a population risk separated from $R_{0n}^*$ by a positive amount. This condition is necessary for distinguishing the correctly specified models through a risk-based criterion: if a weight vector with non-vanishing weight on misspecified models attained the same minimum risk, the population risk itself could not identify whether such misspecified weights were present.

\begin{lemma}
\label{lem:main}
Under Conditions 1--6, the DCSVM estimator for each candidate model satisfies
\begin{equation}
\max_{1 \leq s \leq S_n} \|\widehat{\boldsymbol{\beta}}_{(s)} - \boldsymbol{\beta}_{(s)}^*\|_2 = O_p\left(\sqrt{\frac{p_{\max} \log p_{\max}}{n}}\right).
\end{equation}
Moreover, the leave-one-fold estimators $\widetilde{\boldsymbol{\beta}}_{(s)}^{[-j]}$ obtained by removing the $j$th fold of data also satisfy
\begin{equation}
\max_{1 \leq j \leq J} \max_{1 \leq s \leq S_n} \|\widetilde{\boldsymbol{\beta}}_{(s)}^{[-j]} - \boldsymbol{\beta}_{(s)}^*\|_2 = O_p\left(\sqrt{\frac{p_{\max} \log p_{\max}}{n}}\right),
\end{equation}
where $J$ is the number of folds in cross-validation.
\end{lemma}

The proof of Lemma~\ref{lem:main} is provided in Appendix~\ref{sec:A.2}. Lemma~\ref{lem:main} establishes the uniform consistency of the coefficient estimators across all candidate models. Both the estimators based on the full sample and the leave-one-fold estimators used in cross-validation converge to their corresponding quasi-true coefficient vectors at the rate $O_p\bigl(\sqrt{p_{\max}\log p_{\max}/n}\bigr)$.

\begin{theorem}
\label{thm:main}
Under Conditions 1--7, the DCSVMMA estimator satisfies
\begin{equation}
\frac{R_n(\widehat{\mathbf{w}})}{\inf_{\mathbf{w} \in \mathcal{W}} R_n(\mathbf{w})} \to 1 \quad \text{in probability}.
\end{equation}
\end{theorem}

The proof of Theorem~\ref{thm:main} is provided in Appendix~\ref{sec:A.3}. Theorem~\ref{thm:main} establishes the asymptotic optimality of the proposed DCSVMMA method. Specifically, its risk is asymptotically equivalent to that of the infeasible optimal model average over the weight space $\mathcal{W}$.

\begin{theorem}
\label{thm:weight_consistency}
Under Conditions 1--6 and 8, if $\mathcal{D}$ is nonempty, then the cross-validation weights in \eqref{eq:cv_weight} satisfy
\begin{equation}
\label{eq:weight_consistency}
\widehat{\rho} := \sum_{s\in\mathcal{D}}\widehat{w}_s \to 1 \quad\text{in probability}.
\end{equation}
If $\mathcal{D}=\{s_0\}$ contains only one correctly specified model, then $\widehat{w}_{s_0}\to1$ in probability.
\end{theorem}

The proof of Theorem~\ref{thm:weight_consistency} is provided in Appendix~\ref{sec:A.4}. Theorem~\ref{thm:weight_consistency} establishes the consistency of the DCSVMMA weight estimator. When several correctly specified models are included in the candidate set, their total cross-validation weight estimator converges to one in probability. Equivalently, the total weight estimator assigned to incorrectly specified models converges to zero in probability. When the correctly specified model is unique, its weight estimator converges to one in probability, which yields the selection consistency for that model.

\subsection{Screening Process and Algorithms}

When $p$ is large, considering all $2^p-1$ possible candidate models is computationally prohibitive. Motivated by the screening strategy of Zhang et al.~\cite{zhang2020}, we use the solution path of an $\ell_1$-penalized DCSVM to rank the covariates and construct a nested sequence of candidate models. Specifically, for a given penalty parameter $\lambda_1>0$, we consider
\begin{align}
\widehat{\boldsymbol{\beta}}(\lambda_1)
&= \arg\min_{\boldsymbol{\beta}\in\mathbb{R}^{p+1}} \biggl\{\frac{1}{n}\sum_{i=1}^n L_h\!\left(y_i\mathbf{x}_i^\top\boldsymbol{\beta}\right)
 + \lambda_1\|\boldsymbol{\beta}^+\|_1\biggr\},
\label{eq:l1_screening}
\end{align}
where $\boldsymbol{\beta}^+$ denotes the coefficient vector excluding the intercept.

We compute the solution path over an increasing sequence of penalty parameters in $[a,b]$:
\[
0<a\leq\lambda_{1,1}<\lambda_{1,2}<\cdots<\lambda_{1,L}\leq b,
\]
where $\lambda_{1,l}$ denotes the $l$th value of the penalty parameter $\lambda_1$ along the solution path, for $l=1,\ldots,L$. For each $\lambda_{1,l}$, define the active set
\[
\mathcal{C}_l = \left\{ j: \widehat{\beta}_j(\lambda_{1,l})\neq 0,\; j=1,\ldots,p \right\}, \quad l=1,\ldots,L.
\]
Starting from the smallest penalty, each covariate index is recorded only when its coefficient first becomes zero as $\lambda_1$ increases. Covariates whose coefficients first become zero at larger penalty values are placed earlier in the ordering, and those remaining nonzero throughout the path are placed first. If several covariates have the same first-zero position, ties are resolved first by their maximum absolute coefficients along the path, in decreasing order, and then by their original indices. This procedure yields an ordered sequence of distinct covariate indices $j^{(1)},j^{(2)},\ldots,j^{(p)}$, where $j^{(r)}\in\{1,\ldots,p\}$ denotes the index of the covariate ranked in the $r$th position.

Based on this ordering, we construct $S_n$ nested candidate models. For $s=1,\ldots,S_n$, where $S_n\leq p$, the $s$th candidate model contains the intercept and the first $s$ ranked covariates. Thus, $p_s=s$, and the covariate index set is
\[
\mathcal{M}_s = \left\{ j^{(1)},j^{(2)},\ldots,j^{(s)} \right\}, \quad s=1,\ldots,S_n.
\]
Accordingly, the predictor vector for the $s$th candidate model is
\[
\mathbf{x}_{(s),i} = \left(1, x_{i,j^{(1)}}, x_{i,j^{(2)}}, \ldots, x_{i,j^{(s)}} \right)^\top.
\]
Therefore,
\[
\mathcal{M}_1 \subsetneq \mathcal{M}_2 \subsetneq \cdots \subsetneq \mathcal{M}_{S_n},
\]
and the candidate models are nested by construction. This screening-and-ranking procedure reduces the candidate model set from the $2^p-1$ possible nonempty subsets of the original predictors to only $S_n$ nested models, substantially reducing the computational burden when the original feature dimension is large.

Note that the $\ell_1$ penalty in \eqref{eq:l1_screening} is used only for variable screening and ranking. After the candidate models have been constructed, the coefficients within each candidate model are estimated using the $\ell_2$-penalized DCSVM described in Section~\ref{sec:model}, and the candidate models are subsequently combined using the cross-validation weights defined above. The choice of $S_n$ used in the numerical studies is described in Sections~\ref{sec:simulation} and~\ref{sec:realdata}.

The complete estimation procedure is summarized in Algorithm~\ref{alg:1}, and the prediction procedure is given in Algorithm~\ref{alg:2}.

\begin{algorithm}[H]
    \caption{Calculate $\hat{\mathbf{w}}$}
    \label{alg:1}
    \begin{algorithmic}[1]

        \Require $\mathcal{D}_n=\{(x_1,y_1),(x_2,y_2),\ldots,(x_n,y_n)\}$, $a$, $b$, $L$, $C_0=\emptyset$, $I=\text{list()}$, $J$, $\lambda_n$, $S_n$, and $h$

        \Statex \textbf{Parameters:} $b$ is the largest $\ell_1$ penalty value in the solution path and is automatically computed by the \texttt{dcsvm} package from the maximal absolute initial gradient. It is the smallest penalty value for which all covariate coefficients are shrunk to zero. Since $n_{\mathrm{train}}<p$ in our simulations, the package uses its default value $\texttt{lambda.factor}=0.01$, and the smallest penalty value is $a=0.01b$. $L=\max\{50,\lfloor p/5\rfloor\}$. $J=5$ is the number of folds in cross-validation. $\lambda_n=0.1$ is the $\ell_2$ penalty parameter used to estimate the coefficients within each candidate model. The bandwidth is $h=Cn_{\mathrm{train}}^{-1/5}$ with $C\in\{0.2,0.5,1\}$, where $n_{\mathrm{train}}$ is the size of the complete training set in each numerical replication. The same $h$ is used for screening, cross-validation, and prediction. $S_n$ is the number of nested candidate models.

        \State \textbf{Step 1: Pre-screening}
        \For{$l=0$ \textbf{to} $L$}
            \State $\lambda_1\leftarrow b-l(b-a)/L$
            \State $\hat{\bm\beta}(\lambda_1)\leftarrow\argmin_{\bm\beta\in\mathbb{R}^{p+1}}n^{-1}\sum_{i=1}^n L_h(y_i\bm x_i^\top\bm\beta)+\lambda_1\|\bm\beta^+\|_1$ \# $\hat{\bm\beta}=(\hat\beta_0,(\hat{\bm\beta}^{+})^\top)^\top$, $\hat{\bm\beta}^{+}=(\hat\beta_1^{+},\ldots,\hat\beta_p^{+})^\top$
            \State $C_{l+1}\leftarrow\{i:\hat\beta_i^{+}(\lambda_1)\neq0,\ i=1,\ldots,p\}$
            \State $I\leftarrow I.\,\text{append}\big(\text{vector}((C_{l+1}\setminus C_l)\setminus\operatorname{set}(I))\big)$ \# append only indices not already recorded in $I$
        \EndFor
        \State $I\leftarrow I.\,\text{append}\big(\text{vector}(\{1,\ldots,p\}\setminus\operatorname{set}(I))\big)$
        \State Reorder $I$ using the first-zero ranking rule stated in the text
        \Statex Here, $C_0=\emptyset$ initializes the active-set sequence, and $\operatorname{set}(I)$ denotes the indices already recorded in $I$.
        \Statex \# Define the $s$th candidate model's feature index set as $\mathcal{M}_s=I[1:s]$ for $s=1,2,\ldots,S_n$, where $I[1:s]$ denotes the first $s$ variables in the ordered list $I$.

        \State \textbf{Step 2: Estimate each candidate model}
        \State Randomly partition the training observations into $J$ stratified folds $\mathcal A(1),\ldots,\mathcal A(J)$ of approximately equal size
        \For{$j=1$ \textbf{to} $J$}
            \State $\mathcal B(j)\leftarrow\{1,2,\ldots,n\}\cap\mathcal A(j)^c$
            \For{$s=1$ \textbf{to} $S_n$}
                \State $\tilde{\bm\beta}^{[-j]}_{(s)}\leftarrow\argmin_{\bm\beta_{(s)}\in\mathbb R^{p_s+1}}\Big\{\frac{1}{|\mathcal B(j)|}\sum_{i\in\mathcal B(j)}L_h(y_i\bm x_{(s),i}^{\top}\bm\beta_{(s)})+\frac{\lambda_n}{2}\|\bm\beta_{(s)}^+\|_2^2\Big\}$ \# $\bm x_{(s),i}$: elements from $\bm x_i$ with indices in $I[1:s]$
                \State $\tilde{\bm\beta}_s^{[-j]}\leftarrow\Pi_s\tilde{\bm\beta}_{(s)}^{[-j]}$ \# $\Pi_s$ is the selection matrix
            \EndFor
        \EndFor

        \State \textbf{Step 3: Calculate $\hat{\mathbf{w}}$}
        \State $\hat{\mathbf{w}}\leftarrow\argmin_{\mathbf w\in\mathcal W}n^{-1}\sum_{j=1}^J\sum_{i\in\mathcal A(j)}L_h\Big(y_ix_i^\top\sum_{s=1}^{S_n}w_s\tilde{\bm\beta}_s^{[-j]}\Big)$
        \State \textbf{return} $\hat{\mathbf{w}}$

    \end{algorithmic}
\end{algorithm}

\begin{algorithm}[H]
		\caption{Prediction}
		\label{alg:2}
		\begin{algorithmic}[1]
			\Require $\hat{\mathbf{w}}, x_{\text{new}}, I, S_n, \mathcal{D}_n = \{(x_{1},y_{1}),(x_{2},y_{2}),\ldots,(x_{n},y_{n})\}$

			\State Based on $I$, $S_n$ and $\mathcal{D}_n$, estimate each candidate model to obtain 
			\[
			\hat{\bm\beta}_{(s)} = \argmin_{\bm\beta_{(s)} \in \mathbb{R}^{p_s+1}} \left\{ \frac{1}{n}\sum_{i=1}^n L_h\big(y_i\mathbf{x}_{(s),i}^\top\bm\beta_{(s)}\big) + \frac{\lambda_{n}}{2}\|\bm\beta_{(s)}^+\|_2^2 \right\},
			\]
			\[\hat{\bm\beta}_s = \Pi_s\hat{\bm\beta}_{(s)}, \quad s = 1, 2, \ldots, S_n\]

			\State \textbf{return} $\text{sign}\Big(x_{\text{new}}^{\top} \sum_{s=1}^{S_n} \hat{w}_{s} \hat{\bm\beta}_{s}\Big)$
		\end{algorithmic}
	\end{algorithm}
    
\section{Simulation Studies}
\label{sec:simulation}

\subsection{Comparison Methods and Evaluation Metrics}
\label{subsec:methods}

To evaluate the finite-sample performance of the proposed DCSVMMA estimator under different simulation settings and sample sizes, we compare DCSVMMA with eight competing methods, including random forest, single-model DCSVM, model selection procedures, alternative model averaging methods, uniform weighting method, and a hinge-loss-based SVM model averaging method.

Random forest is a widely used ensemble learning method that constructs multiple decision trees using bootstrap samples and random feature selection, and aggregates their predictions to improve predictive accuracy and robustness~\cite{Breiman2001}. In our simulations, random forest is included as a representative machine-learning benchmark for classification.

We include the elastic-net DCSVM method, fitted directly using all $p$ input covariates without screening candidate models or model averaging. Following the tuning settings of Wang et al.~\cite{Wang2023}, we use five-fold cross-validation on the training sample to select $(h,\lambda_0,\lambda_1)$.
The optimal parameter combination is chosen to yield the smallest cross-validated classification error, 
where $h\in\{0.1,0.25,0.5,1\}$, the $\ell_2$ penalty parameter $\lambda_0$ is selected from $0.5\times\{10^{-4},10^{-3},10^{-2},10^{-1},1,5\}$, and the $\ell_1$ penalty parameter $\lambda_1$ is searched along the solution path generated by the \texttt{dcsvm} R package. 

We also consider several model selection and model averaging procedures based on the DCSVM candidate models. Following the form of the information criteria in Zhang et al.~\cite{Zhang2016}, we define the DCSVM information criteria (DCSVM-ICL) and its modified high dimensional version (DCSVM-ICH) as
\begin{align}
\text{DCSVM-ICL}_s
&= \sum_{i=1}^n L_h\left(y_i \mathbf{x}_{(s),i}^{\top}\widehat{\boldsymbol{\beta}}_{(s)}\right) + p_s\log(n), \quad s=1,2,\ldots,S_n,
\end{align}
and
\begin{align}
\text{DCSVM-ICH}_s
&= \sum_{i=1}^n L_h\left(y_i \mathbf{x}_{(s),i}^{\top}\widehat{\boldsymbol{\beta}}_{(s)}\right) + p_s\log^{3/2}(n), \quad s=1,2,\ldots,S_n,
\end{align}
respectively, where $L_h(\cdot)$ denotes the density-convoluted hinge loss and $p_s$ is the number of covariates included in the $s$th candidate model. DCSVM-ICL and DCSVM-ICH are model selection procedures that select the candidate model attaining the smallest value of the corresponding criterion. Compared with DCSVM-ICL, DCSVM-ICH uses the stronger complexity penalty $p_s\log^{3/2}(n)$, imposing a greater penalization on larger candidate models in high-dimensional settings.

Based on these information criteria, we construct two corresponding model averaging methods, denoted by SDCL and SDCH. Their weights assigned to the $s$th candidate model are defined as
\begin{equation}
\text{SDCL}_s = \frac{\exp\left(-\text{DCSVM-ICL}_s/2\right)}{\sum_{k=1}^{S_n}\exp\left(-\text{DCSVM-ICL}_k/2\right)}, \quad s=1,2,\ldots,S_n,
\end{equation}
and
\begin{equation}
\text{SDCH}_s = \frac{\exp\left(-\text{DCSVM-ICH}_s/2\right)}{\sum_{k=1}^{S_n}\exp\left(-\text{DCSVM-ICH}_k/2\right)}, \quad s=1,2,\ldots,S_n.
\end{equation}
In addition, DCSVM-UNIFORM assigns an equal weight of $1/S_n$ to each candidate model. The proposed DCSVMMA method instead determines the model weights by minimizing the cross-validated density-convoluted hinge loss defined in Equation~\eqref{eq:cv_weight}.

To evaluate the contribution of the density-convoluted loss relative to the original hinge loss, we also include SVCMA, an SVM model averaging procedure based on the classical hinge loss and cross-validation weight selection as in Zou et al.~\cite{Zou2023}. Thus, the classification performance comparison contains nine methods in total: RandomForest, DCSVM, DCSVM-ICL, DCSVM-ICH, SDCL, SDCH, DCSVM-UNIFORM, DCSVMMA, and SVCMA.

We evaluate predictive performance using the normalized smoothed hinge loss (NSHL) and the classification error rate (ER). Since RandomForest does not estimate a coefficient-based classification rule and is not constructed within the SVM model selection or model averaging framework, the density-convoluted hinge loss used to define NSHL is not applicable to this method. DCSVM is evaluated by ER only. Therefore, ER is reported for all nine methods, whereas NSHL is reported only for the remaining seven SVM-based methods.

The simulation study is independently repeated $D=100$ times. For the $d$th simulation replication, let $\{(\widetilde{\mathbf{x}}_i^{(d)},\widetilde{y}_i^{(d)})\}_{i=1}^{n_{\mathrm{test}}}$ be the independent test sample. The NSHL is defined as
\begin{equation}
\label{eq:NSHL}
\text{NSHL} = \frac{\displaystyle\sum_{d=1}^{D}\sum_{i=1}^{n_{\mathrm{test}}}L_h\left(\widetilde{y}_i^{(d)}\widetilde{\mathbf{x}}_i^{(d)\top}\widehat{\boldsymbol{\beta}}^{(d)}\left(\widehat{\mathbf{w}}^{(d)}\right)\right)}{\displaystyle\sum_{d=1}^{D}\sum_{i=1}^{n_{\mathrm{test}}}L_h\left(\widetilde{y}_i^{(d)}\widetilde{\mathbf{x}}_i^{(d)\top}\widehat{\boldsymbol{\beta}}^{(d)}\left(\mathbf{w}_{\mathrm{opt}}^{(d)}\right)\right)},
\end{equation}
where $\widehat{\mathbf{w}}^{(d)}$ is the weight vector obtained by a given model averaging method, and $\mathbf{w}_{\mathrm{opt}}^{(d)}$ is the infeasible optimal weight vector that minimizes the smoothed hinge loss evaluated on the test sample. Accordingly, an NSHL value closer to one indicates a performance closer to that of the infeasible optimal model average.

The classification error rate is defined as
\begin{equation}
\label{eq:ER}
\text{ER} = \frac{1}{D\,n_{\mathrm{test}}}\sum_{d=1}^{D}\sum_{i=1}^{n_{\mathrm{test}}}I\left(\widetilde{y}_i^{(d)}\neq\widehat{y}_i^{(d)}\right),
\end{equation}
where $\widehat{y}_i^{(d)}=\operatorname{sign}\left\{\widetilde{\mathbf{x}}_i^{(d)\top}\widehat{\boldsymbol{\beta}}^{(d)}\left(\widehat{\mathbf{w}}^{(d)}\right)\right\}$. Here, $D=100$ denotes the number of independent simulation replications and $n_{\mathrm{test}}=1000$ denotes the test sample size in each replication.

\subsection{Simulation Designs}
\label{subsec:designs}

We design a comprehensive simulation study to evaluate the performance of the proposed DCSVMMA method under diverging-dimensional settings with varying correlation structures and model specifications. The observed feature dimension is fixed at $p=1000$, and the baseline number of active covariates is $q=10$ for both DGPs. Every simulation setting is independently repeated $D=100$ times. For each replication and each training sample size $n_{\mathrm{train}}\in\{100,200,300,400\}$, we generate a pool of $n_{\mathrm{train}}+1000$ observations, of which $n_{\mathrm{train}}$ are used for training and the remaining 1000 are reserved for testing. We consider four simulation scenarios obtained by combining two DGPs with correctly specified and misspecified settings.

\noindent\textbf{DGP 1:} The binary response satisfies \(\Pr(Y_i=1)=\Pr(Y_i=-1)=0.5\). Conditional on $Y_i = y$, the predictor vector is generated according to \(\mathbf{x}_i\mid(Y_i=1)\sim N(\boldsymbol{\mu},\boldsymbol{\Sigma}),\ \mathbf{x}_i\mid(Y_i=-1)\sim N(-\boldsymbol{\mu},\boldsymbol{\Sigma}),\) where \(\boldsymbol{\mu}=(\underbrace{0.8,\ldots,0.8}_{q},0,\ldots,0)^\top\in\mathbb{R}^{p}.\) The covariance matrix follows an equal-correlation structure: \(\boldsymbol{\Sigma}=(\sigma_{jk})_{p\times p}\), where \(\sigma_{jj}=1\) for \(j=1,2,\ldots,p\), and \(\sigma_{jk}=0.5\) for \(1\leq j\neq k\leq p\).

\medskip

\noindent\textbf{DGP 2:} The predictor vector is generated from a multivariate normal distribution with mean $\mathbf{0}_p$ and covariance matrix $\boldsymbol{\Sigma}=(\sigma_{jk})_{p\times p}$, where $\sigma_{jj}=1$ for $j=1,2,\ldots,p$, and $\sigma_{jk}=0.5^{|j-k|}$ for $1\leq j\neq k\leq p$. Conditional on $\mathbf{x}_i$, the binary response is generated according to $\Pr(Y_i=1\mid\mathbf{x}_i)=\frac{\exp(\mathbf{x}_i^\top\boldsymbol{\beta})}{1+\exp(\mathbf{x}_i^\top\boldsymbol{\beta})}$, and $\Pr(Y_i=-1\mid\mathbf{x}_i)=\frac{1}{1+\exp(\mathbf{x}_i^\top\boldsymbol{\beta})}$, where $\boldsymbol{\beta}=(\underbrace{0.8,\ldots,0.8}_{q},0,\ldots,0)^\top\in\mathbb{R}^{p}$.

For each DGP, we further consider two specification settings involving omission of an active covariate:
\begin{enumerate}
\item \textbf{Correctly specified setting.} The data are generated with $q=10$ active covariates, and no active covariate is omitted.
\item \textbf{Misspecified setting.} We generate $q+1=11$ active covariates and omit the additional active covariate before fitting the model.
\end{enumerate}

For DCSVMMA, we consider the Epanechnikov and Gaussian kernels and set the bandwidth to $h=C\,n_{\mathrm{train}}^{-1/5}$, where $C\in\{0.2,0.5,1\}$. The screening step, candidate-model construction, and cross-validation weight optimization are conducted separately for each kernel and bandwidth setting. We present the results for the Epanechnikov kernel with \(C=1\) in this section. The results for the Epanechnikov kernel with \(C=0.2\) and \(C=0.5\), along with all the results for the Gaussian-kernel, are provided in Appendix~\ref{subsec:appendix_predictive_simulations}.

Before comparing the methods, we determine the number of candidate models $S_n$ separately for each DGP and specification setting. This selection experiment uses $n_{\mathrm{train}}=400$ training observations and 1000 test observations and is repeated 100 times. For each value of $S_n$ from 1 to 50, we evaluate the training and test classification error rates of DCSVMMA and SVCMA based on their respective candidate-model construction procedures. All cross-validation procedures use 5 folds.
For each scenario, we select a suitable $S_n$ from the ER curves in the test data set, where the ER changes little as more candidate models are added or the ER reaches its minimum.

\subsection{Simulation Results}
\label{subsec:results}

\begin{figure}[!t]
\centering
\subfloat[DGP 1, Correctly specified\label{fig:sn_dgp1_correct}]{\includegraphics[width=0.48\linewidth]{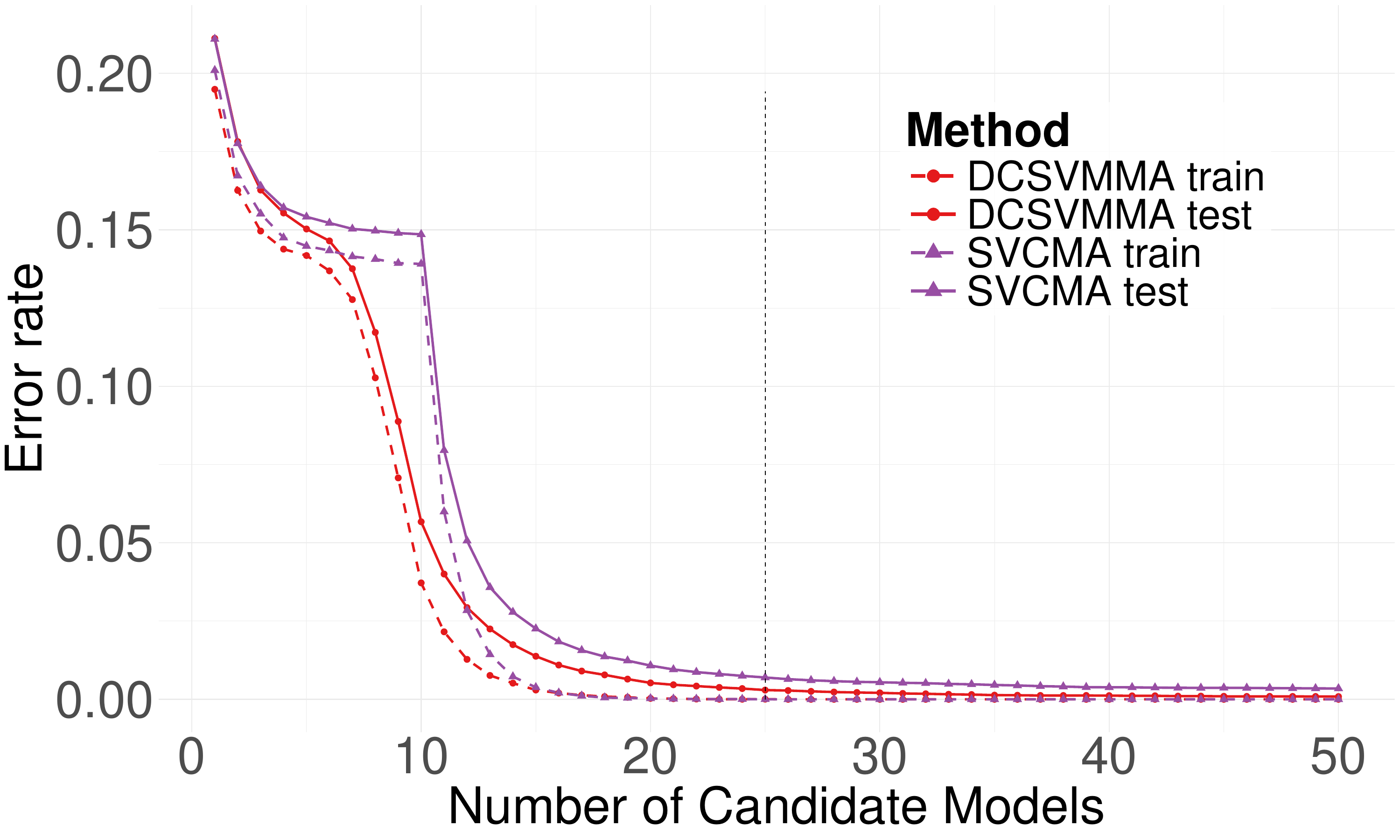}}
\hfill
\subfloat[DGP 1, Misspecified\label{fig:sn_dgp1_misspec}]{\includegraphics[width=0.48\linewidth]{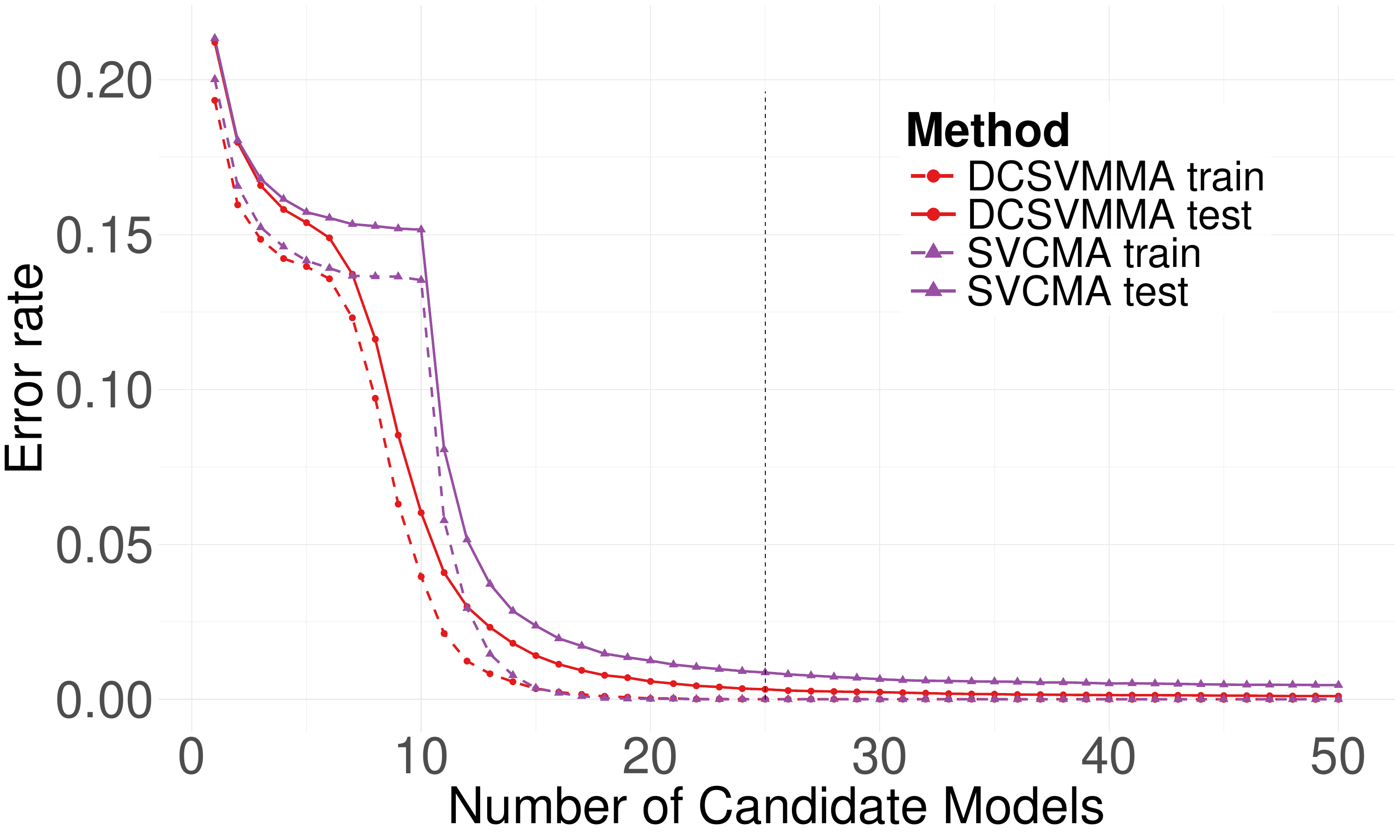}}
\par\medskip
\subfloat[DGP 2, Correctly specified\label{fig:sn_dgp2_correct}]{\includegraphics[width=0.48\linewidth]{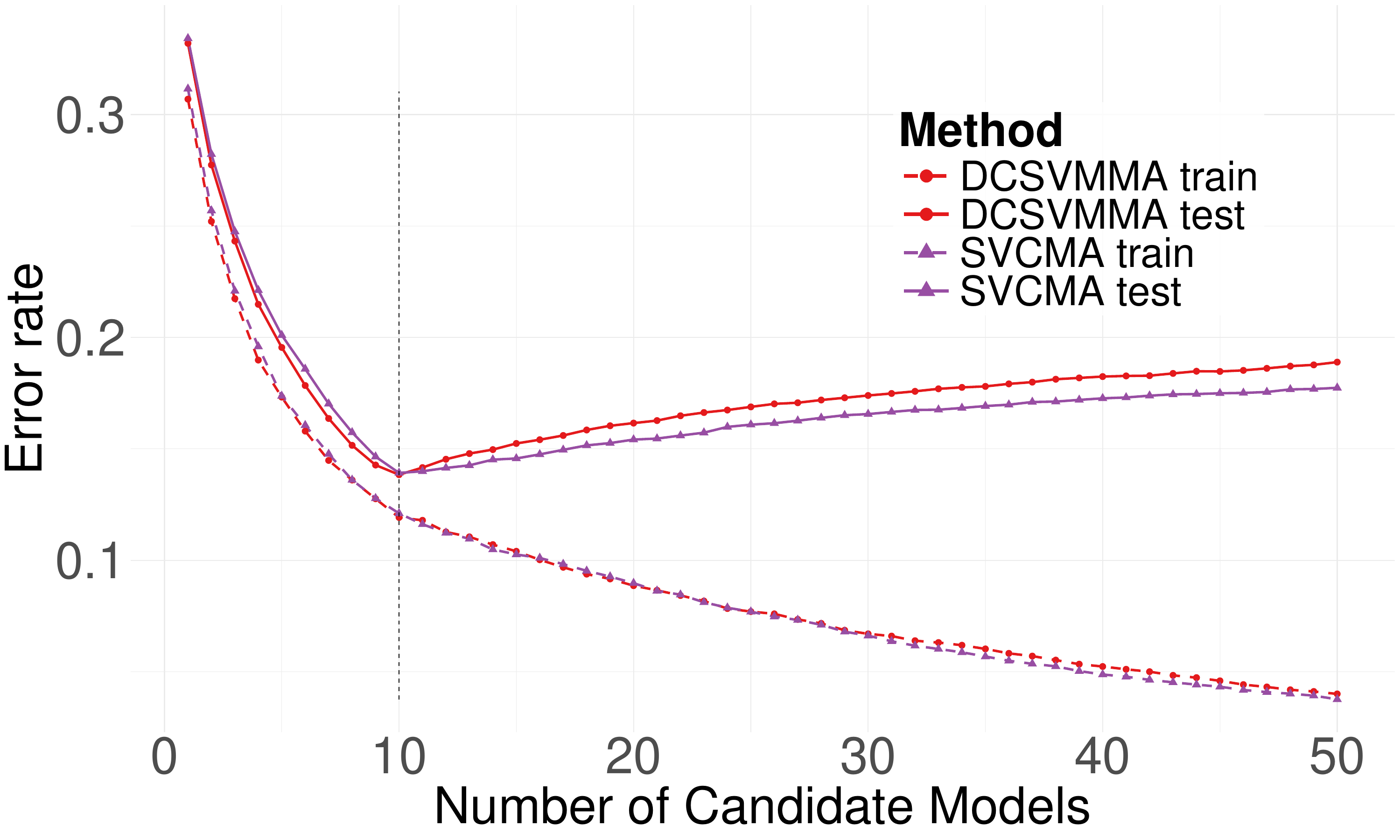}}
\hfill
\subfloat[DGP 2, Misspecified\label{fig:sn_dgp2_misspec}]{\includegraphics[width=0.48\linewidth]{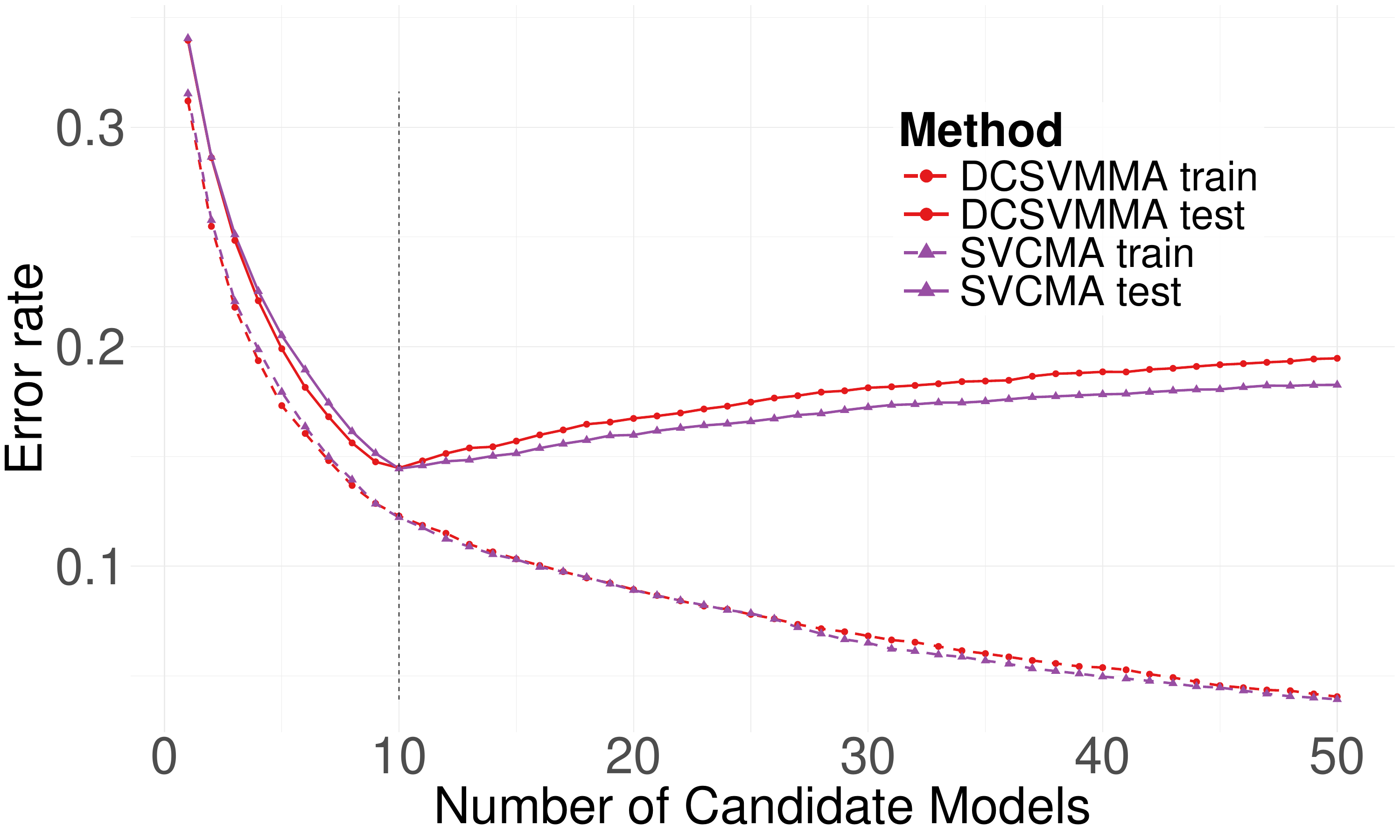}}
\caption{Mean training and test classification error rates versus $S_n$ for the four simulation scenarios with training sample size $n_{\mathrm{train}}=400$. The Epanechnikov kernel with \(C=1\) is used for DCSVMMA. The vertical line denotes the selected number of candidate models \(S_n\).}
\label{fig:sn_trend}
\end{figure}

Fig.~\ref{fig:sn_trend} shows how the mean training and test classification error rates of DCSVMMA and SVCMA, averaged over 100 replications, vary with $S_n$ for the four simulation scenarios, where an Epanechnikov kernel with \(C=1\) is adopted for DCSVMMA. Based on these curves, we use $S_n=25$ for DGP 1 and $S_n=10$ for DGP 2 under both correctly specified and misspecified settings. Because the two methods exhibit similar ER patterns as $S_n$ varies, we use the same number of candidate models for DCSVMMA and SVCMA within each scenario.

\begin{figure}[!t]
\centering
\subfloat[Correctly specified: NSHL\label{fig:dgp1_ep_c1_correct_nshl}]{\includegraphics[width=0.48\linewidth]{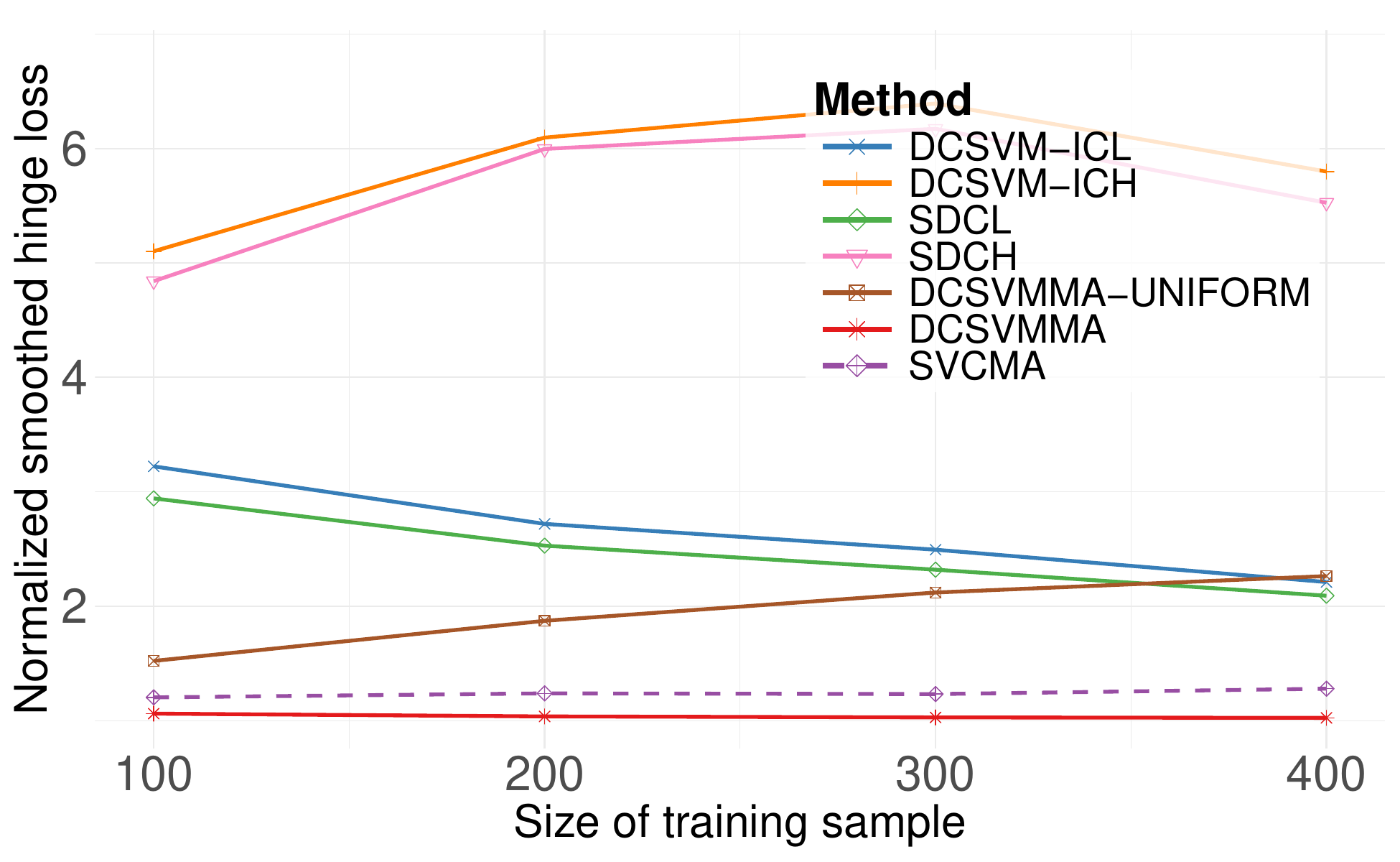}}
\hfill
\subfloat[Correctly specified: ER\label{fig:dgp1_ep_c1_correct_er}]{\includegraphics[width=0.48\linewidth]{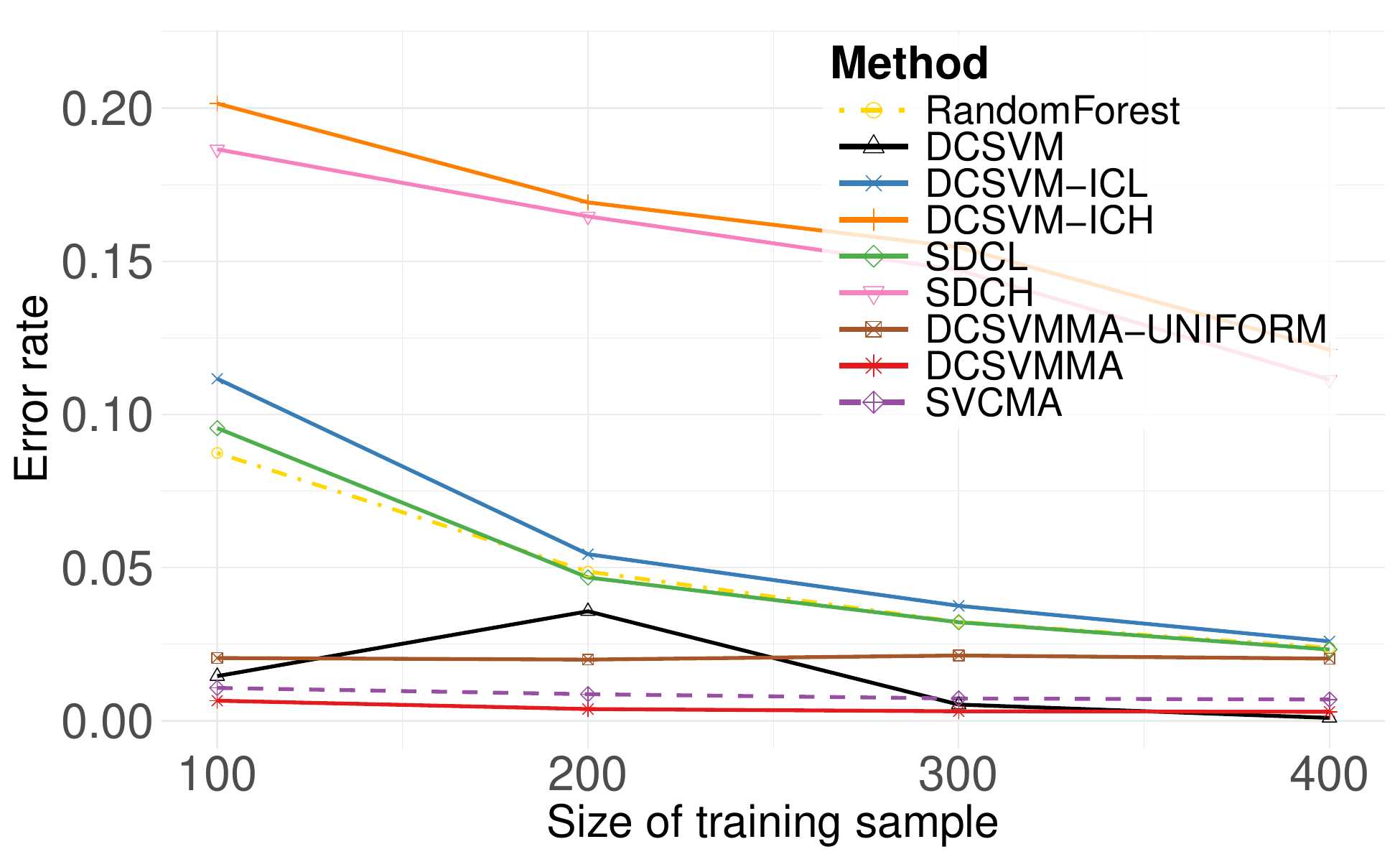}}
\par\medskip
\subfloat[Misspecified: NSHL\label{fig:dgp1_ep_c1_misspec_nshl}]{\includegraphics[width=0.48\linewidth]{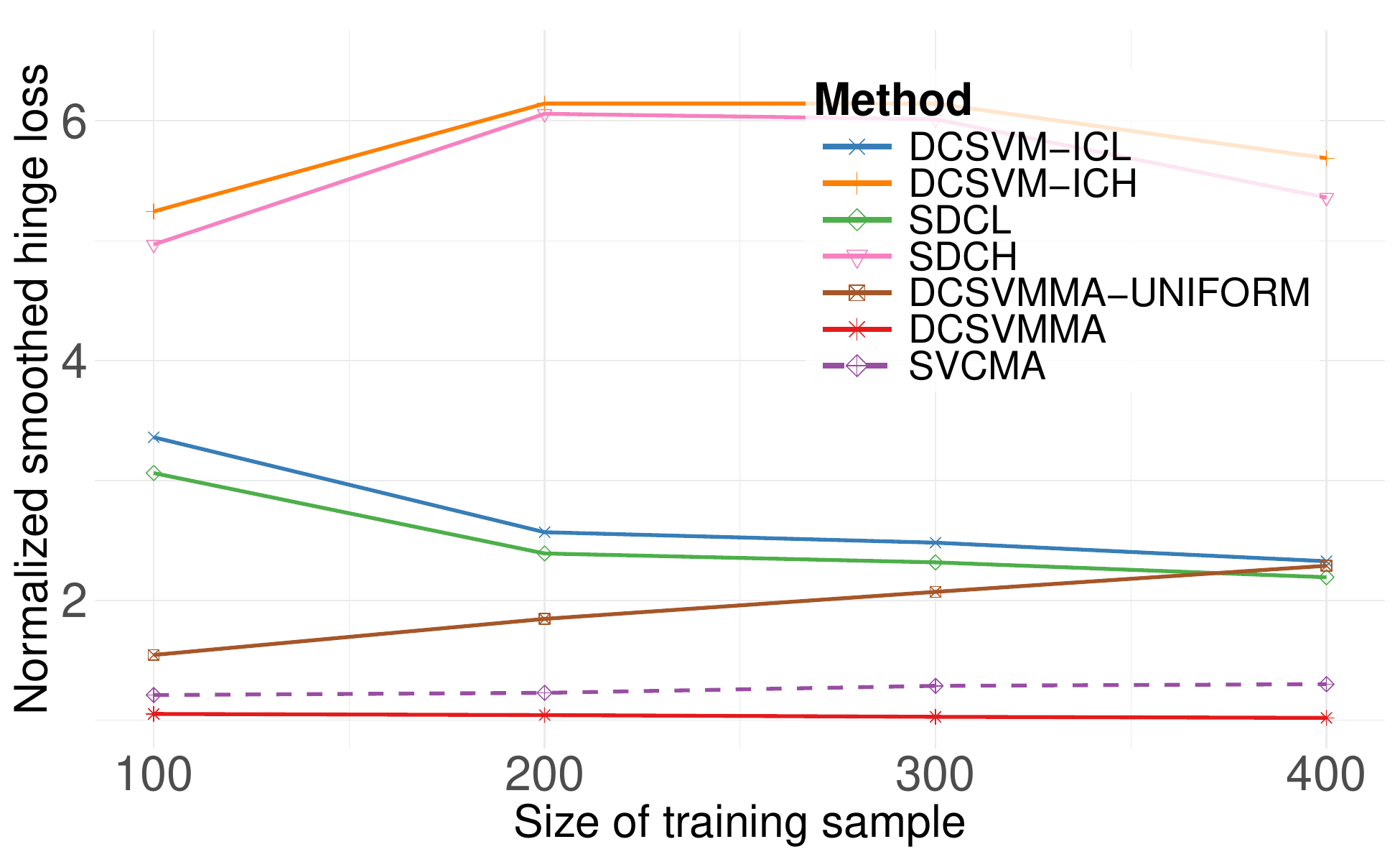}}
\hfill
\subfloat[Misspecified: ER\label{fig:dgp1_ep_c1_misspec_er}]{\includegraphics[width=0.48\linewidth]{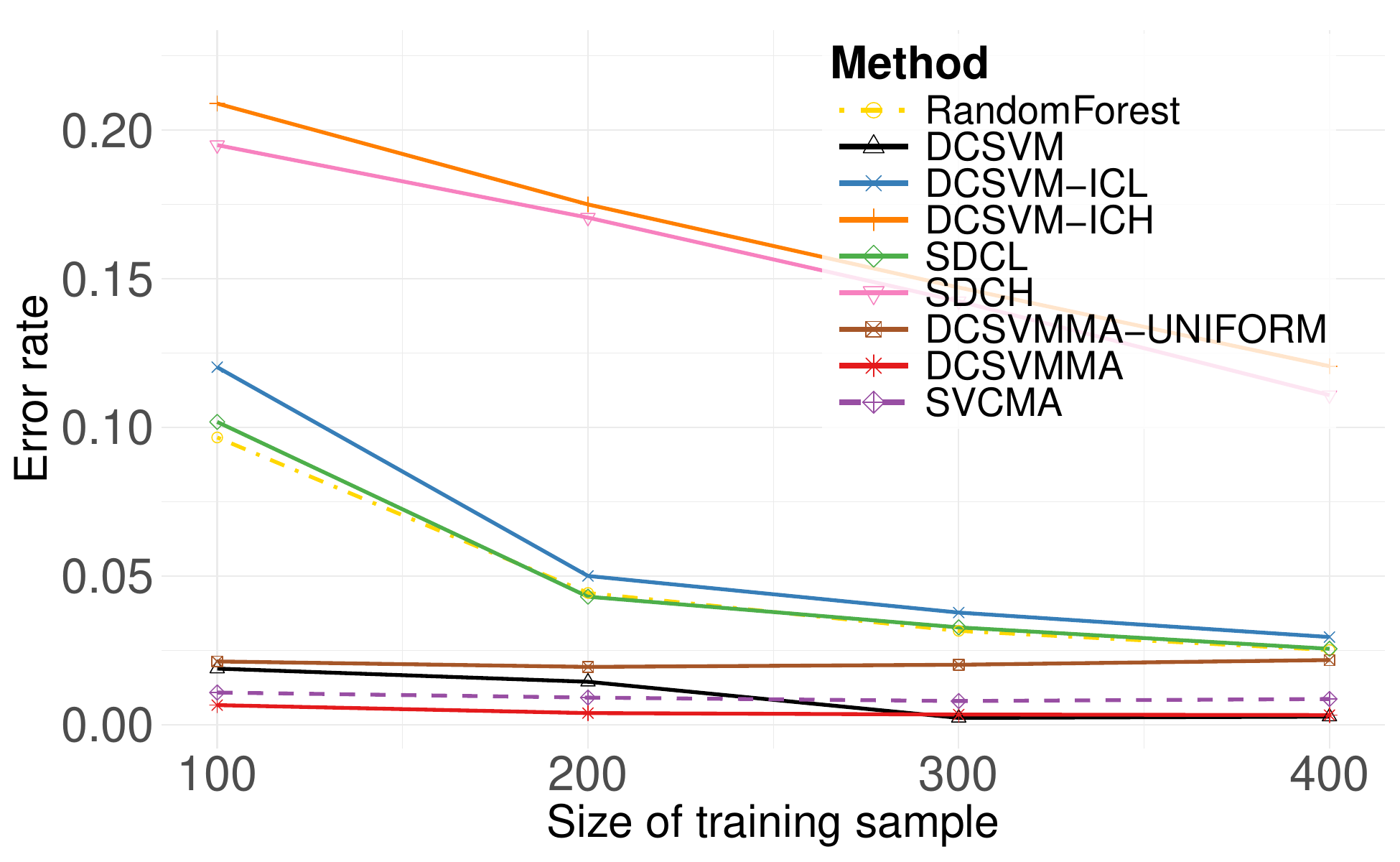}}
\caption{Performance under DGP 1 using the Epanechnikov kernel with $C=1$ for DCSVMMA. The top and bottom rows correspond to the correctly specified and misspecified settings, respectively. The left column reports NSHL for seven methods, whereas the right column reports ER for all nine methods, including DCSVM.}
\label{fig:dgp1_results}
\end{figure}

\begin{figure}[!t]
\centering
\subfloat[Correctly specified: NSHL\label{fig:dgp2_ep_c1_correct_nshl}]{\includegraphics[width=0.48\linewidth]{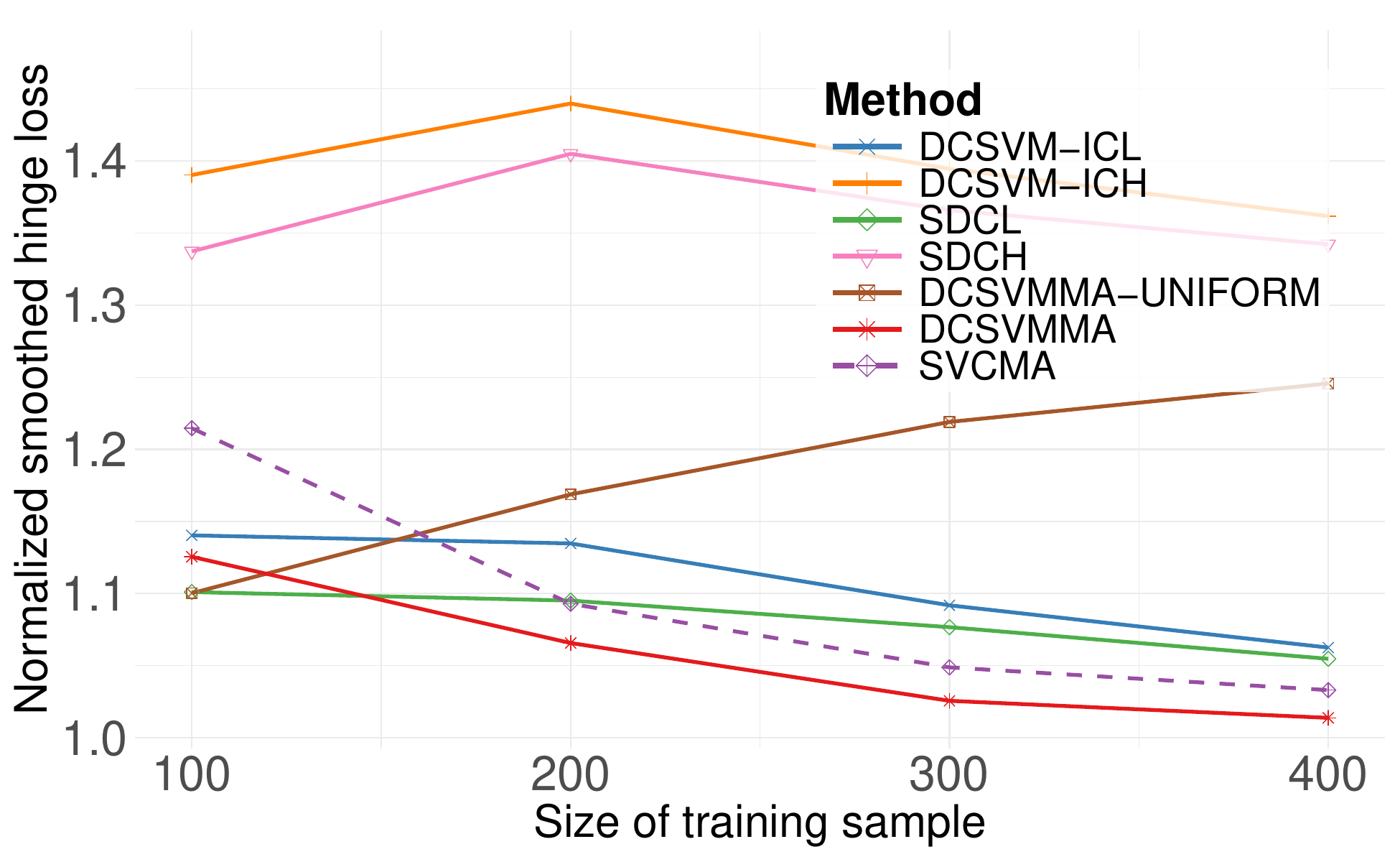}}
\hfill
\subfloat[Correctly specified: ER\label{fig:dgp2_ep_c1_correct_er}]{\includegraphics[width=0.48\linewidth]{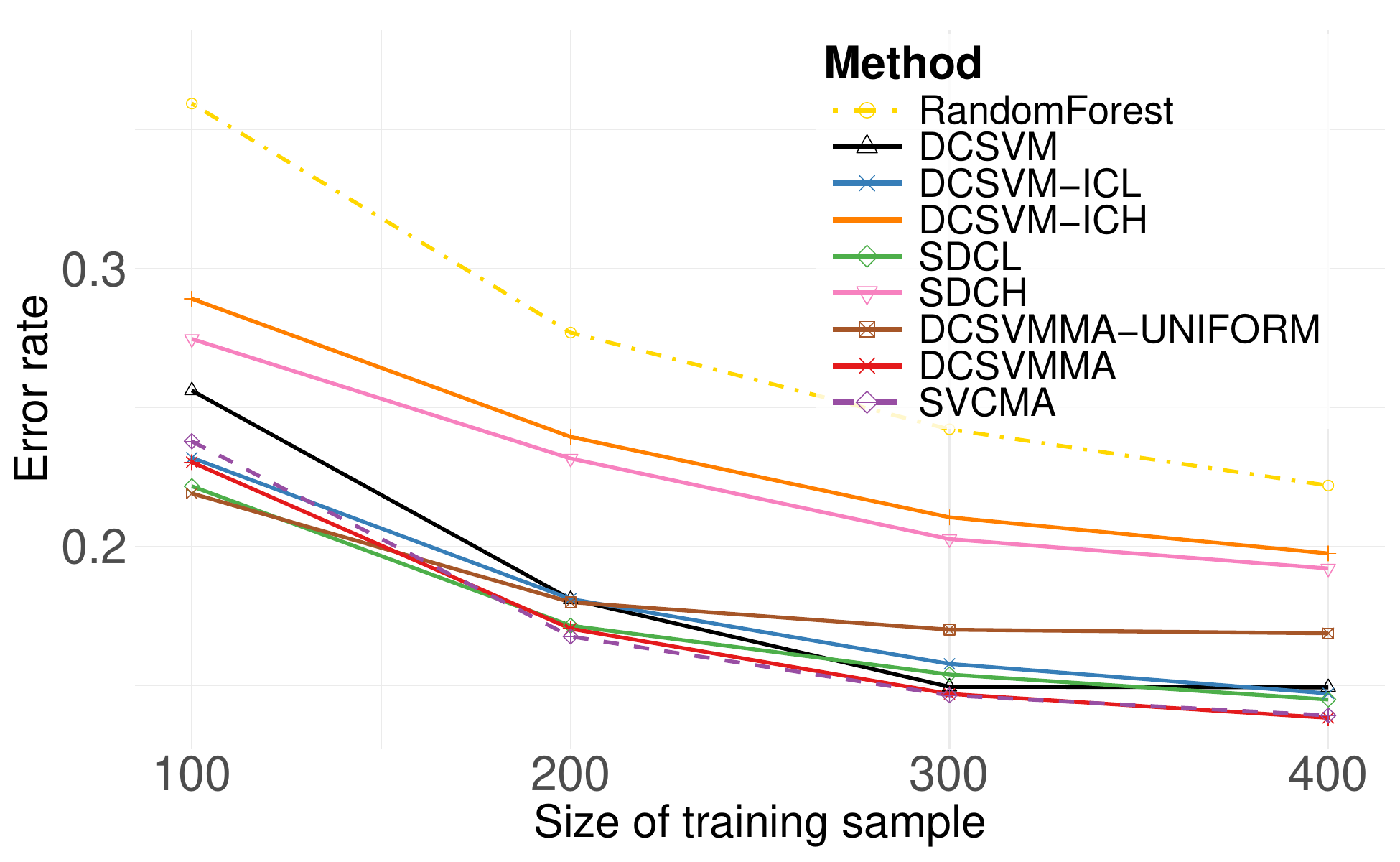}}
\par\medskip
\subfloat[Misspecified: NSHL\label{fig:dgp2_ep_c1_misspec_nshl}]{\includegraphics[width=0.48\linewidth]{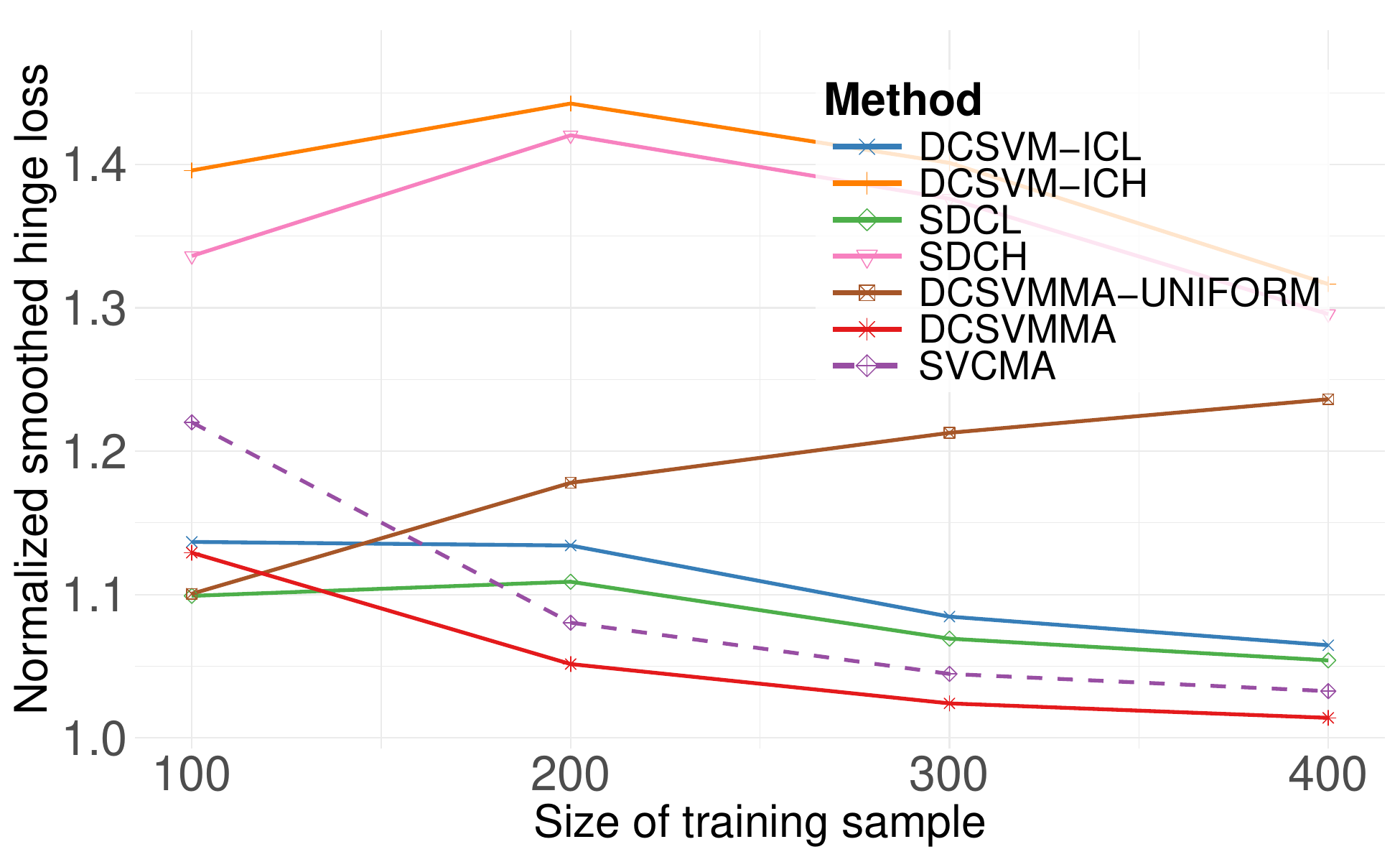}}
\hfill
\subfloat[Misspecified: ER\label{fig:dgp2_ep_c1_misspec_er}]{\includegraphics[width=0.48\linewidth]{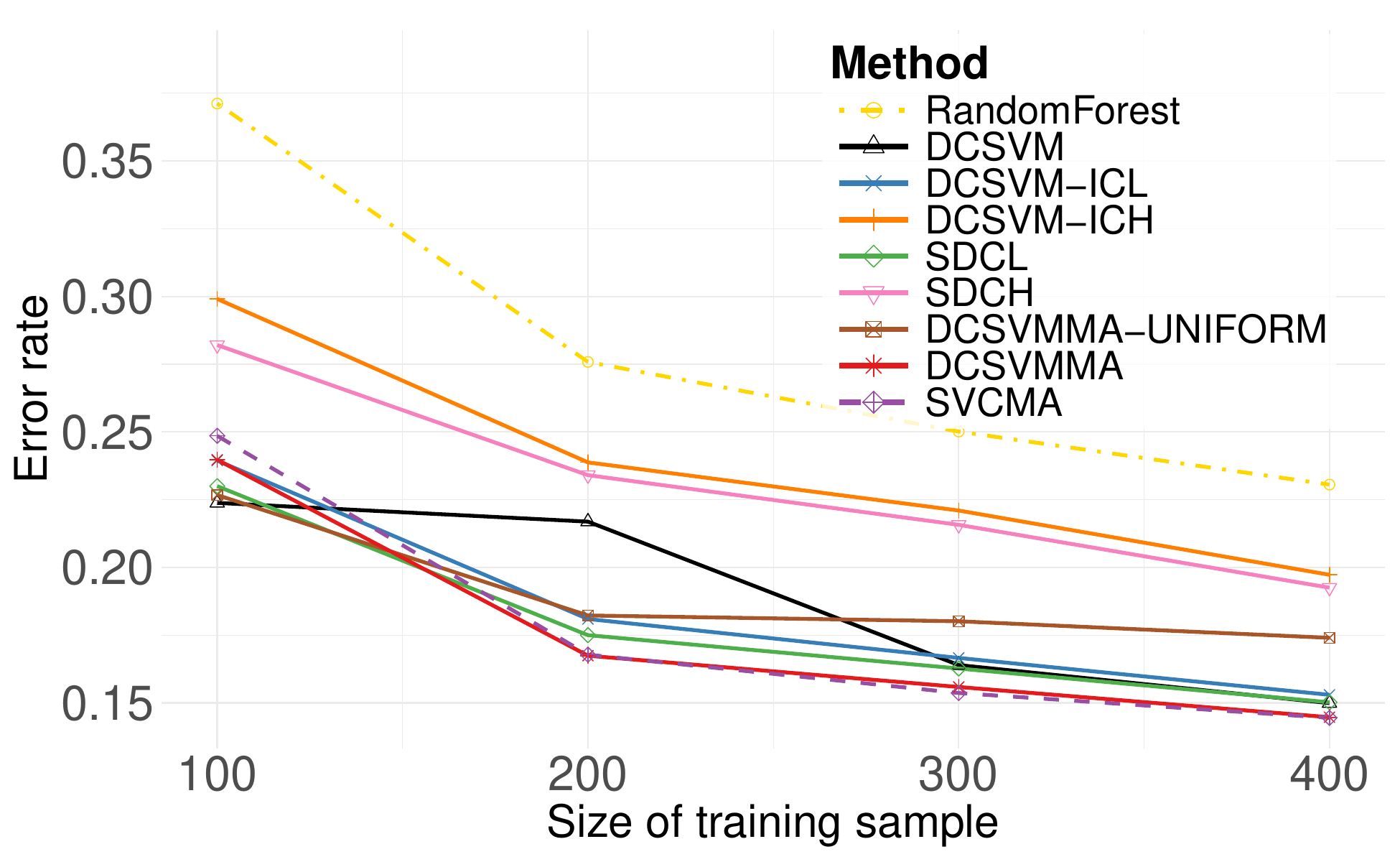}}
\caption{Performance under DGP 2 using the Epanechnikov kernel with $C=1$ for DCSVMMA. The top and bottom rows correspond to the correctly specified and misspecified settings, respectively. The left column reports NSHL for seven methods, whereas the right column reports ER for all nine methods, including DCSVM.}
\label{fig:dgp2_results}
\end{figure}

Figs.~\ref{fig:dgp1_results} and~\ref{fig:dgp2_results} report NSHL and ER for DGP 1 and DGP 2, respectively, using an Epanechnikov kernel with \(C=1\) for DCSVMMA. Under DGP 1, DCSVMMA consistently achieves the lowest NSHL and generally provides the lowest ER in both the correctly specified and misspecified settings. Compared with DCSVM, its advantage in ER is particularly evident at smaller training sample sizes, whereas DCSVM becomes more competitive as the sample size increases. SVCMA and DCSVMMA-UNIFORM also perform reasonably well, while DCSVM-ICH and SDCH generally exhibit larger losses and classification errors.
Under DGP 2, DCSVMMA and SVCMA yield similar ER values, especially as the training sample size increases. DCSVMMA also generally achieves the lowest or nearly lowest NSHL, although DCSVMMA-UNIFORM and SDCL are competitive at smaller sample sizes. DCSVM provides competitive classification performance in some settings, while RandomForest has the largest ER throughout the DGP 2 experiments. Overall, classification performance improves as the training sample size increases, and the correctly specified and misspecified settings exhibit similar patterns.

Table~\ref{tab:sim_time_c1_all} presents running times (seconds) for DCSVMMA using the Epanechnikov and Gaussian kernels with \(C=1\), and for SVCMA, across all four simulation scenarios. Each entry reports the mean and sample standard deviation over 100 independent replications. DCSVMMA with the Epanechnikov kernel is consistently the fastest method across all reported settings. The relative running times of Gaussian-kernel DCSVMMA and SVCMA vary across scenarios and sample sizes. In particular, although DCSVMMA and SVCMA achieve similar ER under DGP 2, the Epanechnikov implementation of DCSVMMA requires substantially less computation, demonstrating its computational advantage while maintaining competitive predictive performance.

\begin{table}[!t]
\centering
\caption{Running times (seconds) for DCSVMMA using the Epanechnikov and Gaussian kernels with \(C=1\), and for SVCMA, across the four simulation scenarios. Values are reported as mean \(\pm\) standard deviation over 100 independent replications.}
\label{tab:sim_time_c1_all}
\resizebox{\linewidth}{!}{%
\begin{tabular}{l cccc}
\toprule
Method & $n_{\mathrm{train}}=100$ & $n_{\mathrm{train}}=200$ & $n_{\mathrm{train}}=300$ & $n_{\mathrm{train}}=400$ \\
\midrule
\multicolumn{5}{l}{\textbf{DGP 1: Correctly specified}} \\
DCSVMMA (Epanechnikov) & 0.2241 $\pm$ 0.0781 & 0.3259 $\pm$ 0.1125 & 0.8449 $\pm$ 0.2688 & 0.5133 $\pm$ 0.1457 \\
DCSVMMA (Gaussian) & 0.7186 $\pm$ 0.1266 & 3.2656 $\pm$ 1.1196 & 5.4900 $\pm$ 1.9055 & 4.0193 $\pm$ 0.4786 \\
SVCMA & 2.1126 $\pm$ 0.8715 & 1.4999 $\pm$ 0.1578 & 3.9089 $\pm$ 1.4610 & 2.4028 $\pm$ 0.2114 \\
\addlinespace[0.6em]
\multicolumn{5}{l}{\textbf{DGP 1: Misspecified}} \\
DCSVMMA (Epanechnikov) & 0.4926 $\pm$ 0.1735 & 0.6502 $\pm$ 0.2045 & 0.4102 $\pm$ 0.1114 & 0.5110 $\pm$ 0.1408 \\
DCSVMMA (Gaussian) & 0.7091 $\pm$ 0.1103 & 3.3058 $\pm$ 1.3138 & 2.7537 $\pm$ 0.3786 & 4.0087 $\pm$ 0.4529 \\
SVCMA & 1.0471 $\pm$ 0.1293 & 2.9605 $\pm$ 1.1691 & 2.0219 $\pm$ 0.2144 & 2.4003 $\pm$ 0.1912 \\
\addlinespace[0.6em]
\multicolumn{5}{l}{\textbf{DGP 2: Correctly specified}} \\
DCSVMMA (Epanechnikov) & 0.0857 $\pm$ 0.0259 & 0.1540 $\pm$ 0.0632 & 0.2349 $\pm$ 0.0683 & 0.3474 $\pm$ 0.0843 \\
DCSVMMA (Gaussian) & 0.4283 $\pm$ 0.0883 & 1.2168 $\pm$ 0.1718 & 4.5794 $\pm$ 1.8618 & 3.7335 $\pm$ 0.5144 \\
SVCMA & 3.0476 $\pm$ 1.3044 & 2.9852 $\pm$ 0.3123 & 4.2339 $\pm$ 0.3380 & 5.2811 $\pm$ 0.3459 \\
\addlinespace[0.6em]
\multicolumn{5}{l}{\textbf{DGP 2: Misspecified}} \\
DCSVMMA (Epanechnikov) & 0.1891 $\pm$ 0.0797 & 0.3163 $\pm$ 0.1308 & 0.2472 $\pm$ 0.0840 & 0.6509 $\pm$ 0.2338 \\
DCSVMMA (Gaussian) & 0.4255 $\pm$ 0.0833 & 2.3909 $\pm$ 1.0357 & 2.4344 $\pm$ 0.3343 & 5.2354 $\pm$ 1.7270 \\
SVCMA & 3.2181 $\pm$ 1.3844 & 2.9700 $\pm$ 0.2757 & 4.2324 $\pm$ 0.4235 & 9.9104 $\pm$ 2.2017 \\
\bottomrule
\end{tabular}%
}
\end{table}

These results demonstrate that DCSVMMA performs favorably in all simulation settings. Under DGP 1, it achieves the lowest NSHL and generally the lowest ER, with a clear advantage over DCSVM at smaller training sample sizes. Under DGP 2, its ER is comparable to that of SVCMA, while its NSHL remains competitive and is generally better at larger sample sizes. Moreover, DCSVMMA with the Epanechnikov kernel consistently requires less running time than SVCMA. Together, these findings indicate that the proposed method combines strong predictive performance with computational efficiency under both correct specification and misspecification.

\subsection{Consistency Analysis for Weight Estimator}
\label{subsec:weight_consistency}

To further examine the consistency of the weight estimators established in Theorem~2, we conduct an additional simulation using two competing candidate models. The first candidate model uses the first nine covariates and omits the tenth relevant covariate, whereas the second candidate model uses the first ten covariates and contains all active covariates. Under both DGPs, the first candidate model containing only the first nine covariates is misspecified, while the second candidate model containing the first ten covariates is correctly specified. The signal strength of the tenth covariate, denoted by $c_0$, varies over $\{0.1,0.2,\ldots,0.8\}$ to control the separation between the two candidate models.

For DGP 1, we set $\sigma_{jk}=0$ for $j\neq k$, so the two class-conditional distributions are
\[
\mathbf{x}_i\mid(Y_i=1)\sim N\big((\underbrace{0.8,\ldots,0.8}_{9\text{ variables}},c_0,0,\ldots,0)_p^\top,\boldsymbol{I}_p\big),
\]
and
\[
\mathbf{x}_i\mid(Y_i=-1)\sim N\big((\underbrace{-0.8,\ldots,-0.8}_{9\text{ variables}},-c_0,0,\ldots,0)_p^\top,\boldsymbol{I}_p\big).
\]
For DGP 2, we generate $\mathbf{x}_i\sim N(\mathbf{0}_p,\boldsymbol{\Sigma})$ with $\sigma_{jk}=0.5^{|j-k|}$ and use the logistic coefficient vector
\[
\boldsymbol{\beta}=(\underbrace{0.8,\ldots,0.8}_{9\text{ variables}},c_0,0,\ldots,0)_p^\top.
\]

\begin{figure}[!t]
\centering
\subfloat[DGP 1\label{fig:theorem2_weight_dgp1}]{\includegraphics[width=0.48\linewidth]{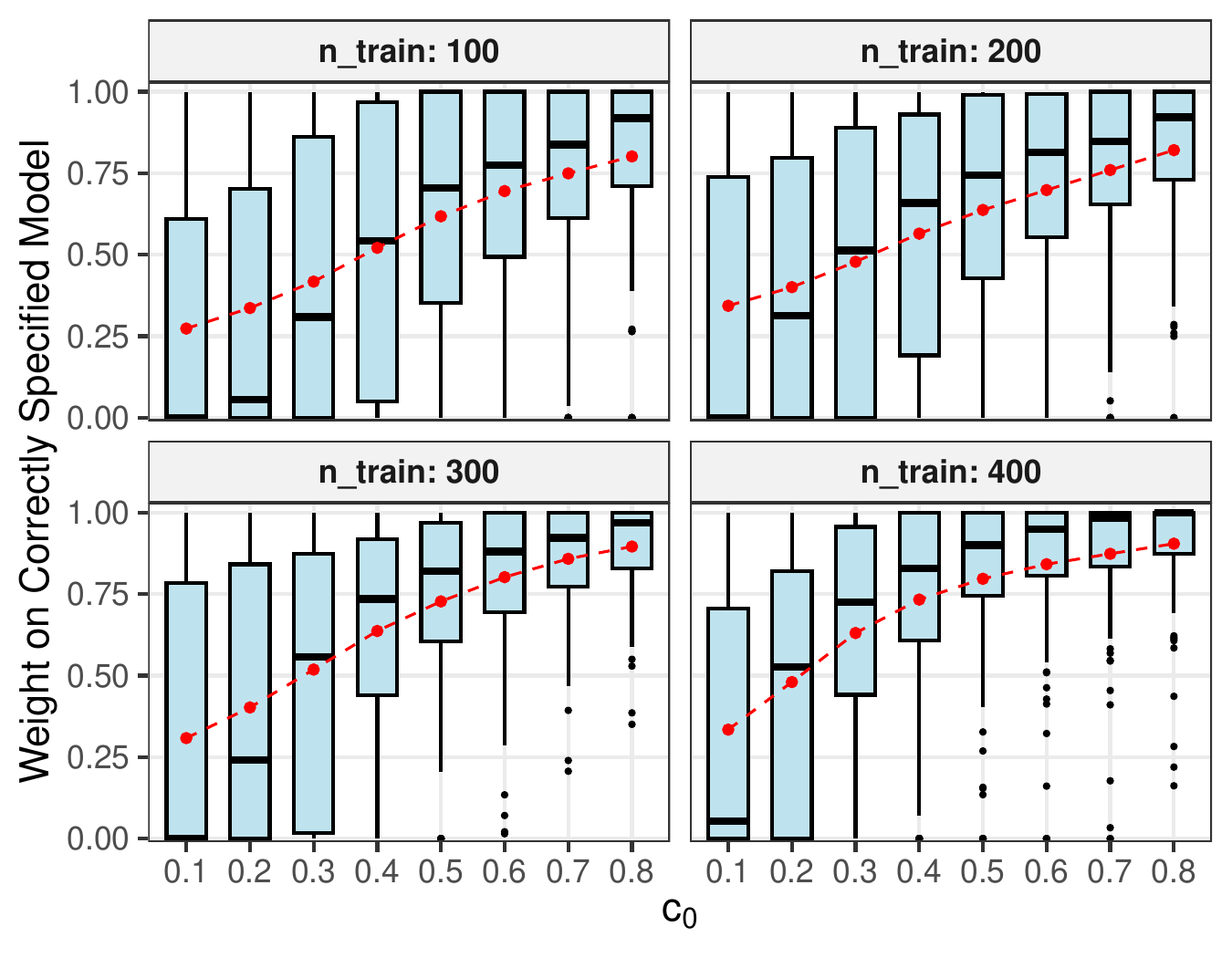}}
\hfill
\subfloat[DGP 2\label{fig:theorem2_weight_dgp2}]{\includegraphics[width=0.48\linewidth]{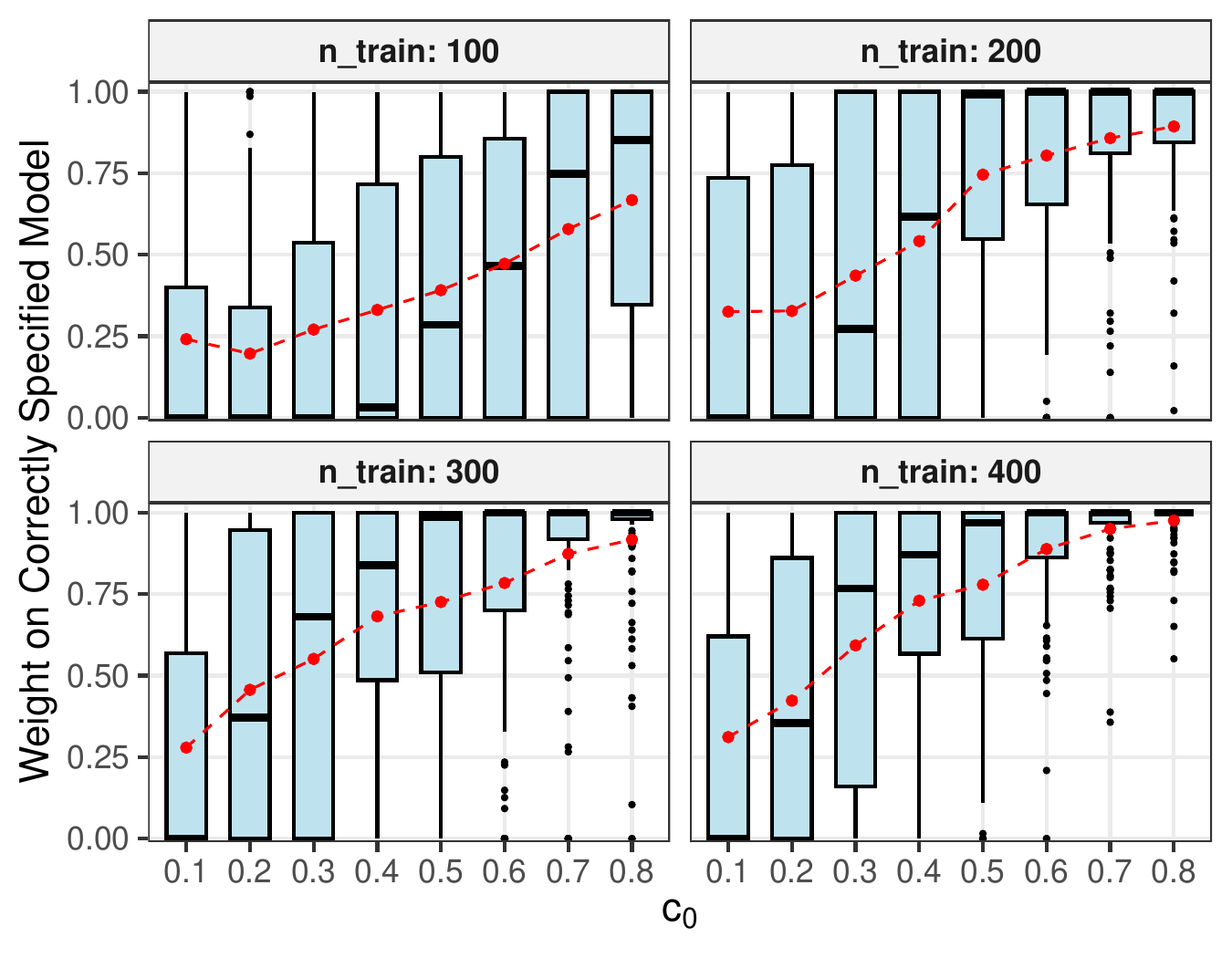}}
\caption{Estimated weight assigned to the correctly specified candidate model for DCSVMMA using the Epanechnikov kernel with \(C=1\), under DGP 1 and DGP 2. Each boxplot is based on 100 independent replications, and the red dashed points represent the mean estimated weights.}
\label{fig:theorem2_weight_consistency}
\end{figure}

We consider $n_{\mathrm{train}}\in\{100,200,300,400\}$, $p=1000$, and use 5-fold cross-validation to estimate the averaging weights. The bandwidth is $h=C\,n_{\mathrm{train}}^{-1/5}$, and every configuration is repeated 100 times. Fig.~\ref{fig:theorem2_weight_consistency} reports the weight consistency results of DCSVMMA using the Epanechnikov kernel with \(C=1\) under correctly specified model. Under both DGPs, the estimated weight assigned to the correctly specified candidate model becomes increasingly concentrated near one as $c_0$ and the training sample size increase, providing numerical support for the weight-consistency result in Theorem~2.

The remaining weight-consistency results of DCSVMMA using the Epanechnikov kernel with $C=0.2$ and $C=0.5$, together with all Gaussian-kernel results for $C\in\{0.2,0.5,1\}$, are provided in Appendix~\ref{subsec:appendix_weight_consistency}.

\section{Real Data Application}
\label{sec:realdata}

In this section, we evaluate the finite-sample performance of the proposed DCSVMMA method on the high-dimensional gene expression dataset of Chowdary et al.~\cite{chowdary2006}, available directly from the R package \texttt{datamicroarray}~\cite{datamicroarray}. This dataset consists of 52 matched pairs of tissue samples from breast and colon cancer patients. Each pair includes a snap-frozen tissue and a tissue preserved in RNAlater, both obtained from the same patient. The 31 breast-cancer pairs and 21 colon-cancer pairs yield 104 samples, comprising 62 breast-cancer samples and 42 colon-cancer samples. Each sample is profiled using Affymetrix U133A arrays, providing 22,283 gene expression features. The binary classification task is to distinguish between breast cancer and colon cancer. All experiments are repeated 100 times.

Before comparing the methods, we select once, using all samples in the dataset, the $p=3,000$ features with the largest empirical variances. These selected features are used in every subsequent training--test split. Within each replication, centering and scaling transformations are computed on the training data and applied to the test data. We examine the effect of $S_n$ on the training and test error rates using $70\%$ of the samples for training and the remaining $30\%$ for testing over 100 independent replications, with $S_n$ ranging from 1 to 50. All cross-validation procedures use 5 folds. The DCSVMMA estimator uses the Epanechnikov kernel with bandwidth $h=C\,n_{\mathrm{train}}^{-1/5}$ and $C=1$. Results for the Epanechnikov kernel with $C=0.2$ and $C=0.5$, along with all Gaussian-kernel results, are provided in Appendix~\ref{subsec:appendix_real_data}.

\begin{figure}[!t]
\centering
\subfloat[NSHL\label{fig:chowdary_nshl}]{\includegraphics[width=0.48\textwidth]{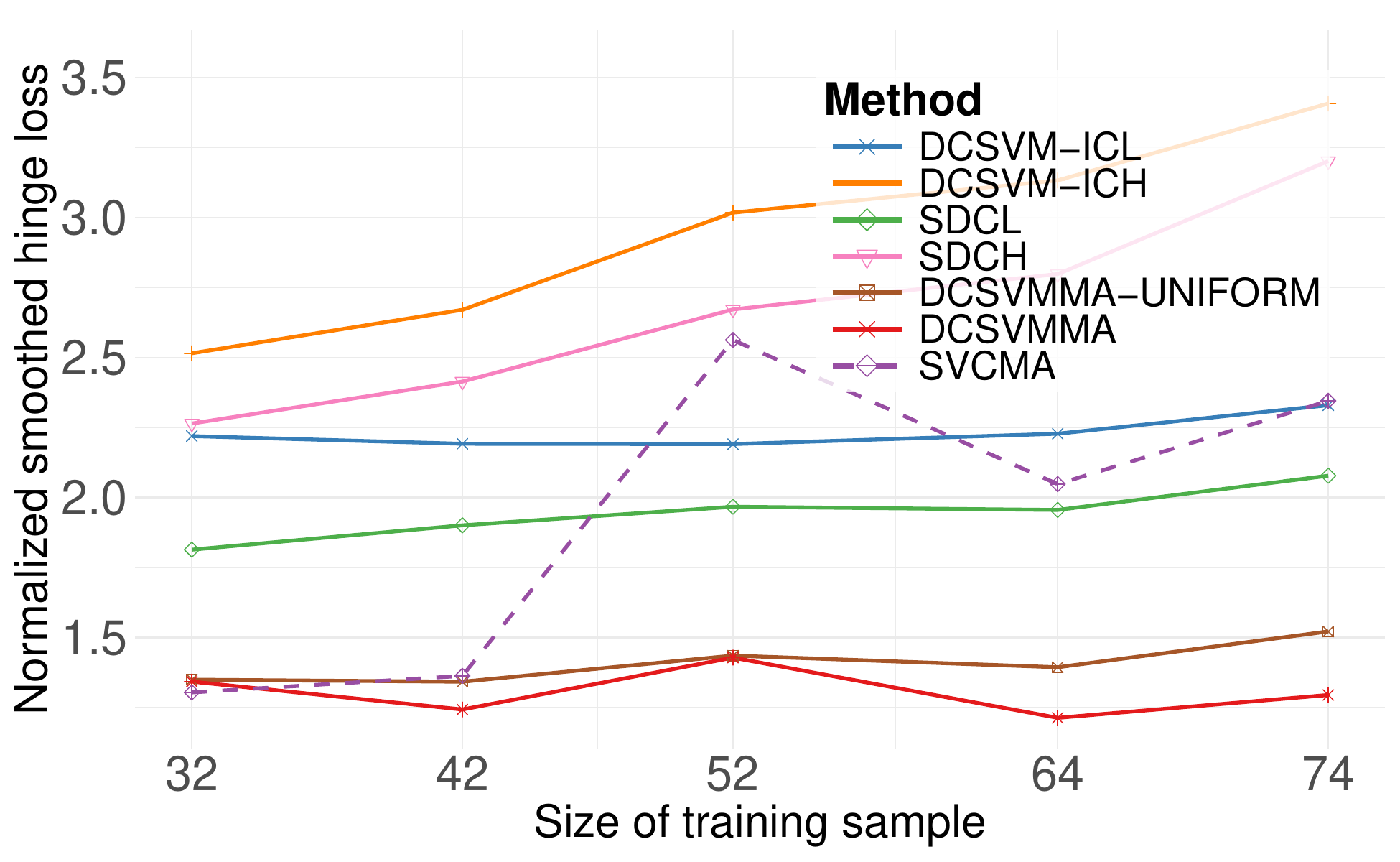}}
\hfill
\subfloat[ER\label{fig:chowdary_er}]{\includegraphics[width=0.48\textwidth]{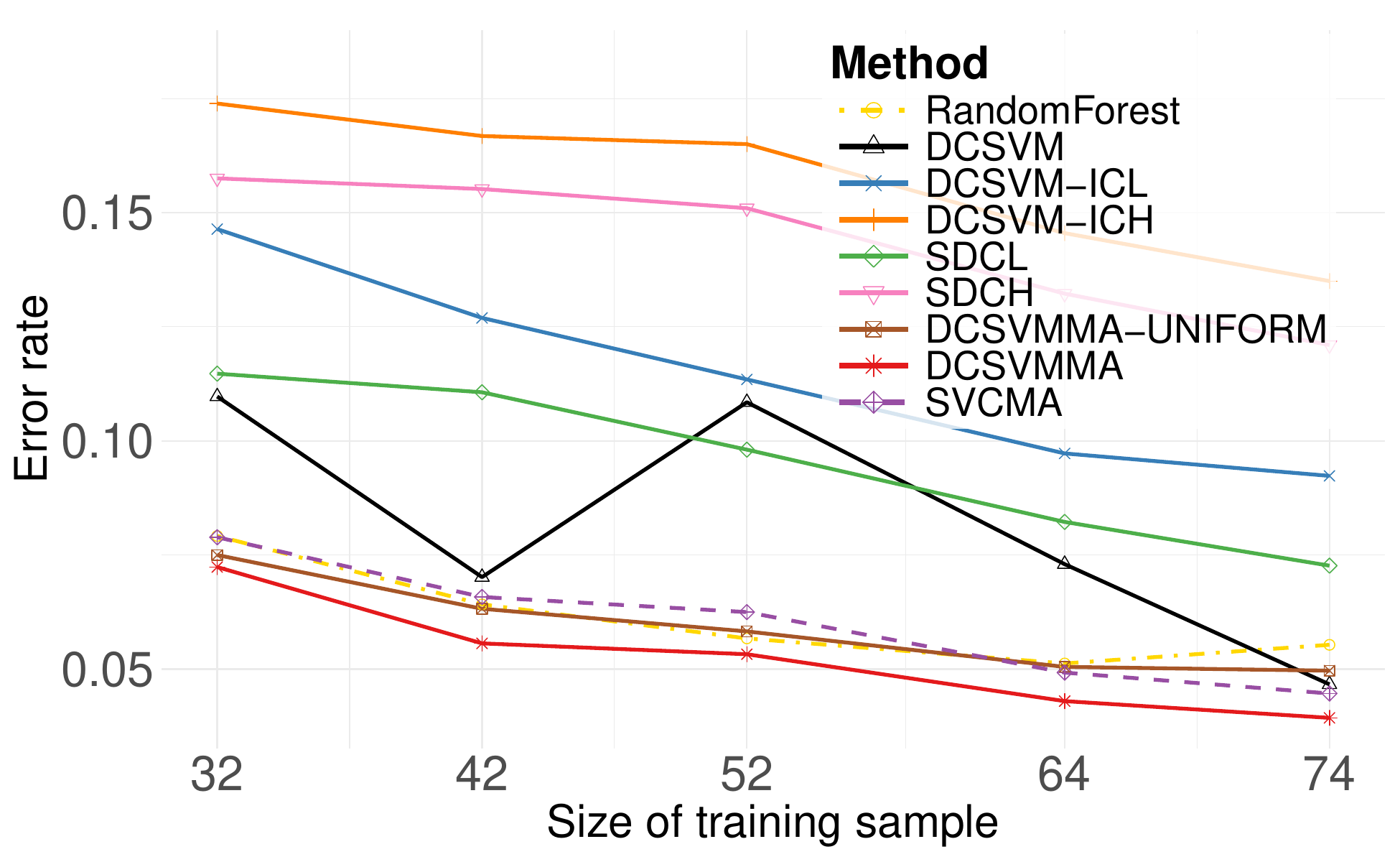}}
\caption{Performance of the different methods on the Chowdary dataset over 100 independent replications, using the Epanechnikov kernel with $C=1$ for DCSVMMA. The left panel shows NSHL for seven methods, and the right panel shows classification ER for all nine methods, including DCSVM.}
\label{fig:real_results}
\end{figure}

Fig.~\ref{fig:trend_k} shows the averaged training and test error rates of DCSVMMA and SVCMA. The test error rates initially decrease as more candidate models are included and then become relatively stable. Based on these results, DCSVMMA averages 10 candidate models and SVCMA averages 20. For the method comparisons, the training proportions are $30\%$, $40\%$, $50\%$, $60\%$, and $70\%$, which correspond to training sample sizes of 32, 42, 52, 64, and 74, respectively; all results are based on 100 independent replications.
Fig.~\ref{fig:real_results} illustrates that DCSVMMA attains the lowest mean ER at all five training proportions, with its ER decreasing as the training sample size increases. It consistently outperforms DCSVM in classification accuracy, supporting the benefit of model averaging in this application. DCSVMMA also achieves the lowest NSHL at the four larger training proportions, while SVCMA performs slightly better at the smallest training proportion. DCSVMMA-UNIFORM provides competitive results, whereas DCSVM-ICL, DCSVM-ICH, SDCL, and SDCH generally exhibit larger ER and NSHL values.

Table~\ref{tab:real_time} compares running times (seconds) for DCSVMMA using the Epanechnikov and Gaussian kernels with $C=1$, and for SVCMA, under different training proportions. Each entry reports the mean and standard deviation over 100 replications. Both implementations of DCSVMMA require substantially less running time than SVCMA at every reported training proportion. The Epanechnikov implementation is generally faster than the Gaussian implementation, although their running times are similar at the smallest training proportion. These results demonstrate the computational advantage of DCSVMMA, particularly when using the Epanechnikov kernel.

Overall, DCSVMMA provides the lowest mean ER across the reported training proportions, competitive or superior NSHL values, and a computational advantage over SVCMA. Its consistently lower ER than that of DCSVM further supports the effectiveness of model averaging in this gene-expression application.

\begin{figure}[!t]
\centering
\includegraphics[width=0.6\textwidth]{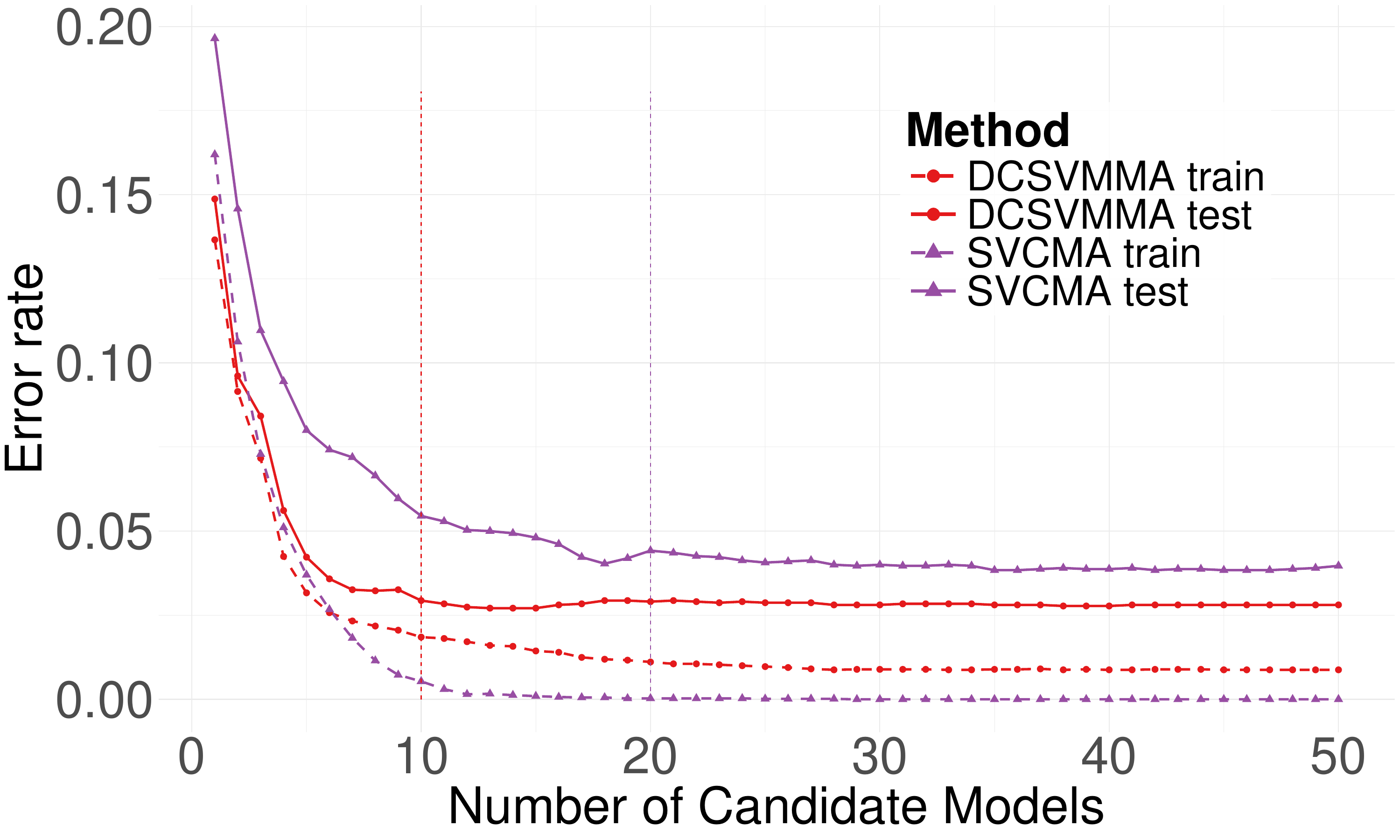}
\caption{Mean training and test classification error rates versus the number of candidate models $S_n$ on the Chowdary dataset, using $70\%$ of the observations for training. DCSVMMA uses the Epanechnikov kernel with $C=1$. The vertical dashed lines mark the selected numbers of candidate models: 10 for DCSVMMA and 20 for SVCMA.}
\label{fig:trend_k}
\end{figure}

\begin{table}[!t]
\centering
\small
\caption{Running times (seconds) for DCSVMMA using the Epanechnikov and Gaussian kernels with $C=1$, and for SVCMA, on the Chowdary dataset at different training proportions. Values are reported as mean $\pm$ standard deviation over 100 independent replications.}
\label{tab:real_time}
\resizebox{\textwidth}{!}{%
\begin{tabular}{lccccc}
\toprule
Method & $n_{\mathrm{train}}=32$ & $n_{\mathrm{train}}=42$ & $n_{\mathrm{train}}=52$ & $n_{\mathrm{train}}=64$ & $n_{\mathrm{train}}=74$ \\
\midrule
DCSVMMA (Epanechnikov) & $0.3042 \pm 0.0920$ & $0.3018 \pm 0.1006$ & $0.3413 \pm 0.1213$ & $0.3906 \pm 0.1217$ & $0.2118 \pm 0.0539$ \\
DCSVMMA (Gaussian) & $0.2990 \pm 0.1220$ & $0.3915 \pm 0.1391$ & $0.5333 \pm 0.2453$ & $0.7137 \pm 0.2820$ & $0.8744 \pm 0.2962$ \\
SVCMA & $3.1787 \pm 0.4392$ & $3.3452 \pm 0.3980$ & $3.7271 \pm 0.3500$ & $4.1773 \pm 0.4472$ & $4.5690 \pm 0.3918$ \\
\bottomrule
\end{tabular}%
}
\end{table}

\section{Conclusion}
\label{sec:conclusion}

This paper develops DCSVMMA, a model averaging procedure built upon the density-convoluted support vector machine. The procedure first constructs a sequence of nested sparse candidate models along an $\ell_1$-penalized DCSVM solution path, and then determines their averaging weights by minimizing a cross-validation criterion based on the density-convoluted loss. 
This construction combines variable screening, candidate-model generation, and weight estimation within a unified classification framework. 
On the theoretical side, we establish the uniform consistency of the coefficient estimators across all candidate models and show that the proposed DCSVMMA method is asymptotically optimal. Specifically, under suitable regularity conditions, the out-of-sample risk is asymptotically equivalent to that of the infeasible optimal model average. We further prove consistency of the weight estimators: if the candidate set contains correctly specified models, their total estimated weight converges to one in probability; if the correctly specified candidate model is unique, its estimated weight converges to one in probability. Finally, the smoothness of the density-convoluted loss permits the largest candidate-model dimension to grow at the rate $p_{\max}=O(n^\kappa)$ for $\kappa<1/4$, thereby relaxing the growth-rate restriction in the non-smooth SVM model averaging framework of Zou et al.~\cite{Zou2023}.

Simulation studies under both correctly specified and misspecified settings, together with an application to the high-dimensional gene expression dataset, demonstrate that DCSVMMA provides competitive or superior predictive performance compared with the considered model selection and model averaging methods. The numerical results also indicate that the proposed method performs favorably across different sample sizes, remains robust to the considered form of model misspecification, and, particularly when the Epanechnikov kernel is used, offers substantial computational advantages over the competing SVM-based model averaging procedure.

Several directions for future research remain. First, developing a data-adaptive procedure for selecting the regularization parameter $\lambda_n$ may further improve the finite-sample performance of DCSVMMA. Since $\lambda_n$ controls the amount of $\ell_2$ regularization used in estimating each candidate model, its choice can affect both the fitted candidate models and the resulting model-averaged predictor. One possible direction is to select $\lambda_n$ within the cross-validation framework used for model averaging, rather than fixing it at a prespecified value. Second, the current method is designed for binary classification. Extending DCSVMMA to multi-class classification would broaden its range of potential applications. Third, the present framework is based on a linear decision function. Incorporating nonlinear kernels into DCSVMMA may improve its ability to handle data with more complex, nonlinear decision boundaries. Finally, developing more scalable implementations, for example through distributed computing or subsampling techniques, may facilitate the application of DCSVMMA to larger-scale classification problems.



\appendix
\setcounter{equation}{0}
\renewcommand{\theequation}{A\arabic{equation}}
\renewcommand{\theHequation}{A.\arabic{equation}}
\setcounter{lemma}{0}
\renewcommand{\thelemma}{A.\arabic{lemma}}

\renewcommand{\theHlemma}{A.\arabic{lemma}}

\section{Appendix}
\label{sec:appendix}

This appendix presents the theoretical proofs and additional numerical results and is organized into seven parts. Appendix~\ref{sec:A.1} establishes the smoothness properties of the density-convoluted loss $L_h$, including its first and second derivatives, Lipschitz continuity and twice differentiability, which are fundamental for the subsequent analysis. Appendix~\ref{sec:A.2} provides the proof of Lemma~1. Appendix~\ref{sec:A.3} gives Lemma~A.2 and the proof of Theorem~1, where Lemma~A.2 is used to prove Theorem~1. Appendix~\ref{sec:A.4} provides the proof of Theorem~\ref{thm:weight_consistency}. Appendix~\ref{subsec:appendix_predictive_simulations} reports additional simulation results under different kernel functions and bandwidth settings. Appendix~\ref{subsec:appendix_weight_consistency} provides additional simulation evidence for the consistency of weight estimators in Theorem~2. Finally, Appendix~\ref{subsec:appendix_real_data} presents supplementary real-data results under different kernel and bandwidth settings.
Throughout this appendix, all limiting processes correspond to $n\rightarrow\infty$ unless stated otherwise.

\subsection{Smoothness of DCSVM Loss} 
\label{sec:A.1}
\begin{lemma}
	\label{lem:Lh_smooth}
	Under Condition 1, for each fixed $h>0$, the smoothed hinge loss $L_h$ is $1$-Lipschitz continuous, and its second derivative is bounded and Lipschitz continuous.
\end{lemma}
\label{app:proofs}

\begin{proof}[Proof of Lemma A.1]
	
	Recall that the smoothed hinge loss is defined by convolution with a kernel density $K$, namely,
	\[
	L_h(t) = \int_{-\infty}^{\infty} (1-u)_+ \frac{1}{h} K\!\left(\frac{u-t}{h}\right) du,
	\]
	where $\int_{-\infty}^{\infty} K(u)du = 1$. The finite first absolute moment in Condition 1 ensures that $L_h(t)<\infty$ for every $t\in\mathbb R$. Differentiating under the integral sign yields
	
	\begin{align*}
		L_h'(t) &= \frac{\partial}{\partial t} \int_{\frac{t-1}{h}}^{\infty} (1 - t + hv) K(v) dv \\
		&= \int_{\frac{t-1}{h}}^{\infty} \frac{\partial}{\partial t}(1 - t + hv) K(v) dv - \left(1 - t + h\frac{t-1}{h}\right) K\left(\frac{t-1}{h}\right) \frac{1}{h} \\
		&= -\int_{\frac{t-1}{h}}^{\infty} K(v) dv \\
		&= -\int_{-\infty}^{\frac{1-t}{h}} K(u) du.
	\end{align*}
	
	Here, we differentiate with respect to $t$ using the Leibniz integral rule, and the boundary term evaluates to zero. The final result is obtained by substituting $u = -v$ and applying the symmetry condition of the kernel, $K(-u) = K(u)$.
	Since $K$ is a probability density, we have $0 \le \int_{-\infty}^{(1-t)/h} K(u) du \le 1$ for all $t$, hence $|L_h'(t)| \le 1$ and $L_h$ is 1-Lipschitz continuous.
	
	We differentiate the upper limit of the integral with respect to $t$ to obtain the second derivative
	\begin{align*}
		L_h''(t) &= \frac{\partial}{\partial t} \left( -\int_{-\infty}^{\frac{1-t}{h}} K(u) du \right) \\
		&= -K\left(\frac{1-t}{h}\right) \cdot \frac{\partial}{\partial t}\left(\frac{1-t}{h}\right) \\
		&= -K\left(\frac{1-t}{h}\right) \cdot \left(-\frac{1}{h}\right) \\
		&= \frac{1}{h} K\left(\frac{1-t}{h}\right).
	\end{align*}
	By Condition 1, $L_h''$ is continuous and satisfies $\sup_{t\in\mathbb R}|L_h''(t)|\leq C_K/h$. Moreover,
	\[
		|L_h''(u)-L_h''(v)|=\frac{1}{h}\left|K\left(\frac{1-u}{h}\right)-K\left(\frac{1-v}{h}\right)\right|\leq\frac{D_K}{h^2}|u-v|,\qquad u,v\in\mathbb R.
	\]
	This completes the proof of Lemma A.1.
	
\end{proof}

\setcounter{equation}{0}
\renewcommand{\theequation}{B\arabic{equation}}
\renewcommand{\theHequation}{B.\arabic{equation}}
\setcounter{lemma}{0}
\renewcommand{\thelemma}{B.\arabic{lemma}}

\renewcommand{\theHlemma}{B.\arabic{lemma}}

\subsection{Proof of Lemma 1}
\label{sec:A.2}
\begin{proof}[Proof of Lemma 1]
	Throughout this proof, $h>0$ and $J\geq2$ are fixed, and the candidate models form a predetermined sequence of distinct nested models, with the covariate ordering fixed independently of the estimation sample. Without loss of generality, take $C_1\geq1$ so that the intercept is also covered by the design bound. To establish the uniform consistency, we aim to show that for any $\eta \in (0, 1)$, there exists a sufficiently large fixed constant $\Delta>0$ such that, for all sufficiently large $n$,
	\begin{equation} \label{eq:uniform_bound}
		\Pr\left( \min_{1 \le s \le S_n} \inf_{\Vert\bm u_{(s)} \Vert_2 = \Delta} \left\{ l_s\left(\bm\beta_{(s)}^* + \sqrt{\frac{p_{\max}\log(p_{\max})}{n}}\bm u_{(s)}\right) - l_s(\bm\beta_{(s)}^*) \right\} > 0 \right) > 1 - \eta,
	\end{equation}
	where the empirical loss function for the $s$th candidate model is defined as
	\begin{equation} \label{eq:ls_definition}
		l_s(\bm\beta_{(s)}) = \frac{1}{n} \sum_{i=1}^n L_h(y_i \bm x_{(s),i}^\top \bm\beta_{(s)}) + \frac{\lambda_n}{2} \Vert \bm\beta^+_{(s)} \Vert_2^2,  \; s = 1,2,\ldots,S_{n}.
	\end{equation}
	Since $l_s(\cdot)$ is convex, \eqref{eq:uniform_bound} guarantees that $\max_{1 \le s \le S_n} \Vert\hat{\bm\beta}_{(s)} - \bm\beta_{(s)}^*\Vert_2 \le \Delta \sqrt{n^{-1} p_{\max} \log(p_{\max})}$ with probability at least $1 - \eta$.
	
	By applying a second-order Taylor expansion to the objective difference at $\bm\beta_{(s)}^*$, we have
	\begin{align}
		&l_s\left(\bm\beta_{(s)}^* + \sqrt{\frac{p_{\max}\log(p_{\max})}{n}}\bm u_{(s)}\right) - l_s(\bm\beta_{(s)}^*) 
		\equiv I_1 + I_2 + I_3, \label{eq:taylor_decomp}
	\end{align}
	where the components are defined as follows:
	\begin{align*}
		I_1 = \frac{1}{n} \sum_{i=1}^n L_h'\left(y_i \bm x_{(s),i}^\top \bm\beta_{(s)}^*\right) \left( \sqrt{\frac{p_{\max}\log(p_{\max})}{n}} y_i \bm x_{(s),i}^\top\bm u_{(s)} \right), 
        \end{align*} 
    \begin{align*}
		I_2 = \frac{1}{2n} \sum_{i=1}^n L_h''\left( y_i \bm x_{(s),i}^\top \left(\bm\beta_{(s)}^* + t \sqrt{\frac{p_{\max}\log(p_{\max})}{n}}\bm u_{(s)}\right) \right) \left( \sqrt{\frac{p_{\max}\log(p_{\max})}{n}} y_i \bm x_{(s),i}^\top\bm u_{(s)} \right)^2, 
    \end{align*}
    and
    \begin{align*}
		I_3 = \frac{\lambda_n}{2} \left( \left\Vert \left(\bm\beta_{(s)}^* + \sqrt{\frac{p_{\max}\log(p_{\max})}{n}}\bm u_{(s)} \right)^+ \right\Vert_2^2 - \Vert \bm\beta_{(s)}^{*+} \Vert_2^2 \right).
	\end{align*}
	Here, $t \in (0, 1)$ is an intermediate scalar originating from the exact Lagrange remainder of the Taylor expansion.
	
	For the first-order term $I_1$, we expand the inner product into a sum over the coordinates $j = 0, 1, \dots, p_s$, namely,
	\begin{equation*}
		I_1 = \sqrt{\frac{p_{\max}\log(p_{\max})}{n}} \sum_{j=0}^{p_s} u_{(s),j} \left[ \frac{1}{n} \sum_{i=1}^n L_h'\left(y_i \bm x_{(s),i}^\top \bm\beta_{(s)}^*\right) y_i x_{(s),ij} \right].
	\end{equation*}
    By taking the absolute value, we separate the perturbation $\bm u_{(s)}$ from the empirical gradient. We bound this sum by the $\ell_1$ norm of $\bm u_{(s)}$ multiplied by the maximum absolute coordinate of the gradient vector. This gives
	\begin{align*}
		|I_1| &\le \sqrt{\frac{p_{\max}\log(p_{\max})}{n}} \left( \sum_{j=0}^{p_s} |u_{(s),j}| \right) \left( \max_{0 \le j \le p_s} \left| \frac{1}{n} \sum_{i=1}^n L_h'\left(y_i \bm x_{(s),i}^\top \bm\beta_{(s)}^*\right) y_i x_{(s),ij} \right| \right) \\
		&= \sqrt{\frac{p_{\max}\log(p_{\max})}{n}} \Vert\bm u_{(s)} \Vert_1 \left( \max_{0 \le j \le p_s} \left| \frac{1}{n} \sum_{i=1}^n L_h'\left(y_i \bm x_{(s),i}^\top \bm\beta_{(s)}^*\right) y_i x_{(s),ij} \right| \right) \\
		&\le \sqrt{\frac{p_{\max}\log(p_{\max})}{n}} \sqrt{p_{\max}} \Delta \left( \max_{0 \le j \le p_s} \left| \frac{1}{n} \sum_{i=1}^n L_h'\left(y_i \bm x_{(s),i}^\top \bm\beta_{(s)}^*\right) y_i x_{(s),ij} \right| \right).
	\end{align*}
	Since $\mathbb{E}[L_h'(y_i \bm x_{(s),i}^\top \bm\beta_{(s)}^*) y_i x_{(s),ij}] = 0$ and $|L_h'(\cdot)| \le 1$, we apply the Nemirovski moment inequality~\cite{Bühlmann2011} jointly to all model-coordinate pairs, whose total number is at most $S_np_{\max}$. Since the candidate models are distinct and nested, $S_n\leq p_{\max}$. Together with Condition 2, this gives
	\begin{align*}
		&\mathbb{E} \left[ \max_{1\leq s\leq S_n}\max_{0 \le j \le p_s} \left| \frac{1}{n} \sum_{i=1}^n L_h'\left(y_i \bm x_{(s),i}^\top \bm\beta_{(s)}^*\right) y_i x_{(s),ij} \right| \right] \\
		&\quad = \frac{1}{n} \mathbb{E} \left[ \max_{1\leq s\leq S_n}\max_{0 \le j \le p_s} \left| \sum_{i=1}^n L_h'\left(y_i \bm x_{(s),i}^\top \bm\beta_{(s)}^*\right) y_i x_{(s),ij} \right| \right] \\
		&\quad \le \frac{\sqrt{8 \log(2S_np_{\max})}}{n} \mathbb{E} \left[ \left( \max_{1\leq s\leq S_n}\max_{0 \le j \le p_s} \sum_{i=1}^n \left( L_h'\left(y_i \bm x_{(s),i}^\top \bm\beta_{(s)}^*\right) y_i x_{(s),ij} \right)^2 \right)^{1/2} \right] \\
		&\quad \le \frac{1}{n} \sqrt{8 \log(2S_np_{\max})} \sqrt{n C_1^2} \\
		&\quad = O\left( \sqrt{\frac{\log(p_{\max})}{n}} \right).
	\end{align*}
	By applying Markov's inequality, for any given $\epsilon > 0$, there exists a constant $M_\epsilon > 0$ such that
	\begin{align*}
		&\Pr \left( \max_{1\leq s\leq S_n}\max_{0 \le j \le p_s} \left| \frac{1}{n} \sum_{i=1}^n L_h'\left(y_i \bm x_{(s),i}^\top \bm\beta_{(s)}^*\right) y_i x_{(s),ij} \right| > M_\epsilon \sqrt{\frac{\log(p_{\max})}{n}} \right) \\
		&\le \frac{\mathbb{E} \left[ \max_{1\leq s\leq S_n}\max_{0 \le j \le p_s} \left| \frac{1}{n} \sum_{i=1}^n L_h'\left(y_i \bm x_{(s),i}^\top \bm\beta_{(s)}^*\right) y_i x_{(s),ij} \right| \right]}{M_\epsilon \sqrt{\frac{\log(p_{\max})}{n}}} < \epsilon.
	\end{align*}
	This establishes that the maximum absolute empirical gradient over all candidate models is $O_p\left(\sqrt{n^{-1}\log(p_{\max})}\right)$. Therefore, the uniform bound for the first-order fluctuation satisfies
	\begin{align}
		\max_{1 \le s \le S_n} \sup_{\Vert\bm u_{(s)}\Vert_2 = \Delta} |I_1|
		&\le \sqrt{\frac{p_{\max}\log(p_{\max})}{n}} \sqrt{p_{\max}} \Delta \left( \max_{1 \le s \le S_n}\max_{0 \le j \le p_s} \left| \frac{1}{n} \sum_{i=1}^n L_h'\left(y_i \bm x_{(s),i}^\top \bm\beta_{(s)}^*\right) y_i x_{(s),ij} \right| \right) \nonumber \\
		&= \sqrt{\frac{p_{\max}\log(p_{\max})}{n}} \left(\sqrt{p_{\max}} \Delta \right) \cdot O_p\left( \sqrt{\frac{\log(p_{\max})}{n}} \right) \nonumber \\
		&= O_p\left( \Delta \frac{p_{\max} \log(p_{\max})}{n} \right). \label{eq:I1_final}
	\end{align}
	For the second-order curvature term $I_2$, let $\tilde{\bm\beta}_{(s)} = \bm\beta_{(s)}^* + t \sqrt{\frac{p_{\max}\log(p_{\max})}{n}}\bm u_{(s)}$ be the perturbed parameter. We rewrite the empirical quadratic form as
	\begin{equation*}
		I_2 = \frac{p_{\max}\log(p_{\max})}{2n}\bm u_{(s)}^\top \hat{\mathbf H}_{s}(\tilde{\bm\beta}_{(s)})\bm u_{(s)},
	\end{equation*}
	where $\hat{\mathbf H}_{s}(\tilde{\bm\beta}_{(s)}) = \frac{1}{n} \sum_{i=1}^n L_h''\left(y_i \bm x_{(s),i}^\top \tilde{\bm\beta}_{(s)}\right) \bm x_{(s),i} \bm x_{(s),i}^\top$ is the empirical Hessian evaluated at $\tilde{\bm\beta}_{(s)}$. To establish the lower bound, we decompose this quadratic form into three components using the unperturbed empirical Hessian $\hat{\mathbf H}_{s}(\bm\beta_{(s)}^*)$ and the population Hessian $\mathbf H_{s}(\bm\beta_{(s)}^*) = \mathbb{E}[L_h''(y_i \bm x_{(s),i}^\top \bm\beta_{(s)}^*) \bm x_{(s),i} \bm x_{(s),i}^\top]$. It gives
	\begin{align}
		\bm u_{(s)}^\top \hat{\mathbf H}_{s}(\tilde{\bm\beta}_{(s)})\bm u_{(s)} &=\bm u_{(s)}^\top \mathbf H_{s}(\bm\beta_{(s)}^*)\bm u_{(s)} \nonumber \\
		&\quad +\bm u_{(s)}^\top \left( \hat{\mathbf H}_{s}(\bm\beta_{(s)}^*) - \mathbf H_{s}(\bm\beta_{(s)}^*) \right)\bm u_{(s)} \nonumber \\
		&\quad +\bm u_{(s)}^\top \left( \hat{\mathbf H}_{s}(\tilde{\bm\beta}_{(s)}) - \hat{\mathbf H}_{s}(\bm\beta_{(s)}^*) \right)\bm u_{(s)}. \label{eq:hessian_decomp}
	\end{align}

	For the first term, Condition 4 guarantees that $\min_{1\leq s\leq S_n}\lambda_{\min}(\mathbf H_s(\bm\beta_{(s)}^*))\geq c_0>0$. We have
	\begin{equation*}
		\bm u_{(s)}^\top \mathbf H_{s}(\bm\beta_{(s)}^*)\bm u_{(s)} \ge \lambda_{\min}(\mathbf H_{s}(\bm\beta_{(s)}^*)) \Vert\bm u_{(s)} \Vert_2^2 \ge c_0 \Delta^2.
	\end{equation*}

	For the second term, Condition 1 and Lemma~\ref{lem:Lh_smooth} imply that $\sup_v|L_h''(v)|\leq B_h$, where $B_h=C_K/h<\infty$. By Condition 2, each entry of the empirical Hessian is an average of independent random variables bounded in absolute value by $B_hC_1^2$. Consequently,
	\[
		\mathbb E\left\|\hat{\mathbf H}_s(\bm\beta_{(s)}^*)-\mathbf H_s(\bm\beta_{(s)}^*)\right\|_F^2
		\leq \frac{B_h^2C_1^4(p_s+1)^2}{n}
		\leq \frac{B_h^2C_1^4p_{\max}^2}{n},
	\]
	where $\|\mathbf A\|_F^2=\sum_{j,k}|A_{jk}|^2$ denotes the squared Frobenius norm. Since $\|\mathbf A\|_2\leq\|\mathbf A\|_F$, Markov's inequality gives, for any $\epsilon>0$,
	\begin{align*}
		&\Prb\left(\max_{1\leq s\leq S_n}\|\hat{\mathbf H}_s(\bm\beta_{(s)}^*)-\mathbf H_s(\bm\beta_{(s)}^*)\|_2>\epsilon\right) \\
		&\qquad\leq \frac{1}{\epsilon^2}\sum_{s=1}^{S_n}\mathbb E\left\|\hat{\mathbf H}_s(\bm\beta_{(s)}^*)-\mathbf H_s(\bm\beta_{(s)}^*)\right\|_F^2 \\
		&\qquad\leq \frac{B_h^2C_1^4S_np_{\max}^2}{n\epsilon^2}=o(1),
	\end{align*}
	where the final equality follows from $S_np_{\max}^2/n=O(n^{\tau+2\kappa-1})=o(1)$ under Condition 5. This establishes the uniform law of large numbers
	\[
		\max_{1\leq s\leq S_n}\|\hat{\mathbf H}_s(\bm\beta_{(s)}^*)-\mathbf H_s(\bm\beta_{(s)}^*)\|_2=o_p(1).
	\]
	Thus,
	\begin{align*}
		\max_{1\leq s\leq S_n}\sup_{\|\bm u_{(s)}\|_2=\Delta}\left|\bm u_{(s)}^\top\left(\hat{\mathbf H}_s(\bm\beta_{(s)}^*)-\mathbf H_s(\bm\beta_{(s)}^*)\right)\bm u_{(s)}\right|
		&\leq \Delta^2\max_{1\leq s\leq S_n}\|\hat{\mathbf H}_s(\bm\beta_{(s)}^*)-\mathbf H_s(\bm\beta_{(s)}^*)\|_2 \\
		&=o_p(\Delta^2).
	\end{align*}

	For the third term, define $\hat{\bm\Sigma}_s=n^{-1}\sum_{i=1}^n\bm x_{(s),i}\bm x_{(s),i}^\top$. By Condition 2,
	\[
		\max_{1\leq s\leq S_n}\|\hat{\bm\Sigma}_s\|_2
		\leq \max_{1\leq s\leq S_n}\frac{1}{n}\sum_{i=1}^n\|\bm x_{(s),i}\|_2^2
		\leq C_1^2p_{\max}.
	\]
	By Condition 1 and Lemma~\ref{lem:Lh_smooth}, $L_h''$ is globally Lipschitz continuous with constant $D_h=D_K/h^2<\infty$. Hence,
	\begin{align*}
		\|\hat{\mathbf H}_s(\tilde{\bm\beta}_{(s)})-\hat{\mathbf H}_s(\bm\beta_{(s)}^*)\|_2
		&\leq D_h\max_{1\leq i\leq n}|y_i\bm x_{(s),i}^\top(\tilde{\bm\beta}_{(s)}-\bm\beta_{(s)}^*)|\,\|\hat{\bm\Sigma}_s\|_2 \\
		&\leq D_hC_1\Delta p_{\max}\sqrt{\frac{\log(p_{\max})}{n}}\,\|\hat{\bm\Sigma}_s\|_2.
	\end{align*}
	The first inequality follows by bounding the absolute value of the quadratic form for each unit vector; the second inequality uses Condition 2, $\|\bm u_{(s)}\|_2=\Delta$ and $0\leq t\leq1$. Therefore,
	\begin{align*}
		\max_{1\leq s\leq S_n}\sup_{\|\bm u_{(s)}\|_2=\Delta}\sup_{0\leq t\leq1}\|\hat{\mathbf H}_s(\tilde{\bm\beta}_{(s)})-\hat{\mathbf H}_s(\bm\beta_{(s)}^*)\|_2
		&\leq D_hC_1^3\Delta p_{\max}^2\sqrt{\frac{\log(p_{\max})}{n}} \\
		&=o(1),
	\end{align*}
	where the final equality follows from Condition 5, since $\kappa<1/4$ implies $p_{\max}^2\sqrt{\log(p_{\max})/n}=o(1)$ for each fixed $\Delta$. This implies
	\begin{align*}
		&\max_{1\leq s\leq S_n}\sup_{\|\bm u_{(s)}\|_2=\Delta}\sup_{0\leq t\leq1}\left|\bm u_{(s)}^\top\left(\hat{\mathbf H}_s(\tilde{\bm\beta}_{(s)})-\hat{\mathbf H}_s(\bm\beta_{(s)}^*)\right)\bm u_{(s)}\right| \\
		&\qquad\leq \Delta^2\max_{1\leq s\leq S_n}\sup_{\|\bm u_{(s)}\|_2=\Delta}\sup_{0\leq t\leq1}\|\hat{\mathbf H}_s(\tilde{\bm\beta}_{(s)})-\hat{\mathbf H}_s(\bm\beta_{(s)}^*)\|_2 \\
		&\qquad=o_p(\Delta^2).
	\end{align*}

	Combining these three pieces back into \eqref{eq:hessian_decomp}, the empirical quadratic form satisfies, uniformly over $s$, $\|\bm u_{(s)}\|_2=\Delta$ and $t\in[0,1]$,
	\begin{align}
		\bm u_{(s)}^\top \hat{\mathbf H}_{s}(\tilde{\bm\beta}_{(s)})\bm u_{(s)} &\ge c_0 \Delta^2 +\bm u_{(s)}^\top \left( \hat{\mathbf H}_{s}(\bm\beta_{(s)}^*) - \mathbf H_{s}(\bm\beta_{(s)}^*) \right)\bm u_{(s)} 
		+\bm u_{(s)}^\top \left( \hat{\mathbf H}_{s}(\tilde{\bm\beta}_{(s)}) - \hat{\mathbf H}_{s}(\bm\beta_{(s)}^*) \right)\bm u_{(s)} \nonumber
		\\
		&= c_0 \Delta^2 + o_p(\Delta^2).\nonumber
	\end{align}
	Substituting this back into $I_2$, we obtain the desired second-order lower bound, given by
	\begin{equation} \label{eq:I2_final}
		\min_{1\leq s\leq S_n}\inf_{\|\bm u_{(s)}\|_2=\Delta} I_2 \ge \frac{p_{\max}\log(p_{\max})}{2n} \left[ c_0 \Delta^2 + o_p(\Delta^2) \right].
	\end{equation}

	For the penalty term $I_3$, we have
	\begin{align}
		|I_3| &= \frac{\lambda_n}{2} \left| \left\Vert \left(\bm\beta_{(s)}^* + \sqrt{\frac{p_{\max}\log(p_{\max})}{n}}\bm u_{(s)} \right)^+ \right\Vert_2^2 - \Vert \bm\beta_{(s)}^{*+} \Vert_2^2 \right| \nonumber\\
		&\le \frac{\lambda_n}{2} \left( \left\Vert \bm\beta_{(s)}^{*+} + \sqrt{\frac{p_{\max}\log(p_{\max})}{n}}\bm u_{(s)}^+ \right\Vert_2 + \Vert \bm\beta_{(s)}^{*+} \Vert_2 \right) \left\Vert \sqrt{\frac{p_{\max}\log(p_{\max})}{n}}\bm u_{(s)}^+ \right\Vert_2 \nonumber\\
		&\le \frac{\lambda_n}{2} \left( 2\Delta C_2 p_{\max} \sqrt{\frac{\log(p_{\max})}{n}} + \Delta^2 \frac{p_{\max} \log(p_{\max})}{n} \right) \nonumber\\
		&= O_p\left( \lambda_n \Delta p_{\max} \sqrt{\frac{\log(p_{\max})}{n}} \right),
	\end{align}
	where the first inequality is obtained from the triangle inequality and the second inequality is obtained from Condition 3. By Condition 6, the uniform bound for the penalty term fluctuation satisfies
	\begin{equation*}
		\max_{1 \le s \le S_n} \sup_{\Vert\bm u_{(s)}\Vert_2 = \Delta} |I_3| = O_p\left( \Delta \frac{p_{\max} \log(p_{\max})}{n} \right).
	\end{equation*}
	Combining the above results, the objective difference in \eqref{eq:taylor_decomp} yields
	\begin{align}
		&\min_{1 \le s \le S_n} \inf_{\Vert\bm u_{(s)} \Vert_2 = \Delta} \left\{ l_s\left(\bm\beta_{(s)}^* + \sqrt{\frac{p_{\max}\log(p_{\max})}{n}}\bm u_{(s)}\right) - l_s(\bm\beta_{(s)}^*) \right\} \nonumber \\
		&\ge \min_{1\leq s\leq S_n}\inf_{\|\bm u_{(s)}\|_2=\Delta} I_2 - \max_{1 \le s \le S_n} \sup_{\Vert\bm u_{(s)} \Vert_2 = \Delta} |I_1| - \max_{1 \le s \le S_n} \sup_{\Vert\bm u_{(s)} \Vert_2 = \Delta} |I_3| \nonumber \\
		&\ge \frac{p_{\max} \log(p_{\max})}{n} \left[ \frac{1}{2} c_0 \Delta^2 - o_p(\Delta^2) - O_p(\Delta) \right].
	\end{align}
	For any $\eta\in(0,1)$, the stochastic bounds above allow us to choose a sufficiently large fixed $\Delta=\Delta_\eta$ such that \eqref{eq:uniform_bound} holds for all sufficiently large $n$. By convexity of $l_s$, this establishes the claimed uniform $O_p$ bound.
	
	The second equation can be proved in a similar way. Note that, for fixed $J\geq2$, $|\mathcal B(j)|=n-|\mathcal A(j)|\asymp n$ uniformly over $j=1,\ldots,J$, and each observation from $\mathcal D_n$ is drawn independently from an identical distribution. Hence $\tilde{\bm\beta}_{(s)}^{[-j]}$ converges to $\bm\beta_{(s)}^*$ at the same rate as $\hat{\bm\beta}_{(s)}$ for each $j=1,2,\ldots,J$, i.e.,
	\begin{align}
		\max_{1 \leq j \leq J} \max_{1 \leq s \leq S_n} \left\| \tilde{\bm\beta}_{(s)}^{[-j]} - \bm\beta_{(s)}^* \right\|_2 = O_p \left( \sqrt{\frac{p_{\max} \log(p_{\max})}{n}} \right).
	\end{align}
	This completes the proof of Lemma 1.
	
\end{proof}

\setcounter{equation}{0}
\renewcommand{\theequation}{C\arabic{equation}}
\renewcommand{\theHequation}{C.\arabic{equation}}
\setcounter{lemma}{0}
\renewcommand{\thelemma}{C.\arabic{lemma}}

\renewcommand{\theHlemma}{C.\arabic{lemma}}

\subsection{Proof of Theorem 1}
\label{sec:A.3}
Before presenting the proof of Theorem 1, we first introduce Lemma A.2, which will be used to establish Theorem 1.

\begin{lemma}
	We assume that Condition 7 and
	\begin{equation} \label{eq:Lemma3 Condition}
		\sup_{\mathbf{w}\in \mathcal{W}}\left|\frac{\mathrm{CV}_n(\mathbf{w}) - R_n(\mathbf{w})}{R_n(\mathbf{w})}\right| = o_p(1) 
	\end{equation}
	hold. Then
	\begin{equation} \label{eq:Lemma3}
		\frac{R_n(\hat{\mathbf{w}})}{\inf_{\mathbf{w}\in \mathcal{W}}R_n(\mathbf{w})}\to 1 
	\end{equation}
	in probability, where \(\hat{\mathbf{w}}\) is the optimal solution from \(\mathrm{CV}_n(\mathbf{w})\) in Equation~\eqref{eq:cv_weight}.
\end{lemma}

\begin{proof}[Proof of Lemma A.2]
	By the definition of infimum, there exist a sequence \(\theta_n\) and a vector sequence \(\mathbf{w}_n\in \mathcal{W}\) such that as \(n\to \infty\), \(\theta_n\to 0\) and
	\begin{equation} \label{eq:Lemma3_1}
		\inf_{\mathbf{w}\in \mathcal{W}}R_n(\mathbf{w}) = R_n(\mathbf{w}_n) - \theta_n. 
	\end{equation}
	From Condition 7, we have
	\begin{equation} \label{eq:Lemma3_2}
		\dfrac{R_n(\mathbf{w}_n)}{\inf_{\mathbf{w}\in \mathcal{W}}R_n(\mathbf{w})} \geq \frac{\inf_{\mathbf{w}\in \mathcal{W}}R_n(\mathbf{w})}{\inf_{\mathbf{w}\in \mathcal{W}}R_n(\mathbf{w})} = 1, 
	\end{equation}
	and
	\begin{equation} \label{eq:Lemma3_3}
		\frac{\theta_n}{\inf_{\mathbf{w}\in \mathcal{W}}R_n(\mathbf{w})} = o_p(1). 
	\end{equation}
	Taking \eqref{eq:Lemma3 Condition}, \eqref{eq:Lemma3_2} and \eqref{eq:Lemma3_3} together, for any \(\delta >0\), we have
	\begin{align}
		&\mathrm{Pr}\left\{\left|\frac{\inf_{\mathbf{w}\in\mathcal{W}}R_n(\mathbf{w})}{R_n(\hat{\mathbf{w}})} -1\right| > \delta \right\} \notag \\
		&\quad = \mathrm{Pr}\left\{\frac{R_n(\hat{\mathbf{w}}) - \inf_{\mathbf{w}\in\mathcal{W}}R_n(\mathbf{w})}{R_n(\hat{\mathbf{w}})} > \delta \right\} \notag \\
		&\quad = \mathrm{Pr}\left\{\frac{R_n(\hat{\mathbf{w}}) - \mathrm{CV}_n(\hat{\mathbf{w}}) + \mathrm{CV}_n(\hat{\mathbf{w}}) - R_n(\mathbf{w}_n) + \theta_n}{R_n(\hat{\mathbf{w}})} >\delta \right\} \notag \\
		&\quad \leq \mathrm{Pr}\left\{\frac{R_n(\hat{\mathbf{w}}) - \mathrm{CV}_n(\hat{\mathbf{w}}) + \mathrm{CV}_n(\mathbf{w}_n) - R_n(\mathbf{w}_n) + \theta_n}{R_n(\hat{\mathbf{w}})} >\delta \right\} \notag \\
		&\quad \leq \mathrm{Pr}\left\{\frac{|R_n(\hat{\mathbf{w}}) - \mathrm{CV}_n(\hat{\mathbf{w}})|}{R_n(\hat{\mathbf{w}})} +\frac{|\mathrm{CV}_n(\mathbf{w}_n) - R_n(\mathbf{w}_n)|}{\inf_{\mathbf{w}\in\mathcal{W}}R_n(\mathbf{w})} + \frac{\theta_n}{\inf_{\mathbf{w}\in\mathcal{W}}R_n(\mathbf{w})} >\delta \right\} \notag \\
		&\quad \leq \mathrm{Pr}\left\{\sup_{\mathbf{w}\in \mathcal{W}}\left|\frac{R_n(\mathbf{w}) - \mathrm{CV}_n(\mathbf{w})}{R_n(\mathbf{w})}\right| + \frac{|\mathrm{CV}_n(\mathbf{w}_n) - R_n(\mathbf{w}_n)| / R_n(\mathbf{w}_n)}{\inf_{\mathbf{w}\in \mathcal{W}}R_n(\mathbf{w}) / R_n(\mathbf{w}_n)} +\frac{\theta_n}{\inf_{\mathbf{w}\in \mathcal{W}}R_n(\mathbf{w})} >\delta \right\} \notag \\
		&\quad \leq \mathrm{Pr}\left\{\sup_{\mathbf{w}\in \mathcal{W}}\left|\frac{R_n(\mathbf{w}) - \mathrm{CV}_n(\mathbf{w})}{R_n(\mathbf{w})}\right| + \sup_{\mathbf{w}\in \mathcal{W}}\left|\frac{\mathrm{CV}_n(\mathbf{w}) - R_n(\mathbf{w})}{R_n(\mathbf{w})}\right|\frac{R_n(\mathbf{w}_n)}{\inf_{\mathbf{w}\in \mathcal{W}}R_n(\mathbf{w})}\right. \notag \\
		&\quad \left. \quad + \frac{\theta_n}{\inf_{\mathbf{w}\in \mathcal{W}}R_n(\mathbf{w})} >\delta \right\} \to 0, 
	\end{align}
	which implies that \eqref{eq:Lemma3} is valid.
    This completes the proof of Lemma A.2.
\end{proof}

\begin{proof}[Proof of Theorem 1]
	Let
	\begin{equation} \label{eq:Ln_def}
		L_n(\mathbf{w}) = \frac{1}{n}\sum_{i = 1}^{n} L_h\left( y_i\mathbf{x}_i^\top \hat{\bm\beta} (\mathbf{w})\right).
	\end{equation}
	By Lemma A.2 and the triangle inequality, it suffices to verify that
	\begin{equation} \label{eq:thm1_cond1}
		\sup_{\mathbf{w}\in \W}\frac{|\CV_n(\mathbf{w}) - L_n(\mathbf{w})|}{R_n(\mathbf{w})} = o_p(1)
	\end{equation}
	and
	\begin{equation} \label{eq:thm1_cond2}
		\sup_{\mathbf{w}\in \W}\frac{|L_n(\mathbf{w}) - R_n(\mathbf{w})|}{R_n(\mathbf{w})} = o_p(1).
	\end{equation}

	For \eqref{eq:thm1_cond1}, we have
	\begin{align}
		& |\CV_n(\mathbf{w}) - L_n(\mathbf{w})| = \left| \frac{1}{n} \sum_{j=1}^{J} \sum_{i \in \mathcal{A}(j)} \left\{ L_h\left(  y_i \mathbf{x}_i^\top \tilde{\bm\beta}^{[-j]}(\mathbf{w}) \right) - L_h\left(  y_i \mathbf{x}_i^\top \hat{\bm\beta} (\mathbf{w}) \right) \right\} \right| \notag \\
		& \leq \frac{1}{n} \sum_{j=1}^{J} \sum_{i \in \mathcal{A}(j)} \left| \left(  y_i \mathbf{x}_i^\top \tilde{\bm\beta}^{[-j]}(\mathbf{w}) \right) - \left(  y_i \mathbf{x}_i^\top \hat{\bm\beta} (\mathbf{w}) \right) \right| \notag \\
		& = \frac{1}{n} \sum_{j=1}^{J} \sum_{i \in \mathcal{A}(j)} \left| y_i \mathbf{x}_i^\top \left( \tilde{\bm\beta}^{[-j]}(\mathbf{w}) - \hat{\bm\beta} (\mathbf{w}) \right) \right| \notag \\
		& \leq \frac{1}{n} \sum_{j=1}^{J} \sum_{i \in \mathcal{A}(j)} \sum_{s=1}^{S_n} w_s \| \mathbf{x}_{(s),i} \| \left\| \tilde{\bm\beta}_{(s)}^{[-j]} - \hat{\bm\beta}_{(s)} \right\| \notag \\
		& \leq \frac{1}{n} \sum_{i=1}^{n} \max_{1\leq s\leq S_n} \| \mathbf{x}_{(s),i} \| \max_{1\leq j\leq J} \max_{1\leq s\leq S_n} \left\| \tilde{\bm\beta}_{(s)}^{[-j]} - \hat{\bm\beta}_{(s)} \right\| \notag \\
		& \leq C_1 \sqrt{p_{\max}} \max_{1\leq j\leq J} \max_{1\leq s\leq S_n} \left\| \tilde{\bm\beta}_{(s)}^{[-j]} - \hat{\bm\beta}_{(s)} \right\| \notag \\
		& \leq C_1 \sqrt{p_{\max}} \max_{1\leq j\leq J} \max_{1\leq s\leq S_n} \left(\left\| \tilde{\bm\beta}_{(s)}^{[-j]} - \bm\beta_{(s)}^* \right\| + \left\|\hat{\bm\beta}_{(s)} - \bm\beta_{(s)}^* \right\|\right) \notag \\
		& = O_p\left( p_{\max} \sqrt{\frac{\log(p_{\max})}{n}} \right) \notag \\
		& = o_p(1), \label{eq:cv_Ln_bound}
	\end{align}
	where the first inequality uses the $1$-Lipschitz continuity of $L_h$; the second inequality applies the Cauchy-Schwarz inequalities; the third inequality takes the maximum over $j$ and $s$ since $\sum_{s=1}^{S_n} w_s = 1$; and the fourth inequality uses Condition 2 to bound $\| \mathbf{x}_{(s),i} \| \leq C_1 \sqrt{p_{\max}}$. The final inequalities applies the triangle inequalities; The final two equalities follow directly from the convergence rate in Lemma 1 and the dimension restriction in Condition 5. Coupled with Condition 7, we obtain \eqref{eq:thm1_cond1}.

	To prove \eqref{eq:thm1_cond2}, note that
	\begin{align}
		& |L_n(\mathbf{w}) - R_n(\mathbf{w})| = \left| \frac{1}{n} \sum_{i=1}^{n} L_h\left(  y_i \mathbf{x}_i^\top \hat{\bm\beta}(\mathbf{w}) \right) - \E\left[ L_h\left(  \tilde{y} \tilde{\mathbf{x}}^\top \hat{\bm\beta}(\mathbf{w}) \right) \mid \mathcal{D}_n \right] \right| \notag \\
		& \leq \left| \frac{1}{n} \sum_{i=1}^{n} L_h\left(  y_i \mathbf{x}_i^\top \hat{\bm\beta}(\mathbf{w}) \right) - \frac{1}{n} \sum_{i=1}^{n} L_h\left(  y_i \mathbf{x}_i^\top \bm\beta^*(\mathbf{w}) \right) \right| \notag \\
		& \quad + \left| \frac{1}{n} \sum_{i=1}^{n} L_h\left(  y_i \mathbf{x}_i^\top \bm\beta^*(\mathbf{w}) \right) - \E\left[ L_h\left( y \mathbf{x}^\top \bm\beta^*(\mathbf{w}) \right) \right] \right| \notag \\
		& \quad + \left| \E\left[ L_h\left(  y \mathbf{x}^\top \bm\beta^*(\mathbf{w}) \right) \right] - \E\left[ L_h\left(  \tilde{y} \tilde{\mathbf{x}}^\top \hat{\bm\beta}(\mathbf{w}) \right) \mid \mathcal{D}_n \right] \right| \notag \\
		& \equiv |\Omega_1(\mathbf{w})| + |\Omega_2(\mathbf{w})| + |\Omega_3(\mathbf{w})|, \label{eq:Ln_Rn_decomp}
	\end{align}
	where the inequality is obtained from the triangle inequality. Now, we only need to proof \(\sup_{\mathbf{w}\in \W} |\Omega_1(\mathbf{w})|\), \(\sup_{\mathbf{w}\in \W} |\Omega_2(\mathbf{w})|\) and \(\sup_{\mathbf{w}\in \W} |\Omega_3(\mathbf{w})|\) are \(o_p(1)\). For the term \(\Omega_1(\mathbf{w})\), using the Lipschitz continuity of \(L_h\), we have
	\begin{align}
		\sup_{\mathbf{w}\in \W} |\Omega_1(\mathbf{w})| &\leq \sup_{\mathbf{w}\in \W} \frac{1}{n} \sum_{i=1}^{n} \left| L_h\left(  y_i \mathbf{x}_i^\top \hat{\bm\beta}(\mathbf{w}) \right) - L_h\left(  y_i \mathbf{x}_i^\top \bm\beta^*(\mathbf{w}) \right) \right| \notag \\
		&\leq \sup_{\mathbf{w}\in \W} \frac{1}{n} \sum_{i=1}^{n} \left| y_i \mathbf{x}_i^\top \left( \hat{\bm\beta}(\mathbf{w}) - \bm\beta^* (\mathbf{w}) \right) \right| \notag \\
		&\leq \sup_{\mathbf{w}\in \W} \frac{1}{n} \sum_{i=1}^{n} \sum_{s=1}^{S_n} w_s \| \mathbf{x}_{(s),i} \| \left\| \hat{\bm\beta}_{(s)} - \bm\beta^*_{(s)} \right\| \notag \\
		&\leq \max_{1\leq s\leq S_n} \left\| \hat{\bm\beta}_{(s)} - \bm\beta^*_{(s)} \right\| \max_{1\leq i\leq n} \max_{1\leq s\leq S_n} \| \mathbf{x}_{(s),i} \| \notag \\
		&= O_p\left( p_{\max} \sqrt{\frac{\log(p_{\max})}{n}} \right) \notag \\
		&= o_p(1), \label{eq:omega1_bound}
	\end{align}
	where the first inequality uses the triangle inequality; the second inequality applies the Lipschitz continuity of $L_h$; the third inequality follows from the Cauchy-Schwarz inequalities; the fourth inequality is obtained by taking the maximum; the final two equalities follow from Lemma 1, Condition 2, and Condition 5.

	Define
	\begin{equation} \label{eq:L1_norm}
		| \mathbf{w} - \mathbf{w}' |_1 = \sum_{s=1}^{S_n} |w_s - w'_s|,
	\end{equation}
	for any $\mathbf{w} = (w_1, \ldots, w_{S_n}) \in \W$ and $\mathbf{w}' = (w'_1, \ldots, w'_{S_n}) \in \W$. Let $m_n = 1/(p_{\max} \log n)$ and create grids using regions of the form $\W^{(l)} = \{ \mathbf{w} \in \W : |\mathbf{w} - \mathbf{w}^{(l)}|_1 \leq m_n \}$. By the notion of the $\epsilon$-covering number, $\W$ can be covered with $N \leq (1+2/m_n)^{S_n}$ regions $\W^{(l)}$, $l = 1, \ldots, N$, with centers $\mathbf{w}^{(l)}\in\W$.

	Without loss of generality, take $C_1\geq 1$ so that the intercept is also covered by the design bound. Now, we control the fluctuation of \(\Omega_2\) within each grid cell. Specifically, we have
	\begin{align}
		& \sup_{\mathbf{w} \in \W^{(l)}} |\Omega_2(\mathbf{w}) - \Omega_2(\mathbf{w}^{(l)})| \notag \\
		& \leq \sup_{\mathbf{w} \in \W^{(l)}} \left| \frac{1}{n} \sum_{i=1}^{n} L_h\left(  y_i \mathbf{x}_i^\top \bm\beta^*(\mathbf{w}) \right) - \frac{1}{n} \sum_{i=1}^{n} L_h\left(  y_i \mathbf{x}_i^\top \bm\beta^*(\mathbf{w}^{(l)}) \right) \right| \notag \\
		& \quad + \sup_{\mathbf{w} \in \W^{(l)}} \left| \E\left[ L_h\left(  y \mathbf{x}^\top \bm\beta^*(\mathbf{w}) \right) \right] - \E\left[ L_h\left( y \mathbf{x}^\top \bm\beta^*(\mathbf{w}^{(l)}) \right) \right] \right| \notag \\
		& \leq \sup_{\mathbf{w} \in \W^{(l)}} \frac{1}{n} \sum_{i=1}^{n} \left| \left(  y_i \mathbf{x}_i^\top \bm\beta^*(\mathbf{w}) \right) - \left(  y_i \mathbf{x}_i^\top \bm\beta^*(\mathbf{w}^{(l)}) \right) \right| \notag \\
		& \quad + \sup_{\mathbf{w} \in \W^{(l)}} \E \left| \left(  y \mathbf{x}^\top \bm\beta^*(\mathbf{w}) \right) - \left(  y \mathbf{x}^\top \bm\beta^*(\mathbf{w}^{(l)}) \right) \right| \notag \\
		& = \sup_{\mathbf{w} \in \W^{(l)}} \frac{1}{n} \sum_{i=1}^{n} \left| y_i \mathbf{x}_i^\top \left( \bm\beta^*(\mathbf{w}^{(l)}) - \bm\beta^*(\mathbf{w}) \right) \right| \notag \\
		& \quad + \sup_{\mathbf{w} \in \W^{(l)}} \E \left| y \mathbf{x}^\top \left( \bm\beta^*(\mathbf{w}^{(l)}) - \bm\beta^*(\mathbf{w}) \right) \right| \notag \\
		& \leq \sup_{\mathbf{w} \in \W^{(l)}} \frac{1}{n} \sum_{i=1}^{n} \sum_{s=1}^{S_n} |w_s - w_s^{(l)}| \left| \mathbf{x}_{(s),i}^\top \bm\beta^*_{(s)} \right| \notag \\
		& \quad + \sup_{\mathbf{w} \in \W^{(l)}} \sum_{s=1}^{S_n} |w_s - w_s^{(l)}| \E \left| \mathbf{x}_{(s)}^\top \bm\beta^*_{(s)} \right| \notag \\
		& \leq \sup_{\mathbf{w} \in \W^{(l)}} |\mathbf{w} - \mathbf{w}^{(l)}|_1 \max_{1\leq s\leq S_n} \| \bm\beta^*_{(s)} \| \left( \max_{1\leq i\leq n} \max_{1\leq s\leq S_n} \| \mathbf{x}_{(s),i} \| + \max_{1\leq s\leq S_n} \E \| \mathbf{x}_{(s)} \| \right) \notag \\
		& \leq C_2 \sqrt{p_{\max}} \cdot m_n \cdot 2 C_1 \sqrt{p_{\max}} \notag \\
		& = O_p\left( \log^{-1}(n) \right) \notag \\
		& = o_p(1), \label{eq:omega2_fluct}
	\end{align}
	where the first inequality uses the triangle inequality; the second inequality applies the Lipschitz continuity of $L_h$; the third inequality follows from the triangle inequality by expanding the weighted sum; the fourth inequality is obtained by applying the Cauchy-Schwarz inequality and taking the maximum; the last inequality applies the grid definition $|\mathbf{w} - \mathbf{w}^{(l)}|_1 \leq m_n$, Condition 2, and Condition 3. The bound is uniform over $l=1,\ldots,N$. Hence we have
	\begin{align}
		\sup_{\mathbf{w} \in \W} |\Omega_2(\mathbf{w})| &= \max_{1\leq l\leq N} \sup_{\mathbf{w} \in \W^{(l)}} |\Omega_2(\mathbf{w})| \notag \\
		&= \max_{1\leq l\leq N} \sup_{\mathbf{w} \in \W^{(l)}} |\Omega_2(\mathbf{w})| + \max_{1\leq l\leq N} |\Omega_2(\mathbf{w}^{(l)})| - \max_{1\leq l\leq N} |\Omega_2(\mathbf{w}^{(l)})| \notag \\
		&\leq \max_{1\leq l\leq N} |\Omega_2(\mathbf{w}^{(l)})| + \max_{1\leq l\leq N} \sup_{\mathbf{w} \in \W^{(l)}} |\Omega_2(\mathbf{w}) - \Omega_2(\mathbf{w}^{(l)})| \notag \\
		&= \max_{1\leq l\leq N} |\Omega_2(\mathbf{w}^{(l)})| + o_p(1). \label{eq:omega2_sup}
	\end{align}
	
	To bound \(\max_{1\leq l\leq N} |\Omega_2(\mathbf{w}^{(l)})|\), we write \(L_h(u) = c_h + G(u)\) where \(c_h = L_h(0)\) is a constant depending only on the bandwidth \(h\). Note that \(G(0)=0\) and \(G\) inherits the 1-Lipschitz property from \(L_h\), which implies \(|G(u)| \leq |u|\) for all \(u\). Since \(c_h\) cancels out in the expression \(\Omega_2(\mathbf{w}^{(l)})\), we have
	\[
	\Omega_2(\mathbf{w}^{(l)}) = \frac{1}{n} \sum_{i=1}^{n} G\left(  y_i \mathbf{x}_i^\top \bm\beta^*(\mathbf{w}^{(l)}) \right) - \E\left[ G\left(  y \mathbf{x}^\top \bm\beta^*(\mathbf{w}^{(l)}) \right) \right].
	\]
	For any \(\kappa\in (0,1/2)\), \(\tau \in (0, 1-2\kappa)\), we take \(0 <\epsilon_0 < 1-2\kappa-\tau\), and for any \(\epsilon > 0\), we have
	\begin{align}
		& \Prb\left( \max_{1\leq l\leq N} |\Omega_2(\mathbf{w}^{(l)})| > 3\epsilon \right) \notag \\
		& = \Prb\left( \max_{1\leq l\leq N} \left| \frac{1}{n} \sum_{i=1}^{n} G\left(  y_i \mathbf{x}_i^\top \bm\beta^*(\mathbf{w}^{(l)}) \right) \ind\left( | y_i \mathbf{x}_i^\top \bm\beta^*(\mathbf{w}^{(l)})| < p_{\max} n^{\epsilon_0} \right) \right. \right. \notag \\
		& \quad + \frac{1}{n} \sum_{i=1}^{n} G\left(  y_i \mathbf{x}_i^\top \bm\beta^*(\mathbf{w}^{(l)}) \right) \ind\left( | y_i \mathbf{x}_i^\top \bm\beta^*(\mathbf{w}^{(l)})| \geq p_{\max} n^{\epsilon_0} \right) \notag \\
		& \quad - \E\left[ G\left(  y \mathbf{x}^\top \bm\beta^*(\mathbf{w}^{(l)}) \right) \ind\left( | y \mathbf{x}^\top \bm\beta^*(\mathbf{w}^{(l)})| < p_{\max} n^{\epsilon_0} \right) \right] \notag \\
		& \quad \left. \left. - \E\left[ G\left( y \mathbf{x}^\top \bm\beta^*(\mathbf{w}^{(l)}) \right) \ind\left( | y \mathbf{x}^\top \bm\beta^*(\mathbf{w}^{(l)})| \geq p_{\max} n^{\epsilon_0} \right) \right] \right| > 3\epsilon \right) \notag \\
		& \leq \Prb\left( \max_{1\leq l\leq N} \left| \frac{1}{n} \sum_{i=1}^{n} G\left(  y_i \mathbf{x}_i^\top \bm\beta^*(\mathbf{w}^{(l)}) \right) \ind\left( | y_i \mathbf{x}_i^\top \bm\beta^*(\mathbf{w}^{(l)})| < p_{\max} n^{\epsilon_0} \right) \right. \right. \notag \\
		& \quad \left. \left. - \E\left[ G\left(  y \mathbf{x}^\top \bm\beta^*(\mathbf{w}^{(l)}) \right) \ind\left( | y \mathbf{x}^\top \bm\beta^*(\mathbf{w}^{(l)})| < p_{\max} n^{\epsilon_0} \right) \right] \right| > \epsilon \right) \notag \\
		& \quad + \Prb\left( \max_{1\leq l\leq N} \left| \frac{1}{n} \sum_{i=1}^{n} G\left(  y_i \mathbf{x}_i^\top \bm\beta^*(\mathbf{w}^{(l)}) \right) \ind\left( | y_i \mathbf{x}_i^\top \bm\beta^*(\mathbf{w}^{(l)})| \geq p_{\max} n^{\epsilon_0} \right) \right| > \epsilon \right) \notag \\
		& \quad + \Prb\left( \max_{1\leq l\leq N} \left| \E\left[ G\left(  y \mathbf{x}^\top \bm\beta^*(\mathbf{w}^{(l)}) \right) \ind\left( | y \mathbf{x}^\top \bm\beta^*(\mathbf{w}^{(l)})| \geq p_{\max} n^{\epsilon_0} \right) \right] \right| > \epsilon \right) \notag \\
		& \equiv \Upsilon_1 + \Upsilon_2 + \Upsilon_3, \label{eq:omega2_split}
	\end{align}
	where \(\ind\left(\cdot\right)\) is the indicator function. We need to prove that all of \(\Upsilon_1, \Upsilon_2, \Upsilon_3\) are \(o(1)\). Here, the equality decomposes the terms into truncated and tail parts using indicator functions; the inequality follows from the triangle inequality and the union bound. We establish a variance bound for the truncated terms. Using \(|G(u)| \leq |u|\), we have
	\begin{align}
		& \sum_{i=1}^{n} \E\left[ \left( G\left( y_i \mathbf{x}_i^\top \bm\beta^*(\mathbf{w}^{(l)}) \right) \right)^2 \right] \notag \\
		& \leq \sum_{i=1}^{n} \E\left[ \left(  \mathbf{x}_i^\top \bm\beta^*(\mathbf{w}^{(l)}) \right)^2 \right] \notag \\
		& \leq \sum_{i=1}^{n} \E\left[\max_{1\leq s\leq S_n} \| \bm\beta^*_{(s)} \|^2 \| \mathbf{x}_{(s),i} \|^2 \right] \notag \\
		& \leq C_1^2 C_2^2 n p_{\max}^2, \label{eq:variance_bound}
	\end{align}
	where the first inequality uses the property $|G(u)| \leq |u|$ and $y_i^2 = 1$; the second inequality follows from the Cauchy-Schwarz inequality and taking the maximum; the final inequality is obtained by applying the bounds from Conditions 2 and 3.
	Using Boole’s and Bernstein’s inequalities~\cite{boucheron2013concentration} and by \eqref{eq:variance_bound}, we have
	\begin{align}
		\Upsilon_1 &\leq \sum_{l=1}^{N} \Prb\left( \left| \frac{1}{n} \sum_{i=1}^{n} G\left(  y_i \mathbf{x}_i^\top \bm\beta^*(\mathbf{w}^{(l)}) \right) \ind\left( | y_i \mathbf{x}_i^\top \bm\beta^*(\mathbf{w}^{(l)})| < p_{\max} n^{\epsilon_0} \right) \right. \right. \notag \\
		& \quad \left. \left. - \E\left[ G\left(  y \mathbf{x}^\top \bm\beta^*(\mathbf{w}^{(l)}) \right) \ind\left( | y \mathbf{x}^\top \bm\beta^*(\mathbf{w}^{(l)})| < p_{\max} n^{\epsilon_0} \right) \right] \right| > \epsilon \right) \notag \\
		& \leq 2N \exp\left( -\frac{n^2 \epsilon^2 / 2}{ C_1^2 C_2^2 n p_{\max}^2 + 2\epsilon p_{\max} n^{1 + \epsilon_0} / 3} \right) \notag \\
		& \leq 2\exp\left( \log N-c_{\epsilon} n^{1-\epsilon_0}p_{\max}^{-2} \right) \notag \\
		& = o(1), \label{eq:upsilon1}
	\end{align}
	where the first inequality uses Boole's inequality; the second inequality applies Bernstein's inequality using the variance bound in \eqref{eq:variance_bound} and the bound $2p_{\max}n^{\epsilon_0}$ for the centered truncated variables; the third inequality bounds the denominator, with $c_{\epsilon}>0$ independent of $n$. The final equality follows from the covering number bound $\log N=O(S_n\log n)$, Condition 5, and the choice $\epsilon_0<1-2\kappa-\tau$.

	Additionally, we have
	\begin{align}
		\Upsilon_2 &= \Prb\left( \max_{1\leq l\leq N} \left| \frac{1}{n} \sum_{i=1}^{n} G\left(  y_i \mathbf{x}_i^\top \bm\beta^*(\mathbf{w}^{(l)}) \right) \ind\left( | y_i \mathbf{x}_i^\top \bm\beta^*(\mathbf{w}^{(l)})| \geq p_{\max} n^{\epsilon_0} \right) \right| > \epsilon \right) \notag \\
		& \leq \Prb\left( \max_{1\leq l\leq N} \max_{1\leq i\leq n} |y_i \mathbf{x}_i^\top \bm\beta^*(\mathbf{w}^{(l)})| \geq p_{\max} n^{\epsilon_0} \right) \notag \\
		& \leq \Prb\left( \max_{1\leq l\leq N} \max_{1\leq i\leq n} \sum_{s=1}^{S_n} w_s^{(l)}  \| \mathbf{x}_{(s),i} \| \| \bm\beta^*_{(s)} \|  \geq p_{\max} n^{\epsilon_0} \right) \notag \\
		& \leq \Prb\left(  \max_{1\leq i\leq n} \max_{1\leq s\leq S_n} \| \mathbf{x}_{(s),i} \| \max_{1\leq s\leq S_n} \| \bm\beta^*_{(s)} \|  \geq p_{\max} n^{\epsilon_0} \right) \notag \\
		& = o(1), \label{eq:upsilon2}
	\end{align}
	where the first inequality holds because the indicator function requires the maximum argument to exceed the truncation threshold; the second inequality applies the Cauchy-Schwarz inequalities; the third inequality bounds the weighted sum by its maximum. The final equality follows from Conditions 2 and 3.

	Similarly, we have
	\begin{align}
		\Upsilon_3 &= \Prb\left( \max_{1\leq l\leq N} \left| \E\left[ G\left( y \mathbf{x}^\top \bm\beta^*(\mathbf{w}^{(l)}) \right) \ind\left( |y \mathbf{x}^\top \bm\beta^*(\mathbf{w}^{(l)})| \geq p_{\max} n^{\epsilon_0} \right) \right] \right| > \epsilon \right) \notag \\
		& \leq \Prb\left( \max_{1\leq l\leq N} \E\left[ |y\mathbf{x}^{\top}\bm\beta^*(\mathbf{w}^{(l)})|\ind\left( |y\mathbf{x}^{\top}\bm\beta^*(\mathbf{w}^{(l)})|\geq p_{\max}n^{\epsilon_0}\right)\right]>\epsilon\right) \notag \\
		& \leq \Prb\left( C_1C_2p_{\max}\ind\left(n^{\epsilon_0}\leq C_1C_2\right)>\epsilon\right) \notag \\
		& = 0 \quad \text{for all } n \text{ such that } n^{\epsilon_0}>C_1C_2 \notag \\
		& = o(1), \label{eq:upsilon3}
	\end{align}
	where the first inequality uses the triangle inequality and $|G(u)|\leq |u|$; the second inequality follows from the uniform bounds in Conditions 2 and 3. The second equality follows from $\ind(n^{\epsilon_0}\leq C_1C_2)=0$ whenever $n^{\epsilon_0}>C_1C_2$. The final equality holds because $\epsilon_0>0$.

	Together with \eqref{eq:omega2_split}, \eqref{eq:upsilon1}-\eqref{eq:upsilon3}, we obtain \(\max_{1\leq l\leq N} |\Omega_2(\mathbf{w}^{(l)})| = o_p(1)\). By \eqref{eq:omega2_sup}, we have
	\begin{equation} \label{eq:omega2_final}
		\sup_{\mathbf{w}\in \W} |\Omega_2(\mathbf{w})| = o_p(1).
	\end{equation}
    
	For \(\Omega_3(\mathbf{w})\), using the Lipschitz continuity of \(L_h\), Lemma 1, and the independence of $(y,x)$ and $(\tilde{y},\tilde{x})$, we have
	\begin{align}
		\sup_{\mathbf{w}\in \W} |\Omega_3(\mathbf{w})| &= \sup_{\mathbf{w}\in \W} \left| \E\left[ L_h\left(  y \mathbf{x}^\top \bm\beta^*(\mathbf{w}) \right) \right] - \E\left[ L_h\left(  \tilde{y} \tilde{\mathbf{x}}^\top \hat{\bm\beta}(\mathbf{w}) \right) \mid \mathcal{D}_n \right] \right| \notag \\
		&= \sup_{\mathbf{w}\in \W} \left| \E\left[ L_h\left(  \tilde{y} \tilde{\mathbf{x}}^\top \bm\beta^*(\mathbf{w}) \right) \right] - \E\left[ L_h\left(  \tilde{y} \tilde{\mathbf{x}}^\top \hat{\bm\beta}(\mathbf{w}) \right) \mid \mathcal{D}_n \right] \right| \notag \\
		&\leq \sup_{\mathbf{w}\in \W} \E \left[ \left| L_h\left(  \tilde{y} \tilde{\mathbf{x}}^\top \bm\beta^*(\mathbf{w}) \right) - L_h\left(  \tilde{y} \tilde{\mathbf{x}}^\top \hat{\bm\beta}(\mathbf{w}) \right) \right| \mid \mathcal{D}_n \right] \notag \\
		&\leq \sup_{\mathbf{w}\in \W} \E \left[ \left| \tilde{y} \tilde{\mathbf{x}}^\top \left( \hat{\bm\beta}(\mathbf{w}) - \bm\beta^*(\mathbf{w}) \right) \right| \mid \mathcal{D}_n \right] \notag \\
		&\leq \sup_{\mathbf{w}\in \W} \sum_{s=1}^{S_n} w_s \E \left[ \left| \tilde{\mathbf{x}}_{(s)}^\top \left( \hat{\bm\beta}_{(s)} - \bm\beta^*_{(s)} \right) \right| \mid \mathcal{D}_n \right] \notag \\
		&\leq \max_{1\leq s\leq S_n} \| \hat{\bm\beta}_{(s)} - \bm\beta^*_{(s)} \| \max_{1\leq s\leq S_n} \E \| \tilde{\mathbf{x}}_{(s)} \| \notag \\
		&= O_p\left( p_{\max} \sqrt{\frac{\log(p_{\max})}{n}} \right) \notag \\
		&= o_p(1), \label{eq:omega3_bound}
	\end{align}
	where the first equality holds by the identical distribution of the samples; the first inequality moves the absolute value inside the expectation; the second inequality applies the Lipschitz continuity of $L_h$; the third inequality uses the triangle inequality; the fourth inequality follows from the Cauchy-Schwarz inequality and taking the maximum; the final two equalities follow from Lemma 1, Condition 2 and Condition 5.
	
	Combining \eqref{eq:Ln_Rn_decomp}, \eqref{eq:omega1_bound}, \eqref{eq:omega2_final}, \eqref{eq:omega3_bound} and Condition 7, we complete the proof of \eqref{eq:thm1_cond2}, and hence establish Theorem 1 for the DCSVMMA method.
    
\end{proof}

\setcounter{equation}{0}
\renewcommand{\theequation}{D\arabic{equation}}
\renewcommand{\theHequation}{D.\arabic{equation}}
\setcounter{lemma}{0}
\renewcommand{\thelemma}{D.\arabic{lemma}}

\renewcommand{\theHlemma}{D.\arabic{lemma}}

\subsection{Proof of Theorem 2}
\label{sec:A.4}

\begin{proof}[Proof of Theorem 2]
	We first establish a uniform relationship between the cross-validation criterion and the population risk $R_n^*(\mathbf{w})$ in \eqref{eq:quasi_true_risk}. Define the empirical loss evaluated at the quasi-true parameter by
	\[
	L_n^*(\mathbf{w})
	=
	\frac{1}{n}\sum_{i=1}^{n}
	L_h\left(y_i\mathbf{x}_i^{\top}\boldsymbol{\beta}^*(\mathbf{w})\right).
	\]
	By the triangle inequality,
	\begin{align*}
		&\sup_{\mathbf{w}\in\mathcal{W}}
		\left|
		\mathrm{CV}_n(\mathbf{w})-R_n^*(\mathbf{w})
		\right|\\
		&\quad\leq
		\sup_{\mathbf{w}\in\mathcal{W}}
		\left|
		\mathrm{CV}_n(\mathbf{w})-L_n(\mathbf{w})
		\right|
		+
		\sup_{\mathbf{w}\in\mathcal{W}}
		\left|
		L_n(\mathbf{w})-L_n^*(\mathbf{w})
		\right|\\
		&\qquad+
		\sup_{\mathbf{w}\in\mathcal{W}}
		\left|
		L_n^*(\mathbf{w})-R_n^*(\mathbf{w})
		\right|,
	\end{align*}
	where the first term on the right-hand side is $o_p(1)$ by \eqref{eq:cv_Ln_bound}. The second term is $o_p(1)$ by \eqref{eq:omega1_bound}, because it is exactly the discrepancy caused by replacing $\widehat{\boldsymbol{\beta}}(\mathbf{w})$ with $\boldsymbol{\beta}^*(\mathbf{w})$ in the empirical loss. The third term is $o_p(1)$ by \eqref{eq:omega2_final}, which gives the uniform difference between the empirical and population losses evaluated at $\boldsymbol{\beta}^*(\mathbf{w})$. Thus, all three terms are $o_p(1)$ uniformly over $\mathcal{W}$, and hence
	\begin{equation}
		\sup_{\mathbf{w}\in\mathcal{W}}
		\left|
		\mathrm{CV}_n(\mathbf{w})-R_n^*(\mathbf{w})
		\right|
		\leq o_p(1).
		\label{eq:cv_quasi_true_uniform}
	\end{equation}

	For notational convenience, let
	\begin{equation}
		\label{eq:eta_n_definition}
		\eta_n
		=
		\sup_{\mathbf{w}\in\mathcal{W}}
		\left|
		\mathrm{CV}_n(\mathbf{w})-R_n^*(\mathbf{w})
		\right|.
	\end{equation}
	It follows from \eqref{eq:cv_quasi_true_uniform} that $\eta_n=o_p(1)$.

	Since $\mathcal{D}$ is nonempty, take any $\widetilde{\mathbf{w}}\in\mathcal{W}_{\mathcal{D}}$. By the first part of Condition 8,
	\begin{equation}
		\label{eq:correct_weight_risk}
		R_n^*(\widetilde{\mathbf{w}})=R_{0n}^*.
	\end{equation}
	Moreover, because $\widehat{\mathbf{w}}$ minimizes $\mathrm{CV}_n(\mathbf{w})$ over $\mathcal{W}$ as defined in \eqref{eq:cv_weight}, we have
	\begin{equation}
		\label{eq:cv_minimization_comparison}
		\mathrm{CV}_n(\widehat{\mathbf{w}})
		\leq
		\mathrm{CV}_n(\widetilde{\mathbf{w}}).
	\end{equation}
	Combining \eqref{eq:eta_n_definition}--\eqref{eq:cv_minimization_comparison}, we obtain
	\begin{align}
		R_n^*(\widehat{\mathbf{w}})
		&\leq \mathrm{CV}_n(\widehat{\mathbf{w}})+\eta_n \notag\\
		&\leq \mathrm{CV}_n(\widetilde{\mathbf{w}})+\eta_n \notag\\
		&\leq R_n^*(\widetilde{\mathbf{w}})+2\eta_n \notag\\
		&=R_{0n}^*+2\eta_n,
		\label{eq:quasi_true_risk_upper}
	\end{align}
	where the first inequality follows from $R_n^*(\widehat{\mathbf{w}})-\mathrm{CV}_n(\widehat{\mathbf{w}})\leq\eta_n$, which is implied by the absolute-value bound in \eqref{eq:eta_n_definition}. The second inequality follows from the minimizing property in \eqref{eq:cv_minimization_comparison}. The third inequality follows from $\mathrm{CV}_n(\widetilde{\mathbf{w}})-R_n^*(\widetilde{\mathbf{w}})\leq\eta_n$, again by \eqref{eq:eta_n_definition}. The final equality follows from \eqref{eq:correct_weight_risk}. On the other hand, the definition $R_{0n}^*=\inf_{\mathbf{w}\in\mathcal{W}}R_n^*(\mathbf{w})$ in \eqref{eq:correct_weight_notation} implies
	\begin{equation}
		\label{eq:quasi_true_risk_lower}
		R_n^*(\widehat{\mathbf{w}})\geq R_{0n}^*.
	\end{equation}
	Indeed, the value of a function at any particular $\mathbf{w}\in\mathcal{W}$ cannot be smaller than its infimum over $\mathcal{W}$. Therefore, \eqref{eq:quasi_true_risk_upper} and \eqref{eq:quasi_true_risk_lower} yield
	\begin{equation}
		\label{eq:quasi_true_risk_closeness}
		0
		\leq
		R_n^*(\widehat{\mathbf{w}})-R_{0n}^*
		\leq
		2\eta_n
		=
		o_p(1),
	\end{equation}
	and it remains to show that the sum of the weight estimators assigned to misspecified models converges to zero in probability. Recall from \eqref{eq:weight_consistency} that  $\widehat{\rho}=\sum_{s\in\mathcal{D}}\widehat{w}_s$. For any fixed $\epsilon\in(0,1)$, the event $\{\widehat{\rho}\leq1-\epsilon\}$ implies that $\widehat{\mathbf{w}}$ belongs to the set over which the infimum defining $\Delta_n(\epsilon)$ in Condition 8 is taken. Hence, on this event,
	\begin{equation}
		\label{eq:risk_separation_event}
		R_n^*(\widehat{\mathbf{w}})-R_{0n}^*
		\geq
		\Delta_n(\epsilon).
	\end{equation}
	This inequality follows directly from the definition of an infimum: every element in the restricted set has a risk difference no smaller than the infimum of the risk differences over that set. By Condition 8, $\liminf_{n\to\infty}\Delta_n(\epsilon)\geq c_{\epsilon}>0$. Consequently, for all sufficiently large $n$, $\Delta_n(\epsilon)\geq c_{\epsilon}/2$. Using \eqref{eq:quasi_true_risk_closeness} and \eqref{eq:risk_separation_event}, we have
	\begin{align}
		\Prb\left(\widehat{\rho}\leq1-\epsilon\right)
		&\leq
		\Prb\left(
		R_n^*(\widehat{\mathbf{w}})-R_{0n}^*
		\geq \frac{c_{\epsilon}}{2}
		\right) \notag\\
		&\leq
		\Prb\left(
		2\eta_n\geq\frac{c_{\epsilon}}{2}
		\right) \notag\\
		&=
		\Prb\left(
		\eta_n\geq\frac{c_{\epsilon}}{4}
		\right)
		\to0.
		\label{eq:weight_consistency_probability}
	\end{align}
	The first inequality in \eqref{eq:weight_consistency_probability} follows from the inclusion of the event
	\[
	\left\{\widehat{\rho}\leq1-\epsilon\right\}
	\subseteq
	\left\{
	R_n^*(\widehat{\mathbf{w}})-R_{0n}^*
	\geq\frac{c_{\epsilon}}{2}
	\right\},
	\]
	which is implied by \eqref{eq:risk_separation_event} and $\Delta_n(\epsilon)\geq c_{\epsilon}/2$. The second inequality follows from the inclusion of the event
	\[
	\left\{
	R_n^*(\widehat{\mathbf{w}})-R_{0n}^*
	\geq\frac{c_{\epsilon}}{2}
	\right\}
	\subseteq
	\left\{
	2\eta_n\geq\frac{c_{\epsilon}}{2}
	\right\},
	\]
	which is implied by the upper bound in \eqref{eq:quasi_true_risk_closeness}. Finally, the convergence to zero holds because $\eta_n=o_p(1)$ and $c_{\epsilon}/4$ is a fixed positive constant. Since \eqref{eq:weight_consistency_probability} holds for every fixed $\epsilon\in(0,1)$, we obtain
	\[
	1-\widehat{\rho}=o_p(1),
	\]
	or equivalently, $\widehat{\rho}\to1$ in probability. If $\mathcal{D}=\{s_0\}$ contains only one correctly specified model, then $\widehat{\rho}=\widehat{w}_{s_0}$, and hence $\widehat{w}_{s_0}\to1$ in probability. This completes the proof of Theorem 2.
	
\end{proof}


\setcounter{figure}{0}
\renewcommand{\thefigure}{E\arabic{figure}}
\renewcommand{\theHfigure}{E.\arabic{figure}}

\setcounter{table}{0}
\renewcommand{\thetable}{E\arabic{table}}
\renewcommand{\theHtable}{E.\arabic{table}}

\subsection{Additional Simulation Results under Different Kernel and Bandwidth Settings}
\label{subsec:appendix_predictive_simulations}

The main text reports the candidate-model selection and performance of DCSVMMA using the Epanechnikov kernel with $C=1$. This appendix presents the remaining combinations of kernel and bandwidth settings, where $h=C\,n_{\mathrm{train}}^{-1/5}$ with $C\in\{0.2,0.5,1\}$. Each figure for the selection of the number of candidate models is followed by the corresponding performance comparisons. Across all settings, DCSVMMA and SVCMA both use 25 candidate models for DGP 1 and 10 for DGP 2 under both correctly specified and misspecified settings.

\begin{figure}[p]
    \centering

    \subfloat[DGP 1, Correctly specified\label{fig:appendix_sn_ep_c02_dgp1_correct}]{%
        \includegraphics[width=0.48\textwidth]{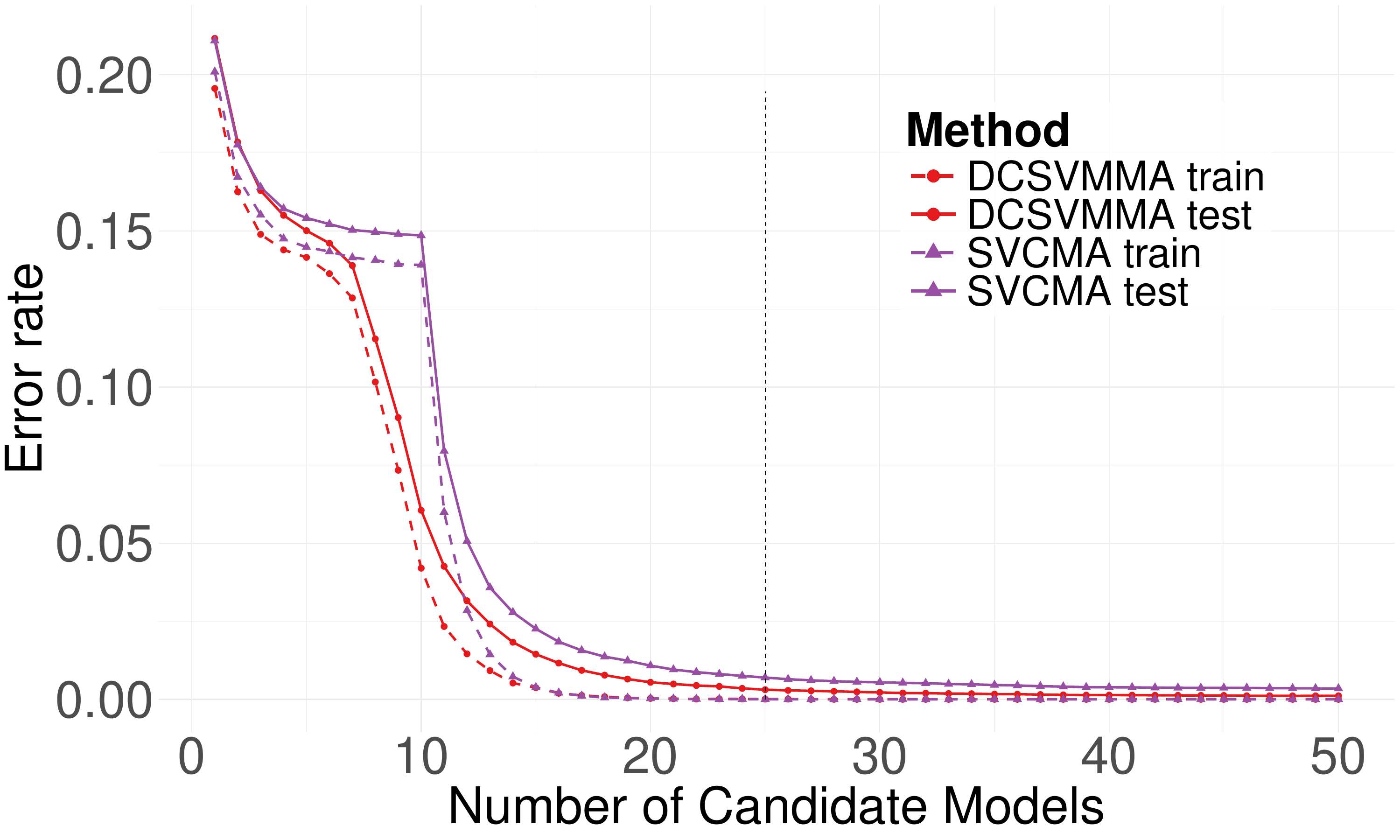}%
    }%
    \hfill
    \subfloat[DGP 1, Misspecified\label{fig:appendix_sn_ep_c02_dgp1_misspec}]{%
        \includegraphics[width=0.48\textwidth]{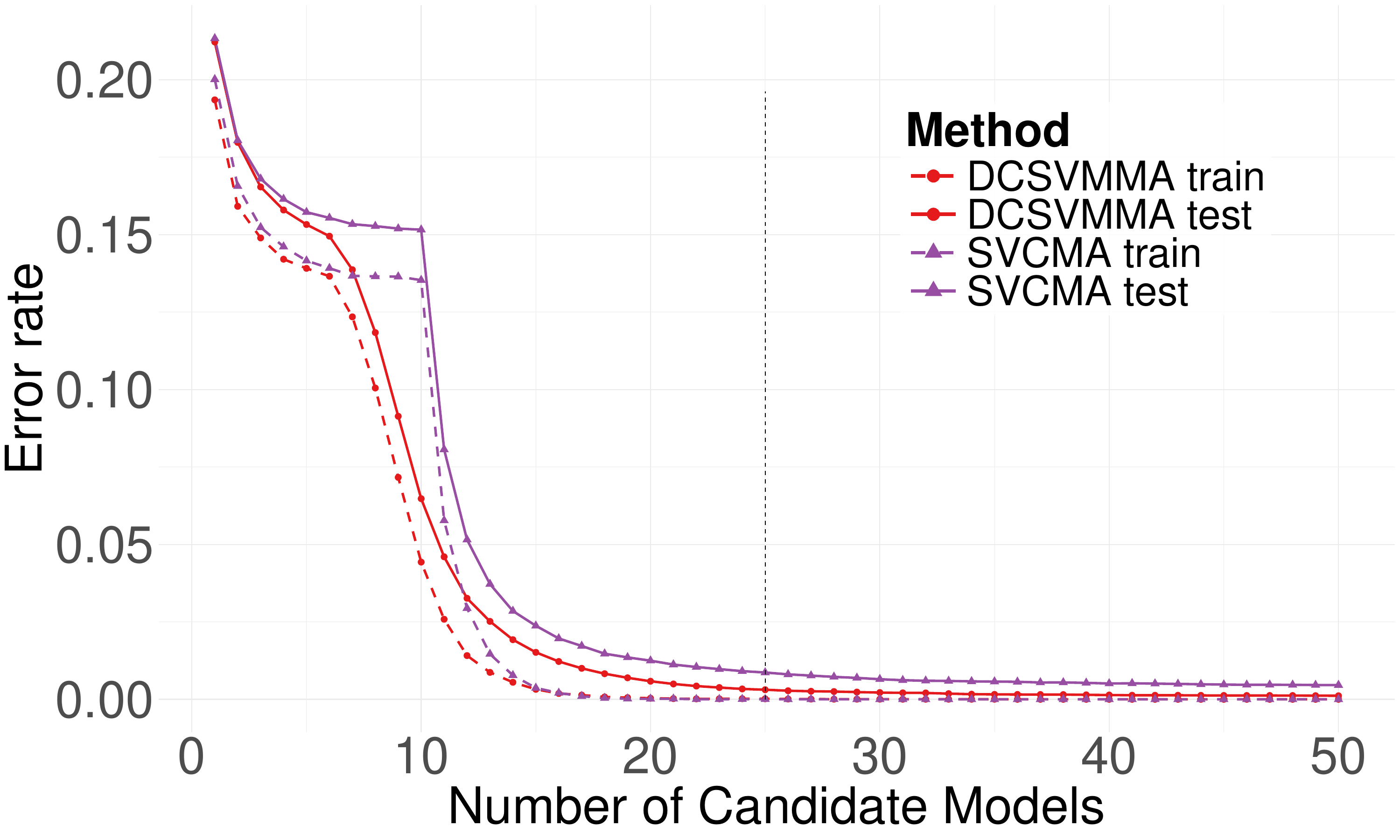}%
    }%

    \par\medskip

    \subfloat[DGP 2, Correctly specified\label{fig:appendix_sn_ep_c02_dgp2_correct}]{%
        \includegraphics[width=0.48\textwidth]{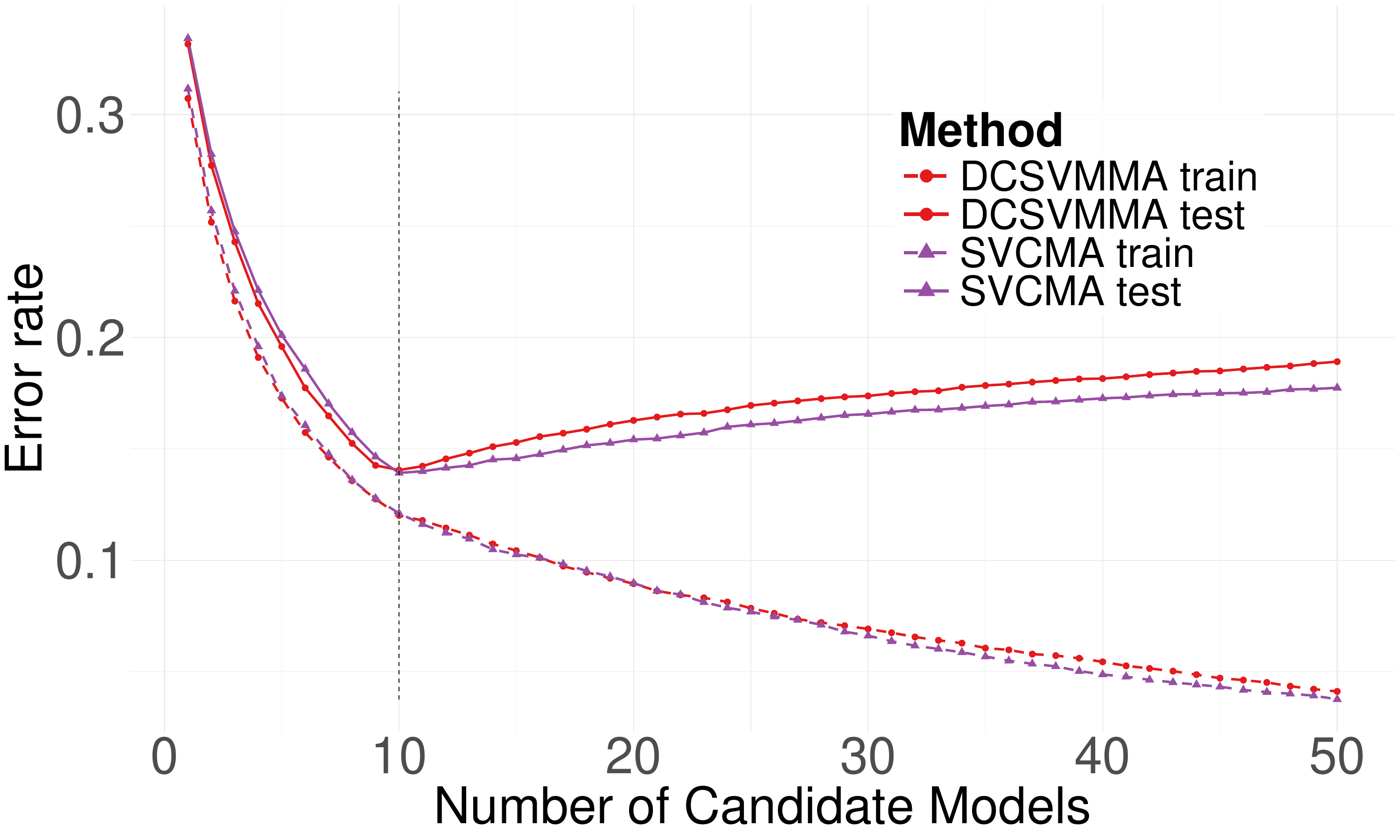}%
    }%
    \hfill
    \subfloat[DGP 2, Misspecified\label{fig:appendix_sn_ep_c02_dgp2_misspec}]{%
        \includegraphics[width=0.48\textwidth]{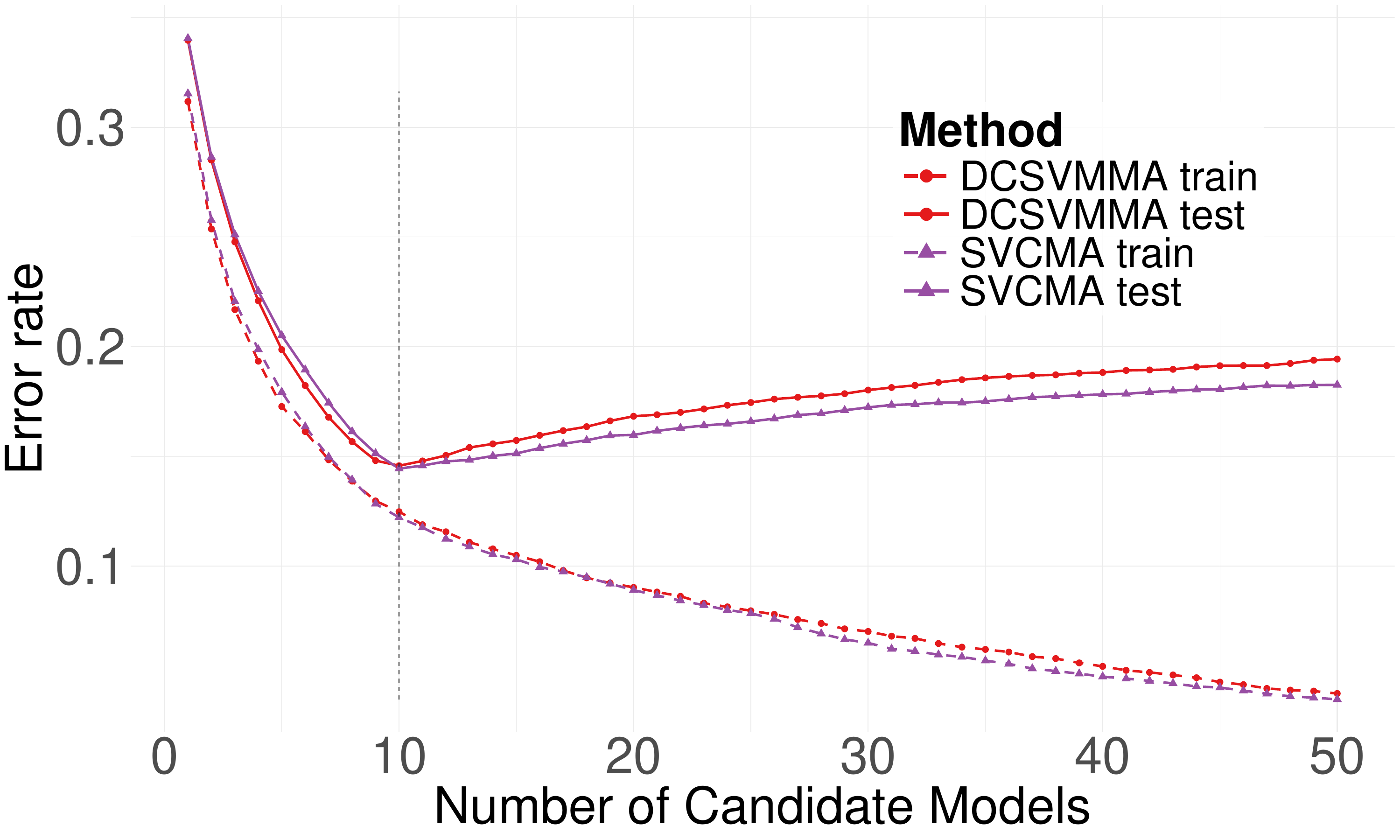}%
    }%

    \caption{%
        Mean training and test classification error rates versus $S_n$ for the four simulation
        scenarios with training sample size $n_{\mathrm{train}}=400$. The Epanechnikov kernel with
        \(C=0.2\) is used for DCSVMMA. The vertical line denotes the selected number of candidate
        models \(S_n\).
    }
    \label{fig:appendix_sn_ep_c02}
\end{figure}

\begin{figure}[p]
    \centering

    \subfloat[DGP 1, Correctly specified: NSHL]{%
        \includegraphics[width=0.48\textwidth,height=0.18\textheight,keepaspectratio]{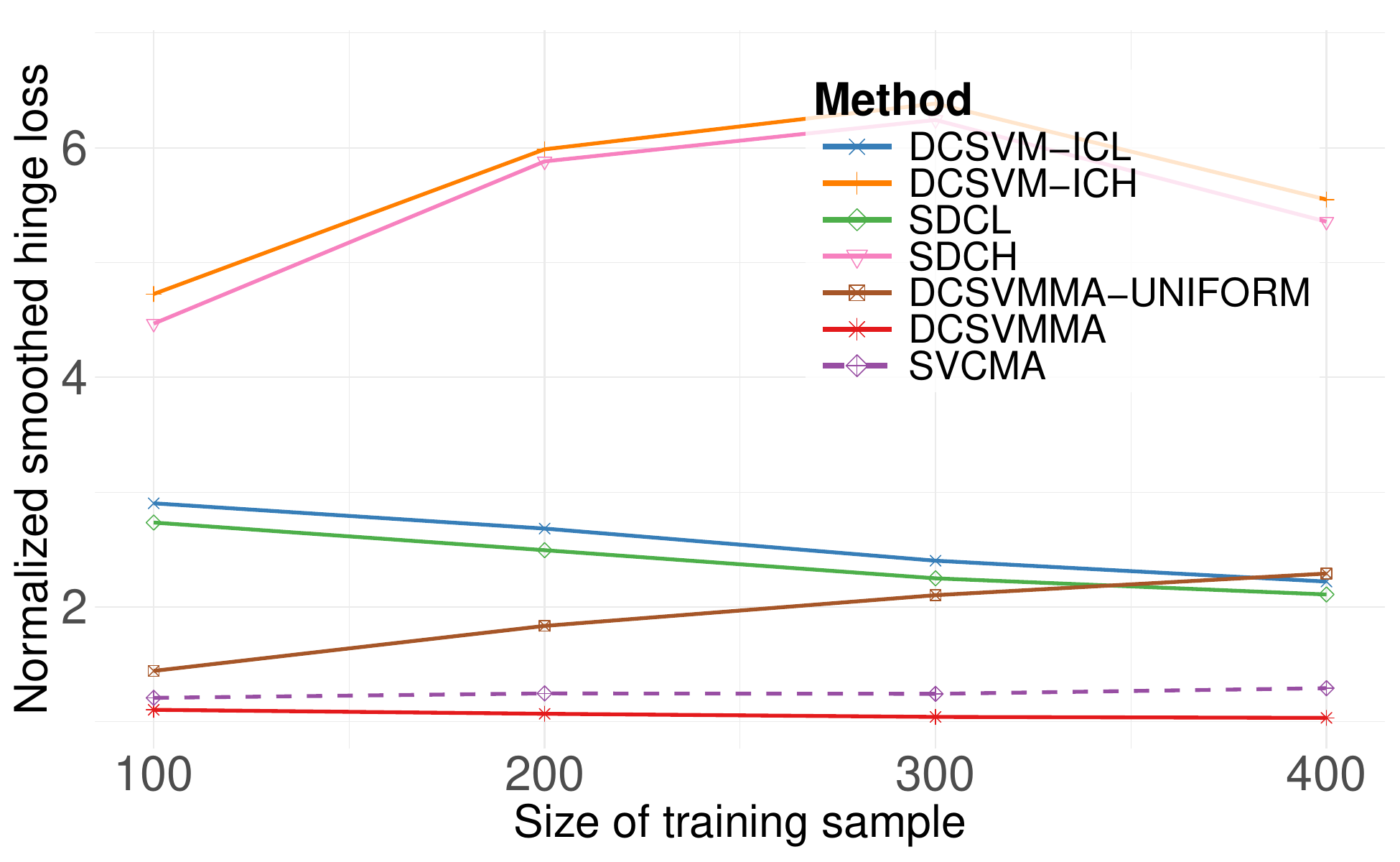}%
    }%
    \hspace{0.02\textwidth}%
    \subfloat[DGP 1, Correctly specified: ER]{%
        \includegraphics[width=0.48\textwidth,height=0.18\textheight,keepaspectratio]{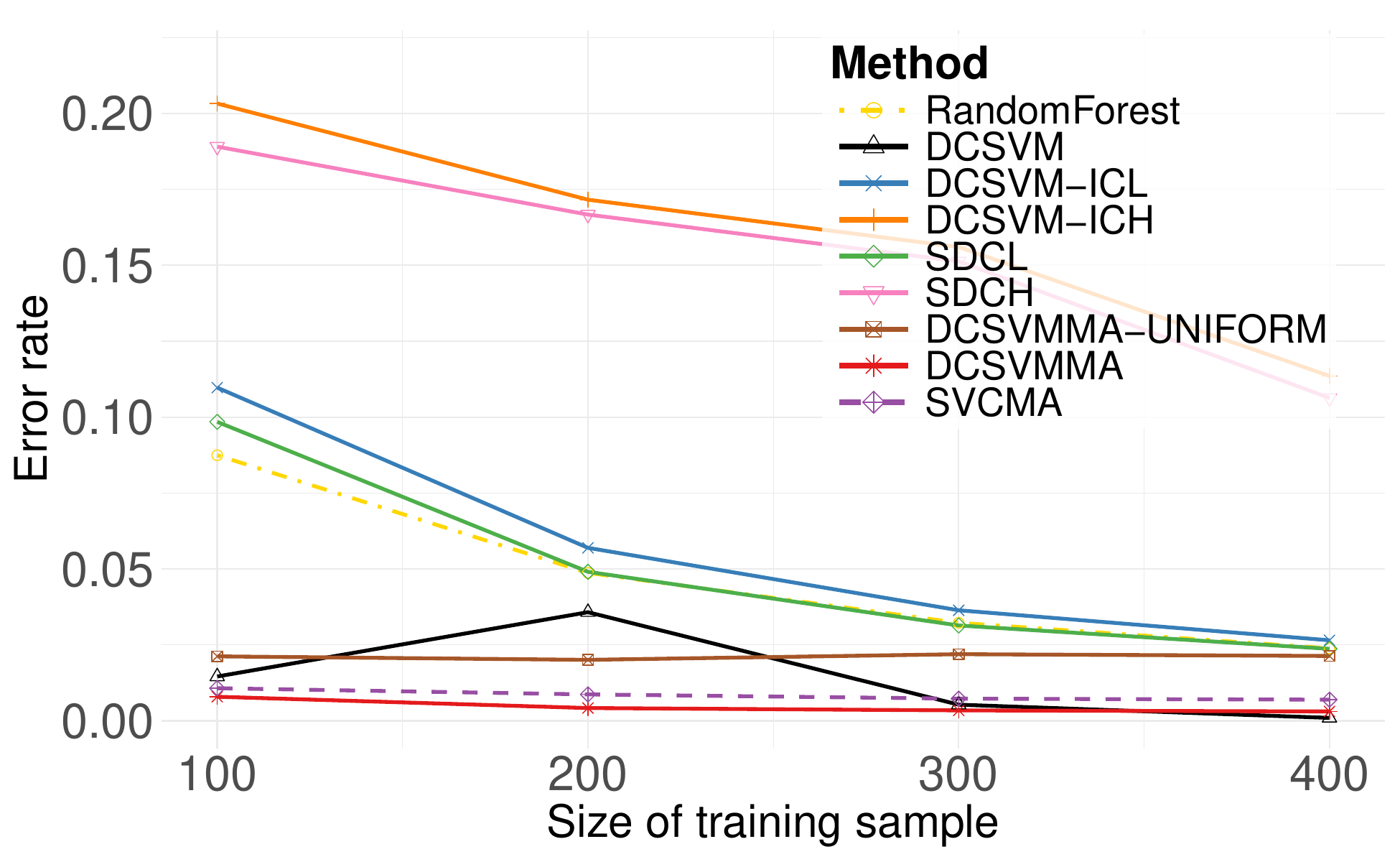}%
    }%

    \par\medskip

    \subfloat[DGP 1, Misspecified: NSHL]{%
        \includegraphics[width=0.48\textwidth,height=0.18\textheight,keepaspectratio]{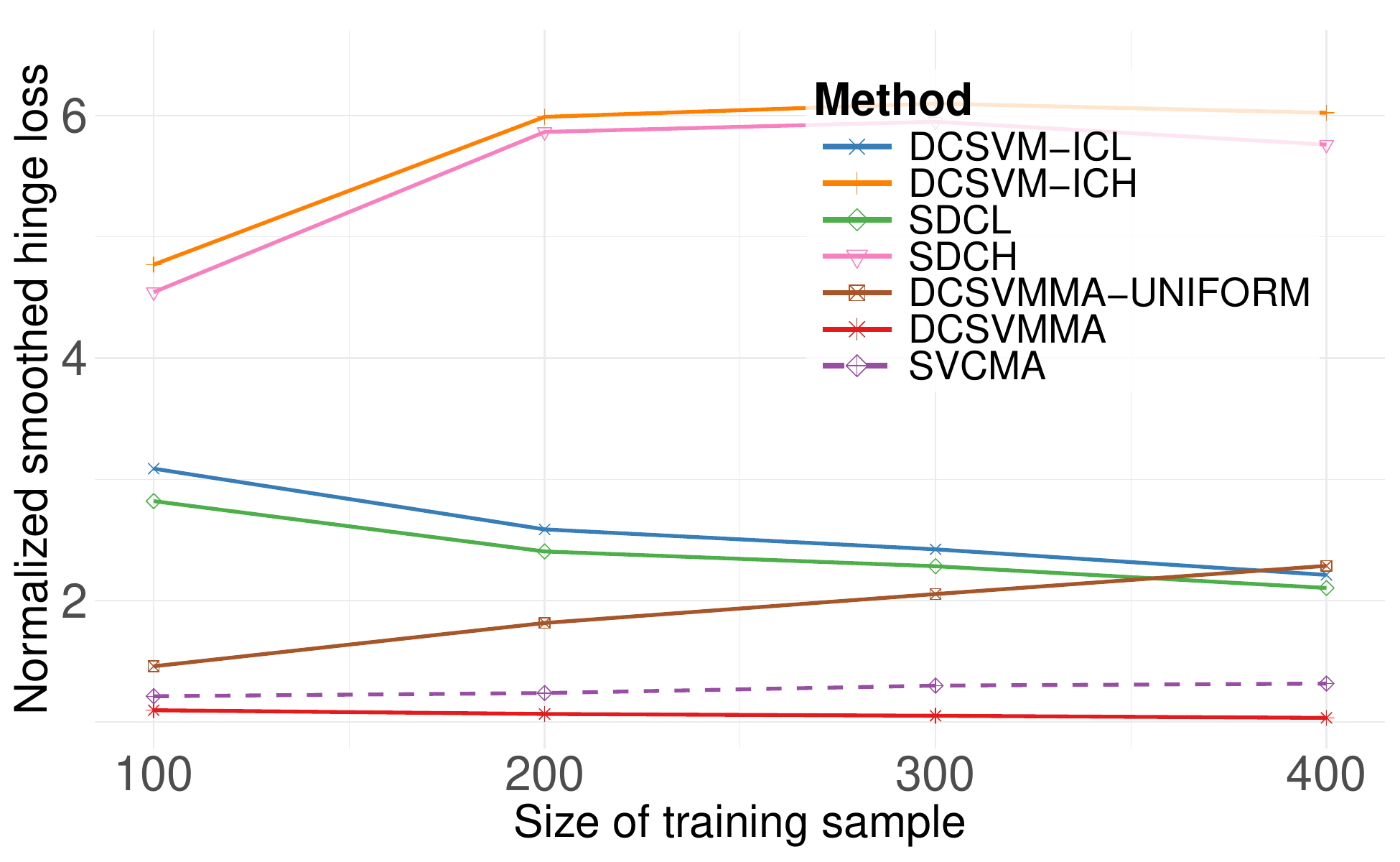}%
    }%
    \hspace{0.02\textwidth}%
    \subfloat[DGP 1, Misspecified: ER]{%
        \includegraphics[width=0.48\textwidth,height=0.18\textheight,keepaspectratio]{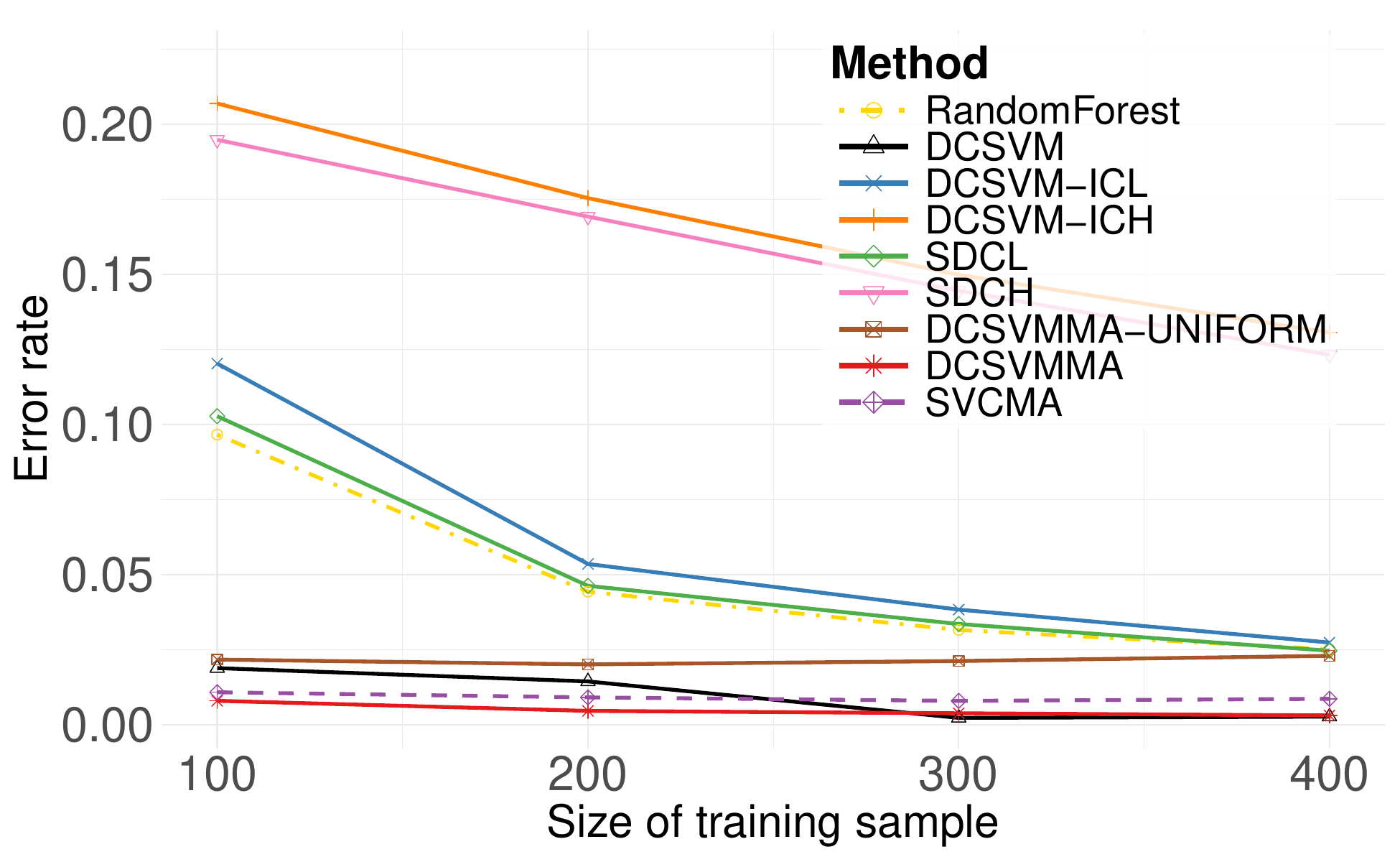}%
    }%

    \par\medskip

    \subfloat[DGP 2, Correctly specified: NSHL]{%
        \includegraphics[width=0.48\textwidth,height=0.18\textheight,keepaspectratio]{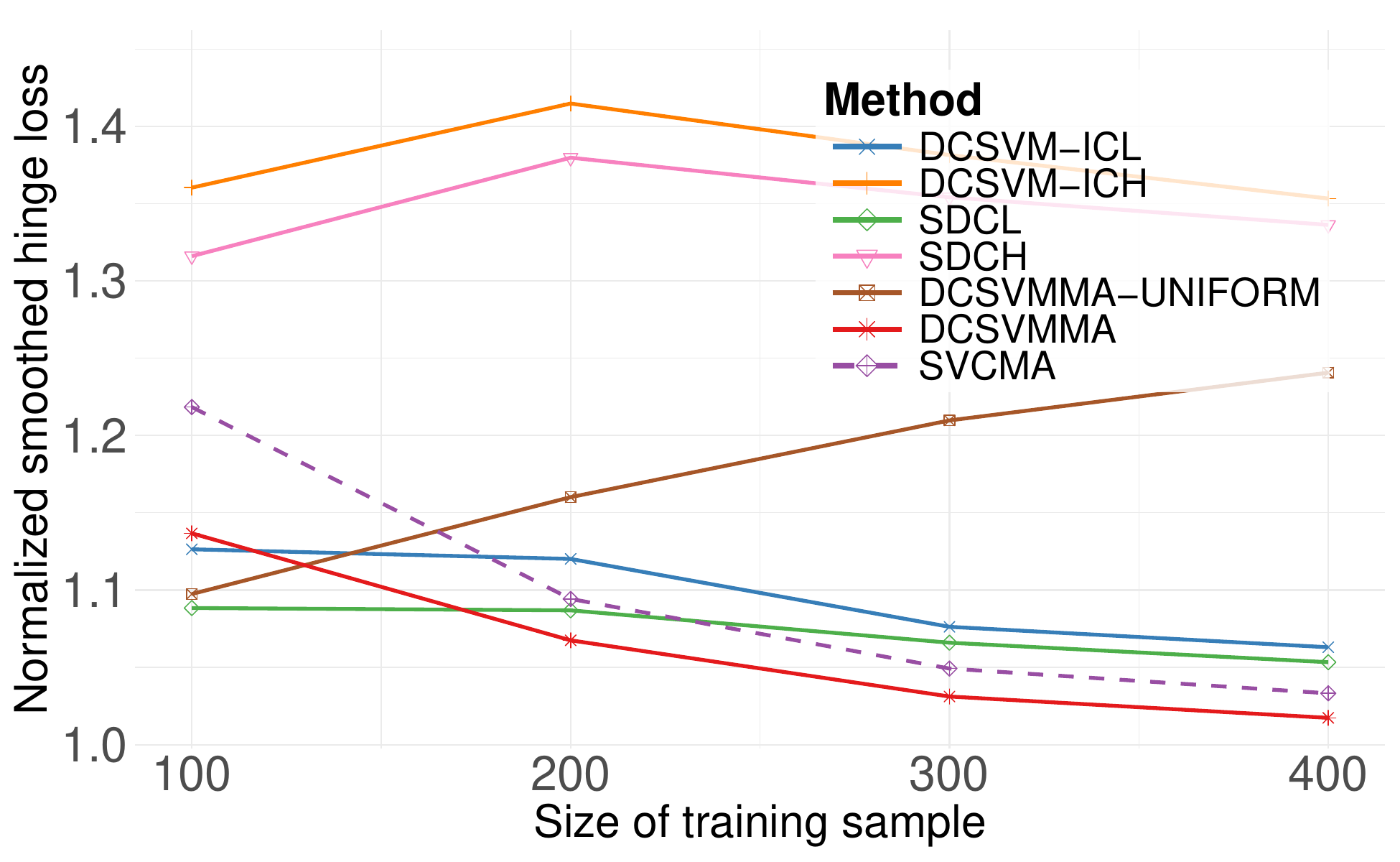}%
    }%
    \hspace{0.02\textwidth}%
    \subfloat[DGP 2, Correctly specified: ER]{%
        \includegraphics[width=0.48\textwidth,height=0.18\textheight,keepaspectratio]{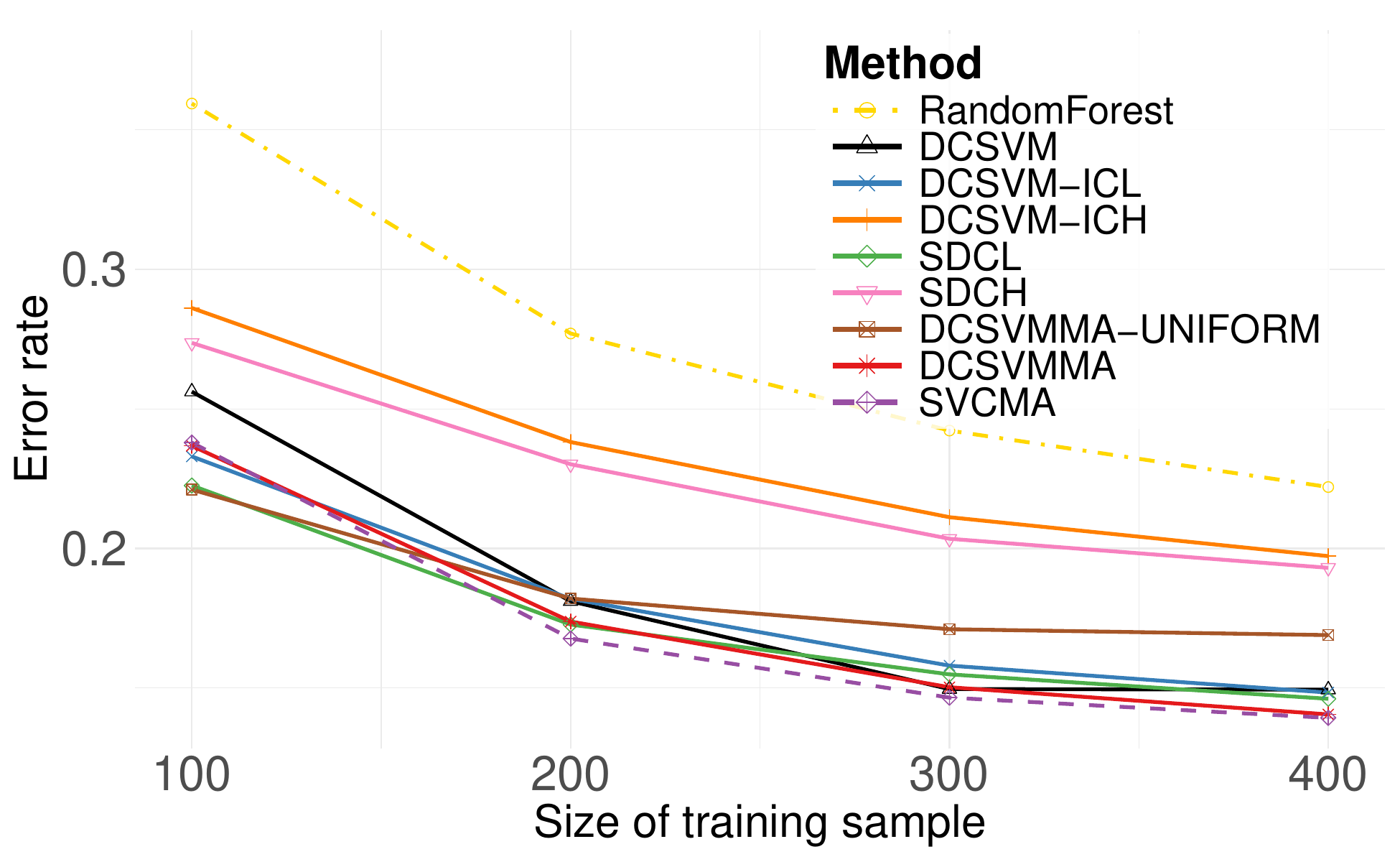}%
    }%

    \par\medskip

    \subfloat[DGP 2, Misspecified: NSHL]{%
        \includegraphics[width=0.48\textwidth,height=0.18\textheight,keepaspectratio]{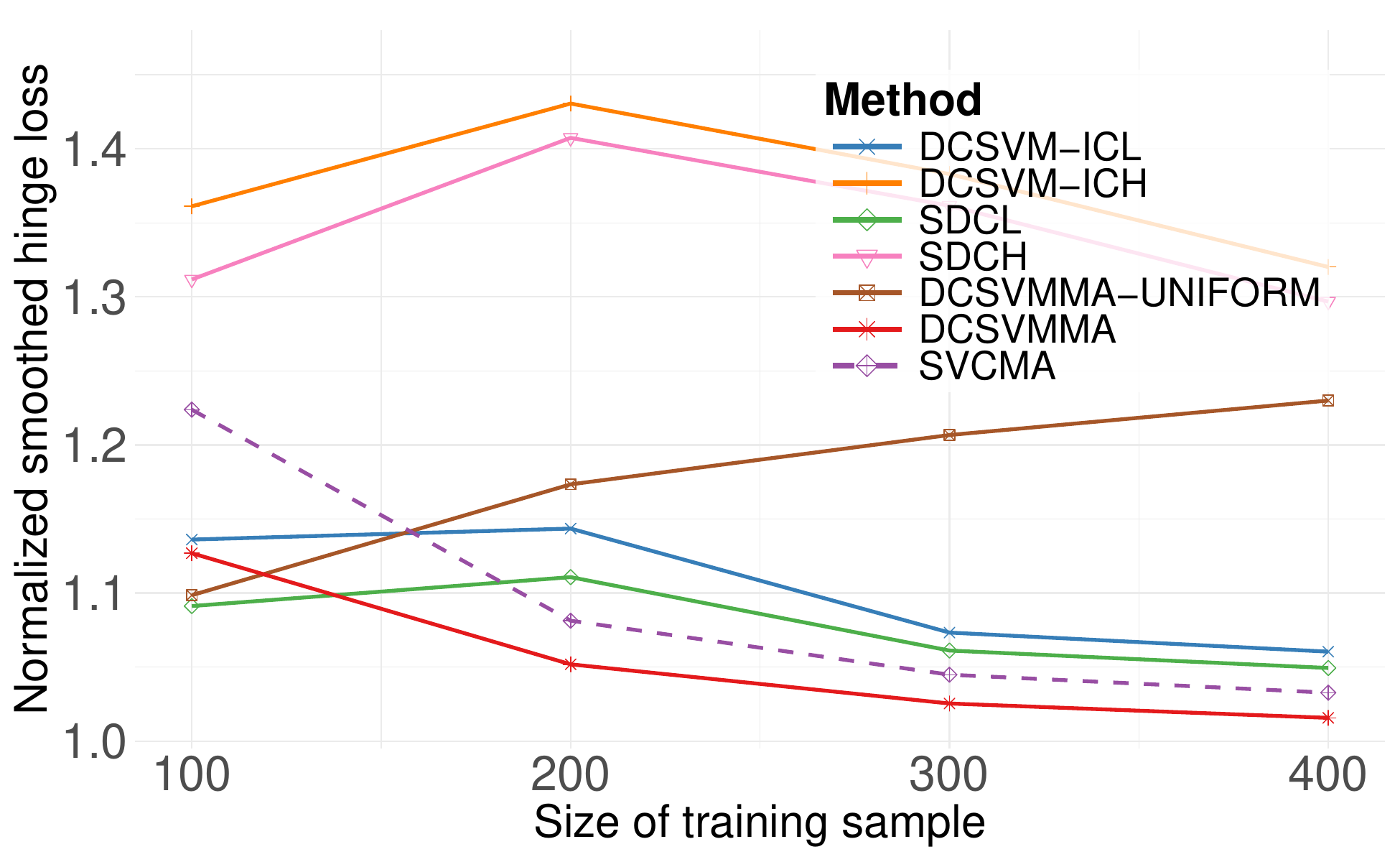}%
    }%
    \hspace{0.02\textwidth}%
    \subfloat[DGP 2, Misspecified: ER]{%
        \includegraphics[width=0.48\textwidth,height=0.18\textheight,keepaspectratio]{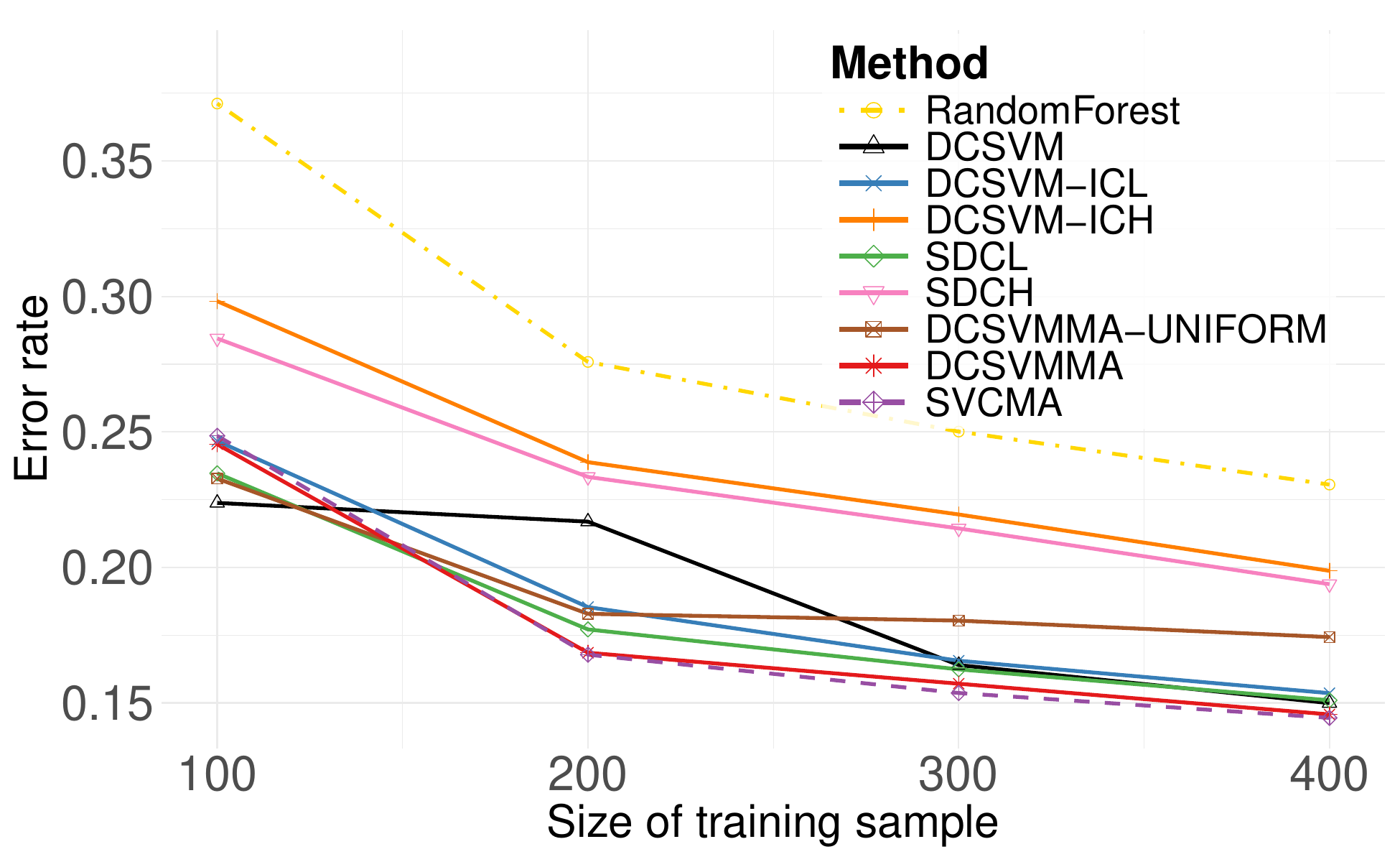}%
    }%

    \caption{%
        Performance using the Epanechnikov kernel with $C=0.2$ for DCSVMMA. The panels present NSHL and ER for
        DGP 1 and DGP 2 under both correctly specified and misspecified settings.
    }
    \label{fig:appendix_ep_c02}
\end{figure}

\begin{figure}[p]
    \centering

    \subfloat[DGP 1, Correctly specified\label{fig:appendix_sn_ep_c05_dgp1_correct}]{%
        \includegraphics[width=0.48\textwidth]{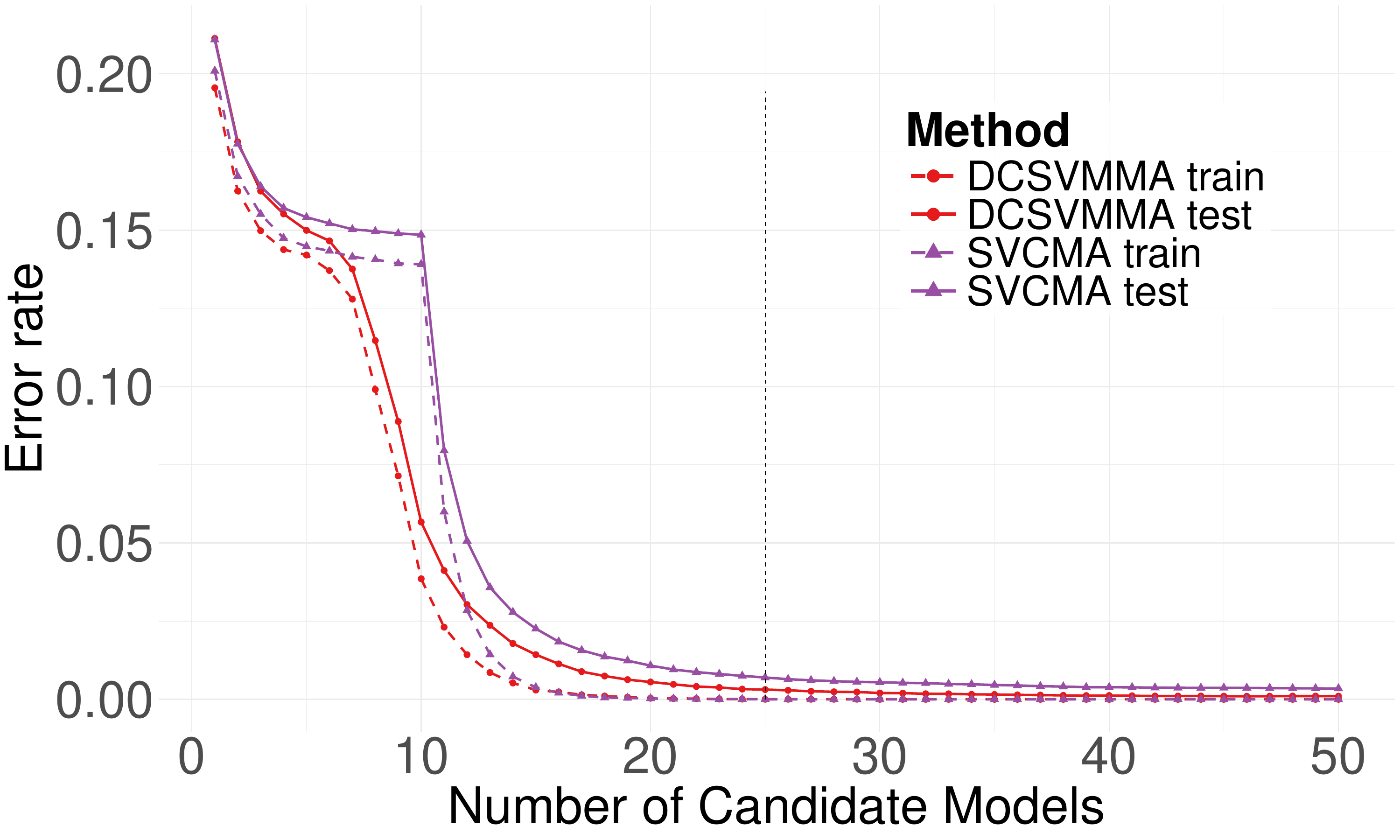}%
    }%
    \hfill
    \subfloat[DGP 1, Misspecified\label{fig:appendix_sn_ep_c05_dgp1_misspec}]{%
        \includegraphics[width=0.48\textwidth]{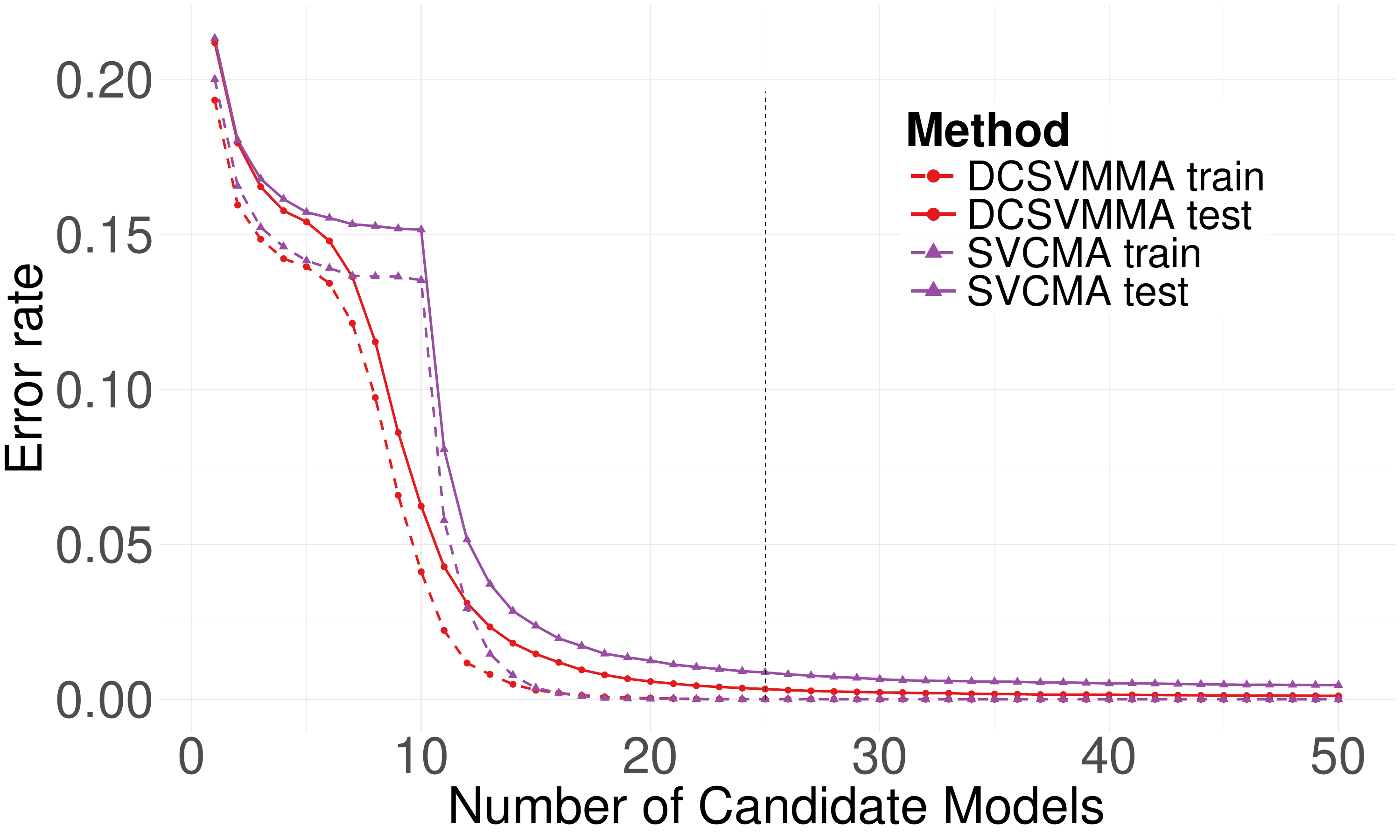}%
    }%

    \par\medskip

    \subfloat[DGP 2, Correctly specified\label{fig:appendix_sn_ep_c05_dgp2_correct}]{%
        \includegraphics[width=0.48\textwidth]{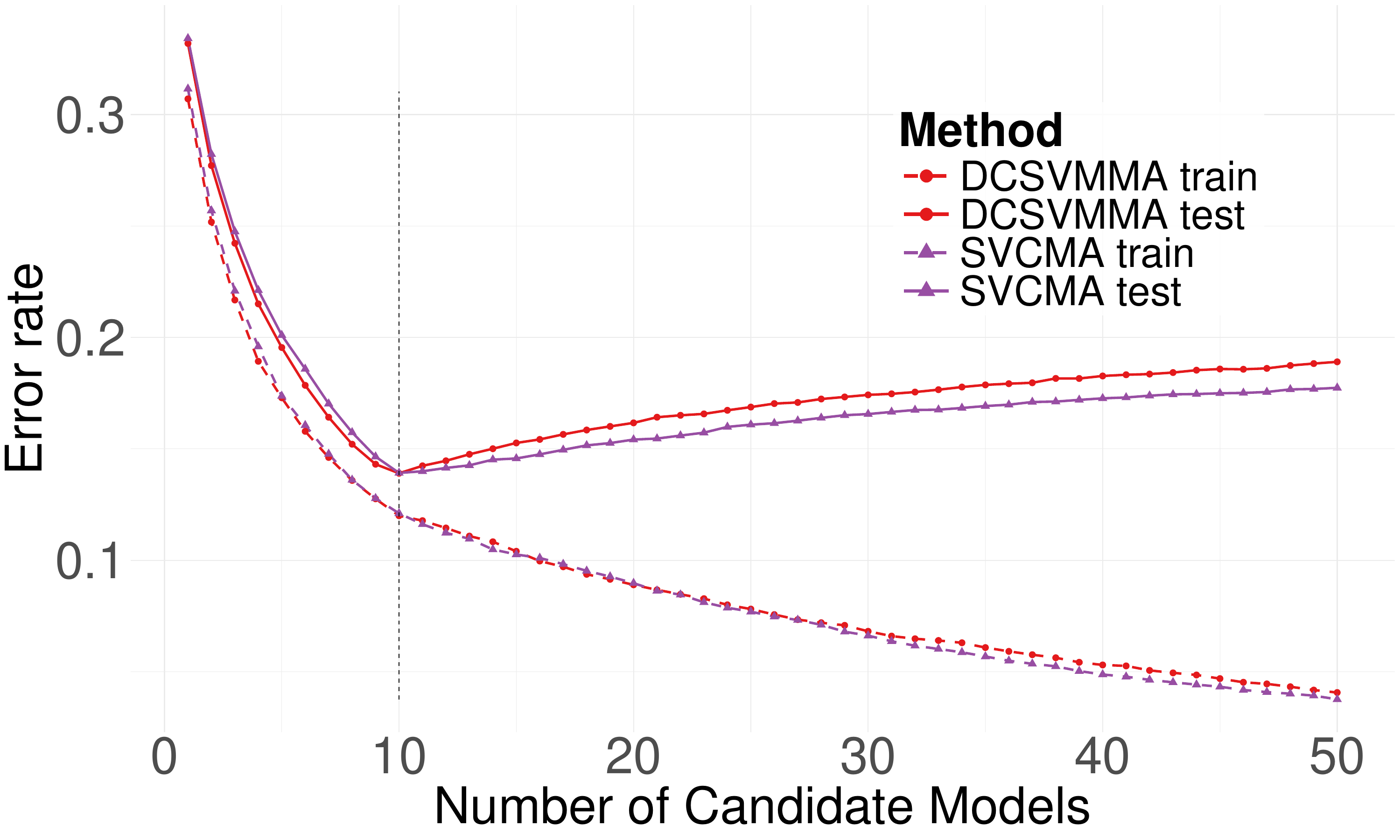}%
    }%
    \hfill
    \subfloat[DGP 2, Misspecified\label{fig:appendix_sn_ep_c05_dgp2_misspec}]{%
        \includegraphics[width=0.48\textwidth]{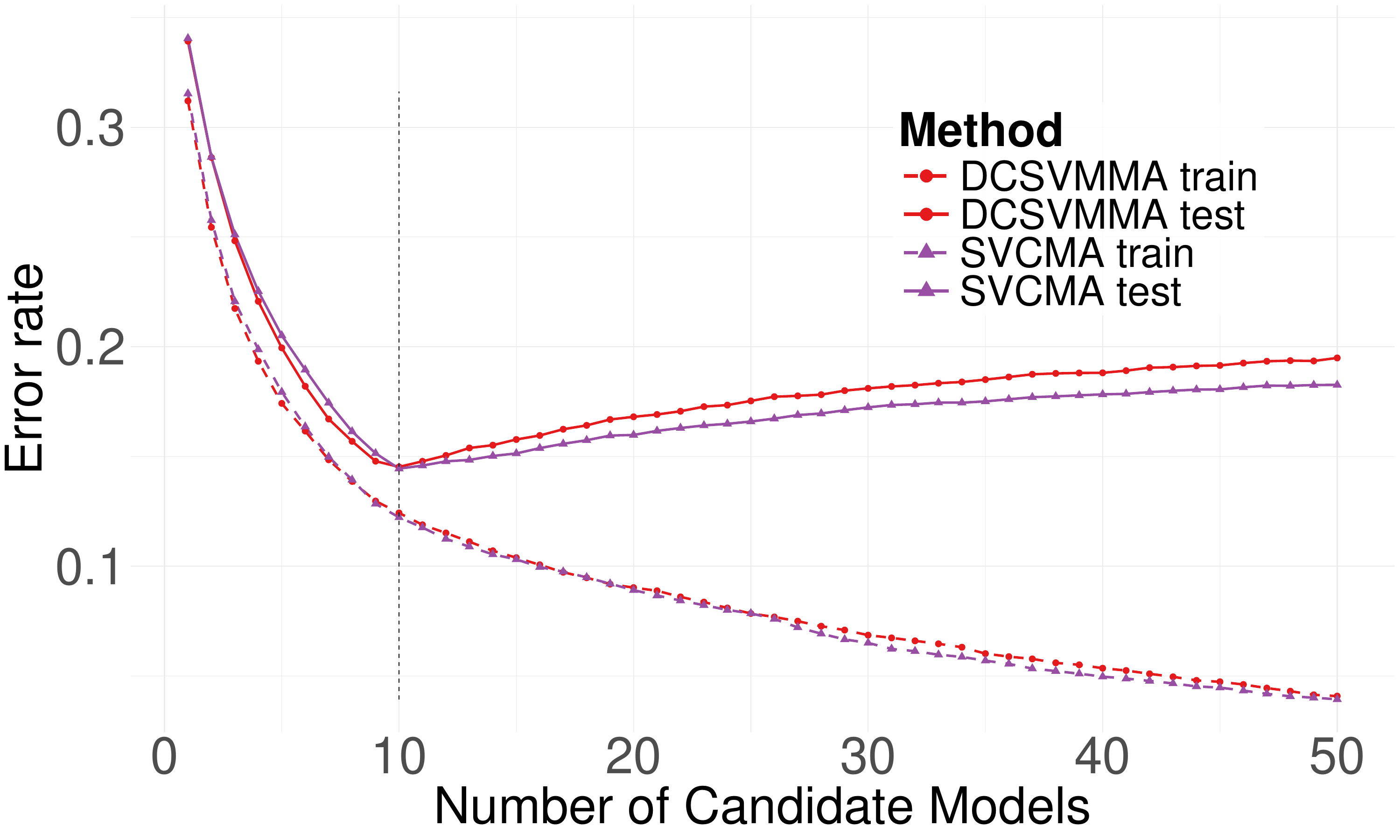}%
    }%

    \caption{%
        Mean training and test classification error rates versus $S_n$ for the four simulation
        scenarios with training sample size $n_{\mathrm{train}}=400$. The Epanechnikov kernel with
        \(C=0.5\) is used for DCSVMMA. The vertical line denotes the selected number of candidate
        models \(S_n\).
    }
    \label{fig:appendix_sn_ep_c05}
\end{figure}

\begin{figure}[p]
    \centering

    \subfloat[DGP 1, Correctly specified: NSHL]{%
        \includegraphics[width=0.48\textwidth,height=0.18\textheight,keepaspectratio]{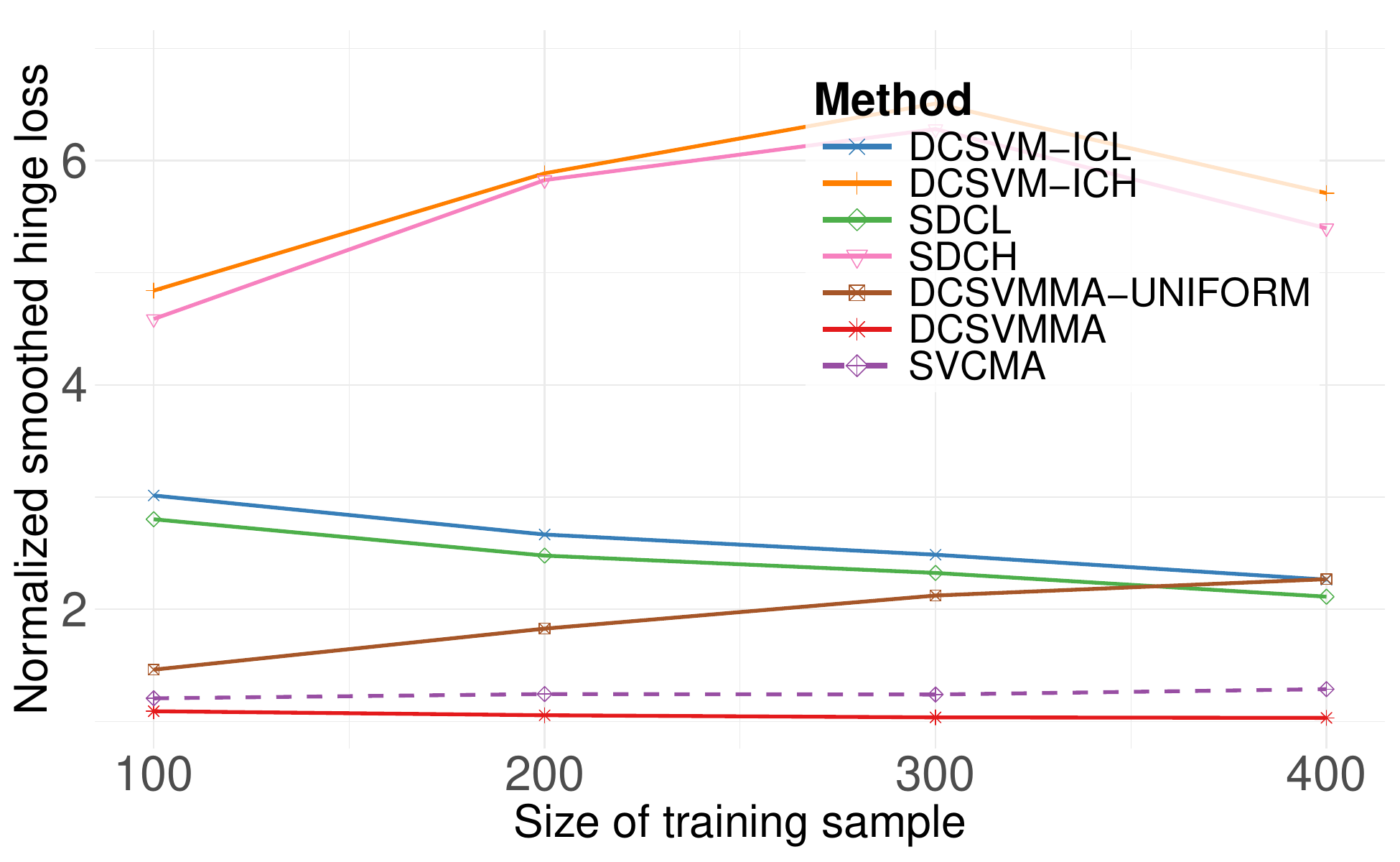}%
    }%
    \hspace{0.02\textwidth}%
    \subfloat[DGP 1, Correctly specified: ER]{%
        \includegraphics[width=0.48\textwidth,height=0.18\textheight,keepaspectratio]{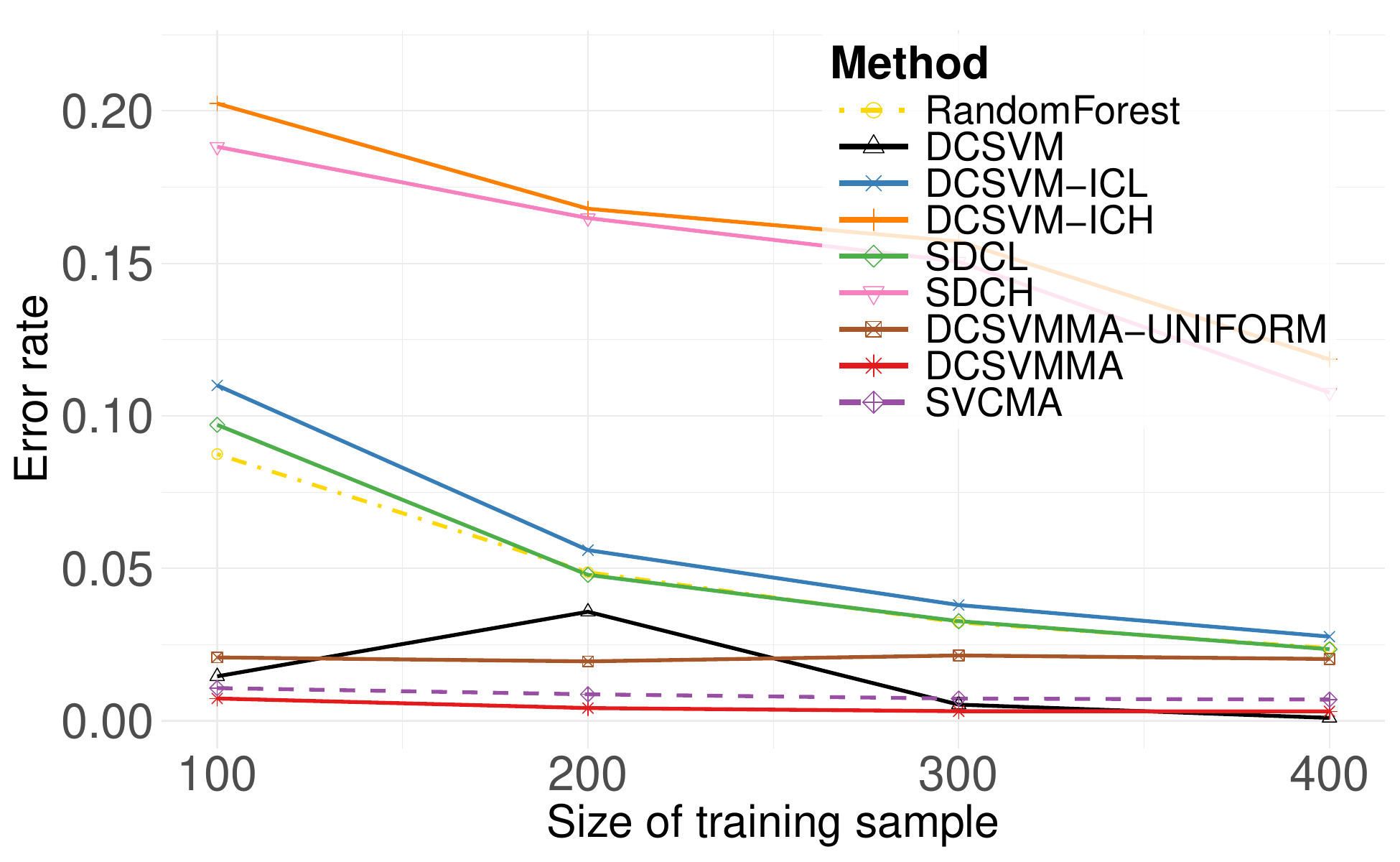}%
    }%

    \par\medskip

    \subfloat[DGP 1, Misspecified: NSHL]{%
        \includegraphics[width=0.48\textwidth,height=0.18\textheight,keepaspectratio]{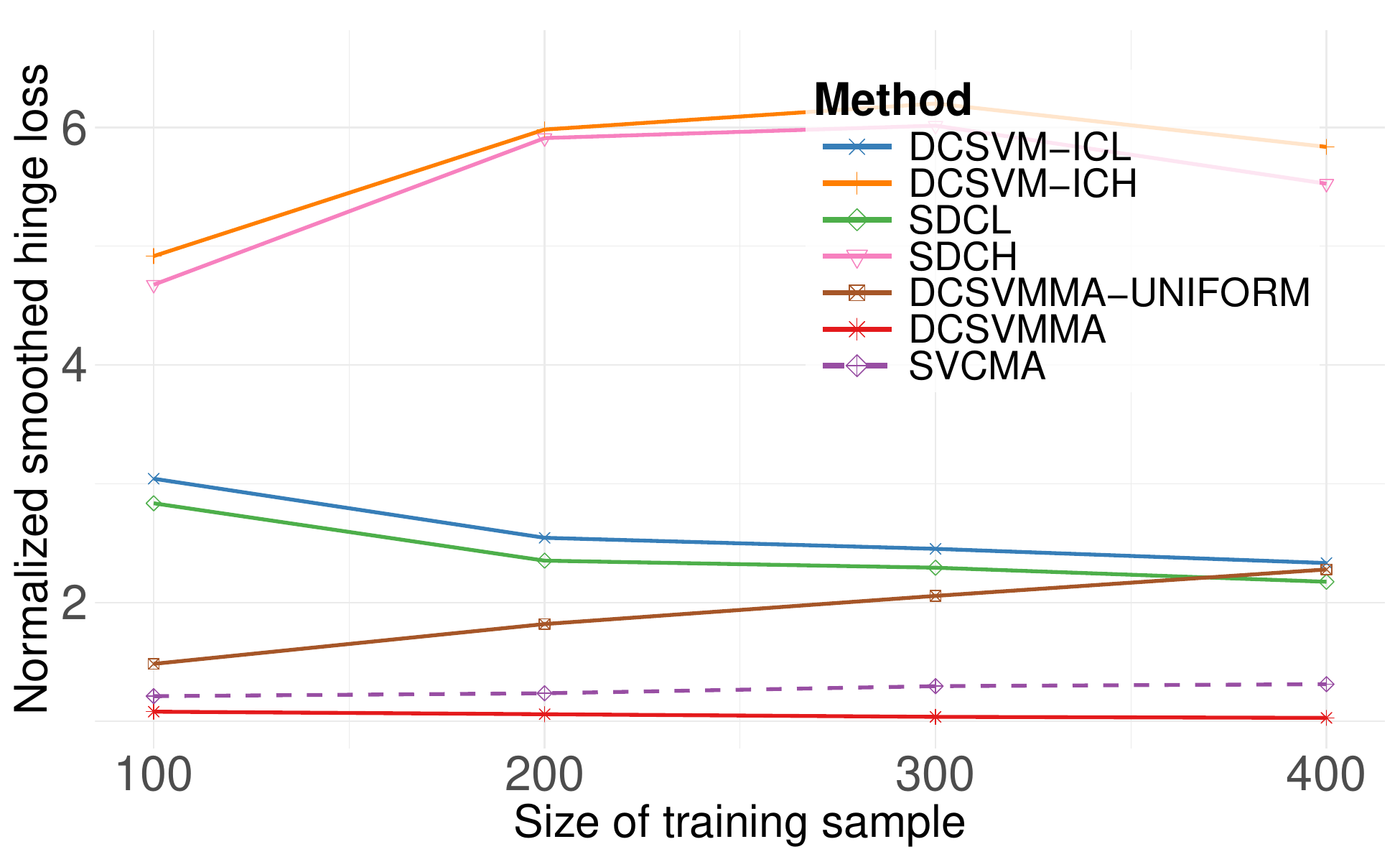}%
    }%
    \hspace{0.02\textwidth}%
    \subfloat[DGP 1, Misspecified: ER]{%
        \includegraphics[width=0.48\textwidth,height=0.18\textheight,keepaspectratio]{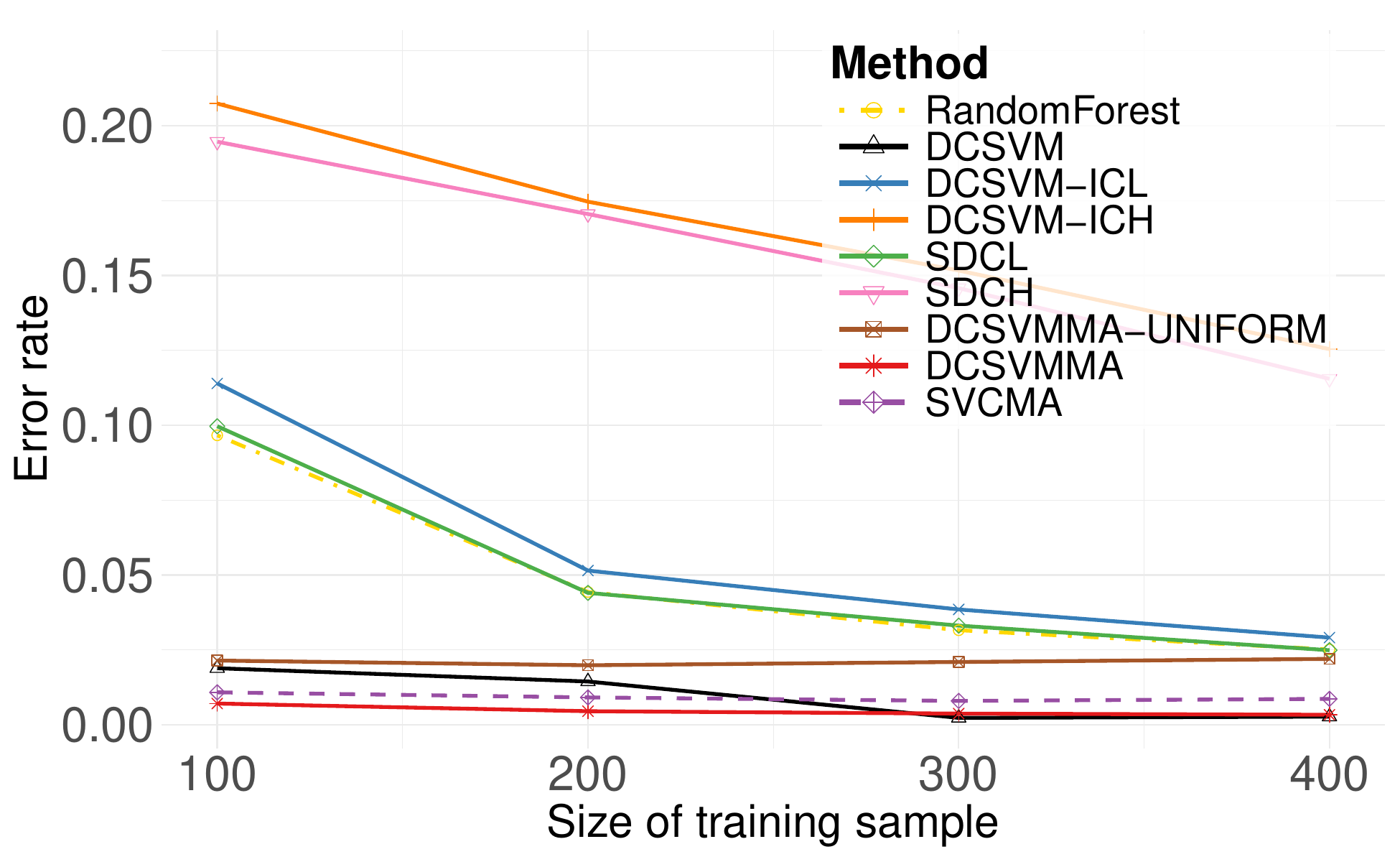}%
    }%

    \par\medskip

    \subfloat[DGP 2, Correctly specified: NSHL]{%
        \includegraphics[width=0.48\textwidth,height=0.18\textheight,keepaspectratio]{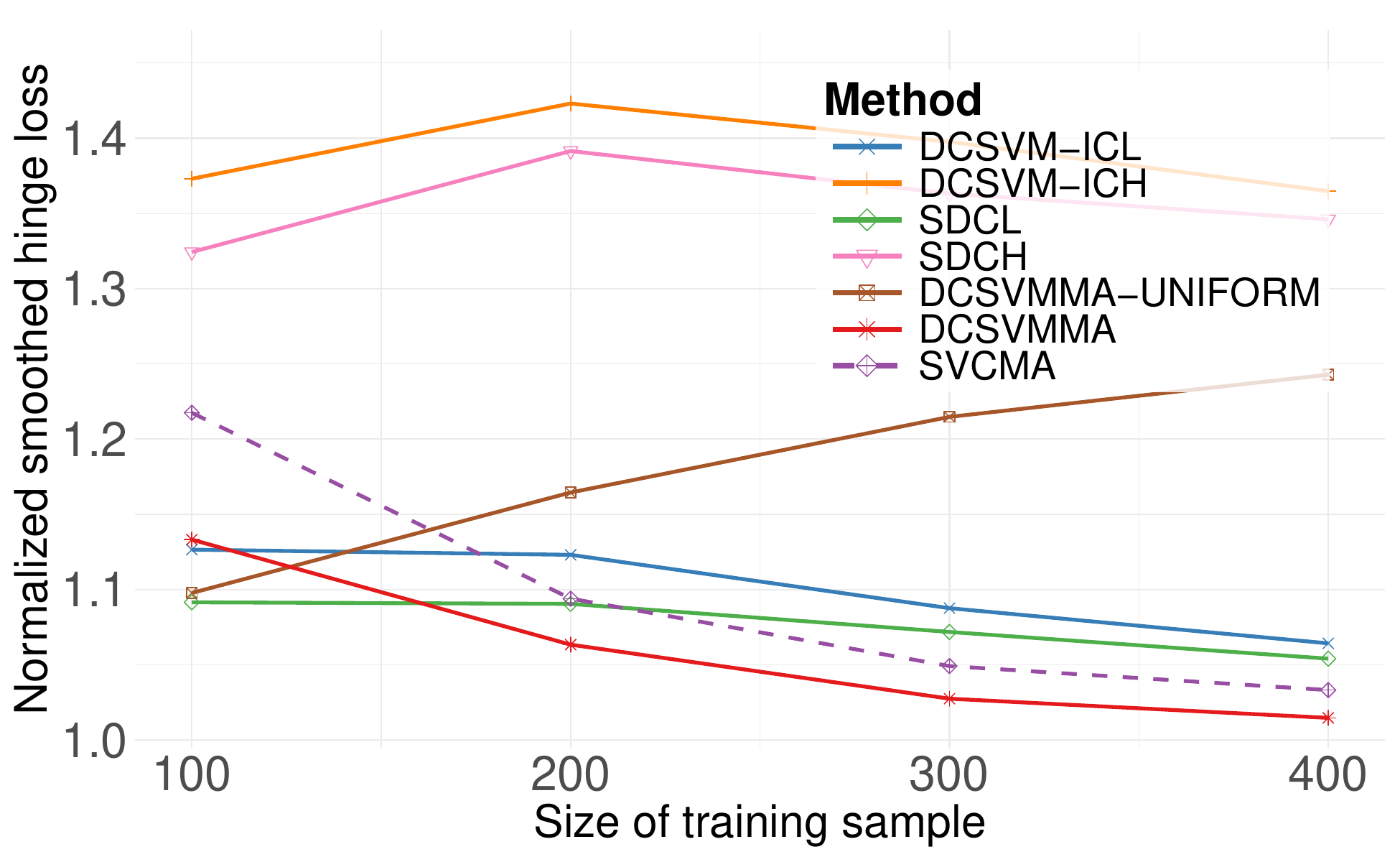}%
    }%
    \hspace{0.02\textwidth}%
    \subfloat[DGP 2, Correctly specified: ER]{%
        \includegraphics[width=0.48\textwidth,height=0.18\textheight,keepaspectratio]{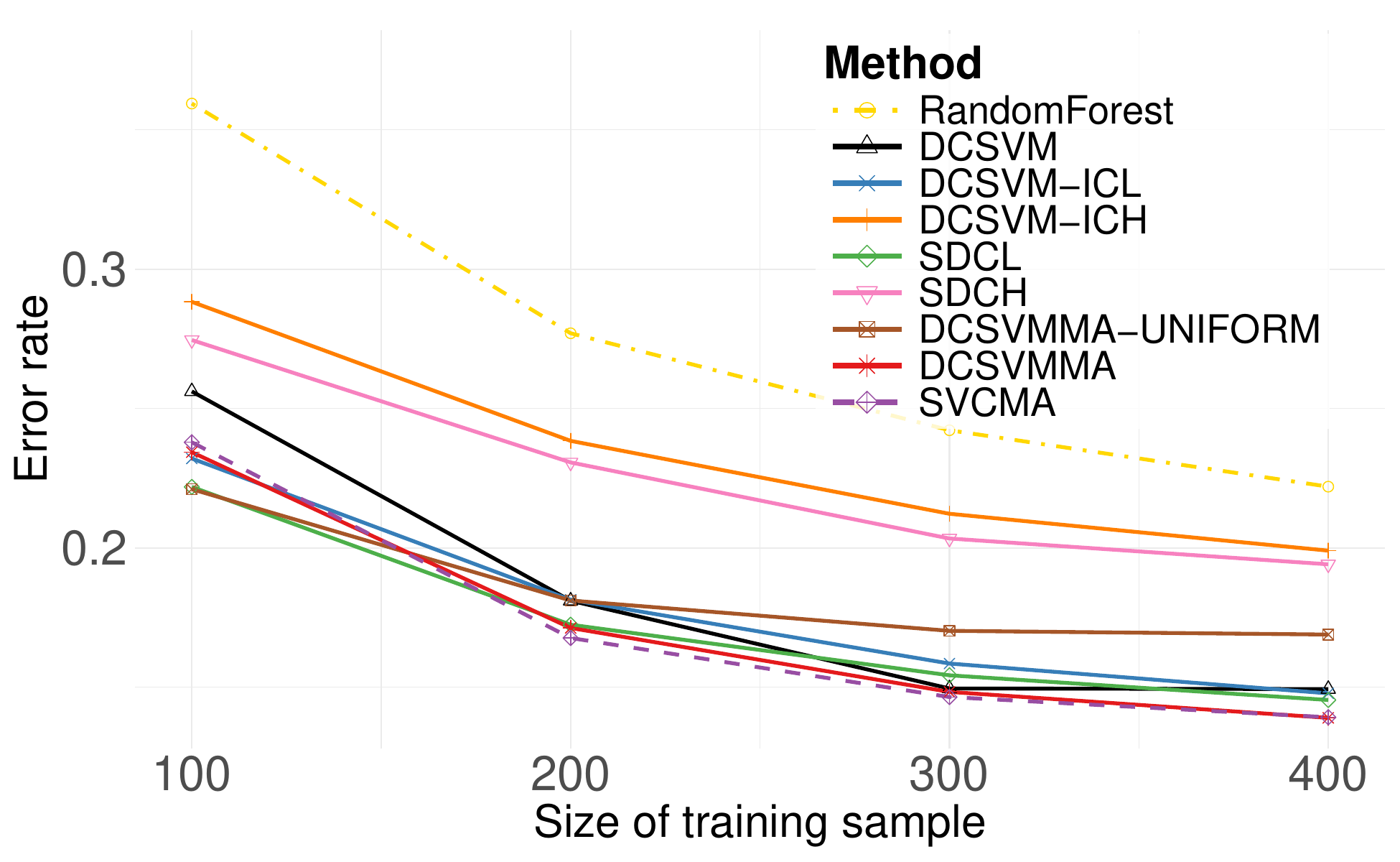}%
    }%

    \par\medskip

    \subfloat[DGP 2, Misspecified: NSHL]{%
        \includegraphics[width=0.48\textwidth,height=0.18\textheight,keepaspectratio]{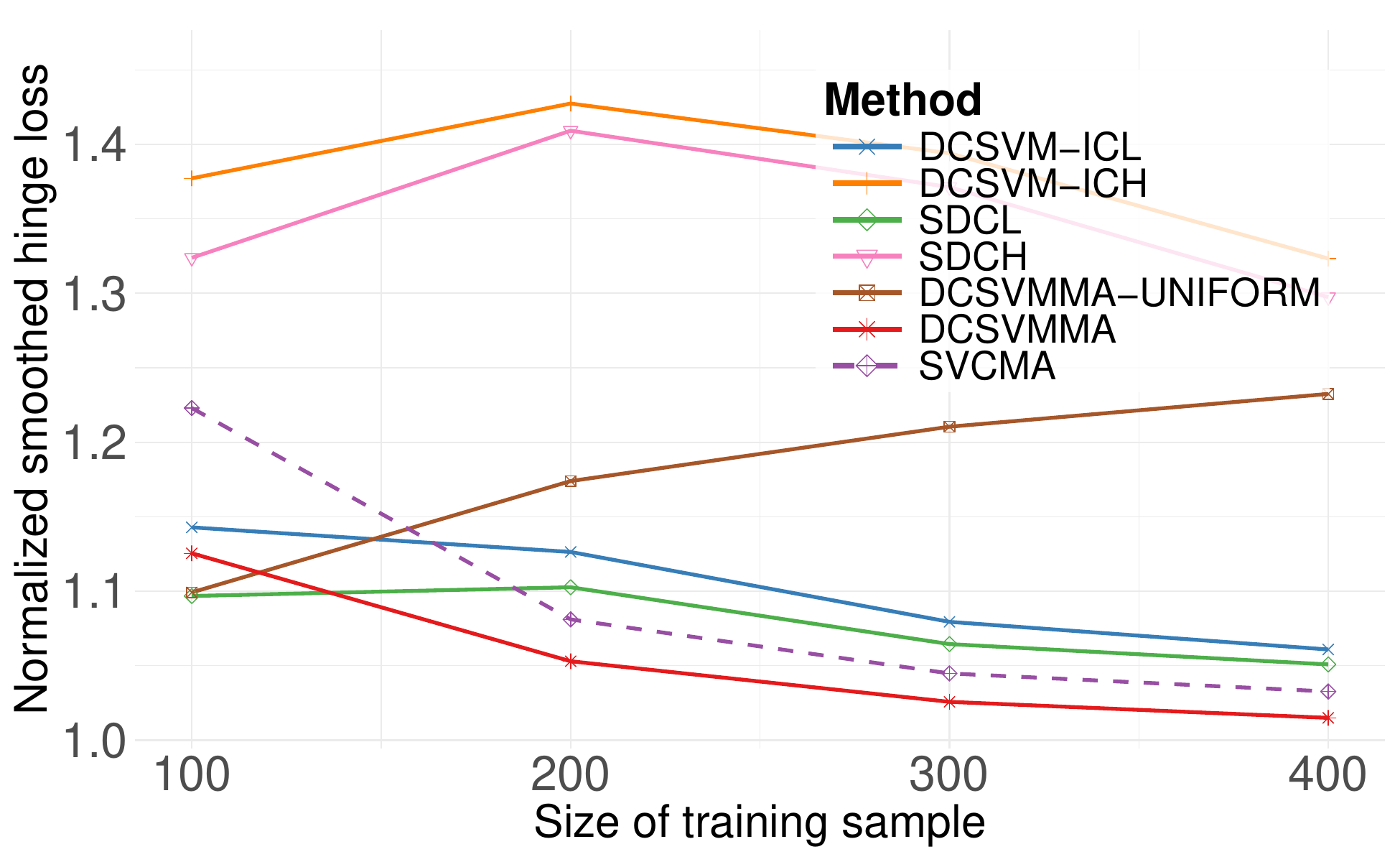}%
    }%
    \hspace{0.02\textwidth}%
    \subfloat[DGP 2, Misspecified: ER]{%
        \includegraphics[width=0.48\textwidth,height=0.18\textheight,keepaspectratio]{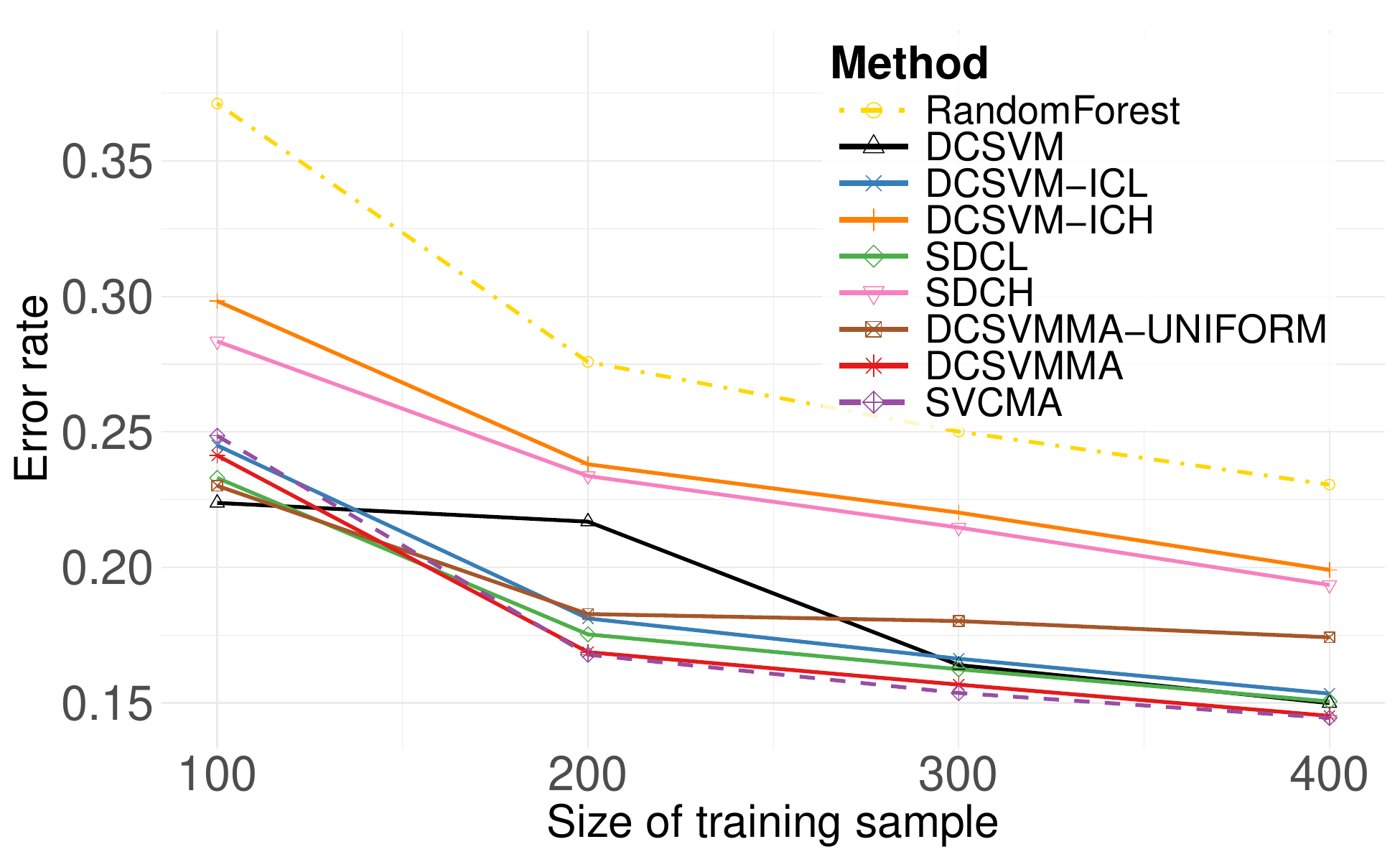}%
    }%

    \caption{%
        Performance using the Epanechnikov kernel with $C=0.5$ for DCSVMMA. The panels present NSHL and ER for
        DGP 1 and DGP 2 under both correctly specified and misspecified settings.
    }
    \label{fig:appendix_ep_c05}
\end{figure}

\begin{figure}[p]
    \centering

    \subfloat[DGP 1, Correctly specified\label{fig:appendix_sn_gaussian_c02_dgp1_correct}]{%
        \includegraphics[width=0.48\textwidth]{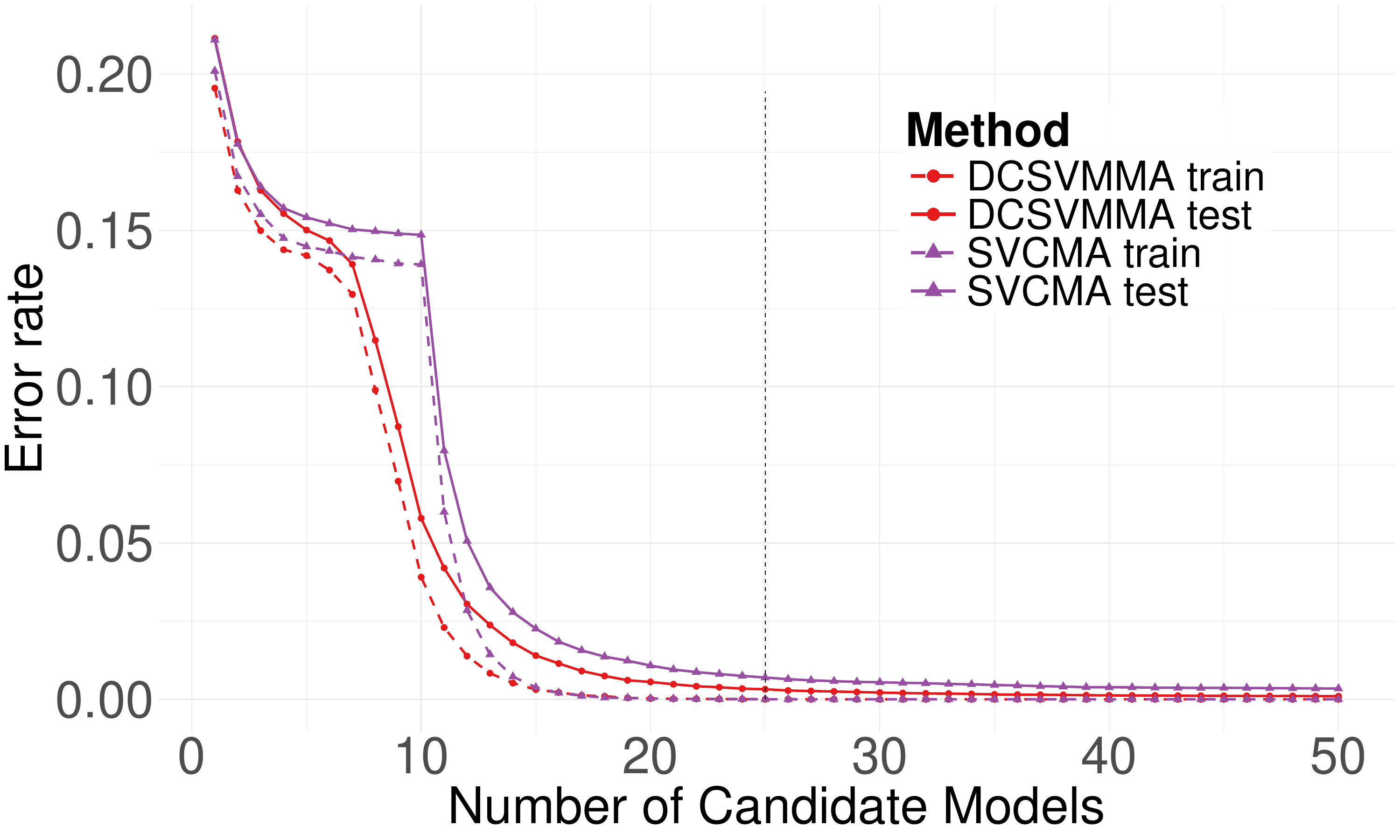}%
    }%
    \hfill
    \subfloat[DGP 1, Misspecified\label{fig:appendix_sn_gaussian_c02_dgp1_misspec}]{%
        \includegraphics[width=0.48\textwidth]{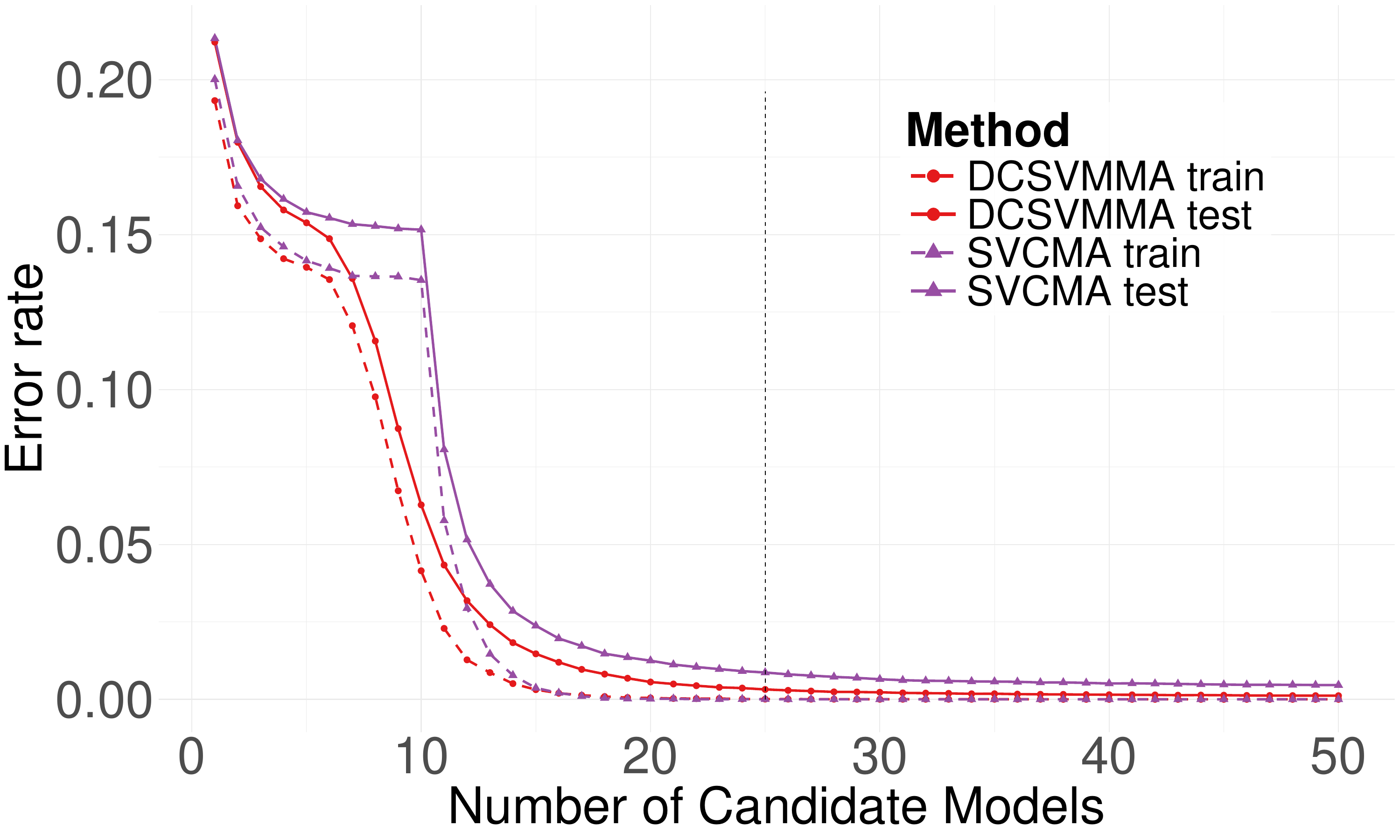}%
    }%

    \par\medskip

    \subfloat[DGP 2, Correctly specified\label{fig:appendix_sn_gaussian_c02_dgp2_correct}]{%
        \includegraphics[width=0.48\textwidth]{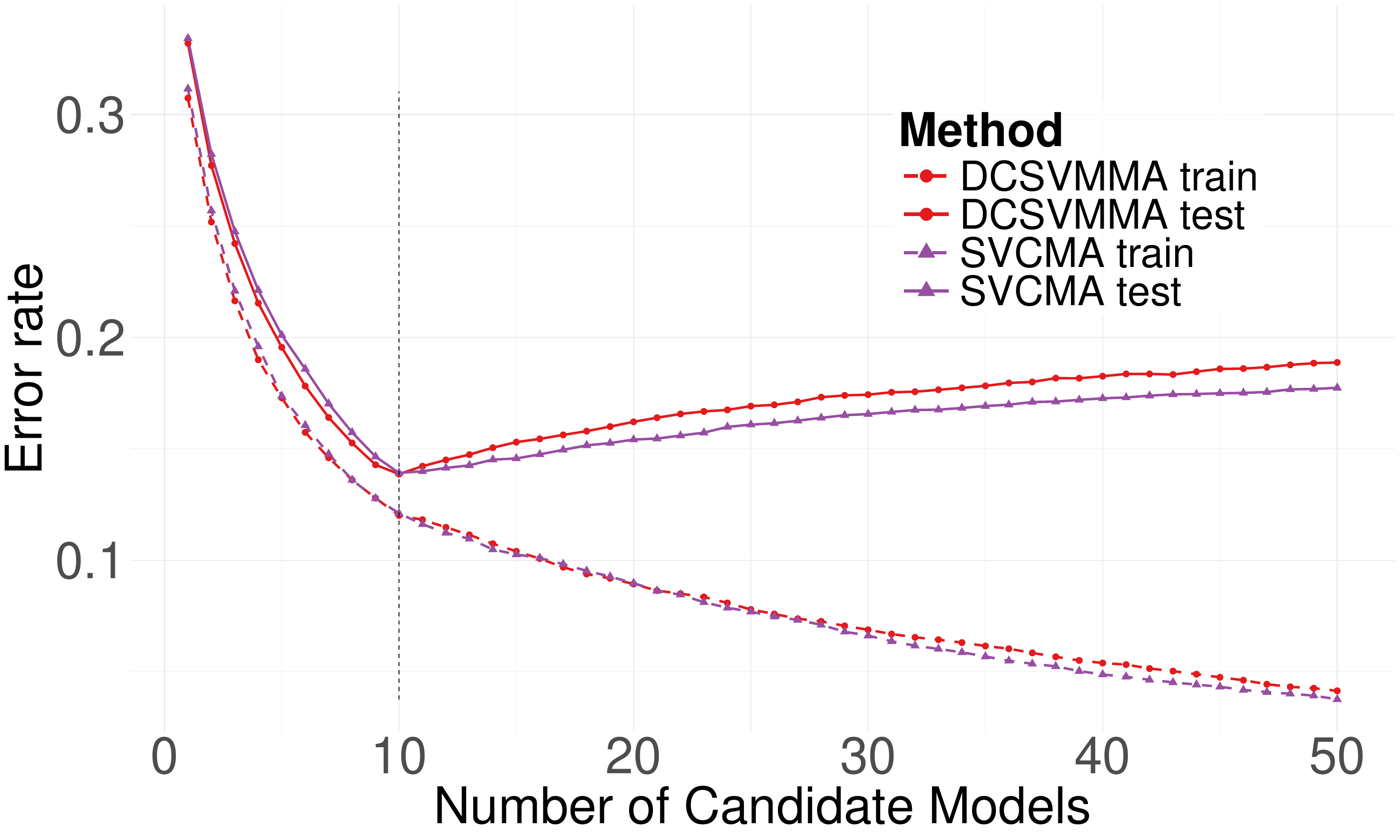}%
    }%
    \hfill
    \subfloat[DGP 2, Misspecified\label{fig:appendix_sn_gaussian_c02_dgp2_misspec}]{%
        \includegraphics[width=0.48\textwidth]{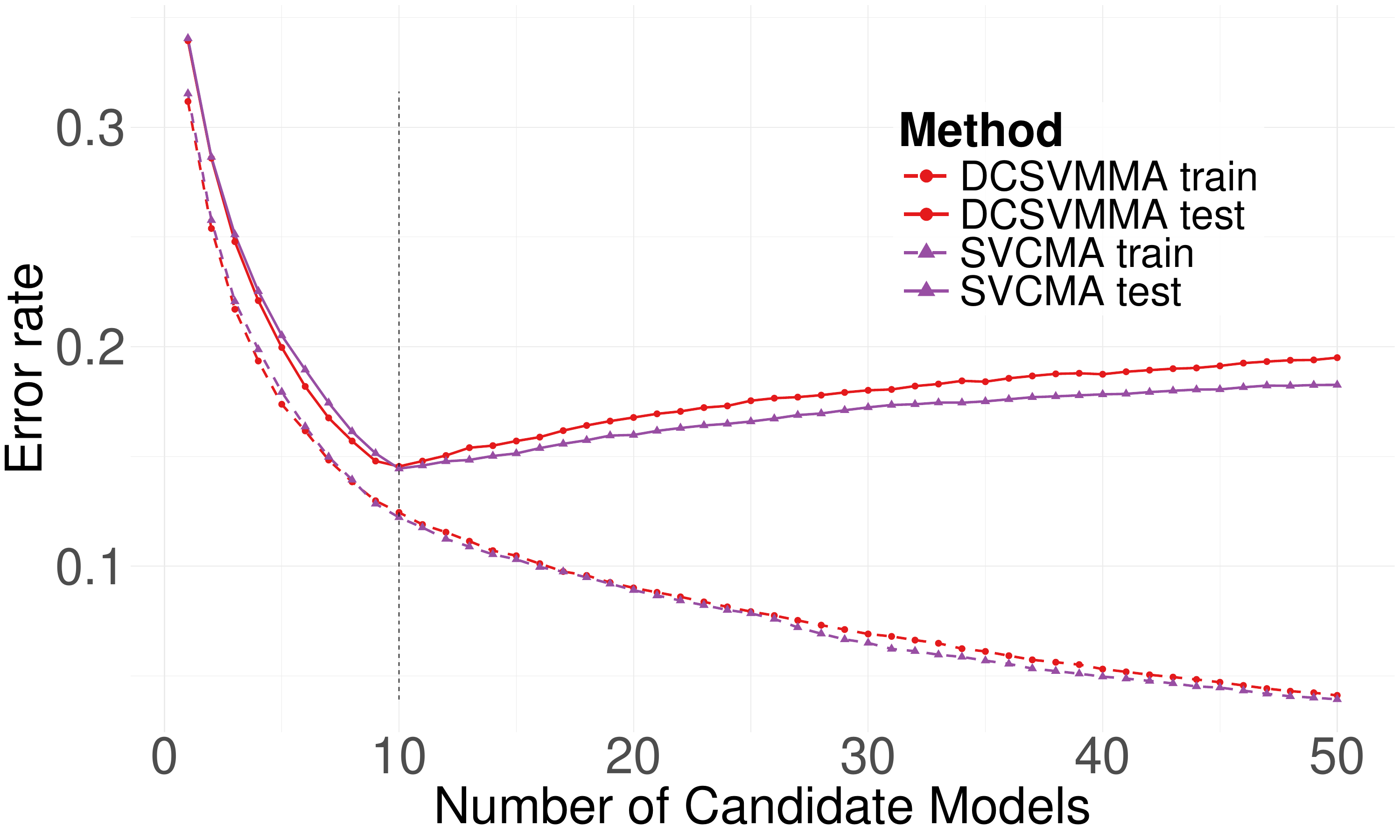}%
    }%

    \caption{%
        Mean training and test classification error rates versus $S_n$ for the four simulation
        scenarios with training sample size $n_{\mathrm{train}}=400$. The Gaussian kernel with
        \(C=0.2\) is used for DCSVMMA. The vertical line denotes the selected number of candidate
        models \(S_n\).
    }
    \label{fig:appendix_sn_gaussian_c02}
\end{figure}

\begin{figure}[p]
    \centering

    \subfloat[DGP 1, Correctly specified: NSHL]{%
        \includegraphics[width=0.48\textwidth,height=0.18\textheight,keepaspectratio]{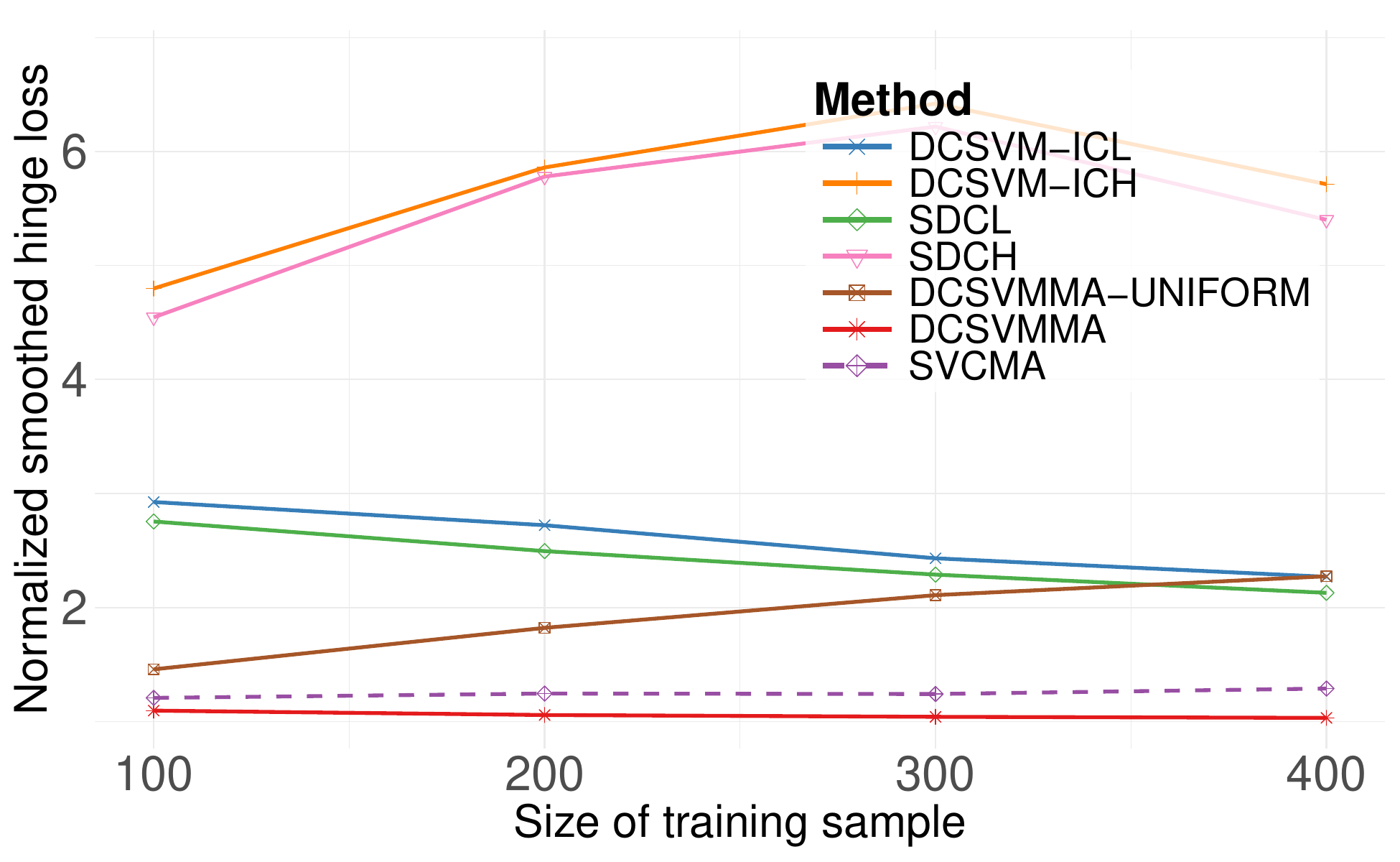}%
    }%
    \hspace{0.02\textwidth}%
    \subfloat[DGP 1, Correctly specified: ER]{%
        \includegraphics[width=0.48\textwidth,height=0.18\textheight,keepaspectratio]{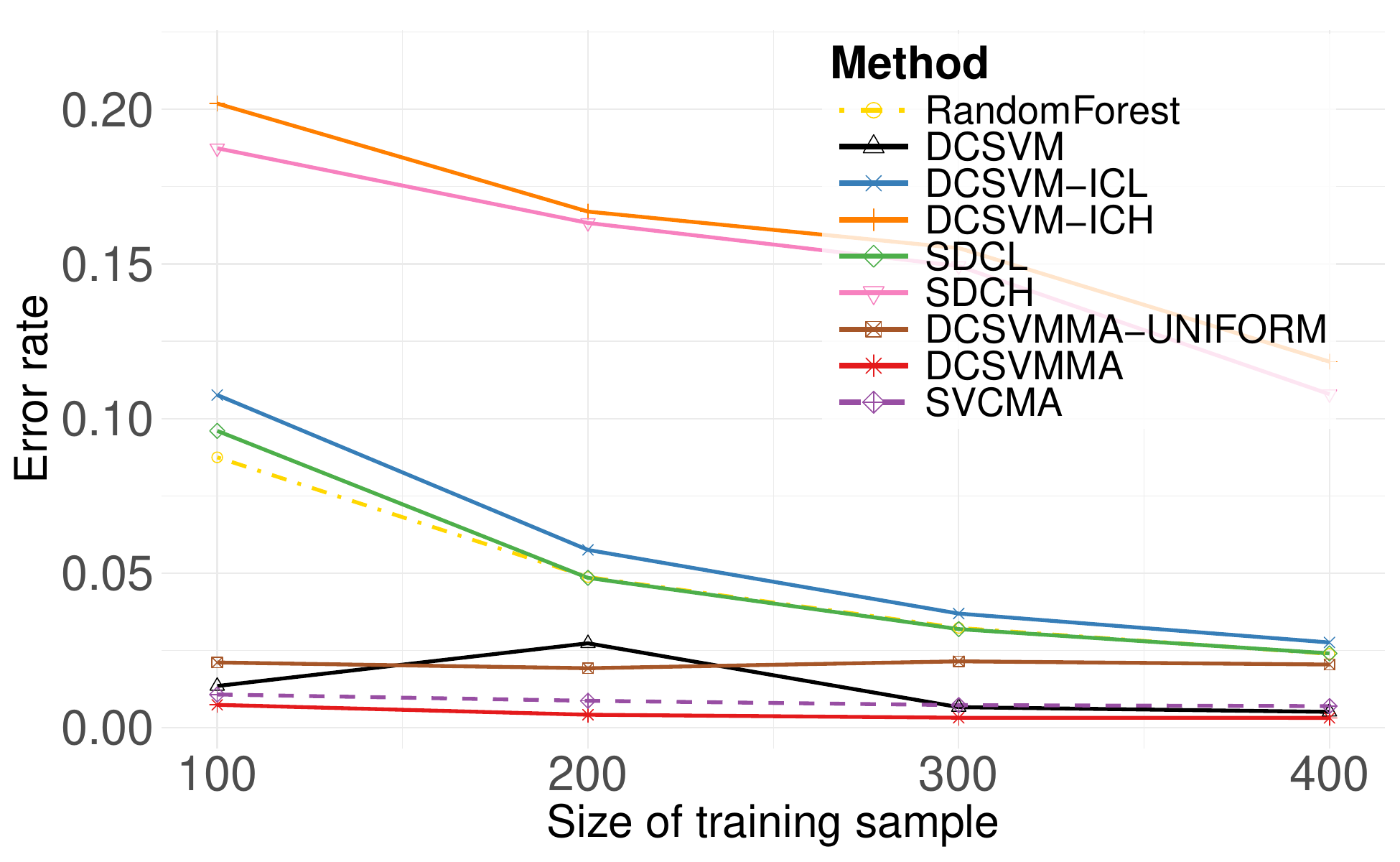}%
    }%

    \par\medskip

    \subfloat[DGP 1, Misspecified: NSHL]{%
        \includegraphics[width=0.48\textwidth,height=0.18\textheight,keepaspectratio]{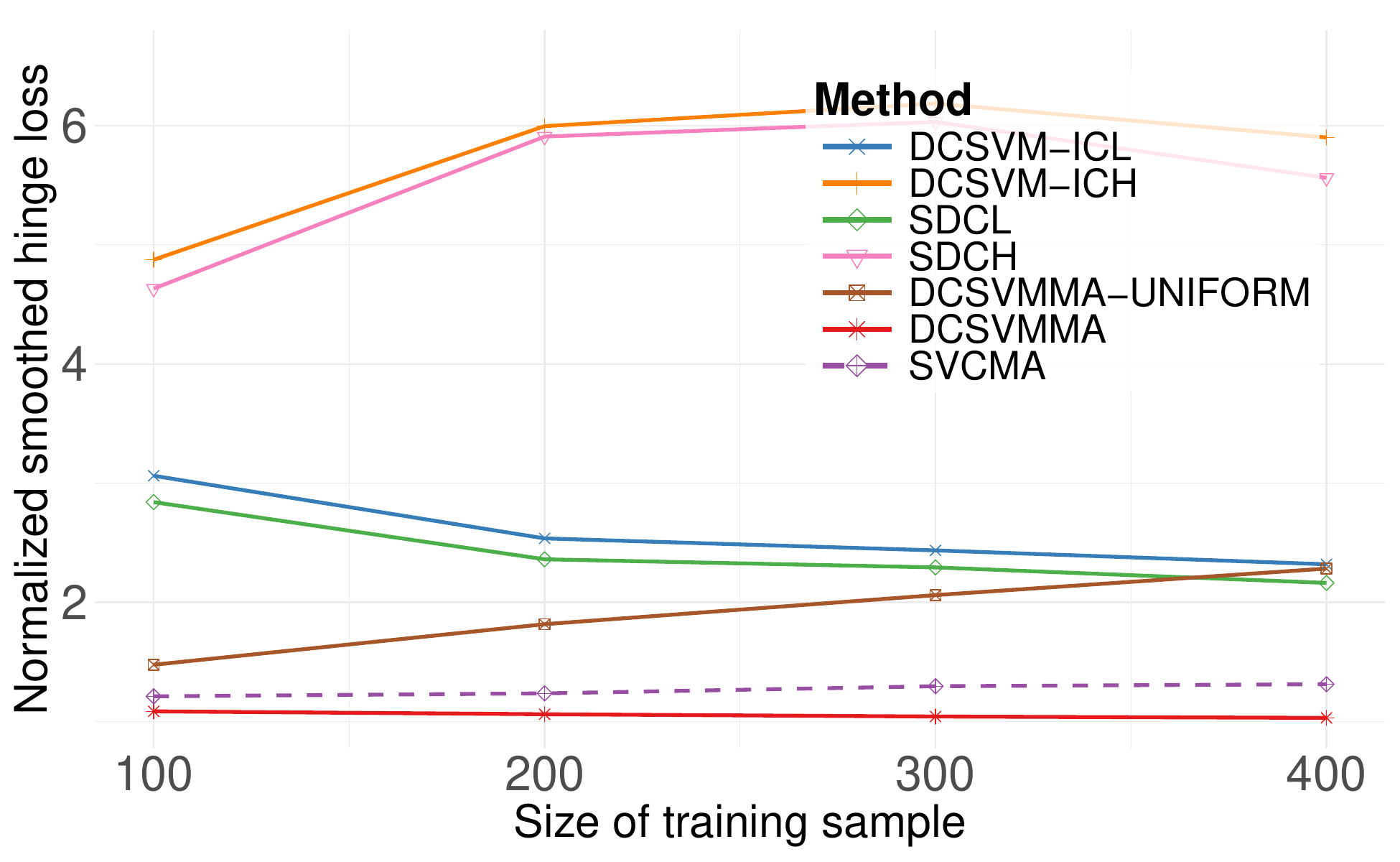}%
    }%
    \hspace{0.02\textwidth}%
    \subfloat[DGP 1, Misspecified: ER]{%
        \includegraphics[width=0.48\textwidth,height=0.18\textheight,keepaspectratio]{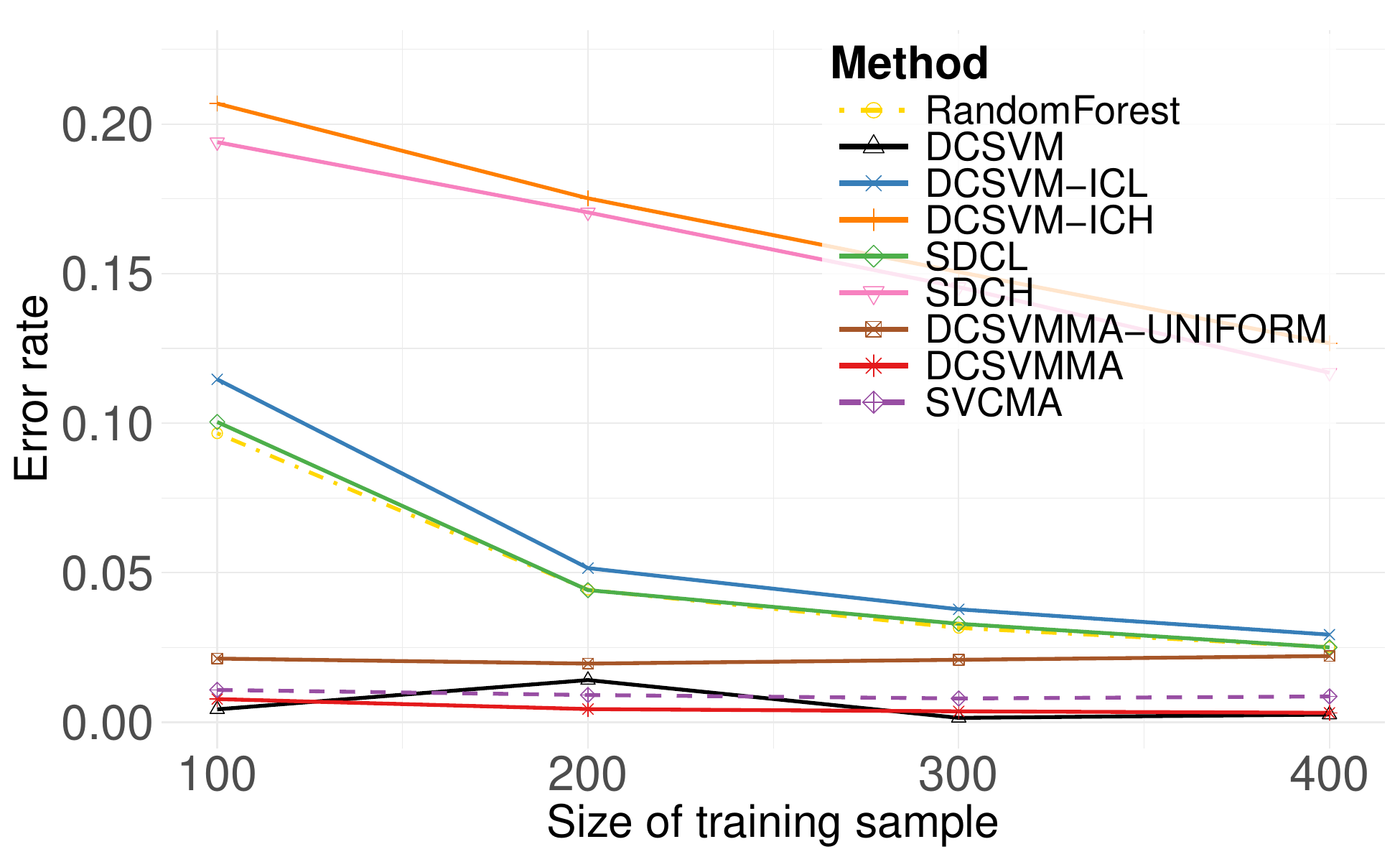}%
    }%

    \par\medskip

    \subfloat[DGP 2, Correctly specified: NSHL]{%
        \includegraphics[width=0.48\textwidth,height=0.18\textheight,keepaspectratio]{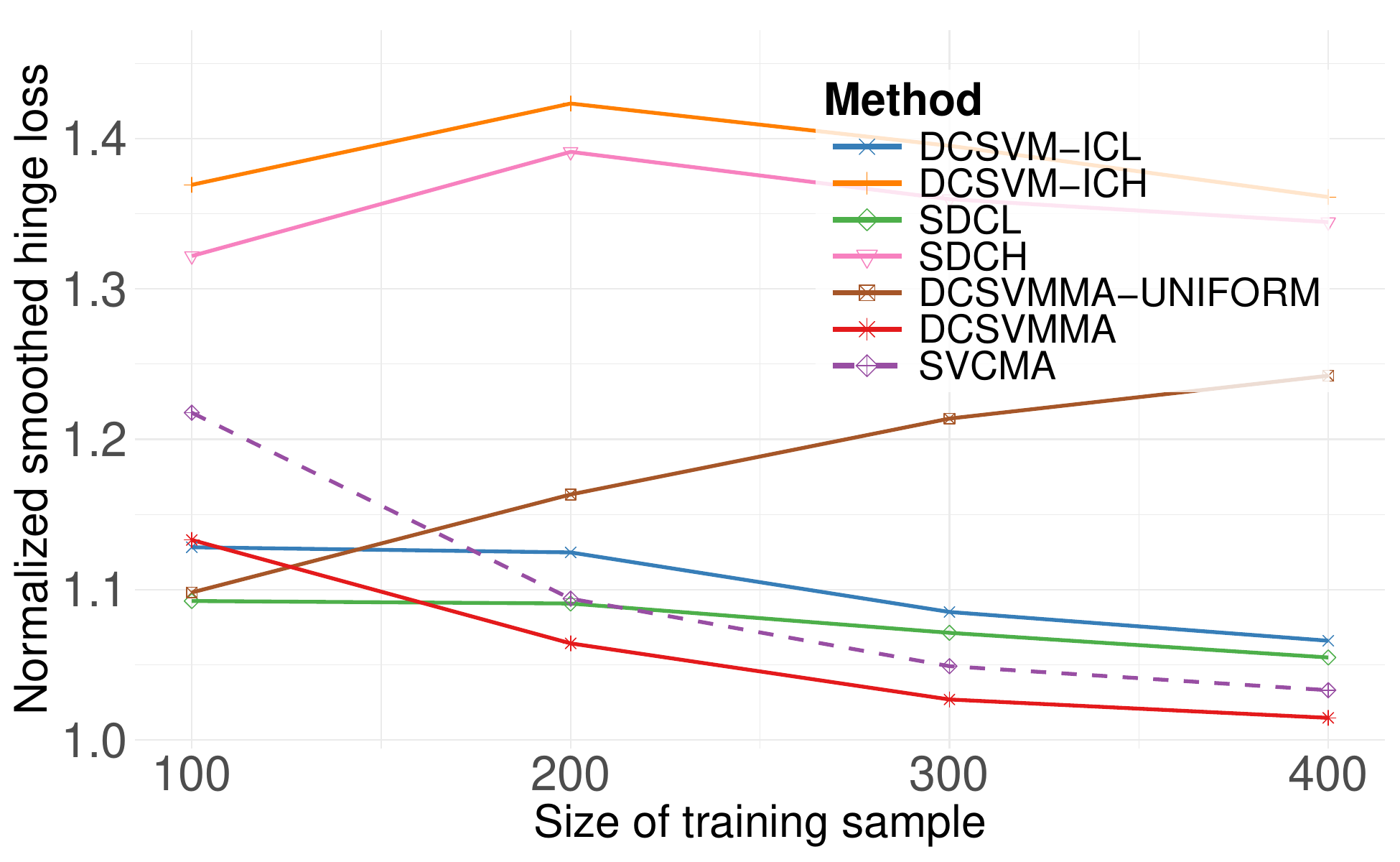}%
    }%
    \hspace{0.02\textwidth}%
    \subfloat[DGP 2, Correctly specified: ER]{%
        \includegraphics[width=0.48\textwidth,height=0.18\textheight,keepaspectratio]{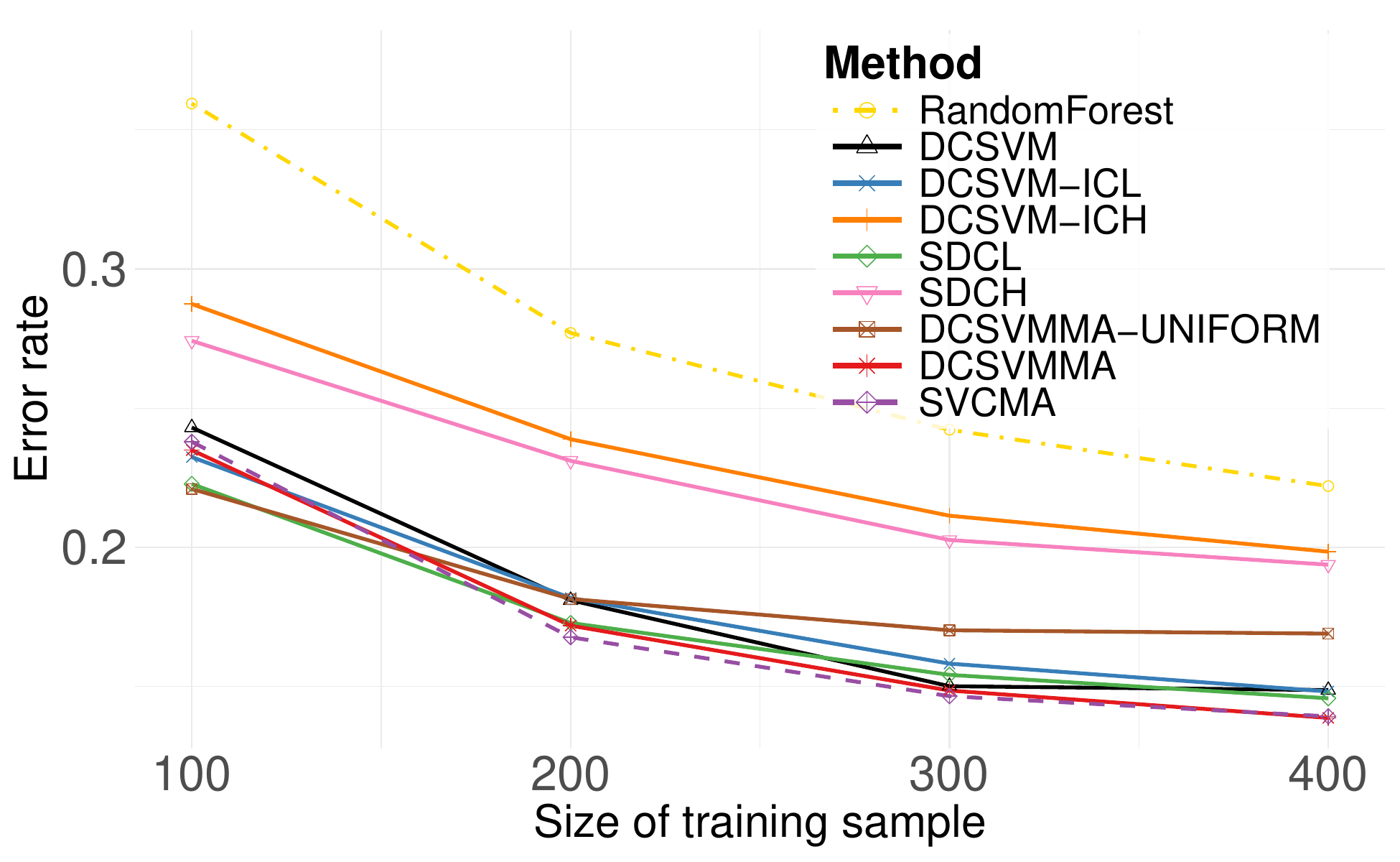}%
    }%

    \par\medskip

    \subfloat[DGP 2, Misspecified: NSHL]{%
        \includegraphics[width=0.48\textwidth,height=0.18\textheight,keepaspectratio]{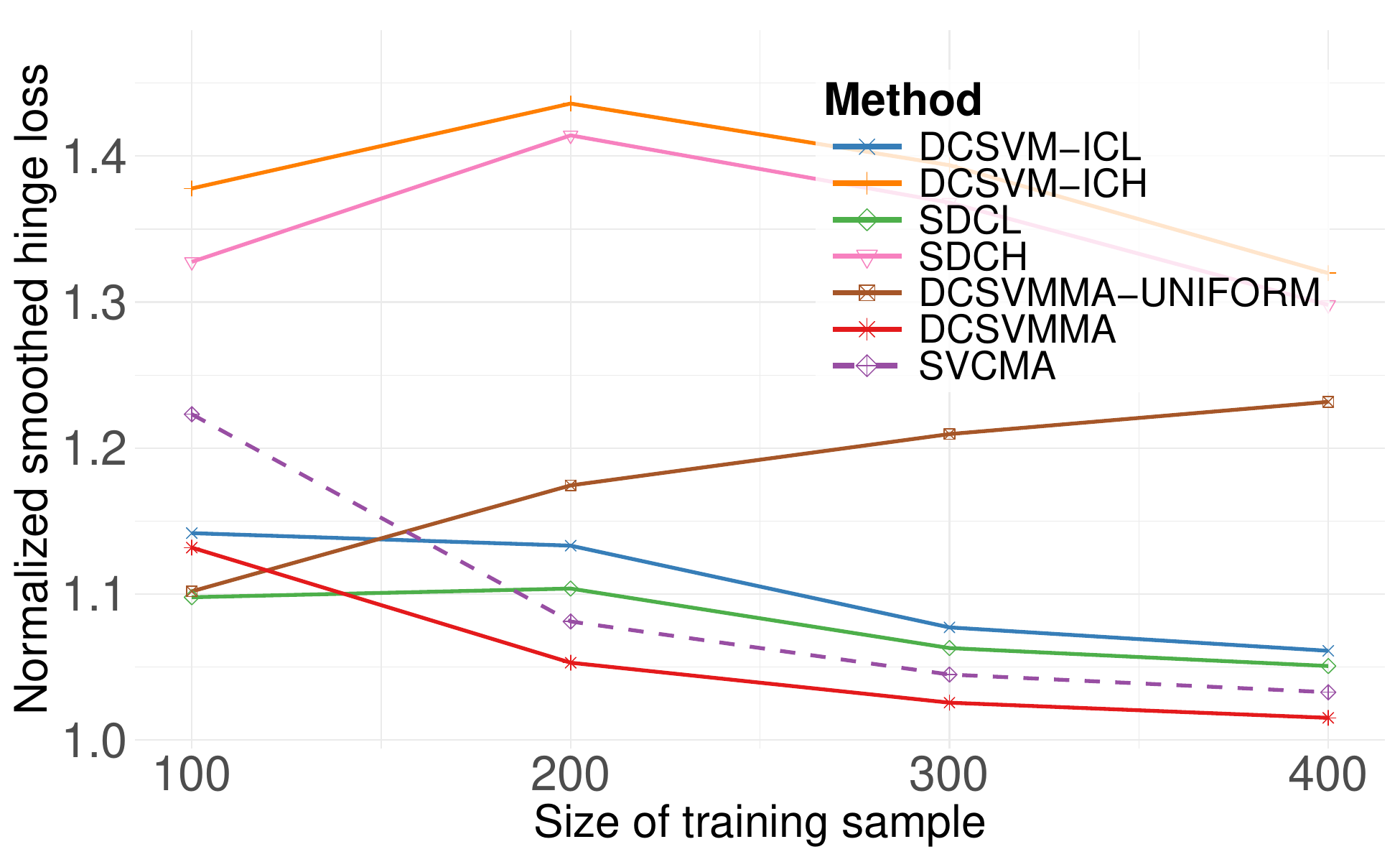}%
    }%
    \hspace{0.02\textwidth}%
    \subfloat[DGP 2, Misspecified: ER]{%
        \includegraphics[width=0.48\textwidth,height=0.18\textheight,keepaspectratio]{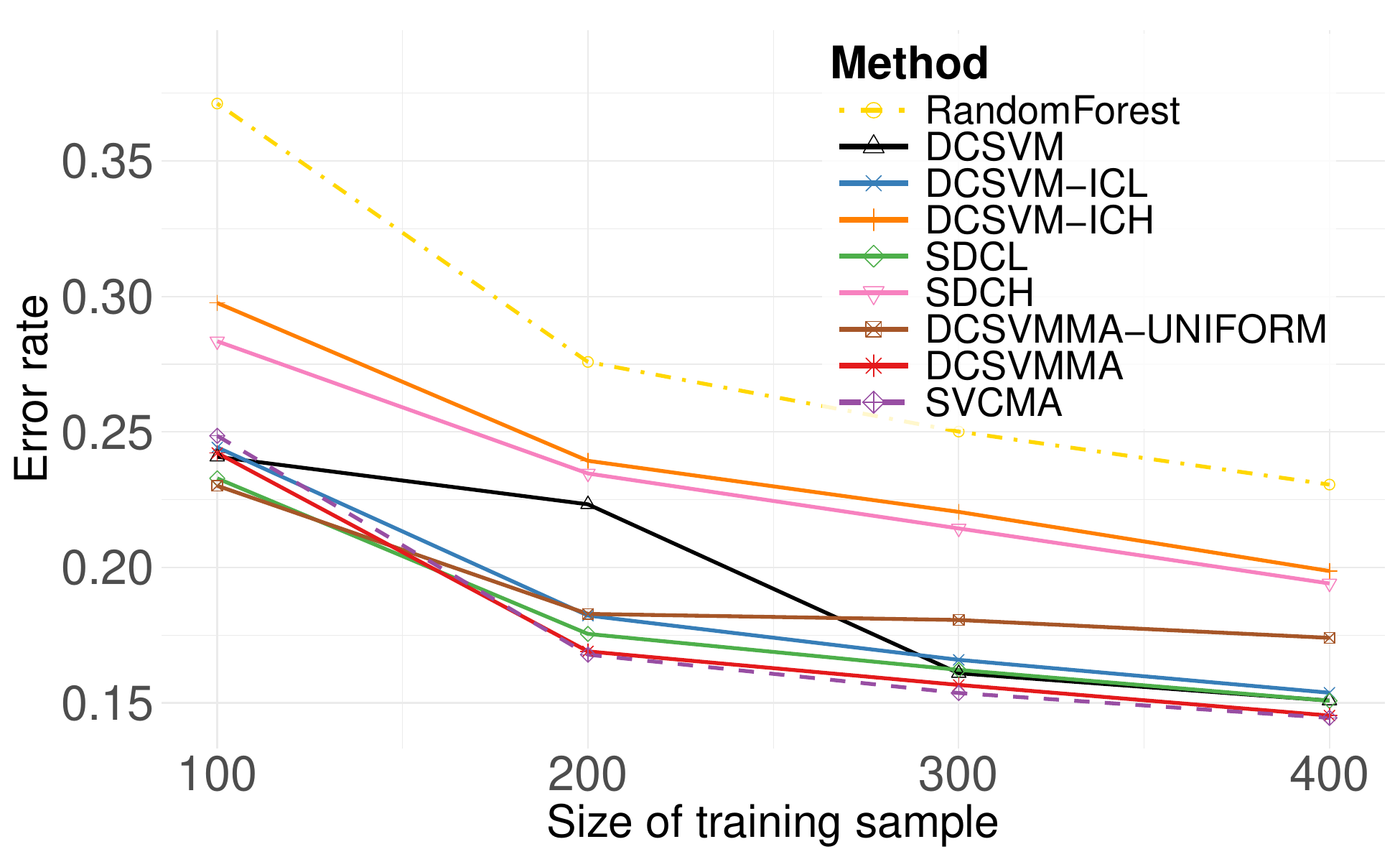}%
    }%

    \caption{%
        Performance using the Gaussian kernel with $C=0.2$ for DCSVMMA. The panels present NSHL and ER for DGP 1
        and DGP 2 under both correctly specified and misspecified settings.
    }
    \label{fig:appendix_gaussian_c02}
\end{figure}

\begin{figure}[p]
    \centering

    \subfloat[DGP 1, Correctly specified\label{fig:appendix_sn_gaussian_c05_dgp1_correct}]{%
        \includegraphics[width=0.48\textwidth]{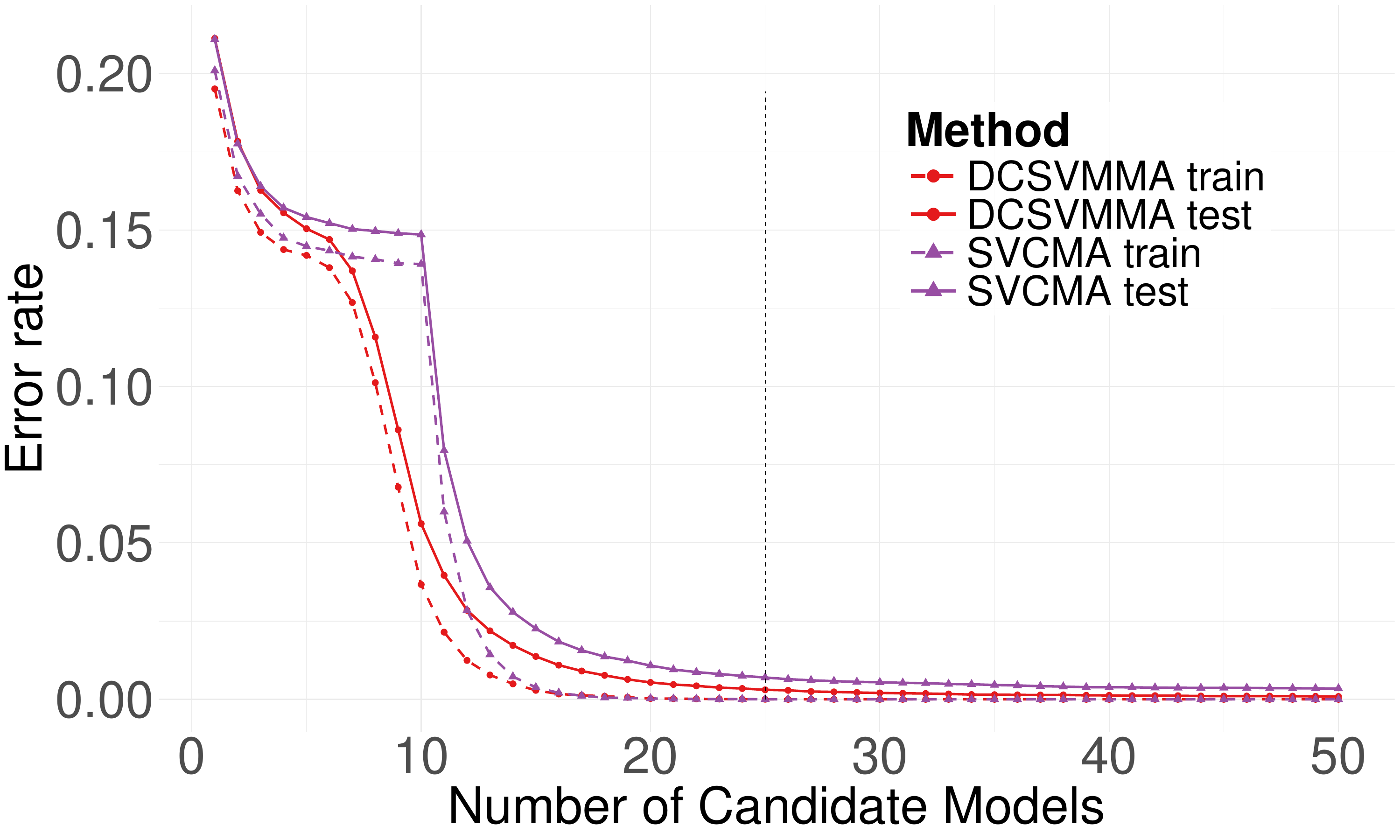}%
    }%
    \hfill
    \subfloat[DGP 1, Misspecified\label{fig:appendix_sn_gaussian_c05_dgp1_misspec}]{%
        \includegraphics[width=0.48\textwidth]{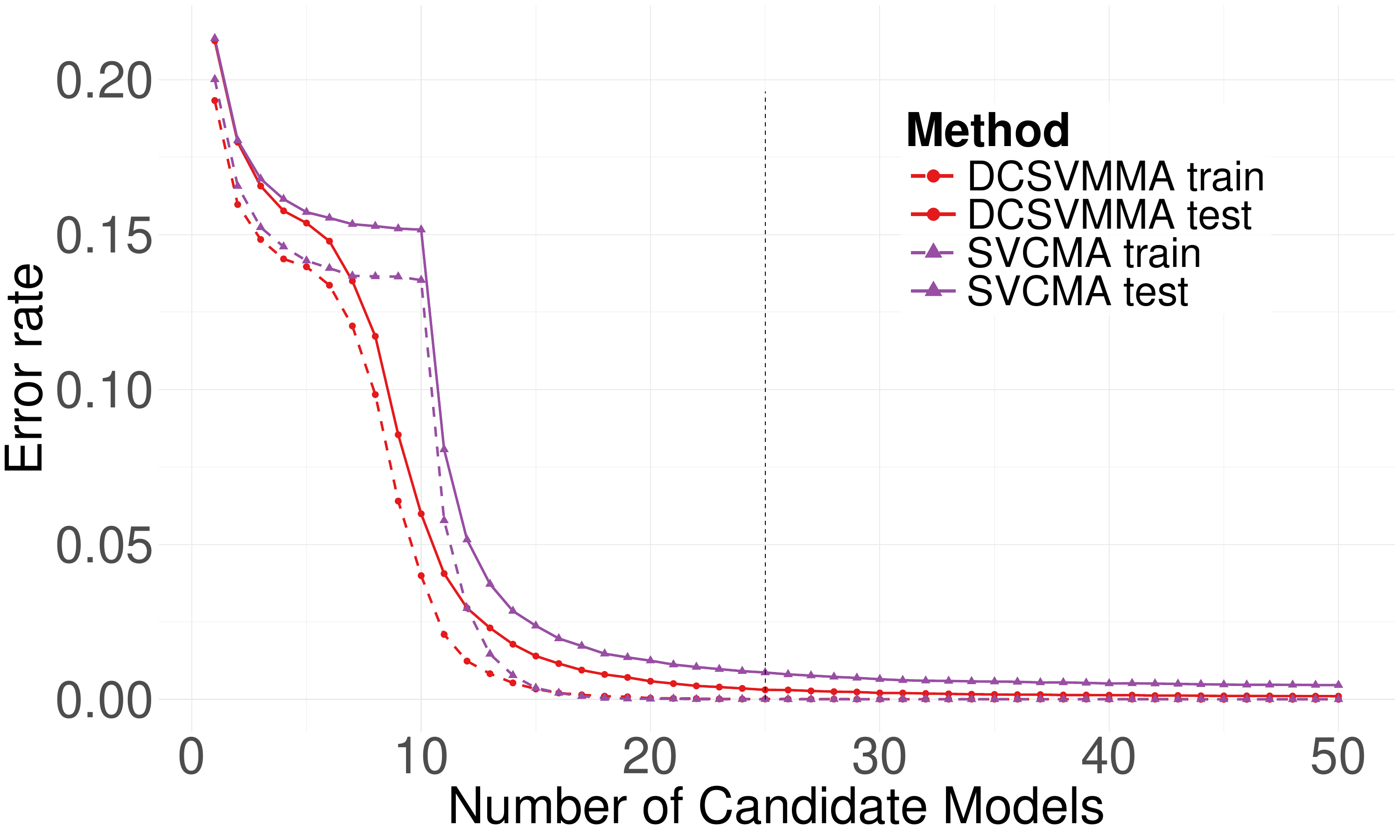}%
    }%

    \par\medskip

    \subfloat[DGP 2, Correctly specified\label{fig:appendix_sn_gaussian_c05_dgp2_correct}]{%
        \includegraphics[width=0.48\textwidth]{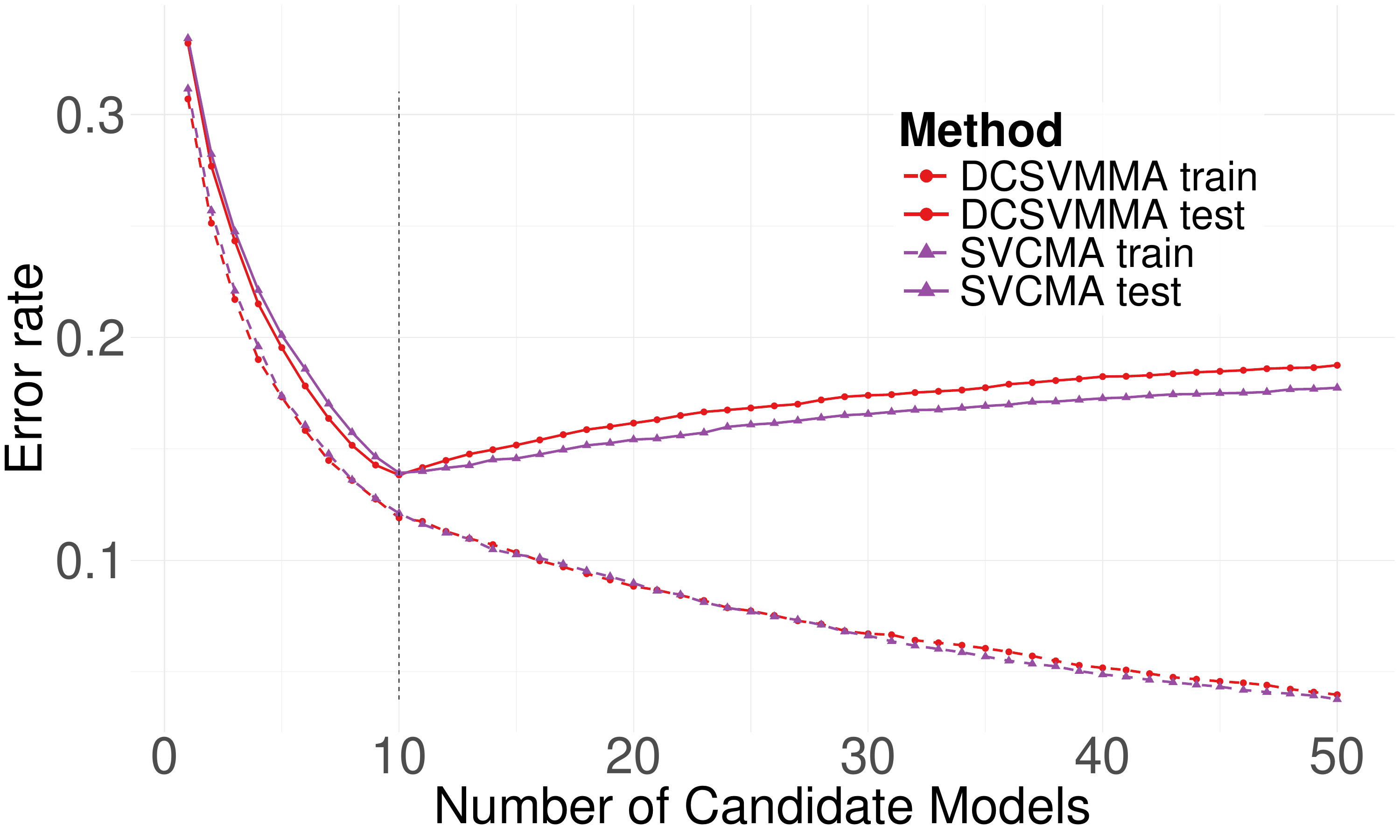}%
    }%
    \hfill
    \subfloat[DGP 2, Misspecified\label{fig:appendix_sn_gaussian_c05_dgp2_misspec}]{%
        \includegraphics[width=0.48\textwidth]{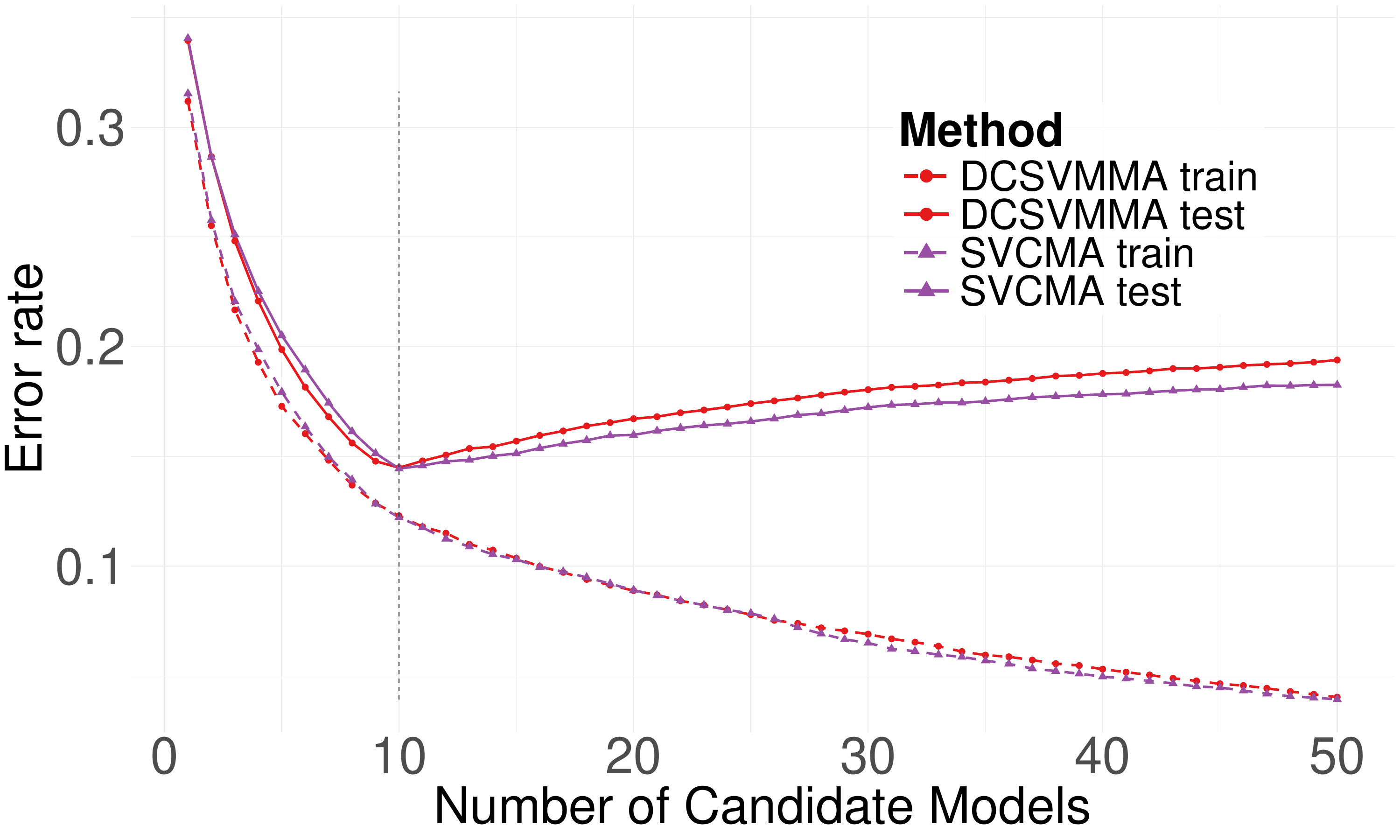}%
    }%

    \caption{%
        Mean training and test classification error rates versus $S_n$ for the four simulation
        scenarios with training sample size $n_{\mathrm{train}}=400$. The Gaussian kernel with
        \(C=0.5\) is used for DCSVMMA. The vertical line denotes the selected number of candidate
        models \(S_n\).
    }
    \label{fig:appendix_sn_gaussian_c05}
\end{figure}

\begin{figure}[p]
    \centering

    \subfloat[DGP 1, Correctly specified: NSHL]{%
        \includegraphics[width=0.48\textwidth,height=0.18\textheight,keepaspectratio]{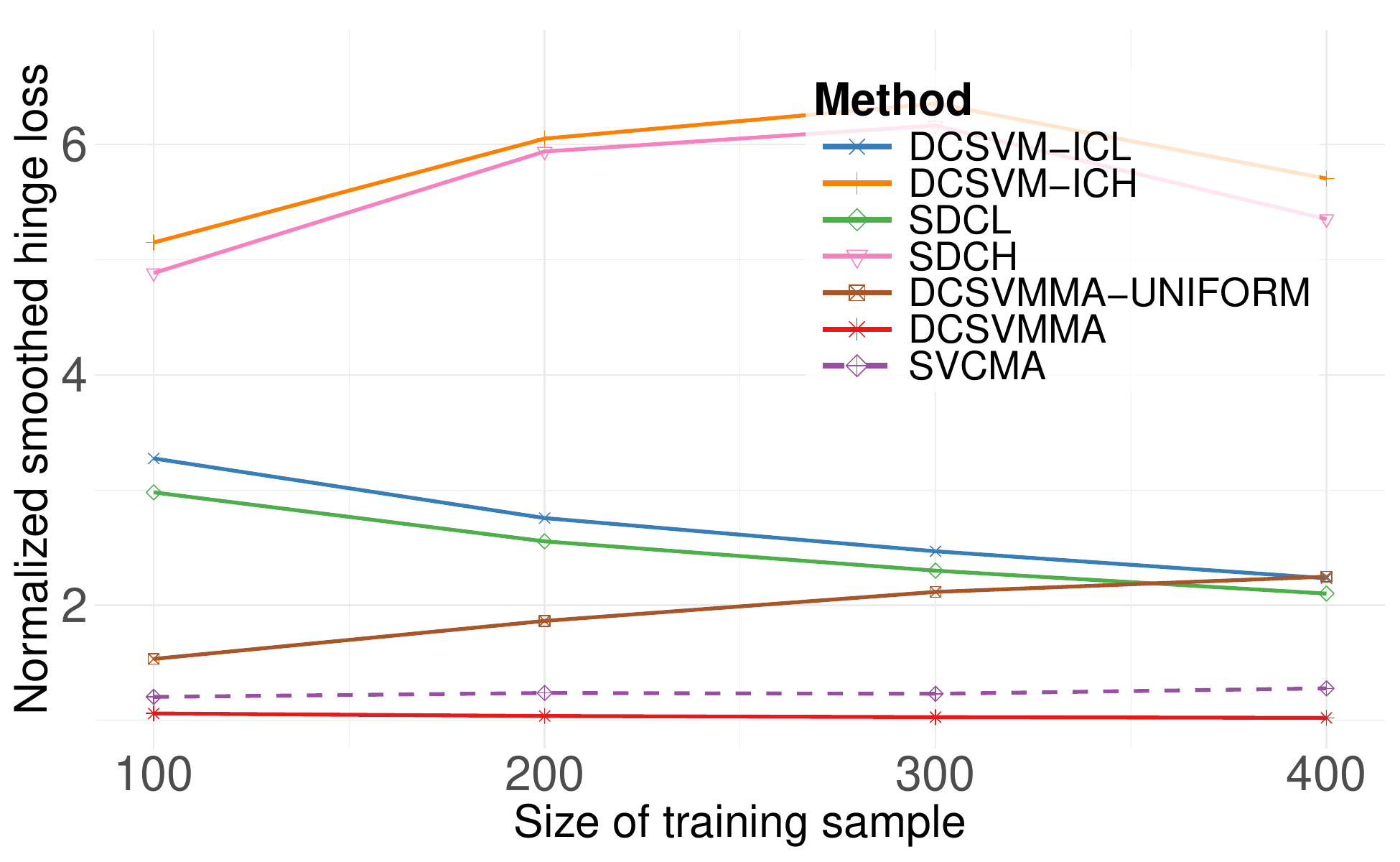}%
    }%
    \hspace{0.02\textwidth}%
    \subfloat[DGP 1, Correctly specified: ER]{%
        \includegraphics[width=0.48\textwidth,height=0.18\textheight,keepaspectratio]{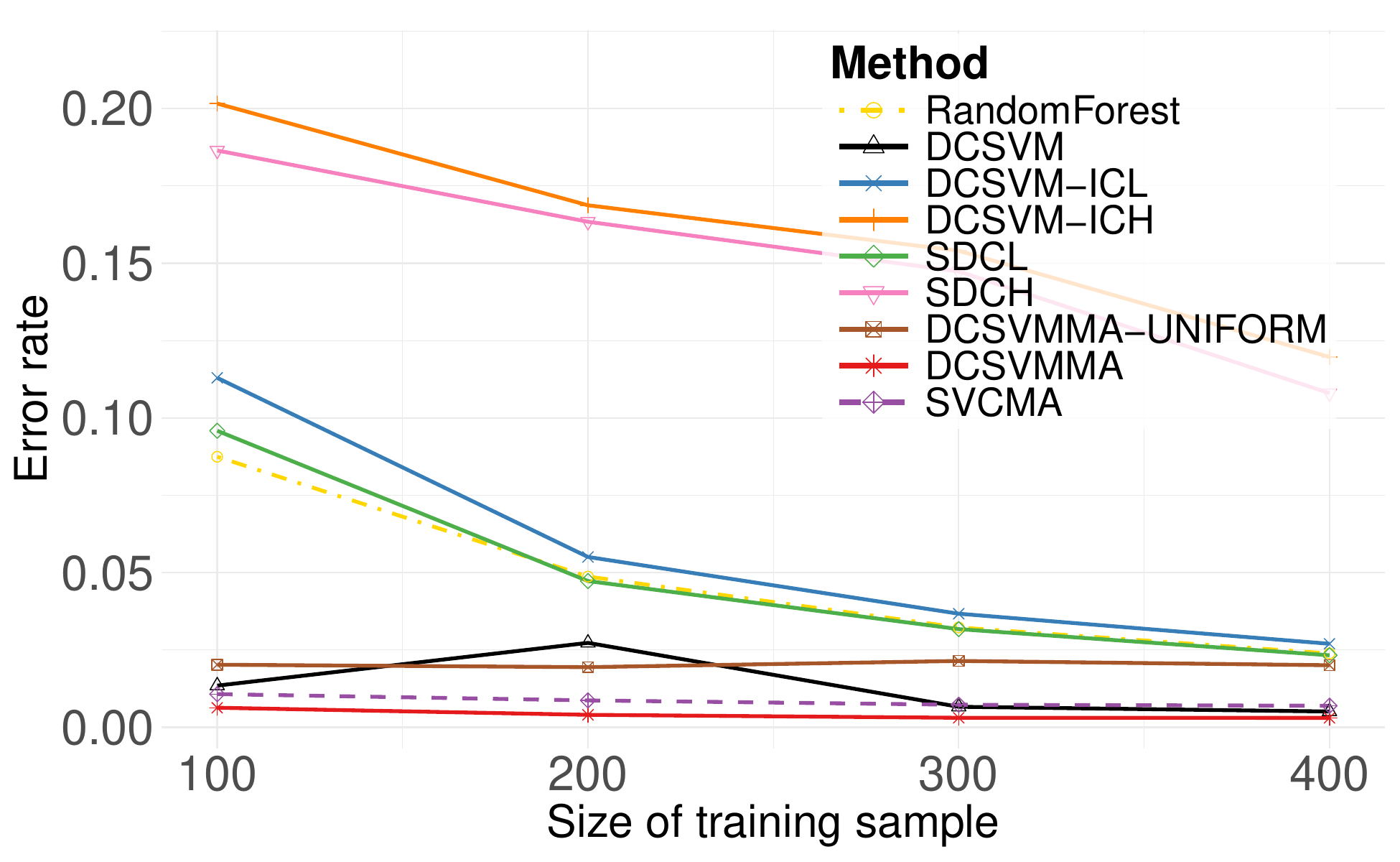}%
    }%

    \par\medskip

    \subfloat[DGP 1, Misspecified: NSHL]{%
        \includegraphics[width=0.48\textwidth,height=0.18\textheight,keepaspectratio]{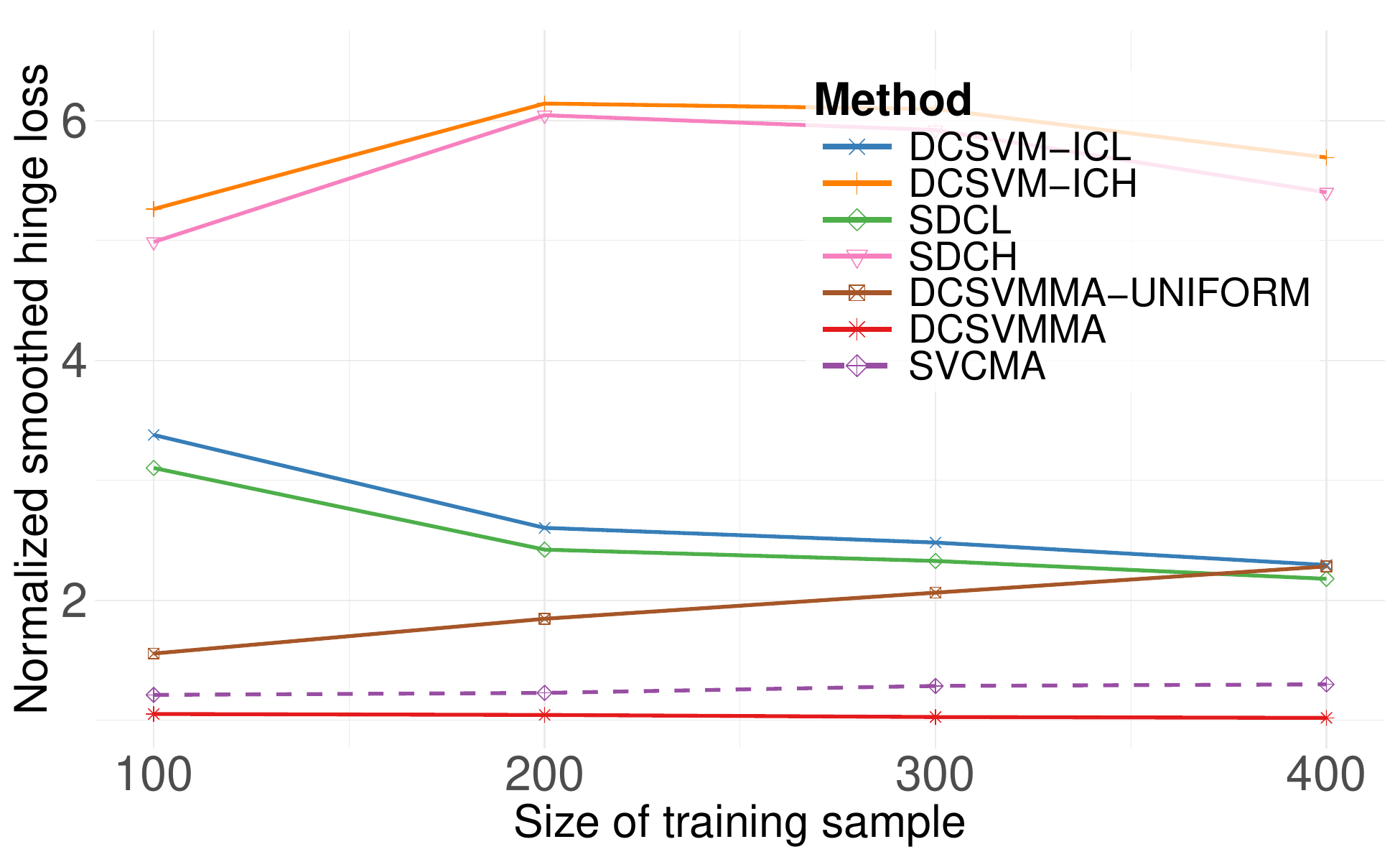}%
    }%
    \hspace{0.02\textwidth}%
    \subfloat[DGP 1, Misspecified: ER]{%
        \includegraphics[width=0.48\textwidth,height=0.18\textheight,keepaspectratio]{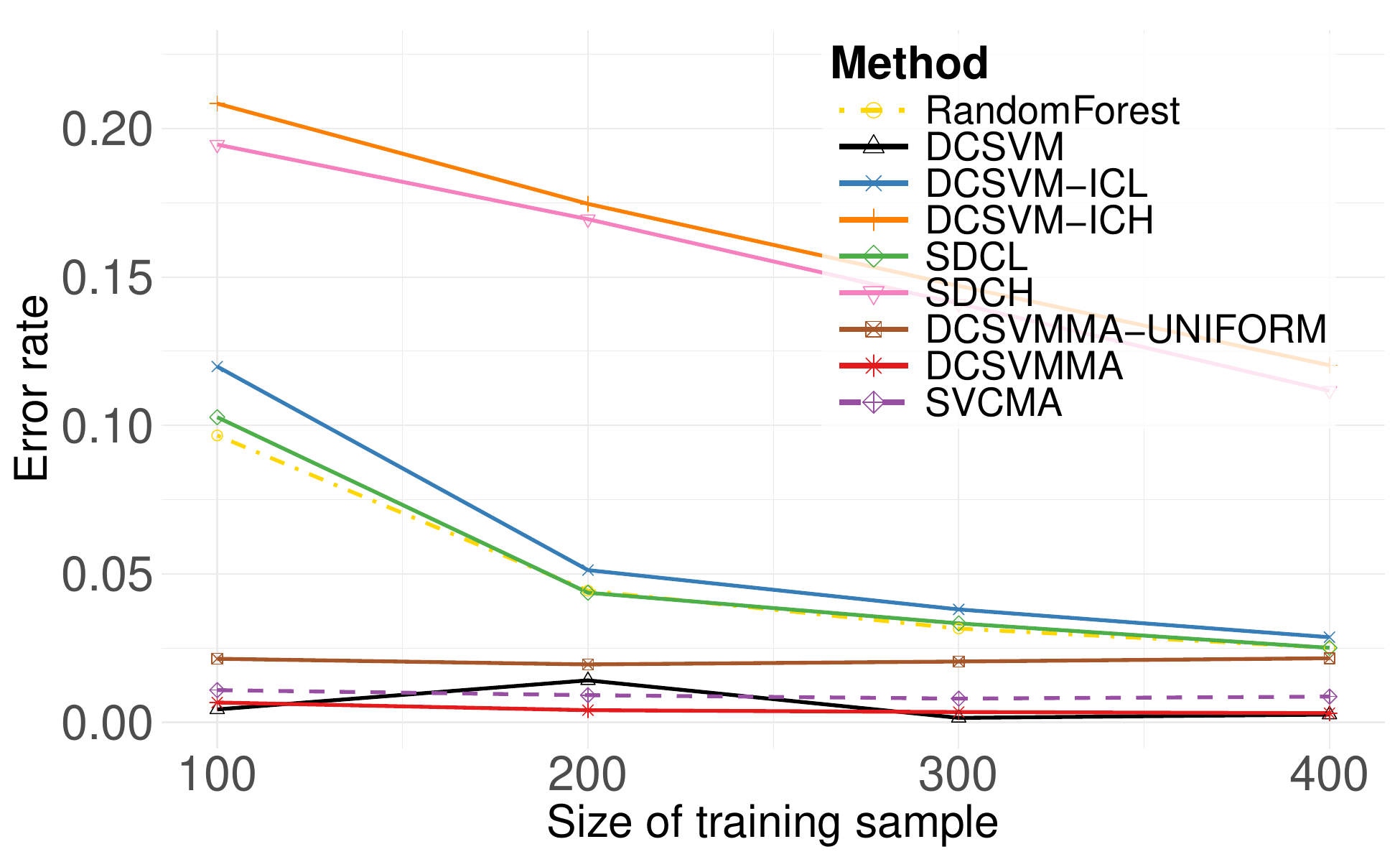}%
    }%

    \par\medskip

    \subfloat[DGP 2, Correctly specified: NSHL]{%
        \includegraphics[width=0.48\textwidth,height=0.18\textheight,keepaspectratio]{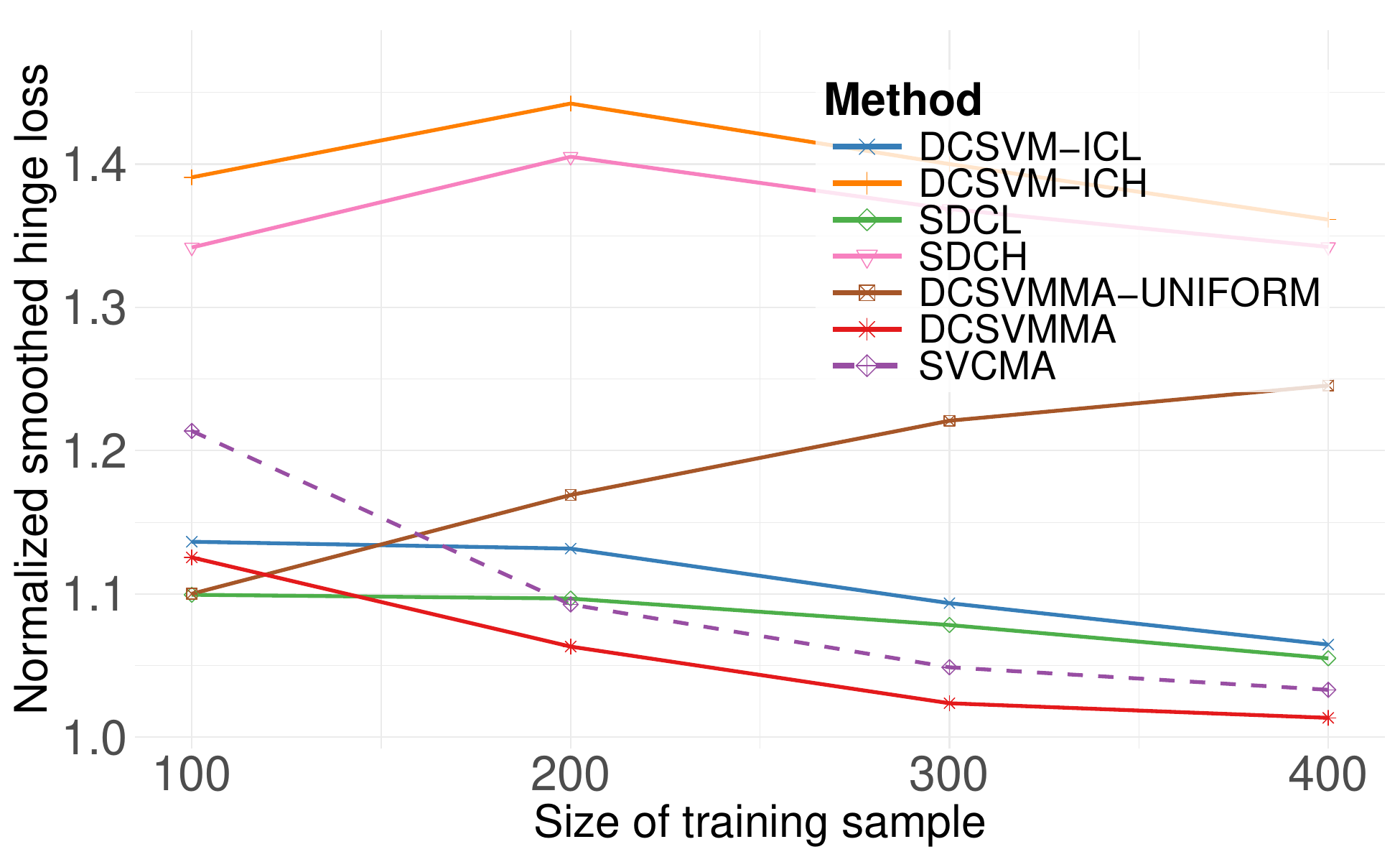}%
    }%
    \hspace{0.02\textwidth}%
    \subfloat[DGP 2, Correctly specified: ER]{%
        \includegraphics[width=0.48\textwidth,height=0.18\textheight,keepaspectratio]{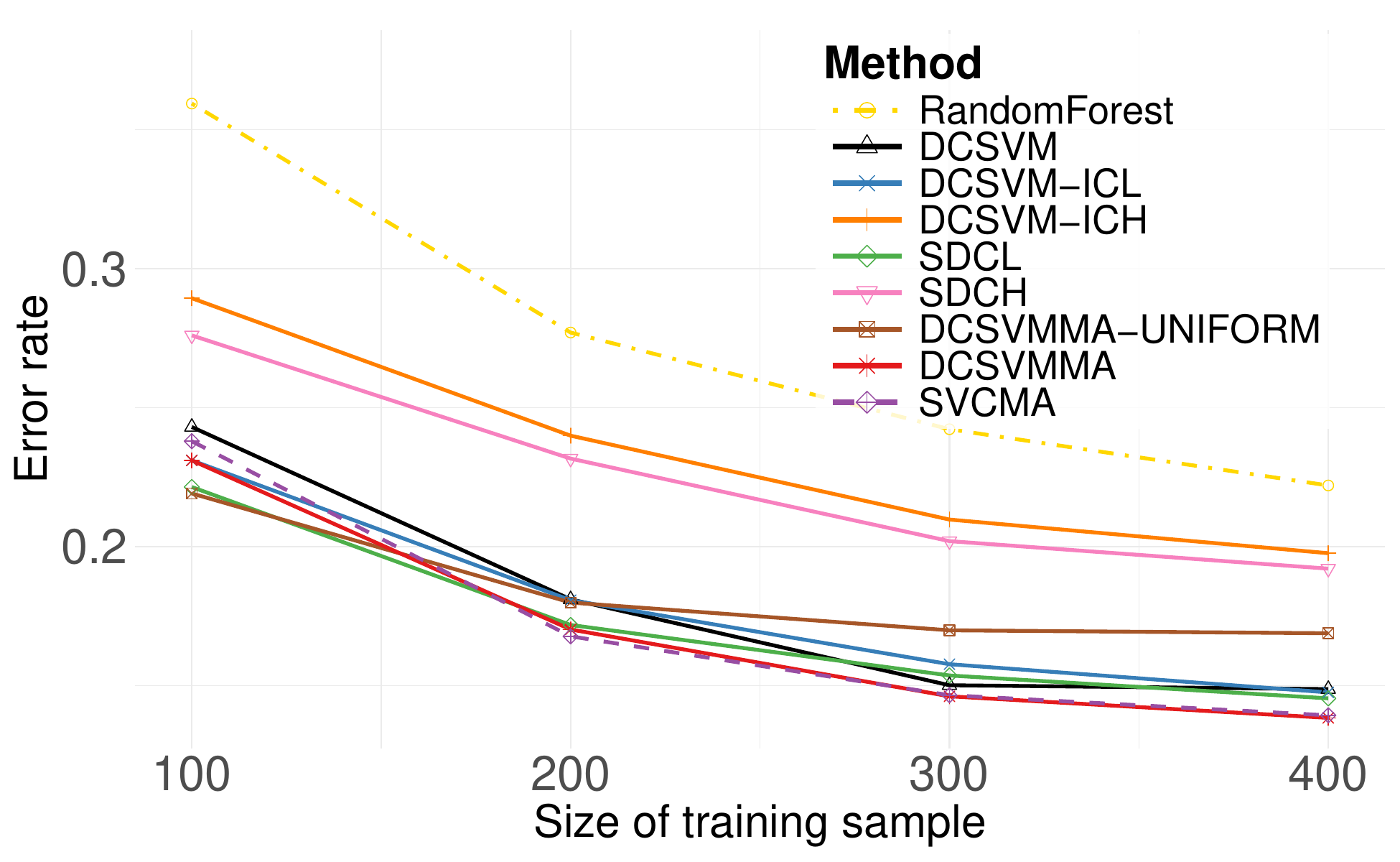}%
    }%

    \par\medskip

    \subfloat[DGP 2, Misspecified: NSHL]{%
        \includegraphics[width=0.48\textwidth,height=0.18\textheight,keepaspectratio]{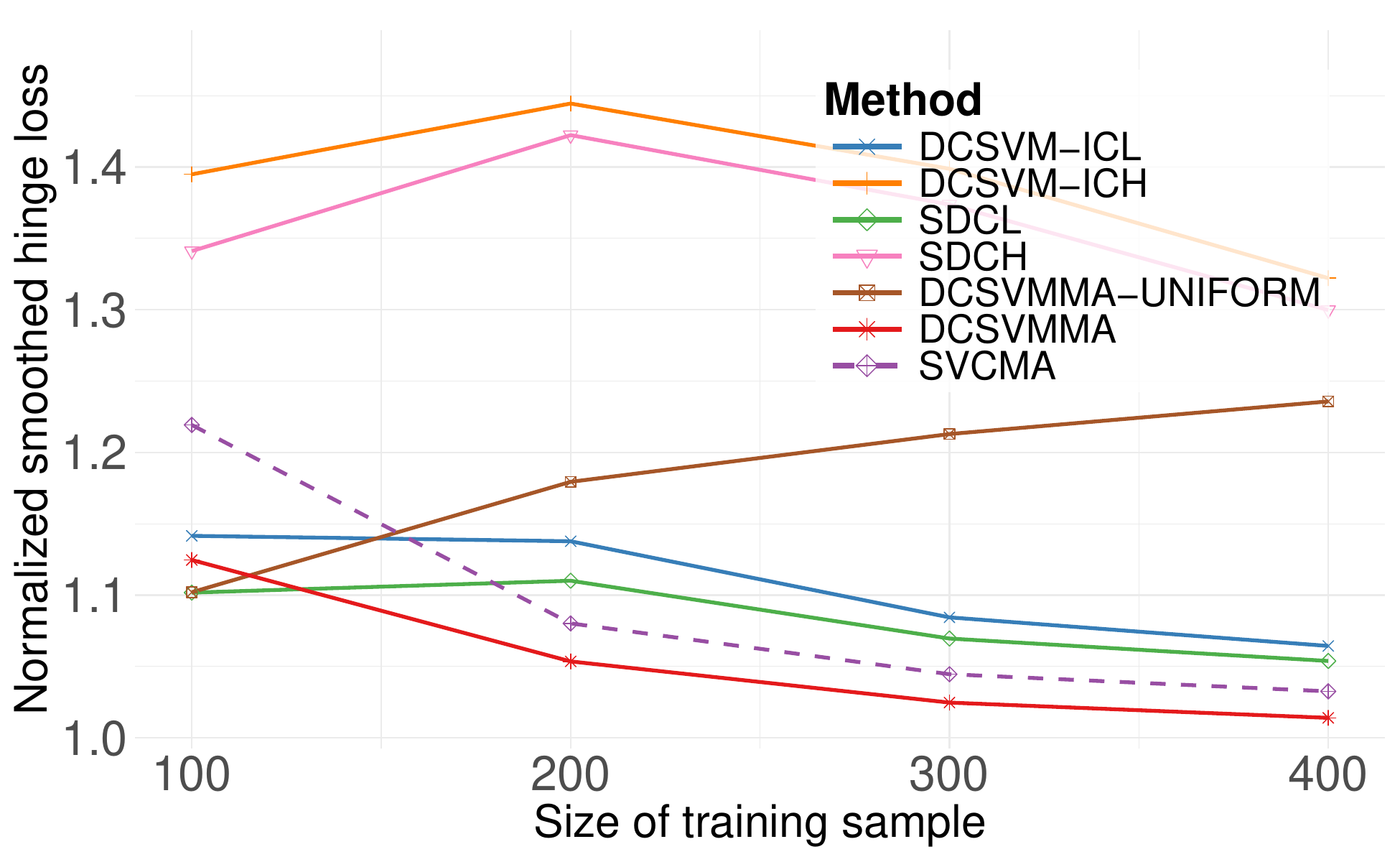}%
    }%
    \hspace{0.02\textwidth}%
    \subfloat[DGP 2, Misspecified: ER]{%
        \includegraphics[width=0.48\textwidth,height=0.18\textheight,keepaspectratio]{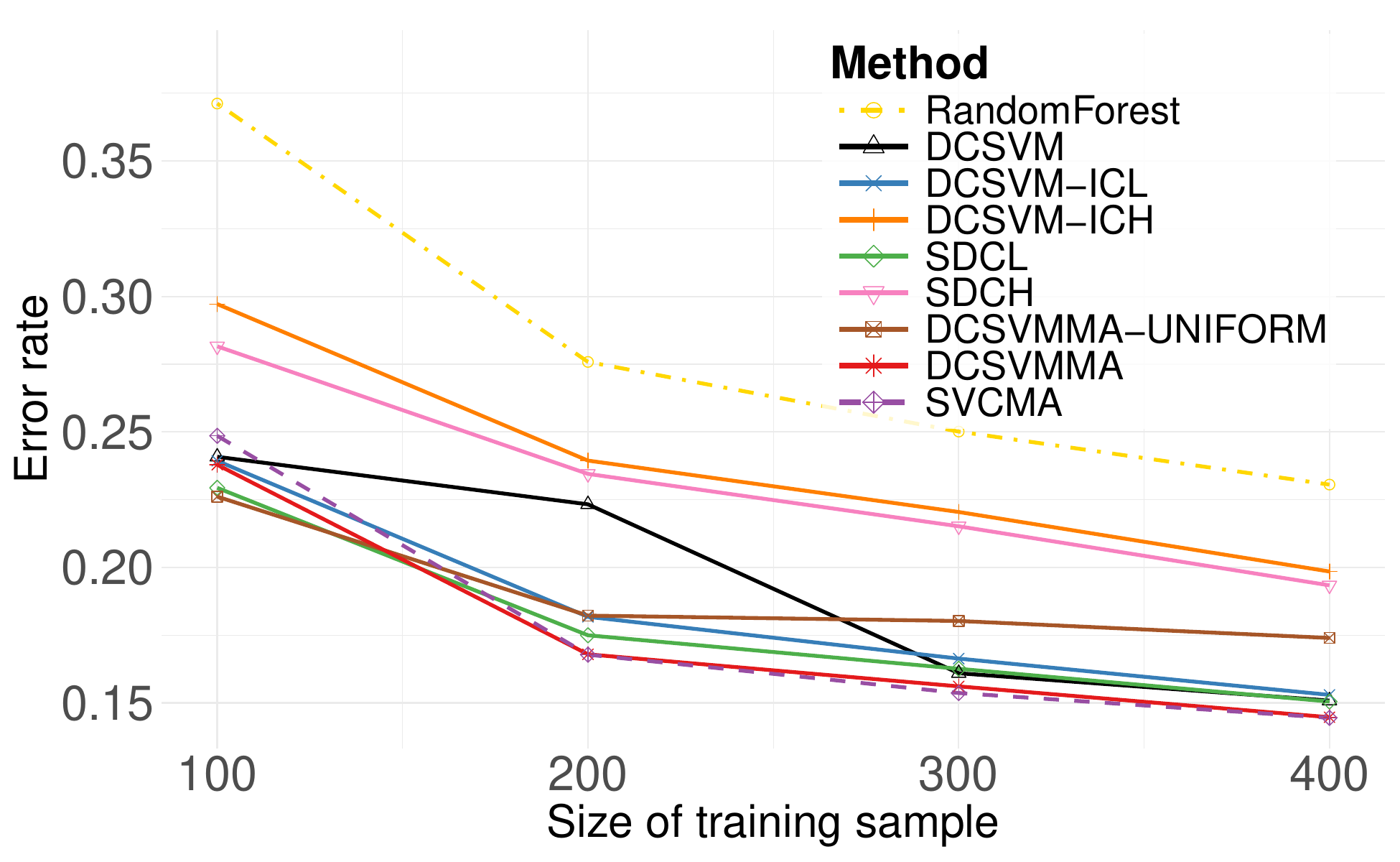}%
    }%

    \caption{%
        Performance using the Gaussian kernel with $C=0.5$ for DCSVMMA. The panels present NSHL and ER for DGP 1
        and DGP 2 under both correctly specified and misspecified settings.
    }
    \label{fig:appendix_gaussian_c05}
\end{figure}

\begin{figure}[p]
    \centering

    \subfloat[DGP 1, Correctly specified\label{fig:appendix_sn_gaussian_dgp1_correct}]{%
        \includegraphics[width=0.48\textwidth]{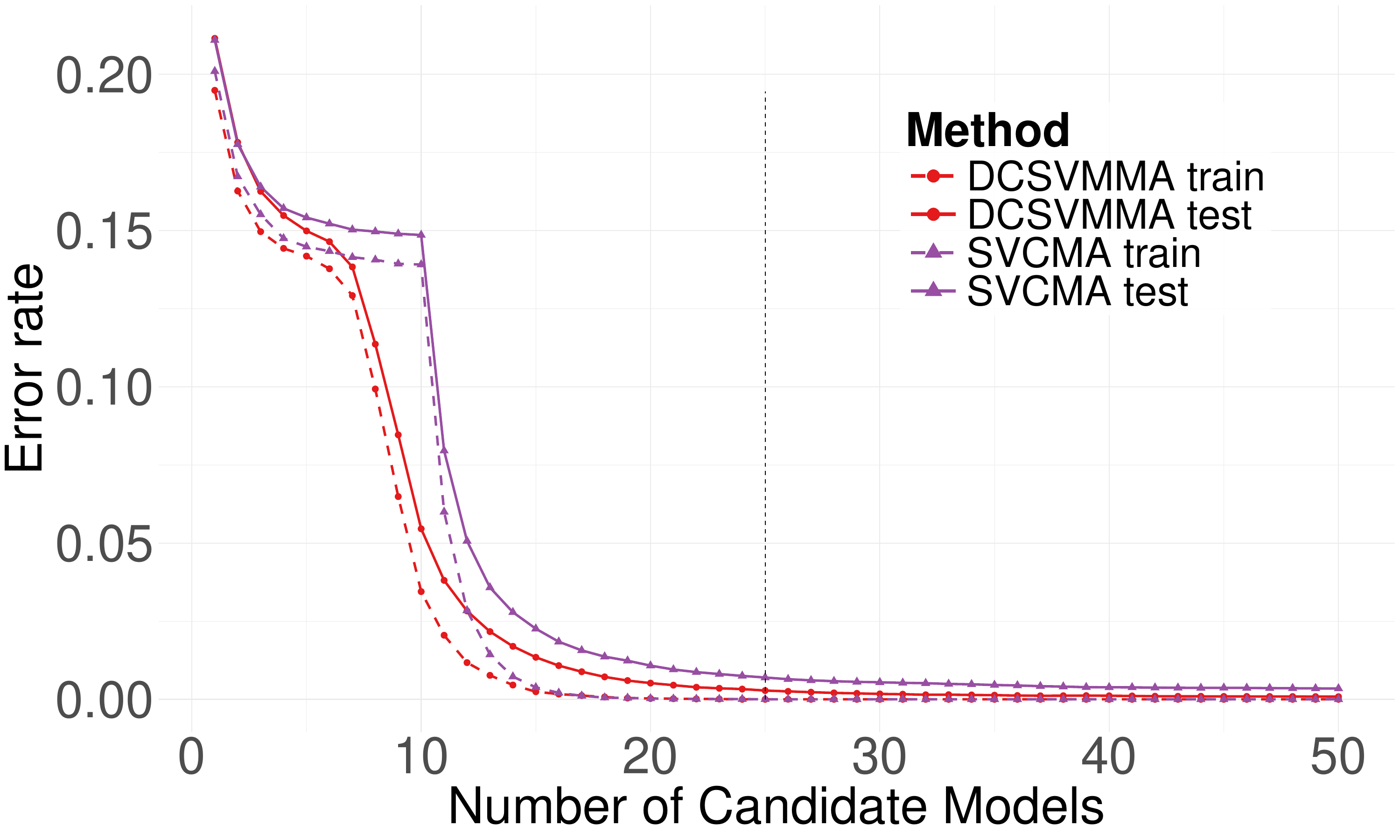}%
    }%
    \hfill
    \subfloat[DGP 1, Misspecified\label{fig:appendix_sn_gaussian_dgp1_misspec}]{%
        \includegraphics[width=0.48\textwidth]{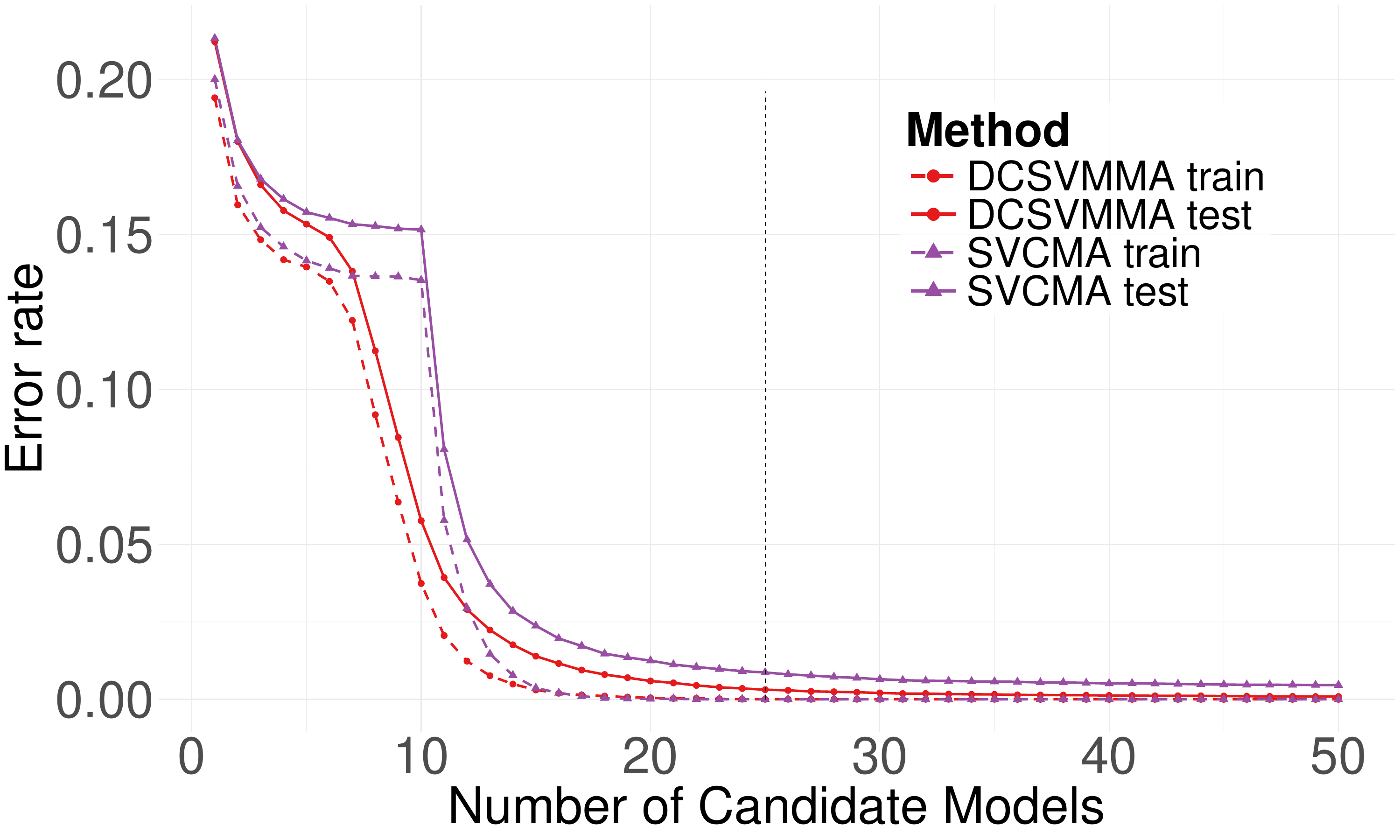}%
    }%

    \par\medskip

    \subfloat[DGP 2, Correctly specified\label{fig:appendix_sn_gaussian_dgp2_correct}]{%
        \includegraphics[width=0.48\textwidth]{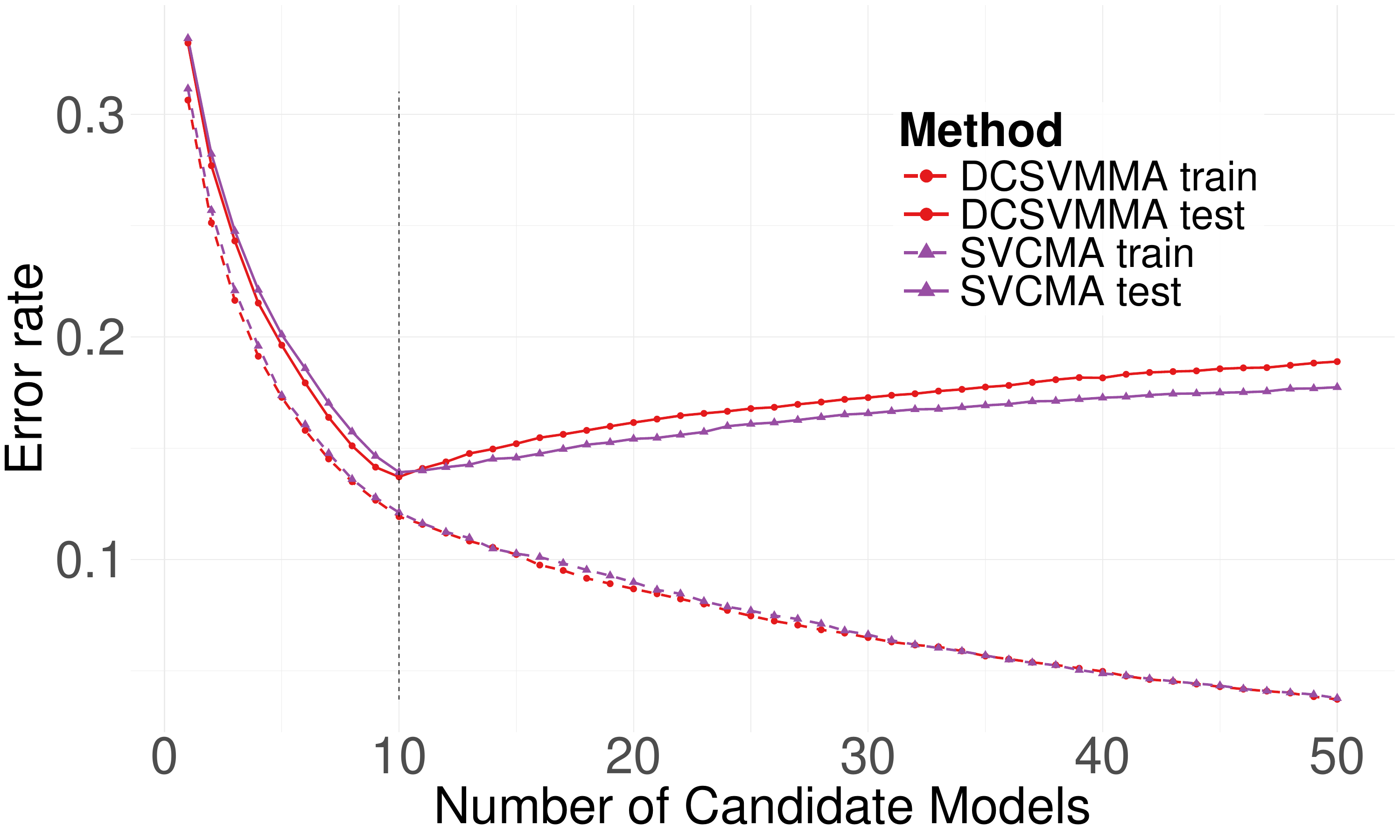}%
    }%
    \hfill
    \subfloat[DGP 2, Misspecified\label{fig:appendix_sn_gaussian_dgp2_misspec}]{%
        \includegraphics[width=0.48\textwidth]{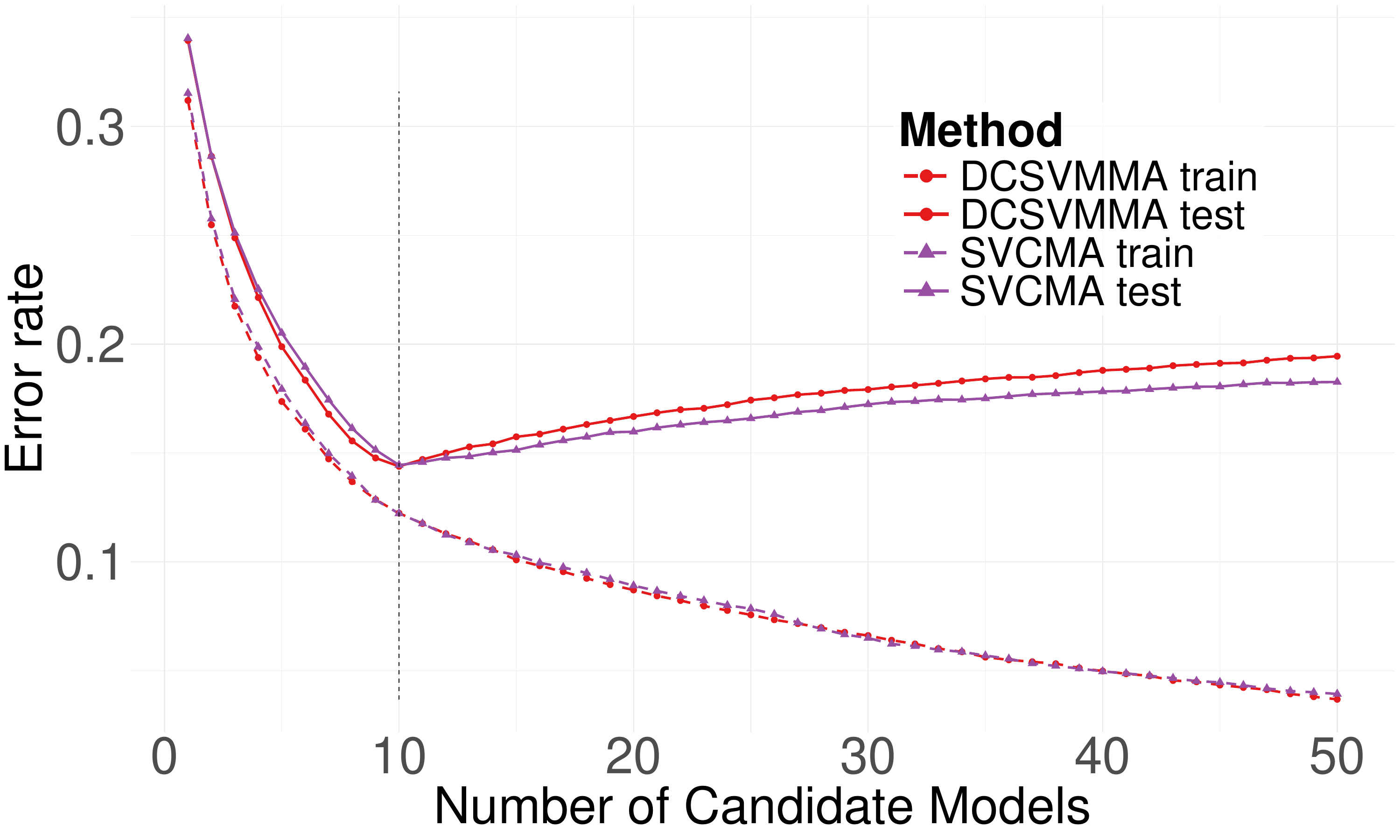}%
    }%

    \caption{%
        Mean training and test classification error rates versus $S_n$ for the four simulation
        scenarios with training sample size $n_{\mathrm{train}}=400$. The Gaussian kernel with
        \(C=1\) is used for DCSVMMA. The vertical line denotes the selected number of candidate
        models \(S_n\).
    }
    \label{fig:appendix_sn_gaussian_c1}
\end{figure}

\begin{figure}[p]
    \centering

    \subfloat[DGP 1, Correctly specified: NSHL]{%
        \includegraphics[width=0.48\textwidth,height=0.18\textheight,keepaspectratio]{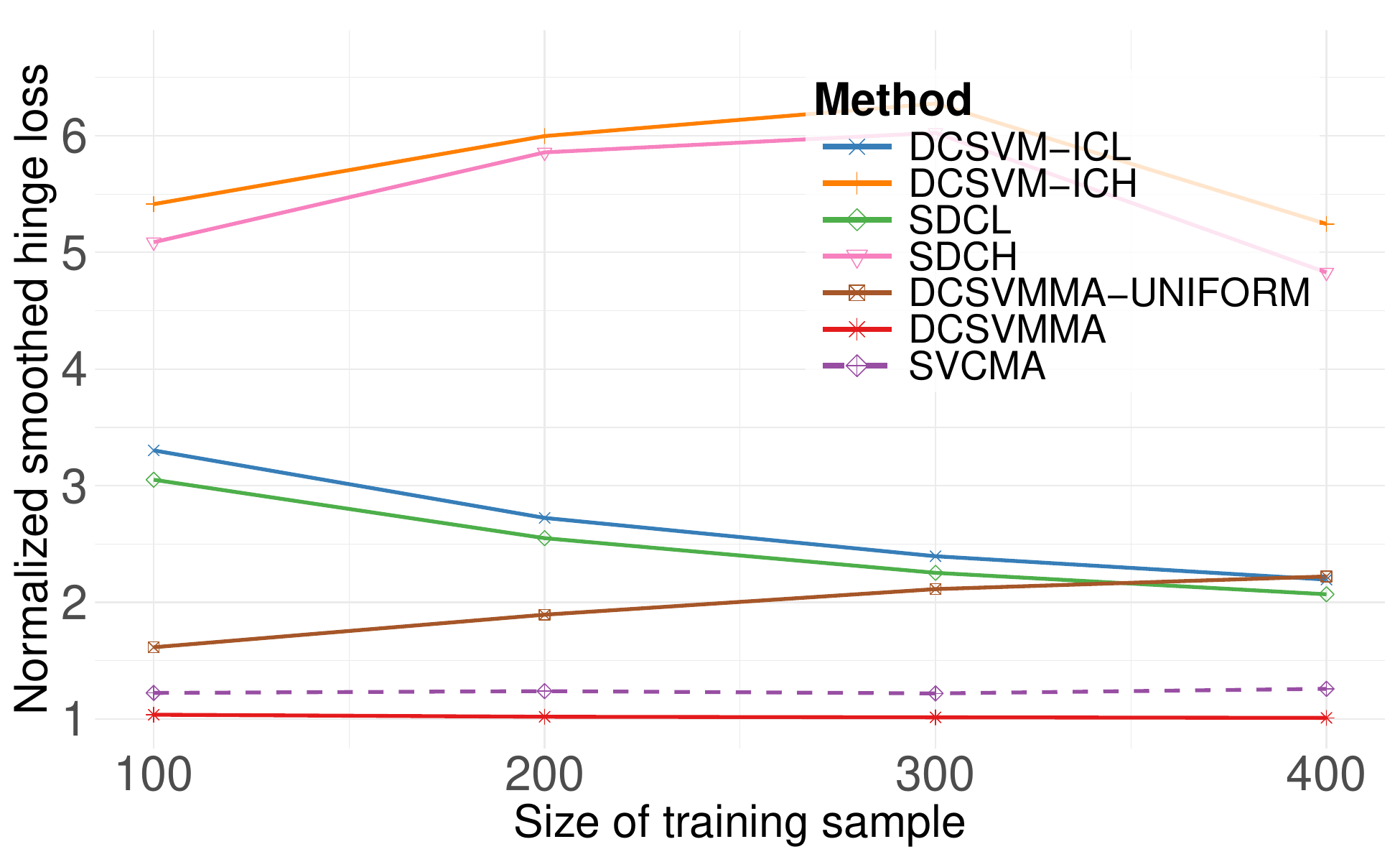}%
    }%
    \hspace{0.02\textwidth}%
    \subfloat[DGP 1, Correctly specified: ER]{%
        \includegraphics[width=0.48\textwidth,height=0.18\textheight,keepaspectratio]{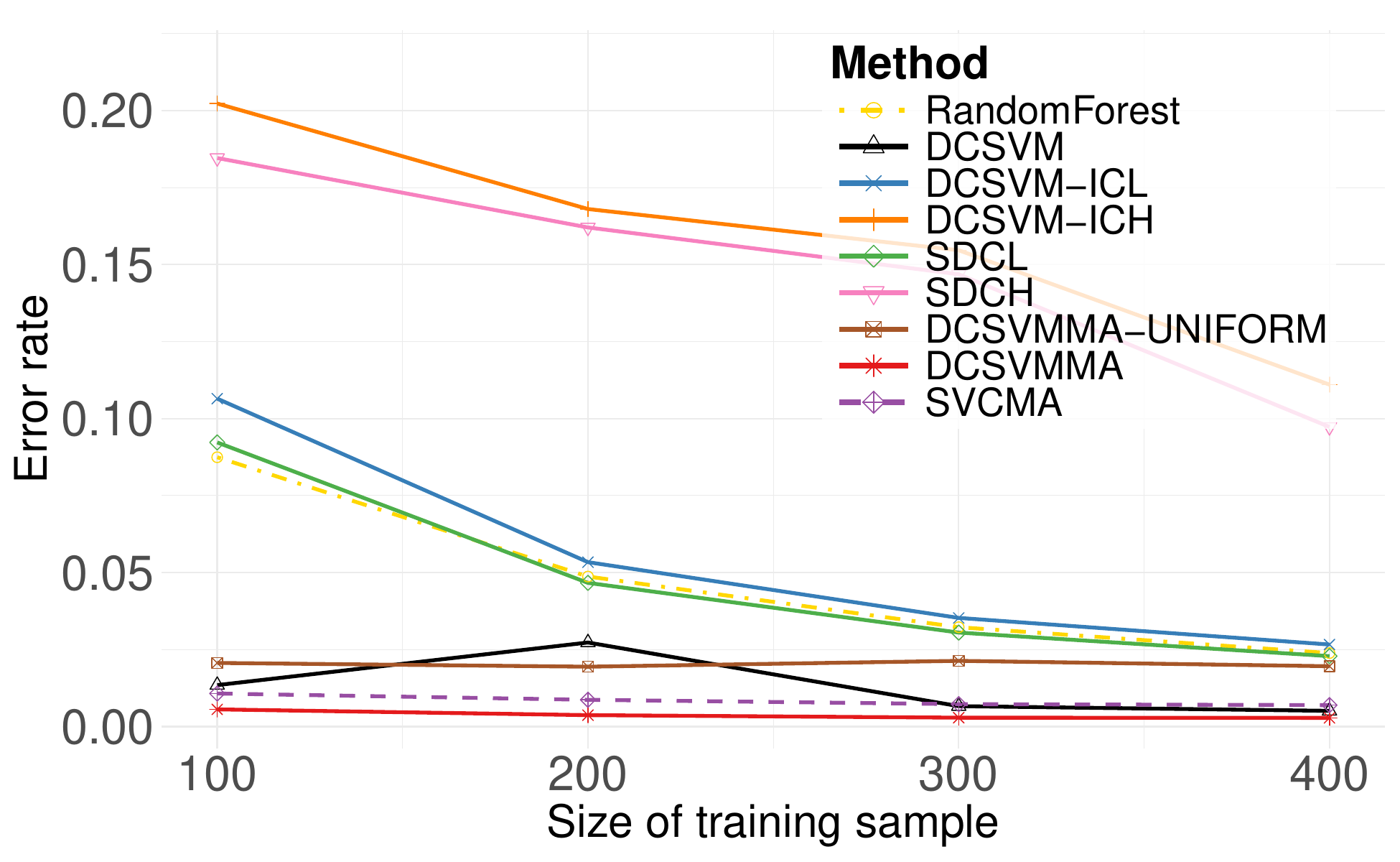}%
    }%

    \par\medskip

    \subfloat[DGP 1, Misspecified: NSHL]{%
        \includegraphics[width=0.48\textwidth,height=0.18\textheight,keepaspectratio]{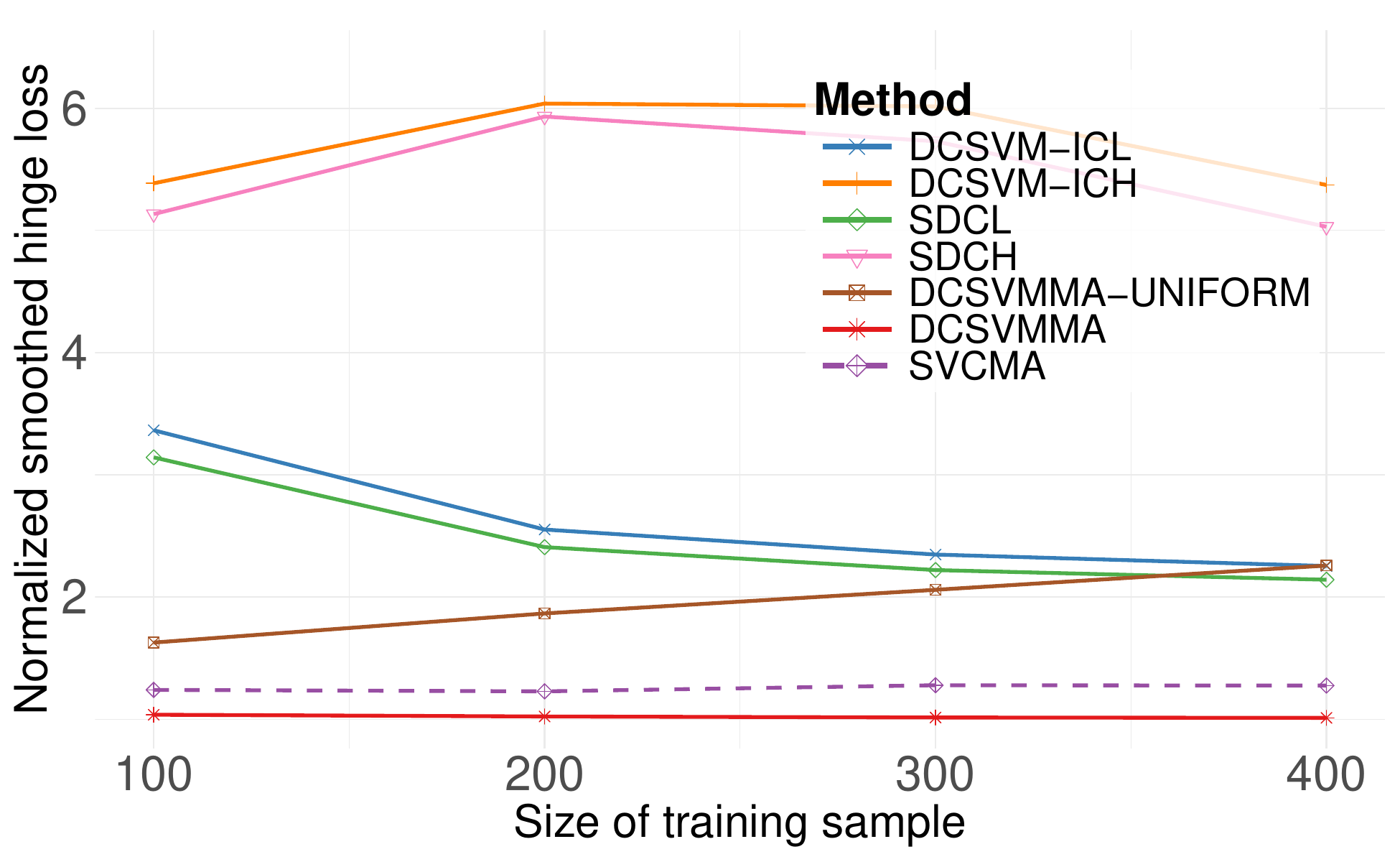}%
    }%
    \hspace{0.02\textwidth}%
    \subfloat[DGP 1, Misspecified: ER]{%
        \includegraphics[width=0.48\textwidth,height=0.18\textheight,keepaspectratio]{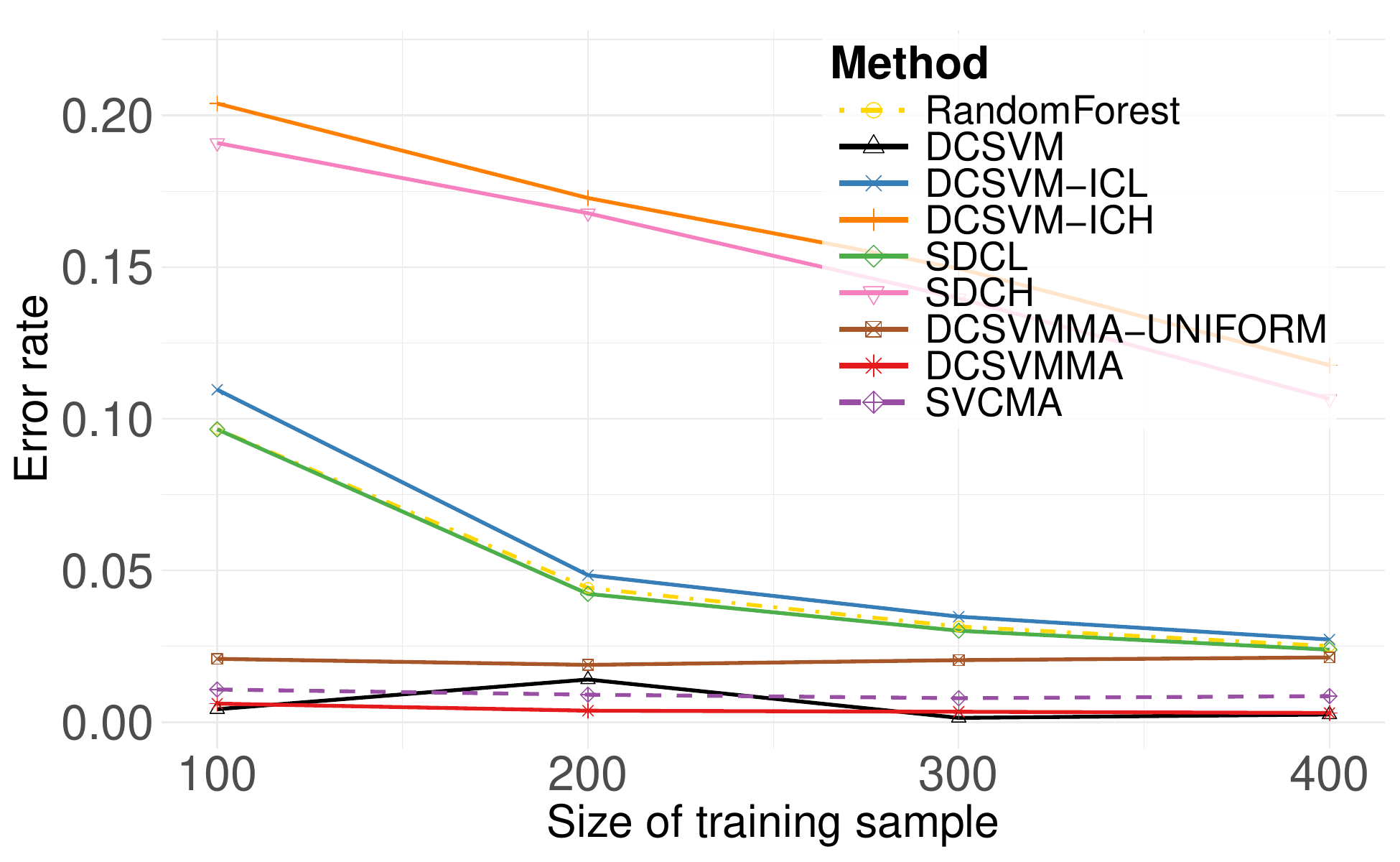}%
    }%

    \par\medskip

    \subfloat[DGP 2, Correctly specified: NSHL]{%
        \includegraphics[width=0.48\textwidth,height=0.18\textheight,keepaspectratio]{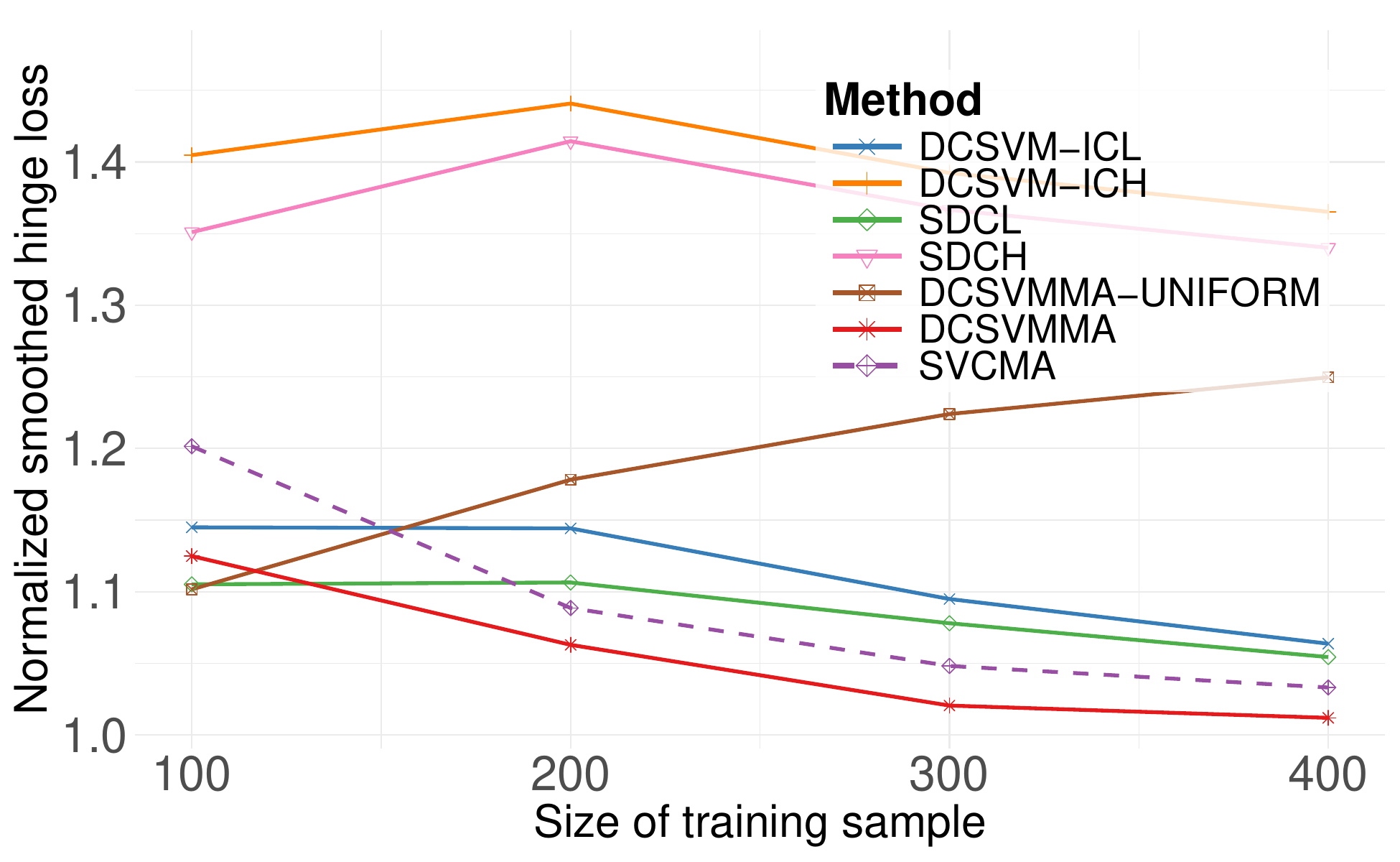}%
    }%
    \hspace{0.02\textwidth}%
    \subfloat[DGP 2, Correctly specified: ER]{%
        \includegraphics[width=0.48\textwidth,height=0.18\textheight,keepaspectratio]{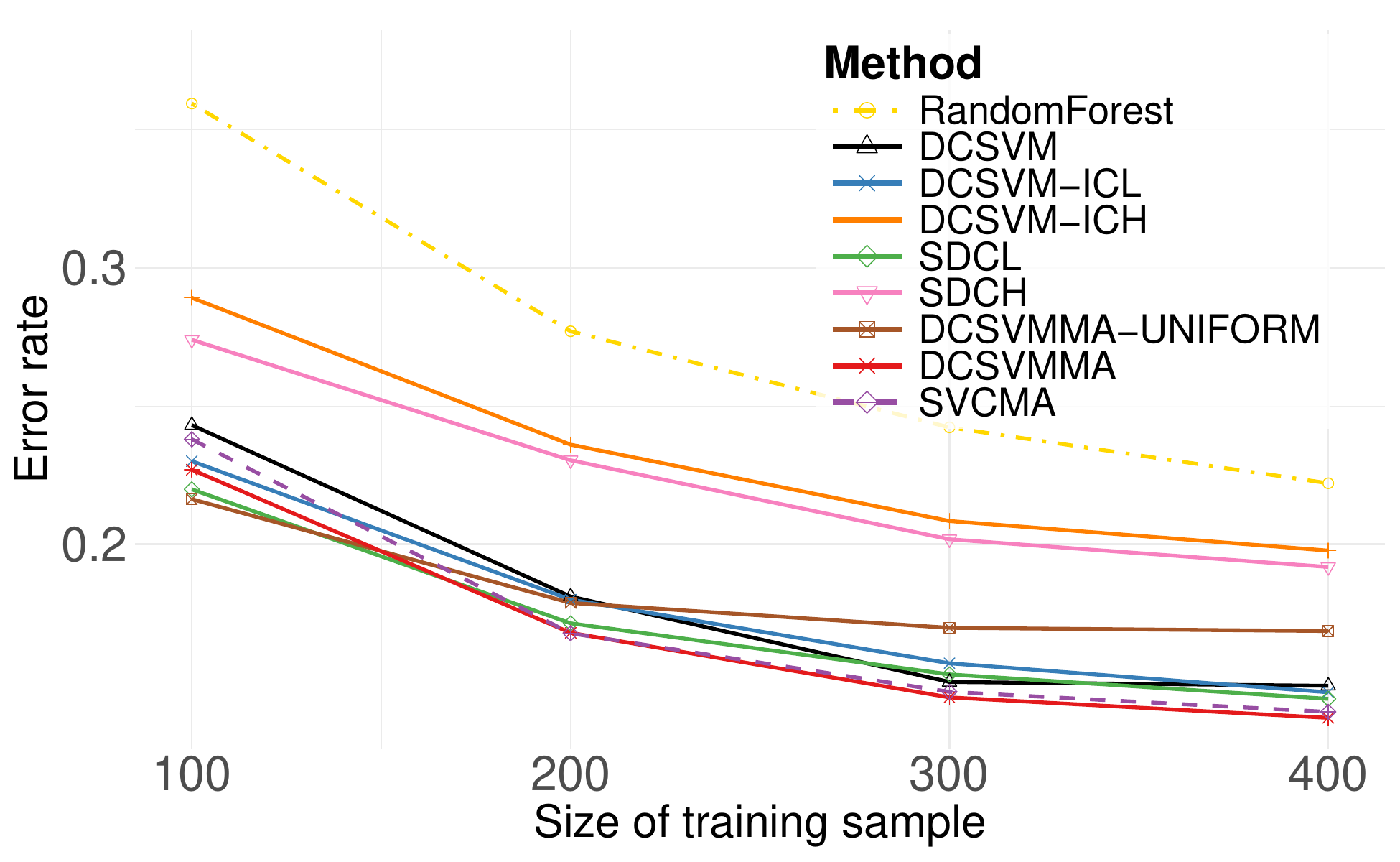}%
    }%

    \par\medskip

    \subfloat[DGP 2, Misspecified: NSHL]{%
        \includegraphics[width=0.48\textwidth,height=0.18\textheight,keepaspectratio]{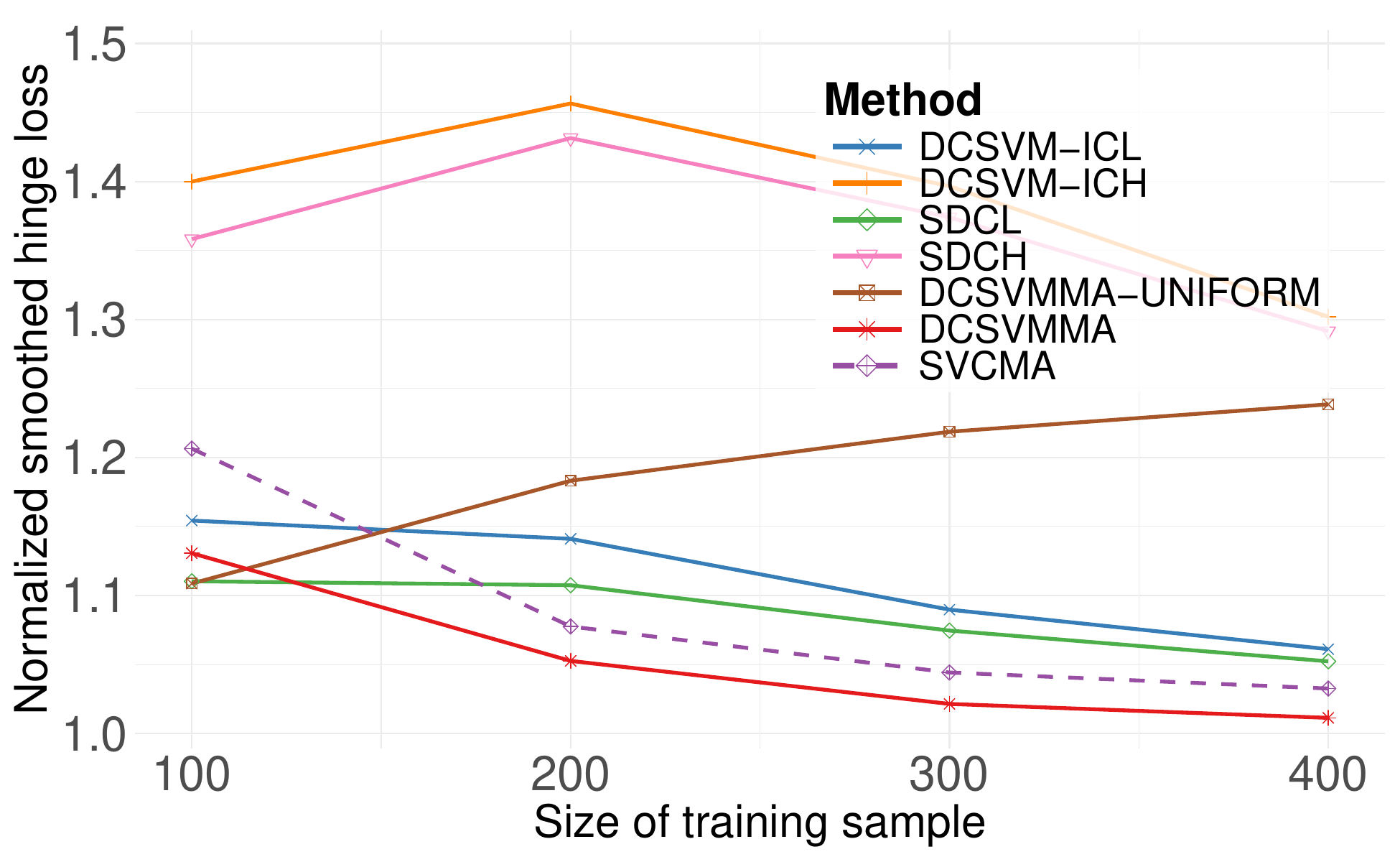}%
    }%
    \hspace{0.02\textwidth}%
    \subfloat[DGP 2, Misspecified: ER]{%
        \includegraphics[width=0.48\textwidth,height=0.18\textheight,keepaspectratio]{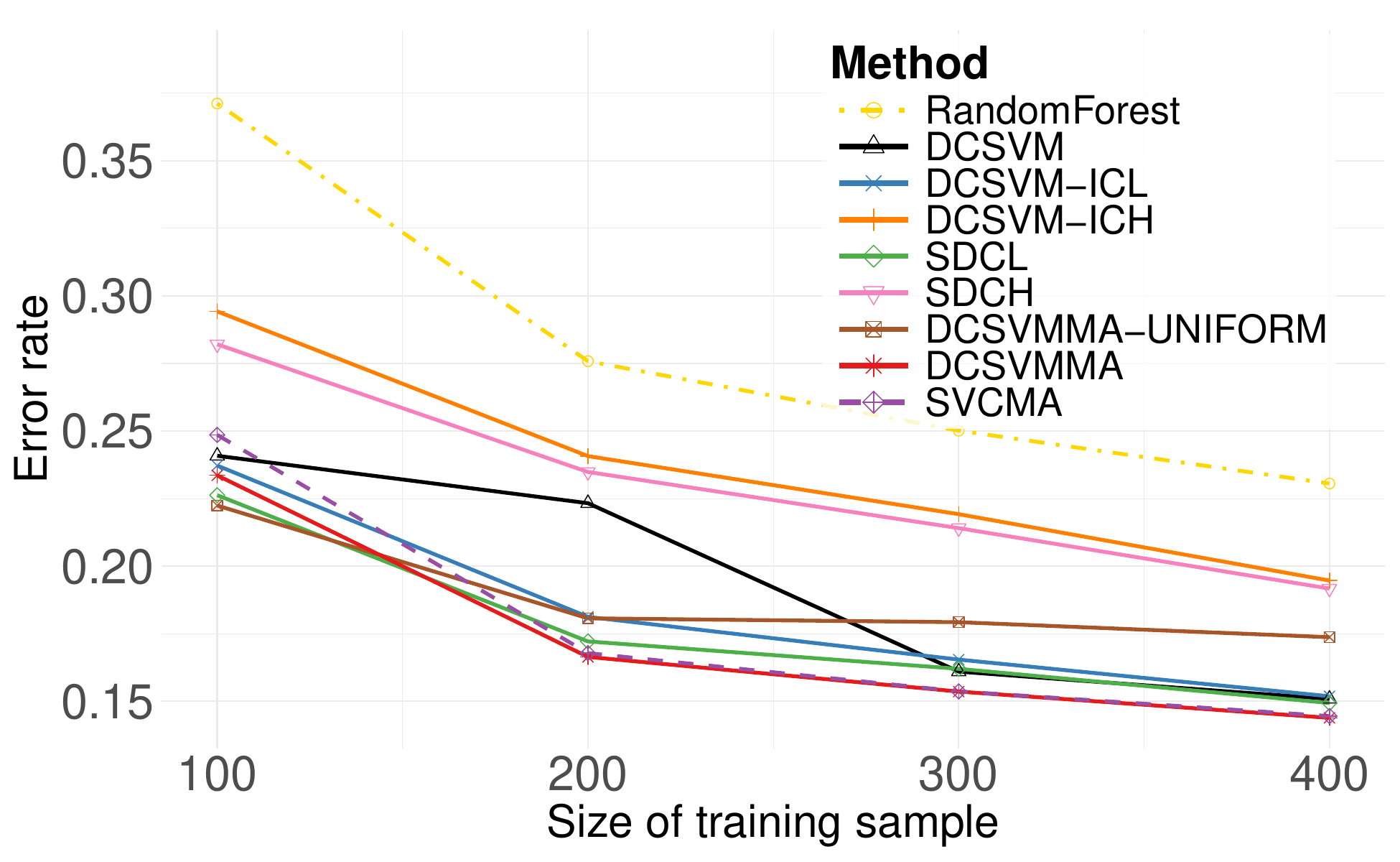}%
    }%

    \caption{%
        Performance using the Gaussian kernel with $C=1$ for DCSVMMA. The panels present NSHL and ER for DGP 1
        and DGP 2 under both correctly specified and misspecified settings.
    }
    \label{fig:appendix_gaussian_c1}
\end{figure}

Figs.~\ref{fig:appendix_sn_ep_c02},~\ref{fig:appendix_sn_ep_c05},~\ref{fig:appendix_sn_gaussian_c02},~\ref{fig:appendix_sn_gaussian_c05} and \ref{fig:appendix_sn_gaussian_c1} for selecting the number of candidate models report mean training and test ER plotted against \(S_n\) with \(n_{\mathrm{train}}=400\). Figs.~\ref{fig:appendix_ep_c02},~\ref{fig:appendix_ep_c05},~\ref{fig:appendix_gaussian_c02},~\ref{fig:appendix_gaussian_c05} and \ref{fig:appendix_gaussian_c1} report NSHL for seven methods and ER for all nine competing methods, including DCSVM, averaged over 100 independent replications. The comparative performance is broadly similar to that in the main text. Under DGP 1, DCSVMMA consistently achieves the lowest NSHL and generally provides low ER, with an advantage over DCSVM in most small-sample settings. Under DGP 2, DCSVMMA and SVCMA yield similar ER, while DCSVMMA generally achieves the lowest or nearly lowest NSHL. Other methods remain competitive in some settings, particularly at smaller sample sizes. Overall, these results show that DCSVMMA performs favorably across the kernel and bandwidth settings considered.

Tables~\ref{tab:appendix_sim_time_c02} and~\ref{tab:appendix_sim_time_c05} report running times under $C=0.2$ and $C=0.5$, supplementing the $C=1$ results in the main text. Under both bandwidth settings, DCSVMMA with the Epanechnikov kernel is consistently faster than its Gaussian-kernel counterpart and SVCMA across all four simulation scenarios. The relative running times of Gaussian-kernel DCSVMMA and SVCMA vary across settings. Together with the predictive results, these findings confirm that Epanechnikov-kernel DCSVMMA maintains a computational advantage while providing competitive predictive performance across the bandwidth settings considered.

\clearpage

\begin{table}[!t]
    \centering

    \small
    \caption{%
        Running times (seconds) for DCSVMMA using the Epanechnikov and Gaussian kernels with
        \(C=0.2\), and for SVCMA, across the four simulation scenarios. Values are reported as mean
        \(\pm\) standard deviation over 100 independent replications.
    }
    \label{tab:appendix_sim_time_c02}

    \resizebox{\textwidth}{!}{%
        \begin{tabular}{l cccc}
            \toprule
            Method & $n_{\mathrm{train}}=100$ & $n_{\mathrm{train}}=200$ & $n_{\mathrm{train}}=300$ & $n_{\mathrm{train}}=400$ \\
            \midrule
            \multicolumn{5}{l}{\textbf{DGP 1: Correctly specified}} \\
            DCSVMMA (Epanechnikov) & 0.2490 $\pm$ 0.0724 & 0.3563 $\pm$ 0.0657 & 1.0947 $\pm$ 0.3779 & 0.6500 $\pm$ 0.1347 \\
            DCSVMMA (Gaussian) & 0.9512 $\pm$ 0.1352 & 4.1451 $\pm$ 1.4603 & 5.7616 $\pm$ 1.7427 & 4.3383 $\pm$ 0.5661 \\
            SVCMA & 2.1126 $\pm$ 0.8715 & 1.4999 $\pm$ 0.1578 & 3.9089 $\pm$ 1.4610 & 2.4028 $\pm$ 0.2114 \\
            \addlinespace[0.6em]
            \multicolumn{5}{l}{\textbf{DGP 1: Misspecified}} \\
            DCSVMMA (Epanechnikov) & 0.5218 $\pm$ 0.2098 & 0.7441 $\pm$ 0.3182 & 0.5119 $\pm$ 0.1269 & 0.6355 $\pm$ 0.1207 \\
            DCSVMMA (Gaussian) & 0.9541 $\pm$ 0.1393 & 3.8184 $\pm$ 1.5503 & 3.1750 $\pm$ 0.3819 & 4.3942 $\pm$ 0.5179 \\
            SVCMA & 1.0471 $\pm$ 0.1293 & 2.9605 $\pm$ 1.1691 & 2.0219 $\pm$ 0.2144 & 2.4003 $\pm$ 0.1912 \\
            \addlinespace[0.6em]
            \multicolumn{5}{l}{\textbf{DGP 2: Correctly specified}} \\
            DCSVMMA (Epanechnikov) & 0.1069 $\pm$ 0.0326 & 0.2148 $\pm$ 0.0601 & 0.3310 $\pm$ 0.0800 & 0.4984 $\pm$ 0.0981 \\
            DCSVMMA (Gaussian) & 0.5367 $\pm$ 0.0751 & 1.5947 $\pm$ 0.2519 & 5.2005 $\pm$ 1.9740 & 4.6244 $\pm$ 0.7016 \\
            SVCMA & 3.0476 $\pm$ 1.3044 & 2.9852 $\pm$ 0.3123 & 4.2339 $\pm$ 0.3380 & 5.2811 $\pm$ 0.3459 \\
            \addlinespace[0.6em]
            \multicolumn{5}{l}{\textbf{DGP 2: Misspecified}} \\
            DCSVMMA (Epanechnikov) & 0.2182 $\pm$ 0.0928 & 0.4319 $\pm$ 0.2019 & 0.3281 $\pm$ 0.0421 & 0.9639 $\pm$ 0.3170 \\
            DCSVMMA (Gaussian) & 0.5335 $\pm$ 0.0983 & 3.1744 $\pm$ 1.2960 & 3.0703 $\pm$ 0.5743 & 6.5911 $\pm$ 2.1302 \\
            SVCMA & 3.2181 $\pm$ 1.3844 & 2.9700 $\pm$ 0.2757 & 4.2324 $\pm$ 0.4235 & 9.9104 $\pm$ 2.2017 \\
            \bottomrule
        \end{tabular}%
    }
\end{table}

\begin{table}[!t]
    \centering

    \small
    \caption{%
        Running times (seconds) for DCSVMMA using the Epanechnikov and Gaussian kernels with
        \(C=0.5\), and for SVCMA, across the four simulation scenarios. Values are reported as mean
        \(\pm\) standard deviation over 100 independent replications.
    }
    \label{tab:appendix_sim_time_c05}

    \resizebox{\textwidth}{!}{%
        \begin{tabular}{l cccc}
            \toprule
            Method & $n_{\mathrm{train}}=100$ & $n_{\mathrm{train}}=200$ & $n_{\mathrm{train}}=300$ & $n_{\mathrm{train}}=400$ \\
            \midrule
            \multicolumn{5}{l}{\textbf{DGP 1: Correctly specified}} \\
            DCSVMMA (Epanechnikov) & 0.2359 $\pm$ 0.0846 & 0.3440 $\pm$ 0.0992 & 0.9208 $\pm$ 0.3106 & 0.5593 $\pm$ 0.1342 \\
            DCSVMMA (Gaussian) & 0.8032 $\pm$ 0.1064 & 3.4525 $\pm$ 1.3601 & 5.6987 $\pm$ 1.9086 & 4.2725 $\pm$ 0.4679 \\
            SVCMA & 2.1126 $\pm$ 0.8715 & 1.4999 $\pm$ 0.1578 & 3.9089 $\pm$ 1.4610 & 2.4028 $\pm$ 0.2114 \\
            \addlinespace[0.6em]
            \multicolumn{5}{l}{\textbf{DGP 1: Misspecified}} \\
            DCSVMMA (Epanechnikov) & 0.4947 $\pm$ 0.1753 & 0.6994 $\pm$ 0.2491 & 0.4455 $\pm$ 0.1370 & 0.5460 $\pm$ 0.1393 \\
            DCSVMMA (Gaussian) & 0.8256 $\pm$ 0.1343 & 3.4610 $\pm$ 1.4852 & 3.0052 $\pm$ 0.3585 & 4.2877 $\pm$ 0.5344 \\
            SVCMA & 1.0471 $\pm$ 0.1293 & 2.9605 $\pm$ 1.1691 & 2.0219 $\pm$ 0.2144 & 2.4003 $\pm$ 0.1912 \\
            \addlinespace[0.6em]
            \multicolumn{5}{l}{\textbf{DGP 2: Correctly specified}} \\
            DCSVMMA (Epanechnikov) & 0.0960 $\pm$ 0.0349 & 0.1849 $\pm$ 0.0675 & 0.2935 $\pm$ 0.1007 & 0.4489 $\pm$ 0.1329 \\
            DCSVMMA (Gaussian) & 0.4530 $\pm$ 0.1027 & 1.3353 $\pm$ 0.1871 & 4.5061 $\pm$ 1.7745 & 4.0490 $\pm$ 0.6087 \\
            SVCMA & 3.0476 $\pm$ 1.3044 & 2.9852 $\pm$ 0.3123 & 4.2339 $\pm$ 0.3380 & 5.2811 $\pm$ 0.3459 \\
            \addlinespace[0.6em]
            \multicolumn{5}{l}{\textbf{DGP 2: Misspecified}} \\
            DCSVMMA (Epanechnikov) & 0.1905 $\pm$ 0.0800 & 0.3745 $\pm$ 0.1712 & 0.3001 $\pm$ 0.1126 & 0.7597 $\pm$ 0.2879 \\
            DCSVMMA (Gaussian) & 0.4417 $\pm$ 0.0776 & 2.4194 $\pm$ 1.1657 & 2.7065 $\pm$ 0.4640 & 5.8825 $\pm$ 2.1008 \\
            SVCMA & 3.2181 $\pm$ 1.3844 & 2.9700 $\pm$ 0.2757 & 4.2324 $\pm$ 0.4235 & 9.9104 $\pm$ 2.2017 \\
            \bottomrule
        \end{tabular}%
    }
\end{table}

\clearpage

\setcounter{figure}{0}
\renewcommand{\thefigure}{F\arabic{figure}}
\renewcommand{\theHfigure}{F.\arabic{figure}}

\setcounter{table}{0}
\renewcommand{\thetable}{F\arabic{table}}
\renewcommand{\theHtable}{F.\arabic{table}}

\subsection{Additional  Consistency Analysis for Weight Estimator}
\label{subsec:appendix_weight_consistency}

\begin{figure}[!t]
    \centering

    \subfloat[DGP 1\label{fig:appendix_theorem2_ep_c02_dgp1}]{%
        \includegraphics[width=0.48\textwidth]{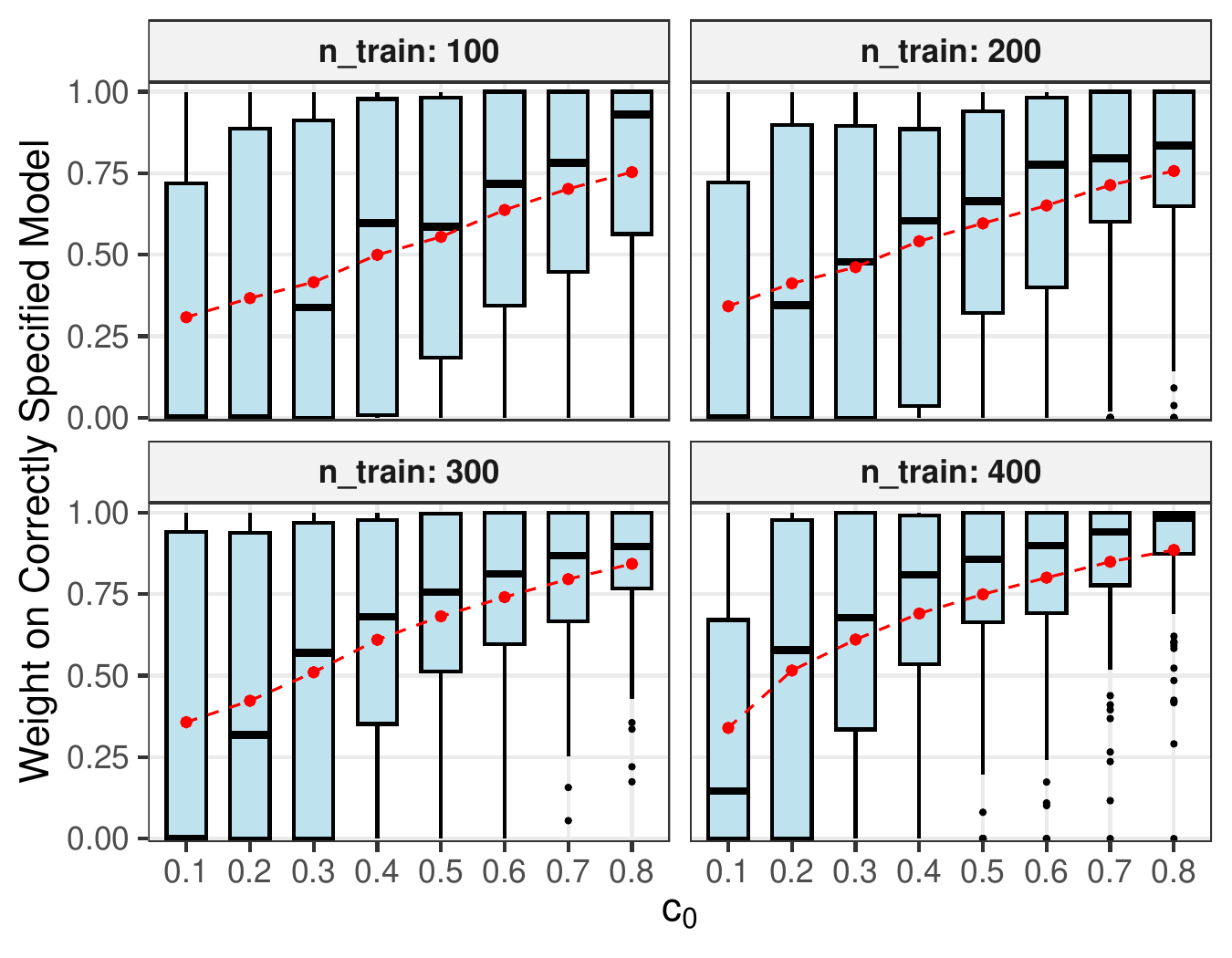}%
    }%
    \hfill
    \subfloat[DGP 2\label{fig:appendix_theorem2_ep_c02_dgp2}]{%
        \includegraphics[width=0.48\textwidth]{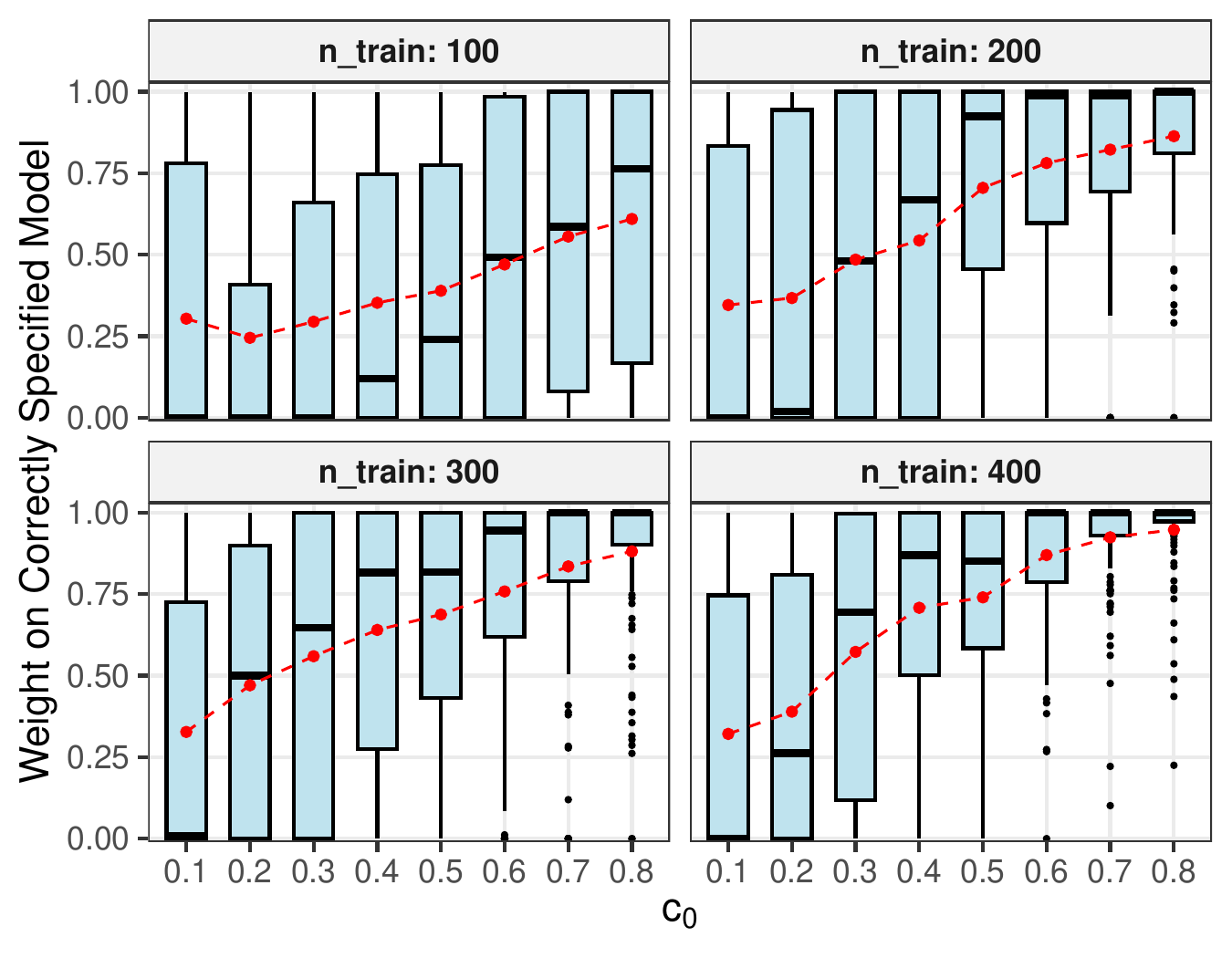}%
    }%

    \caption{%
        Estimated weight assigned to the correctly specified candidate model for DCSVMMA using the
        Epanechnikov kernel with $C=0.2$, under DGP 1 and DGP 2. Each boxplot is based on 100
        independent replications, and the red dashed points represent the mean estimated weights.
    }
    \label{fig:appendix_theorem2_ep_c02}
\end{figure}

\begin{figure}[!t]
    \centering

    \subfloat[DGP 1\label{fig:appendix_theorem2_ep_c05_dgp1}]{%
        \includegraphics[width=0.48\textwidth]{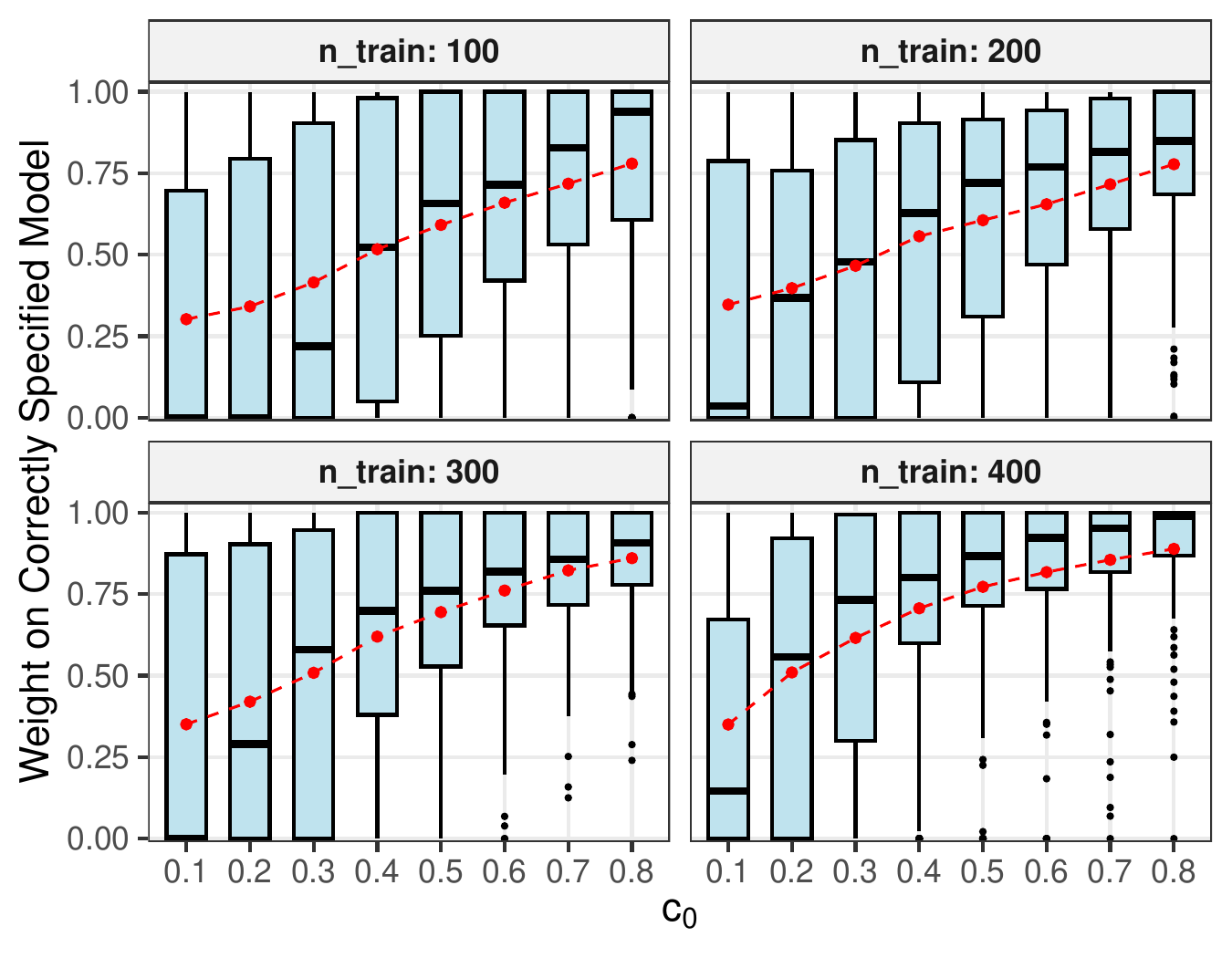}%
    }%
    \hfill
    \subfloat[DGP 2\label{fig:appendix_theorem2_ep_c05_dgp2}]{%
        \includegraphics[width=0.48\textwidth]{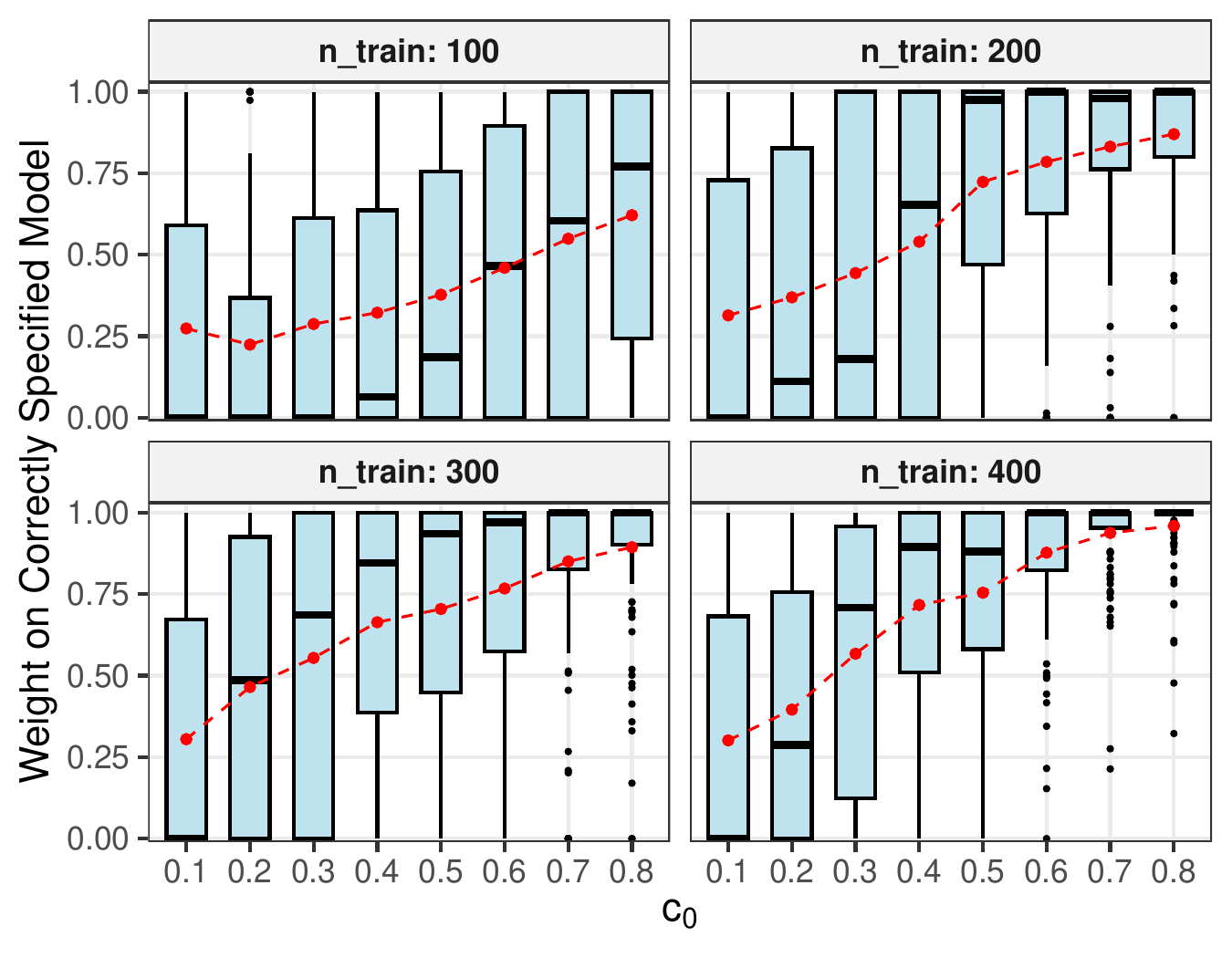}%
    }%

    \caption{%
        Estimated weight assigned to the correctly specified candidate model for DCSVMMA using the
        Epanechnikov kernel with $C=0.5$, under DGP 1 and DGP 2. Each boxplot is based on 100
        independent replications, and the red dashed points represent the mean estimated weights.
    }
    \label{fig:appendix_theorem2_ep_c05}
\end{figure}

\begin{figure}[!t]
    \centering

    \subfloat[DGP 1\label{fig:appendix_theorem2_gaussian_c02_dgp1}]{%
        \includegraphics[width=0.48\textwidth]{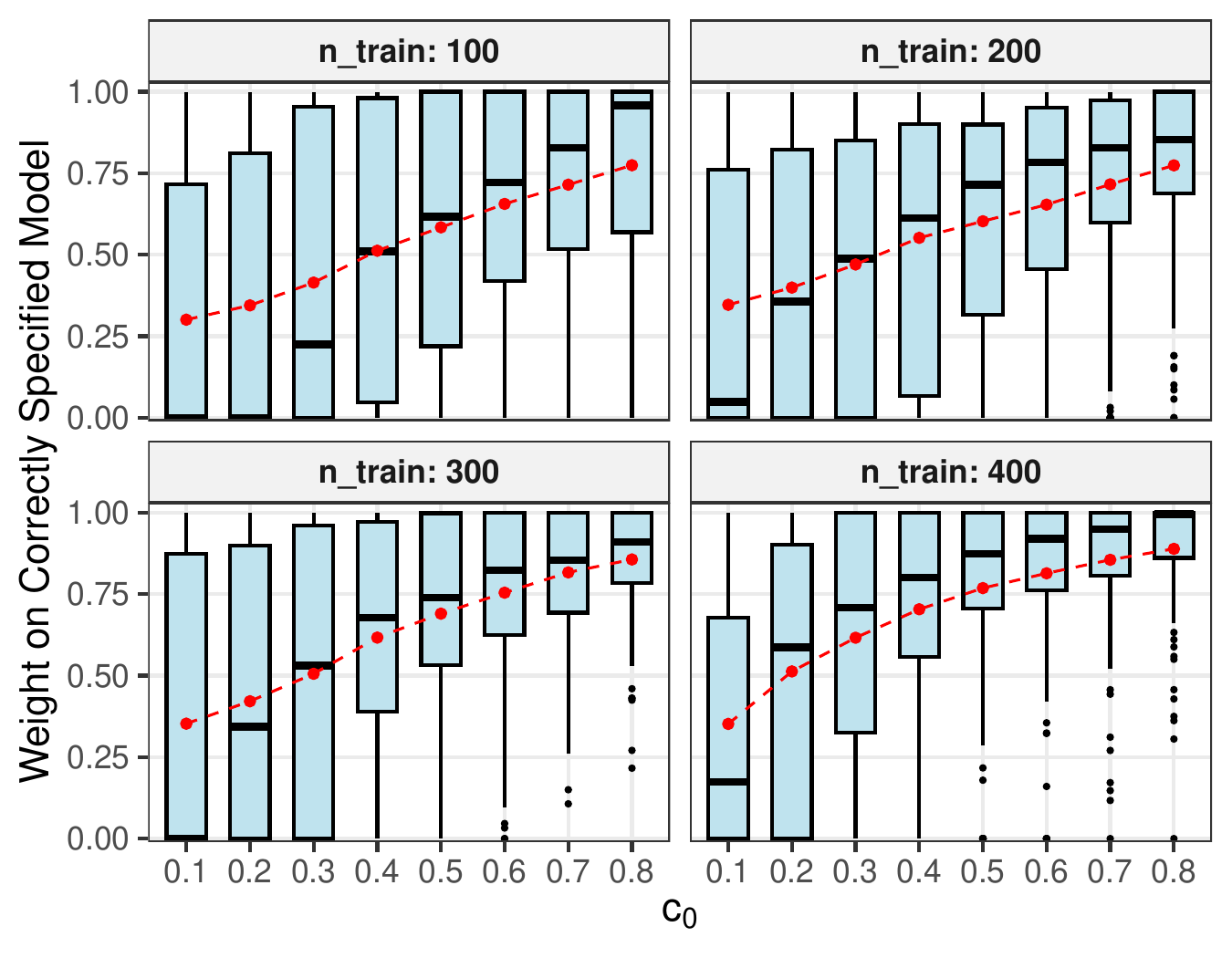}%
    }%
    \hfill
    \subfloat[DGP 2\label{fig:appendix_theorem2_gaussian_c02_dgp2}]{%
        \includegraphics[width=0.48\textwidth]{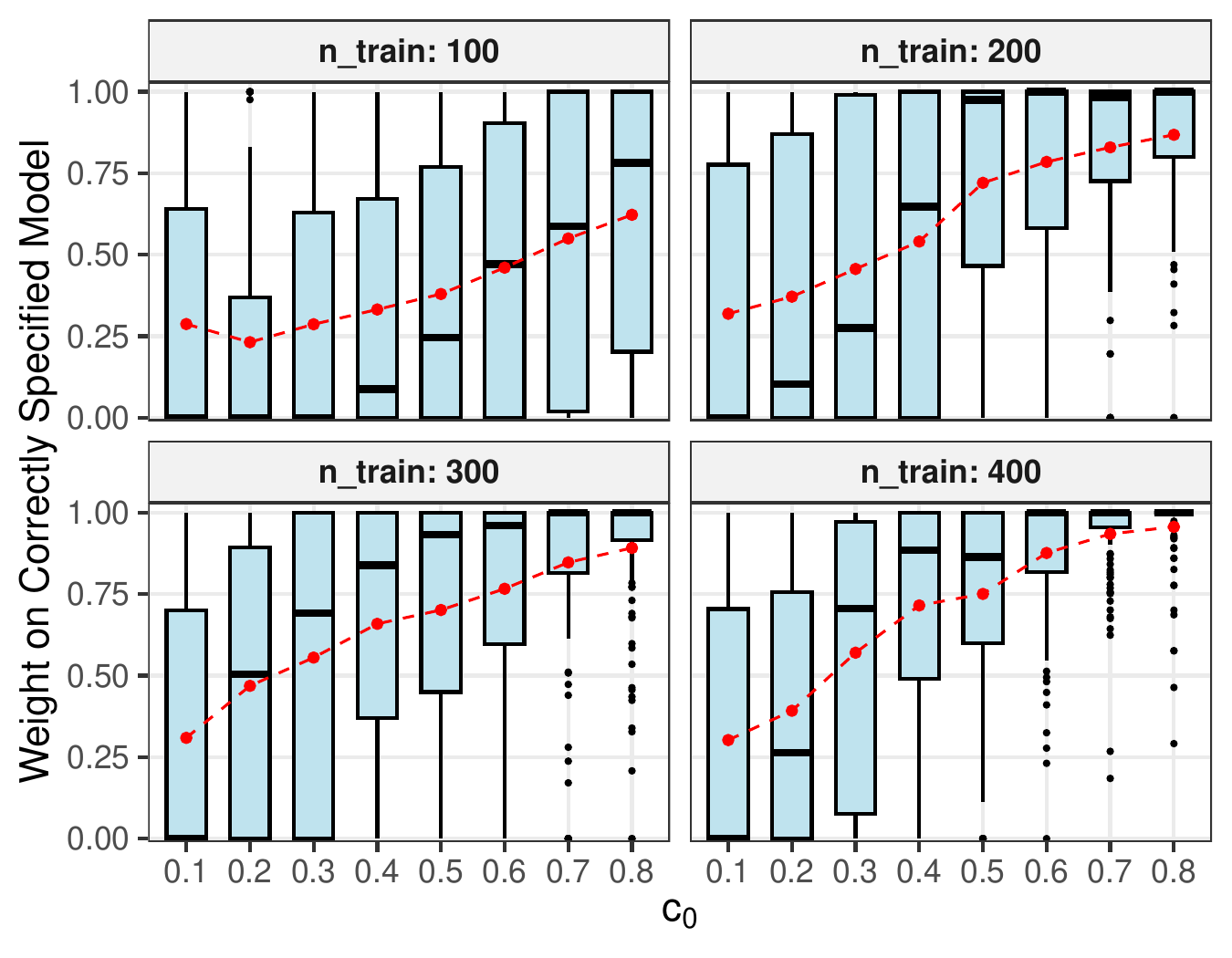}%
    }%

    \caption{%
        Estimated weight assigned to the correctly specified candidate model for DCSVMMA using the
        Gaussian kernel with $C=0.2$, under DGP 1 and DGP 2. Each boxplot is based on 100
        independent replications, and the red dashed points represent the mean estimated weights.
    }
    \label{fig:appendix_theorem2_gaussian_c02}
\end{figure}

\begin{figure}[!t]
    \centering

    \subfloat[DGP 1\label{fig:appendix_theorem2_gaussian_c05_dgp1}]{%
        \includegraphics[width=0.48\textwidth]{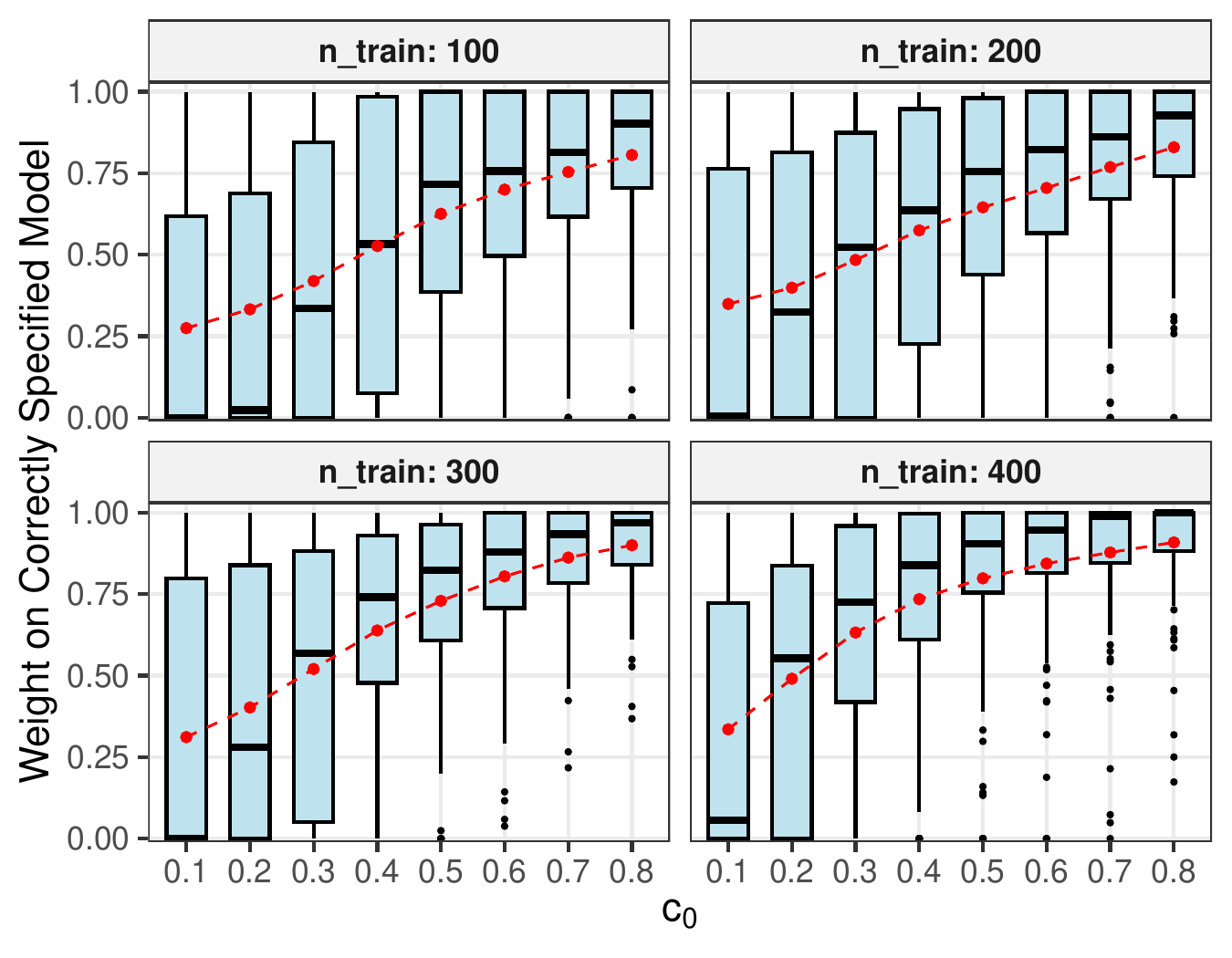}%
    }%
    \hfill
    \subfloat[DGP 2\label{fig:appendix_theorem2_gaussian_c05_dgp2}]{%
        \includegraphics[width=0.48\textwidth]{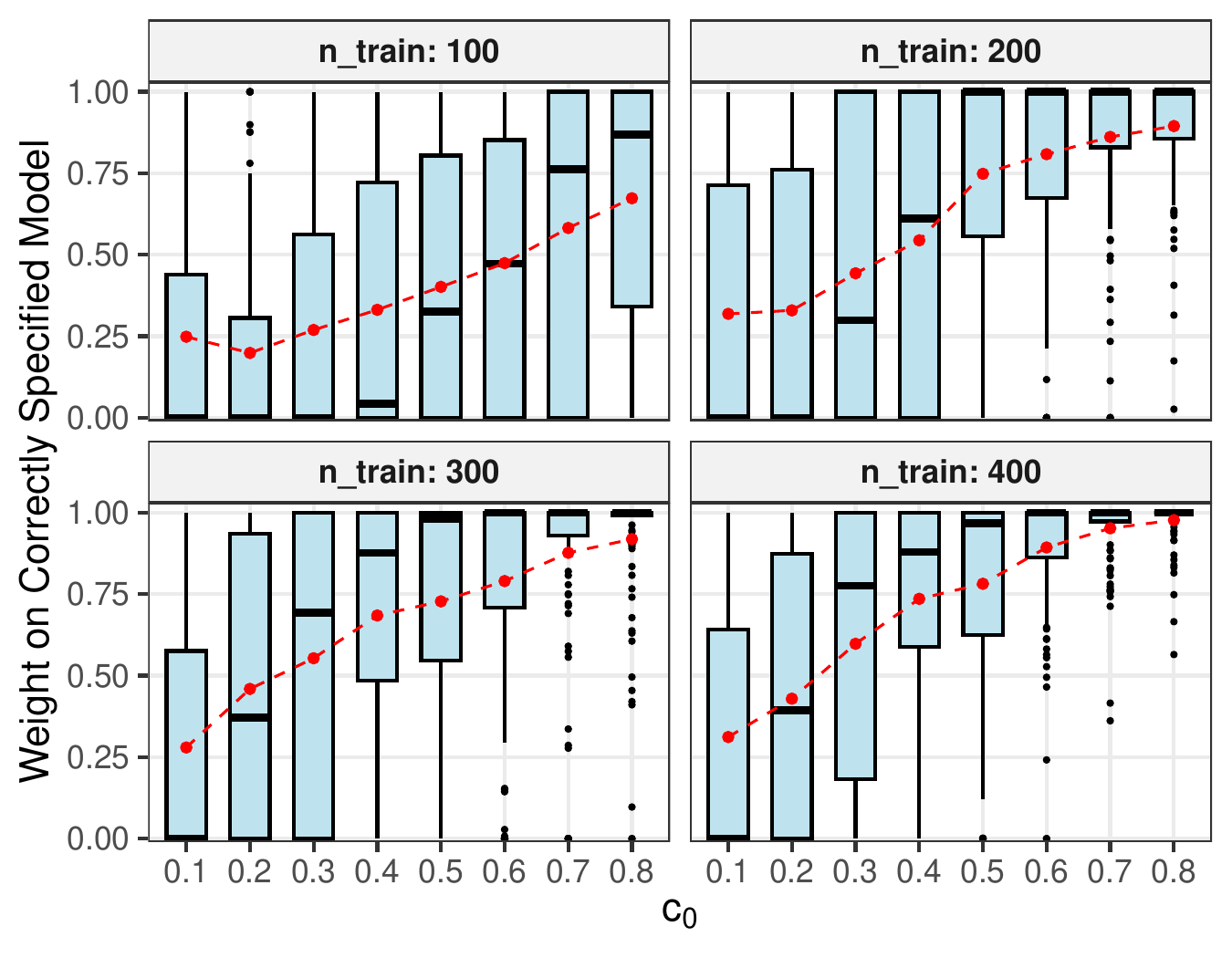}%
    }%

    \caption{%
        Estimated weight assigned to the correctly specified candidate model for DCSVMMA using the
        Gaussian kernel with $C=0.5$, under DGP 1 and DGP 2. Each boxplot is based on 100
        independent replications, and the red dashed points represent the mean estimated weights.
    }
    \label{fig:appendix_theorem2_gaussian_c05}
\end{figure}

\begin{figure}[!t]
    \centering

    \subfloat[DGP 1\label{fig:appendix_theorem2_gaussian_c1_dgp1}]{%
        \includegraphics[width=0.48\textwidth]{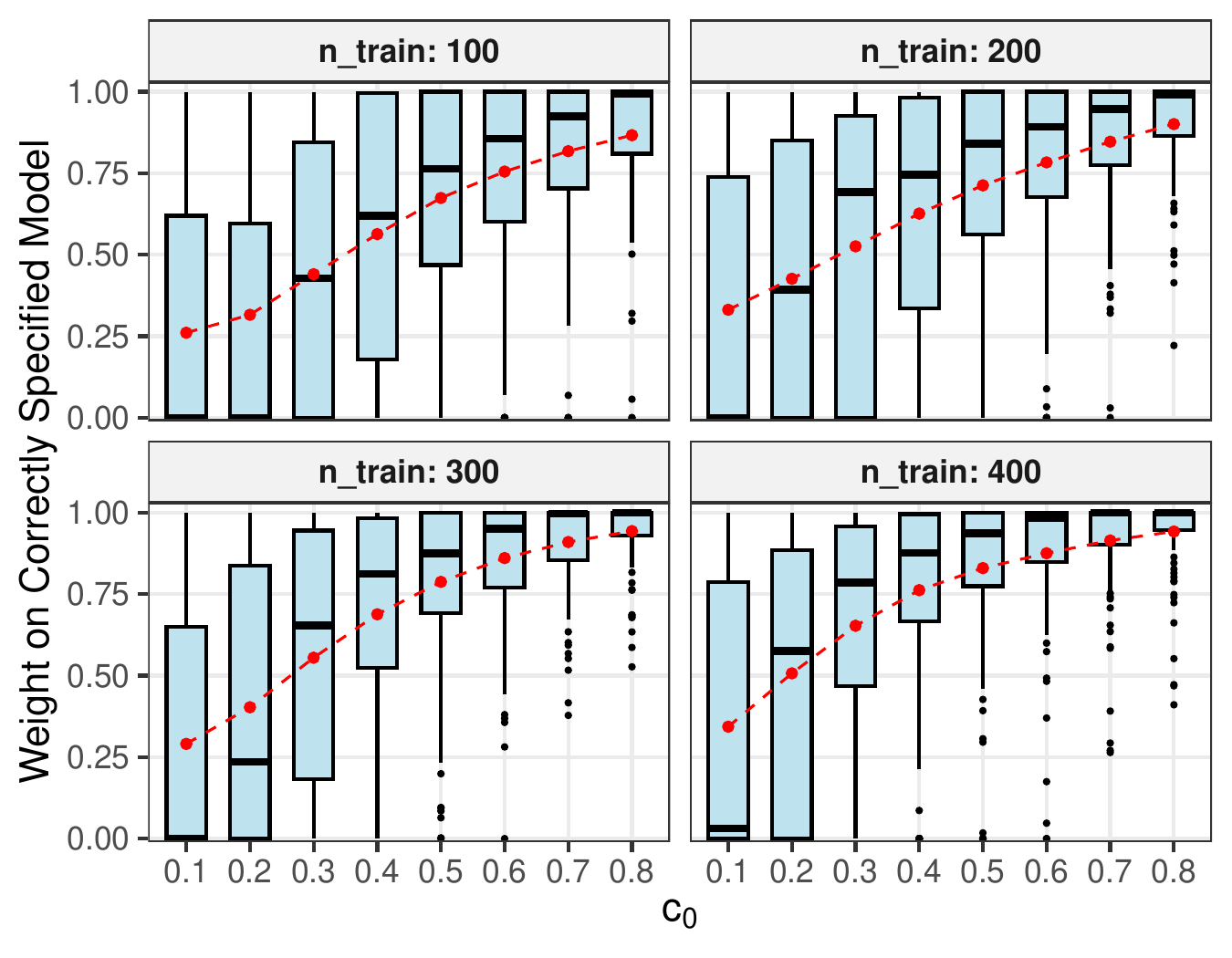}%
    }%
    \hfill
    \subfloat[DGP 2\label{fig:appendix_theorem2_gaussian_c1_dgp2}]{%
        \includegraphics[width=0.48\textwidth]{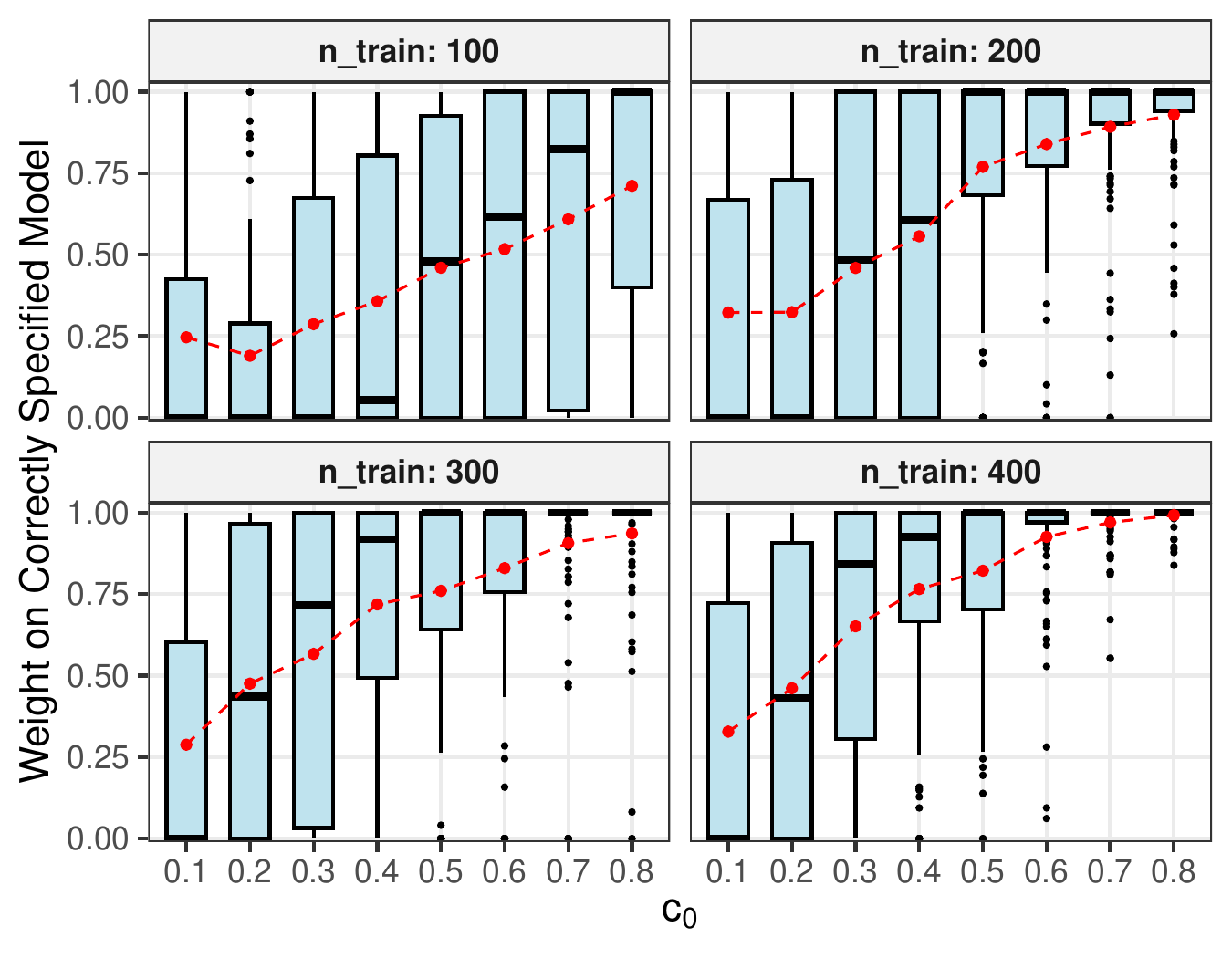}%
    }%

    \caption{%
        Estimated weight assigned to the correctly specified candidate model for DCSVMMA using the
        Gaussian kernel with $C=1$, under DGP 1 and DGP 2. Each boxplot is based on 100 independent
        replications, and the red dashed points represent the mean estimated weights.
    }
    \label{fig:appendix_theorem2_gaussian_c1}
\end{figure}

The main text reports the consistency of the weight estimator results obtained using the Epanechnikov kernel with $C=1$. Figs.~\ref{fig:appendix_theorem2_ep_c02} and \ref{fig:appendix_theorem2_ep_c05} present the results for the Epanechnikov kernel with $C=0.2$ and $C=0.5$, and Figs.~\ref{fig:appendix_theorem2_gaussian_c02} - \ref{fig:appendix_theorem2_gaussian_c1} contain the Gaussian-kernel results with $C=0.2$, $C=0.5$, and $C=1$.

Across the different kernel and bandwidth settings, the estimated weight on the correctly specified model generally increases as $c_0$ and the training sample size increase. For larger values of $c_0$, the weight distributions become more concentrated near one, particularly at the larger training sample sizes. When $c_0$ is small, the two candidate models are less distinguishable and the estimated weights exhibit greater finite-sample variability. Overall, the patterns are consistent across the Epanechnikov and Gaussian kernels and provide additional numerical support for the consistency of the weight estimators result in Theorem~2.

\clearpage

\setcounter{figure}{0}
\renewcommand{\thefigure}{G\arabic{figure}}
\renewcommand{\theHfigure}{G.\arabic{figure}}

\setcounter{table}{0}
\renewcommand{\thetable}{G\arabic{table}}
\renewcommand{\theHtable}{G.\arabic{table}}

\subsection{Additional Real Data Results}
\label{subsec:appendix_real_data}

This appendix supplements the main-text real data analysis results for DCSVMMA using the Epanechnikov kernel with \(C=1\). For the Chowdary dataset, the 3,000 features with the largest empirical variances are selected once using all samples. Within each of the 100 independent training--test splits, centering and scaling transformations are computed on the training data and applied to the test data.

\begin{figure}[!t]
\centering
\includegraphics[width=0.6\textwidth]{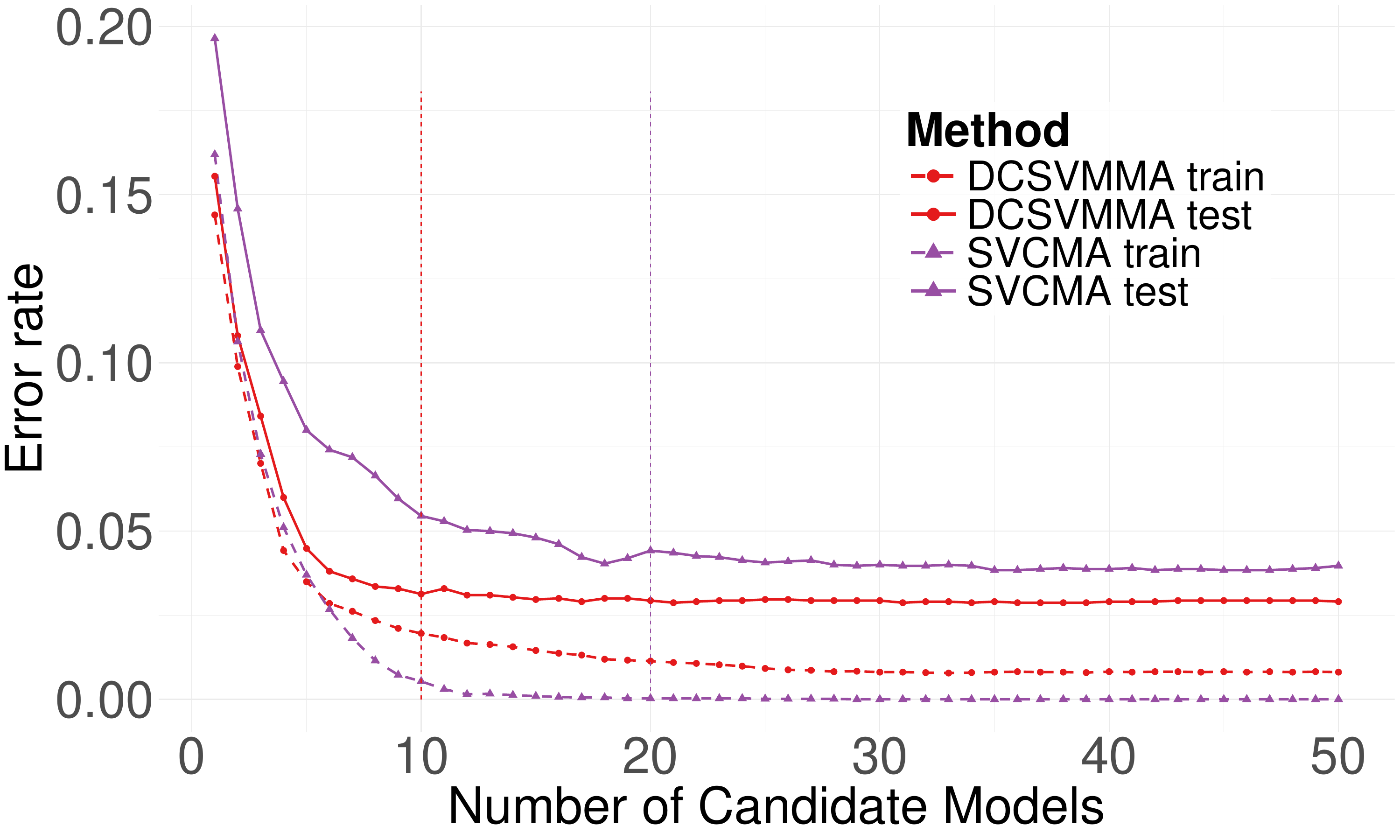}
\caption{Mean training and test classification error rates versus the number of candidate models $S_n$ on the Chowdary dataset, using $70\%$ of the observations for training. DCSVMMA uses the Epanechnikov kernel with $C=0.2$. The vertical dashed lines mark the selected numbers of candidate models: 10 for DCSVMMA and 20 for SVCMA on the Chowdary dataset.}
\label{fig:appendix_real_selection_ep_c02}
\label{fig:appendix_real_selection_ep_c02_chowdary}
\end{figure}

\begin{figure}[!t]
\centering
\includegraphics[width=0.60\textwidth]{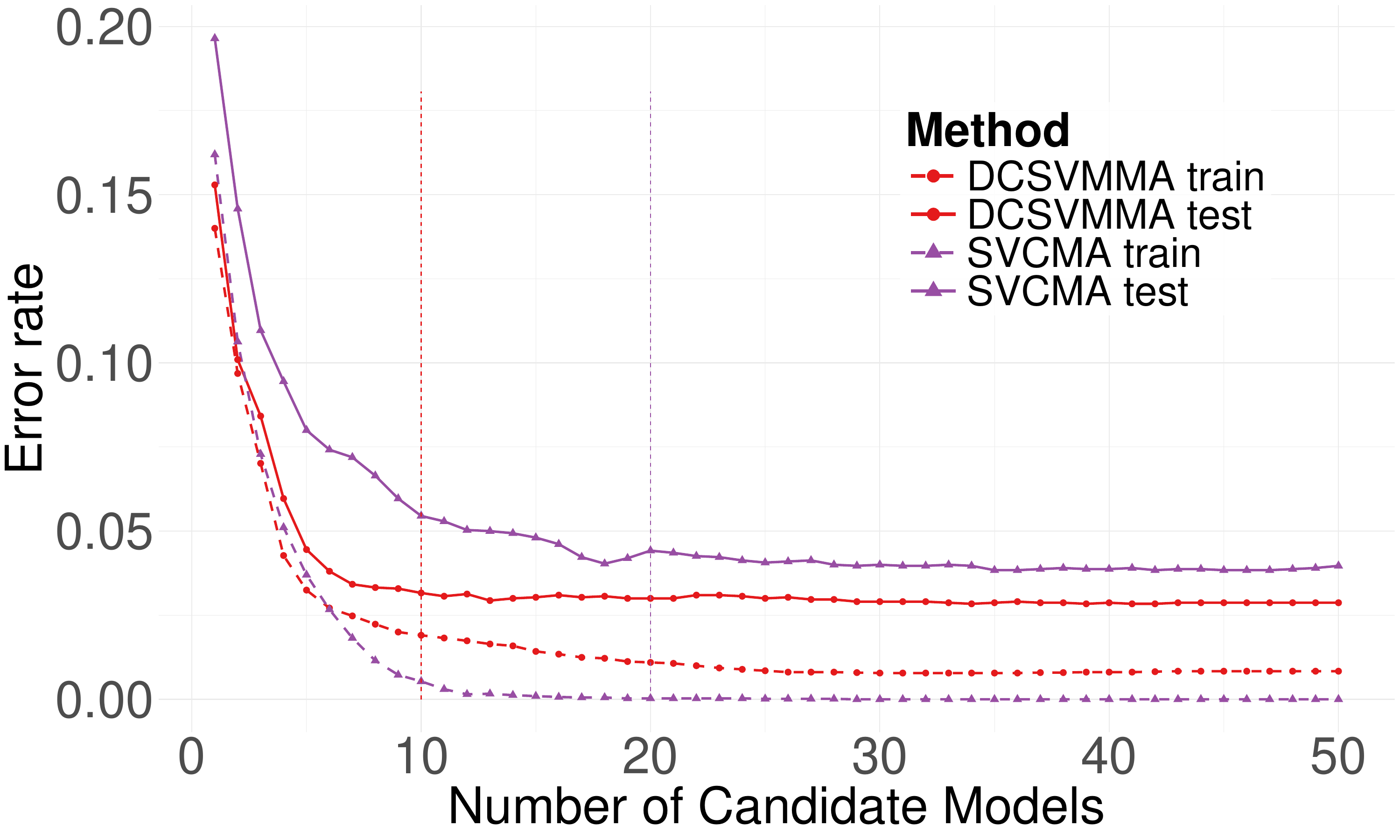}
\caption{Mean training and test classification error rates versus the number of candidate models $S_n$ on the Chowdary dataset, using $70\%$ of the observations for training. DCSVMMA uses the Epanechnikov kernel with $C=0.5$. The vertical dashed lines mark the selected numbers of candidate models: 10 for DCSVMMA and 20 for SVCMA on the Chowdary dataset.}
\label{fig:appendix_real_selection_ep_c05}
\label{fig:appendix_real_selection_ep_c05_chowdary}
\end{figure}

\begin{figure}[!t]
\centering
\includegraphics[width=0.60\textwidth]{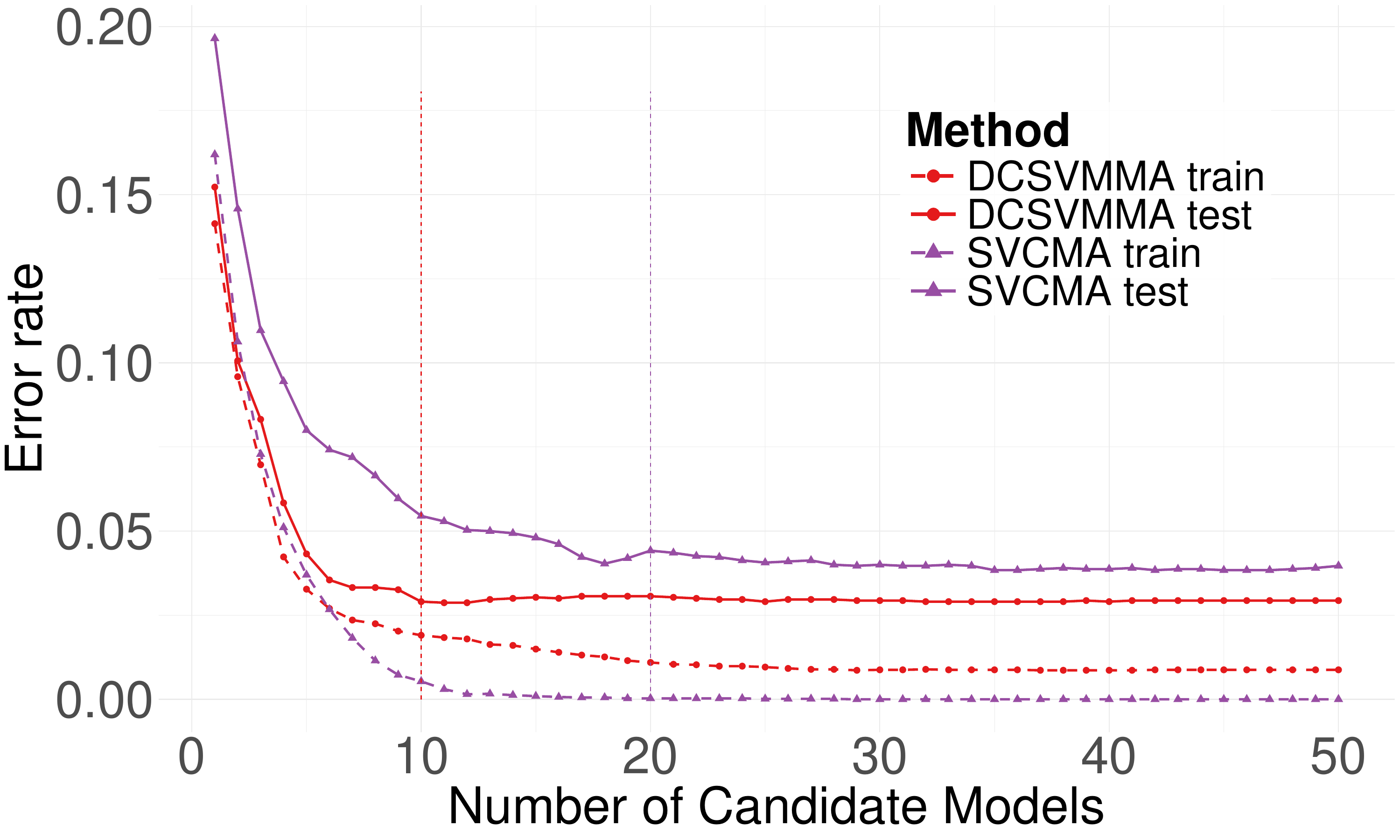}
\caption{Mean training and test classification error rates versus the number of candidate models $S_n$ on the Chowdary dataset, using $70\%$ of the observations for training. DCSVMMA uses the Gaussian kernel with $C=0.2$. The vertical dashed lines mark the selected numbers of candidate models: 10 for DCSVMMA and 20 for SVCMA on the Chowdary dataset.}
\label{fig:appendix_real_selection_gaussian_c02}
\label{fig:appendix_real_selection_gaussian_c02_chowdary}
\end{figure}

\begin{figure}[!t]
\centering
\includegraphics[width=0.60\textwidth]{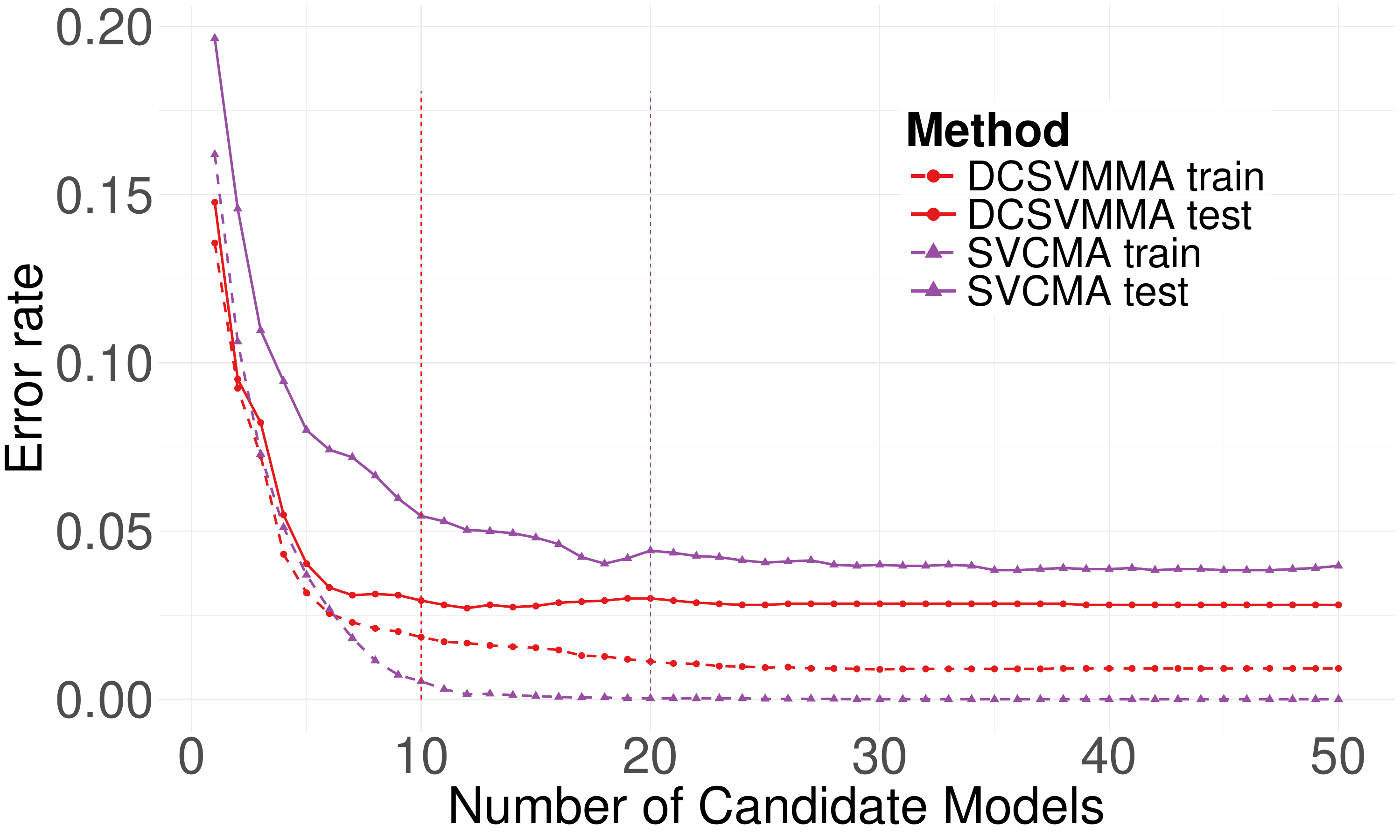}
\caption{Mean training and test classification error rates versus the number of candidate models $S_n$ on the Chowdary dataset, using $70\%$ of the observations for training. DCSVMMA uses the Gaussian kernel with $C=0.5$. The vertical dashed lines mark the selected numbers of candidate models: 10 for DCSVMMA and 20 for SVCMA on the Chowdary dataset.}
\label{fig:appendix_real_selection_gaussian_c05}
\label{fig:appendix_real_selection_gaussian_c05_chowdary}
\end{figure}

\begin{figure}[!t]
\centering
\includegraphics[width=0.60\textwidth]{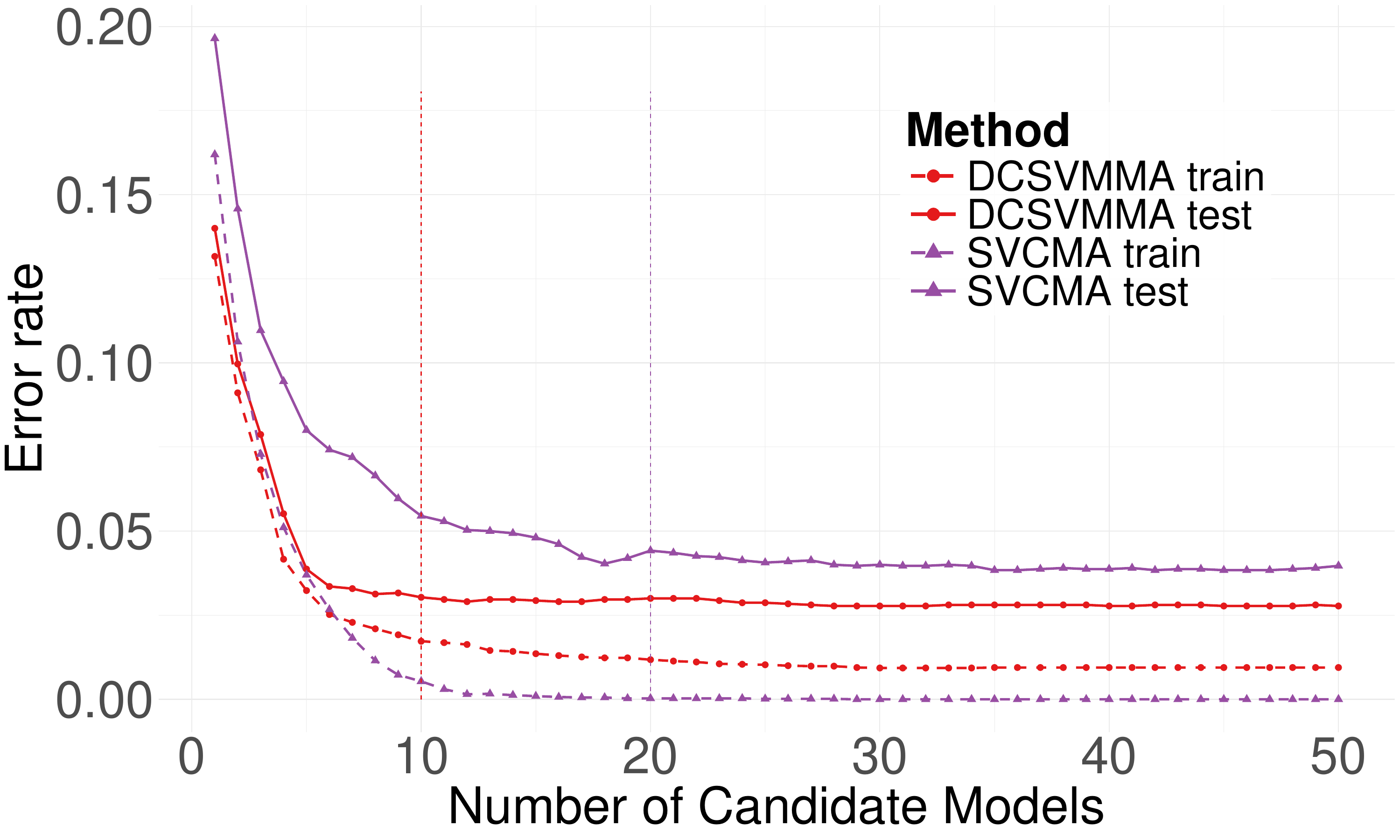}
\caption{Mean training and test classification error rates versus the number of candidate models $S_n$ on the Chowdary dataset, using $70\%$ of the observations for training. DCSVMMA uses the Gaussian kernel with $C=1$. The vertical dashed lines mark the selected numbers of candidate models: 10 for DCSVMMA and 20 for SVCMA on the Chowdary dataset.}
\label{fig:appendix_real_selection_gaussian_c1}
\label{fig:appendix_selection_gaussian_chowdary}
\end{figure}

For each remaining kernel and bandwidth setting, each figure for the selection of the number of candidate models is followed by the corresponding performance comparisons. The bandwidth is $h=C\,n_{\mathrm{train}}^{-1/5}$, with $C\in\{0.2,0.5,1\}$. Figs.~\ref{fig:appendix_real_selection_ep_c02},~\ref{fig:appendix_real_selection_ep_c05},~\ref{fig:appendix_real_selection_gaussian_c02},~\ref{fig:appendix_real_selection_gaussian_c05} and~\ref{fig:appendix_real_selection_gaussian_c1} report mean training and test classification error rates for DCSVMMA and SVCMA, using $70\%$ of the observations for training and varying $S_n$ from 1 to 50. The vertical dashed lines indicate the selected numbers of candidate models: 10 for DCSVMMA and 20 for SVCMA on the Chowdary dataset.

\begin{figure}[!t]
\centering
\subfloat[NSHL\label{fig:appendix_real_ep_c02_chowdary_nshl}]{\includegraphics[width=0.48\textwidth]{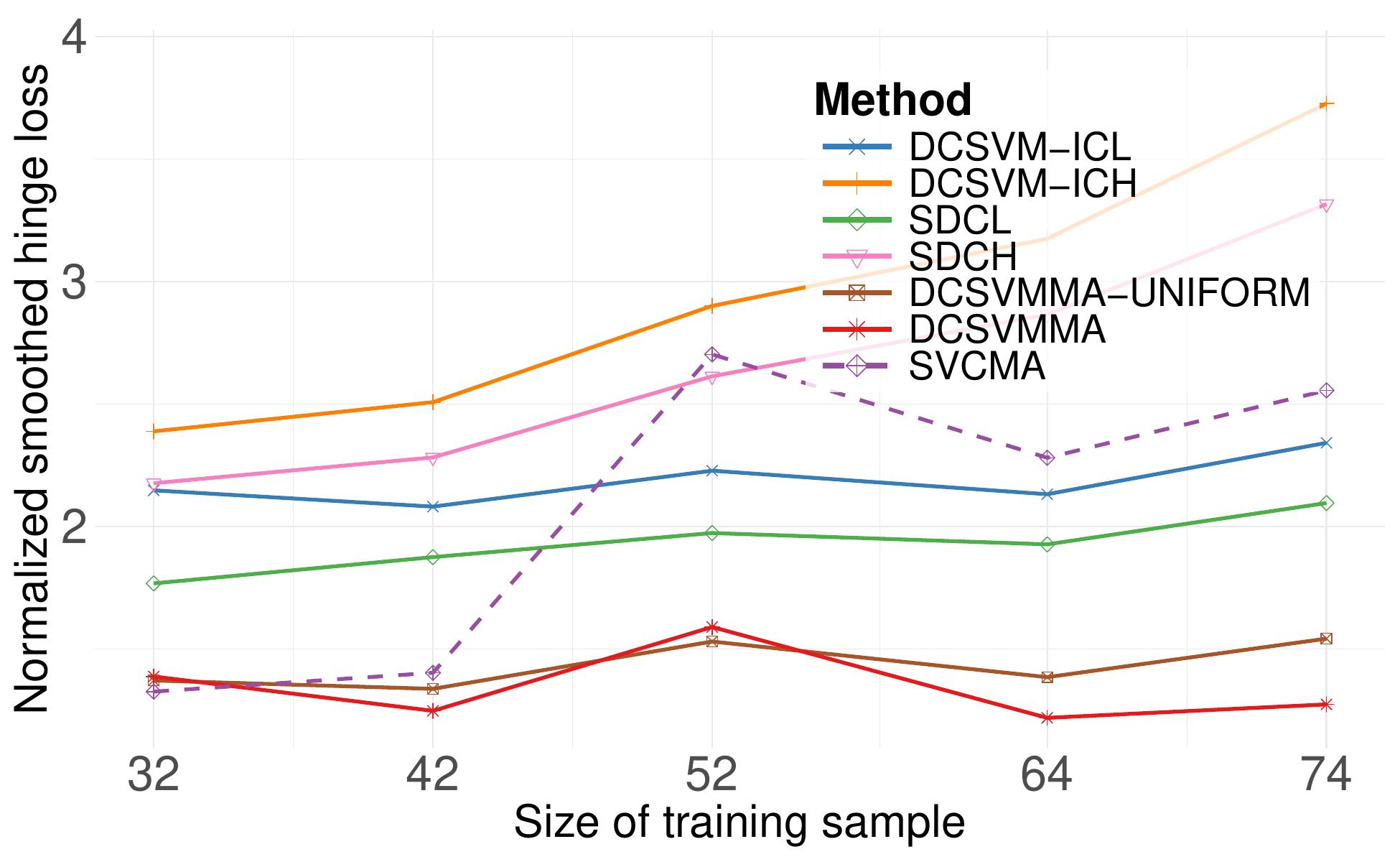}}
\hfill
\subfloat[ER\label{fig:appendix_real_ep_c02_chowdary_er}]{\includegraphics[width=0.48\textwidth]{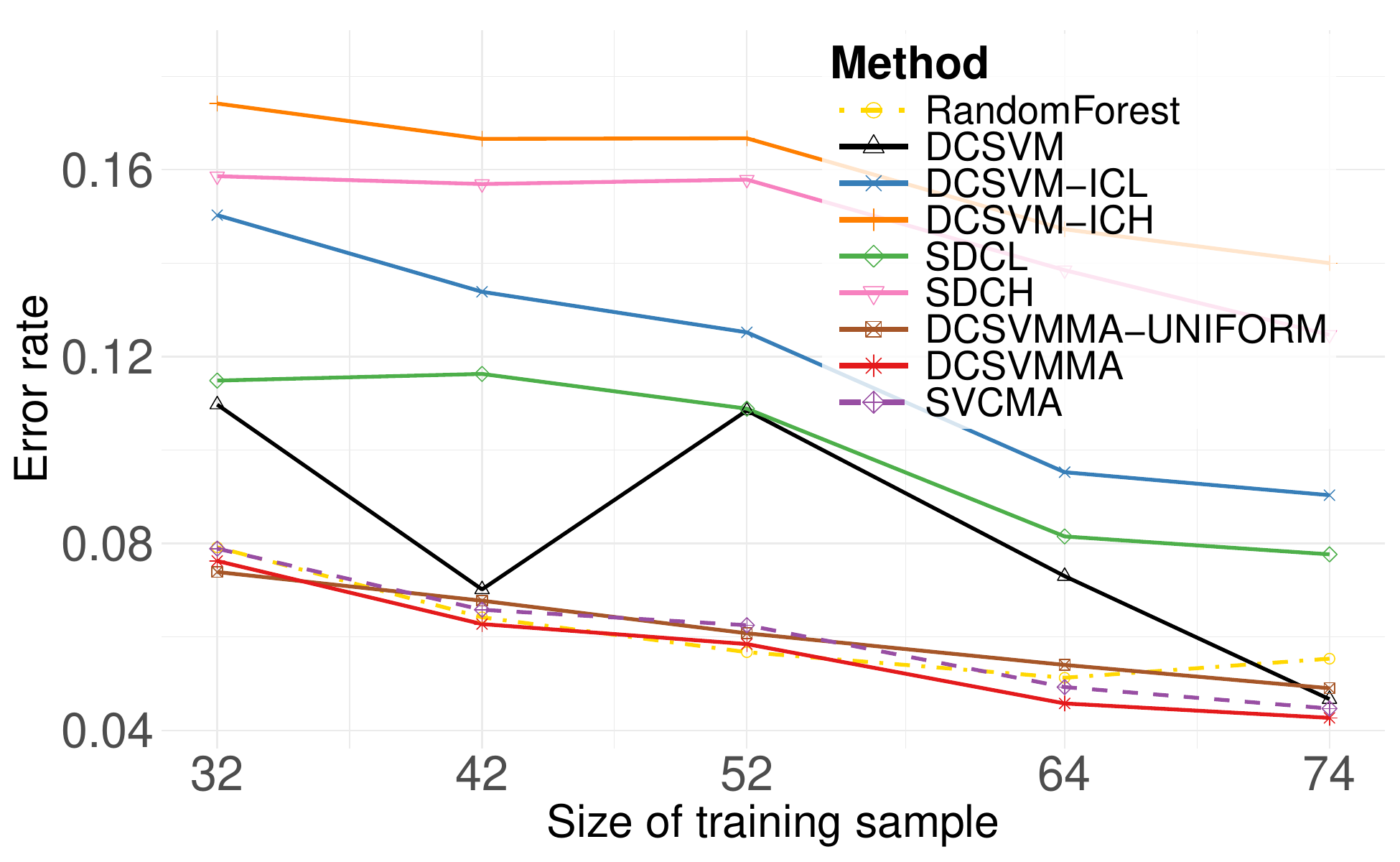}}
\caption{Performance of the different methods on the Chowdary dataset over 100 independent replications, using the Epanechnikov kernel with $C=0.2$ for DCSVMMA. The left panel shows NSHL for seven methods, and the right panel shows classification ER for all nine methods, including DCSVM.}
\label{fig:appendix_real_ep_c02}
\end{figure}

\begin{figure}[!t]
\centering
\subfloat[NSHL\label{fig:appendix_real_ep_c05_chowdary_nshl}]{\includegraphics[width=0.48\textwidth]{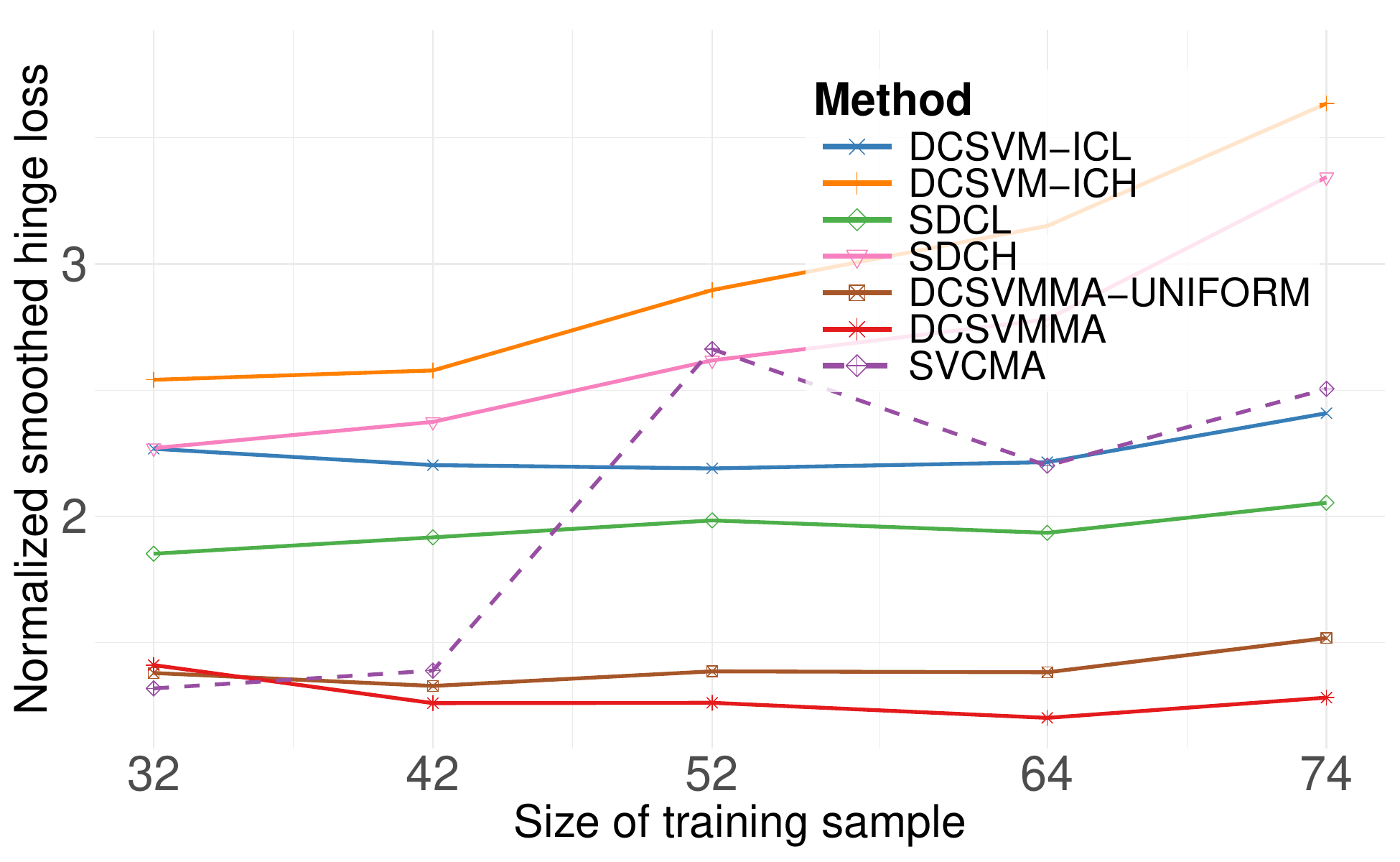}}
\hfill
\subfloat[ER\label{fig:appendix_real_ep_c05_chowdary_er}]{\includegraphics[width=0.48\textwidth]{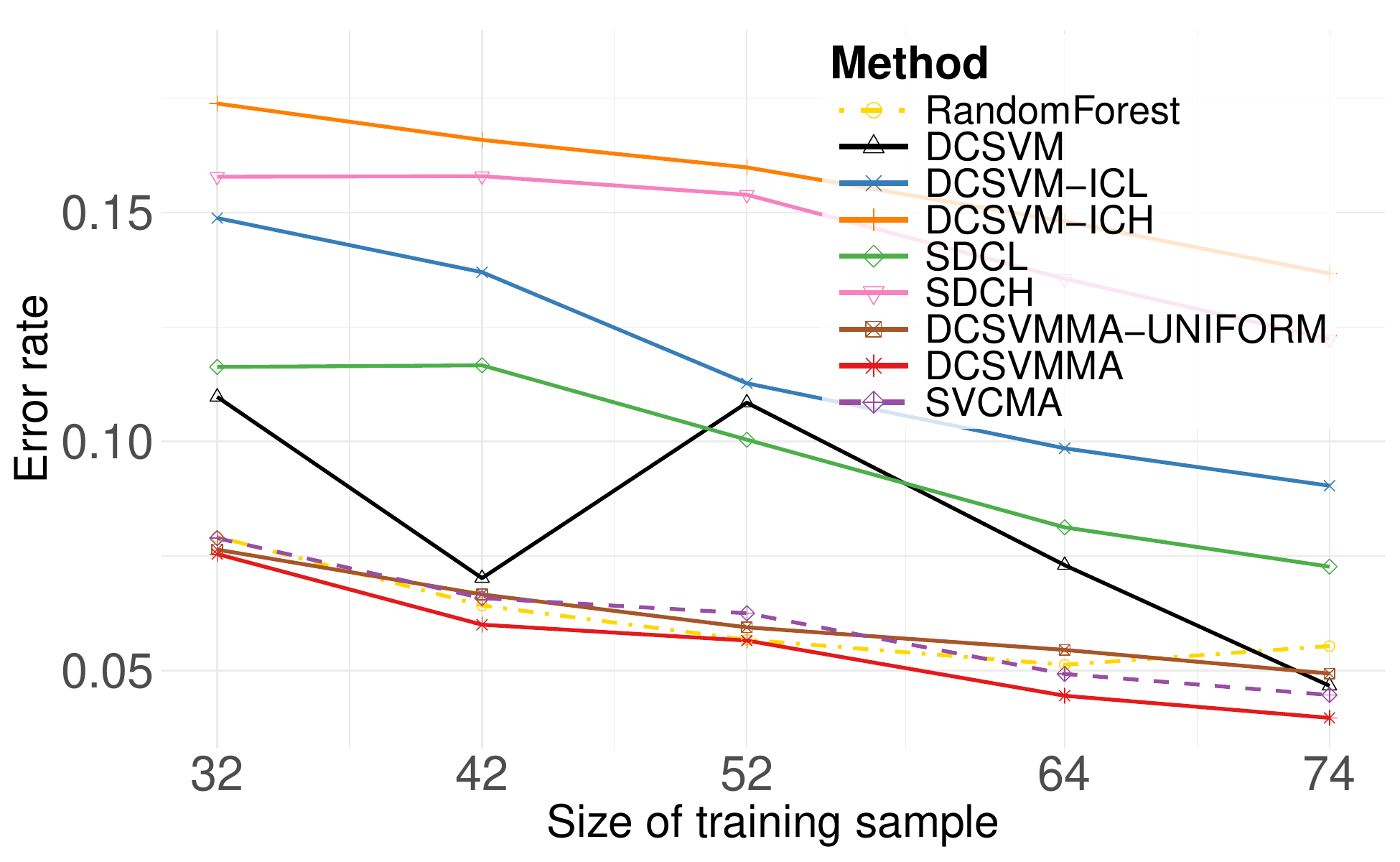}}
\caption{Performance of the different methods on the Chowdary dataset over 100 independent replications, using the Epanechnikov kernel with $C=0.5$ for DCSVMMA. The left panel shows NSHL for seven methods, and the right panel shows classification ER for all nine methods, including DCSVM.}
\label{fig:appendix_real_ep_c05}
\end{figure}

\begin{figure}[!t]
\centering
\subfloat[NSHL\label{fig:appendix_real_gaussian_c02_chowdary_nshl}]{\includegraphics[width=0.48\textwidth]{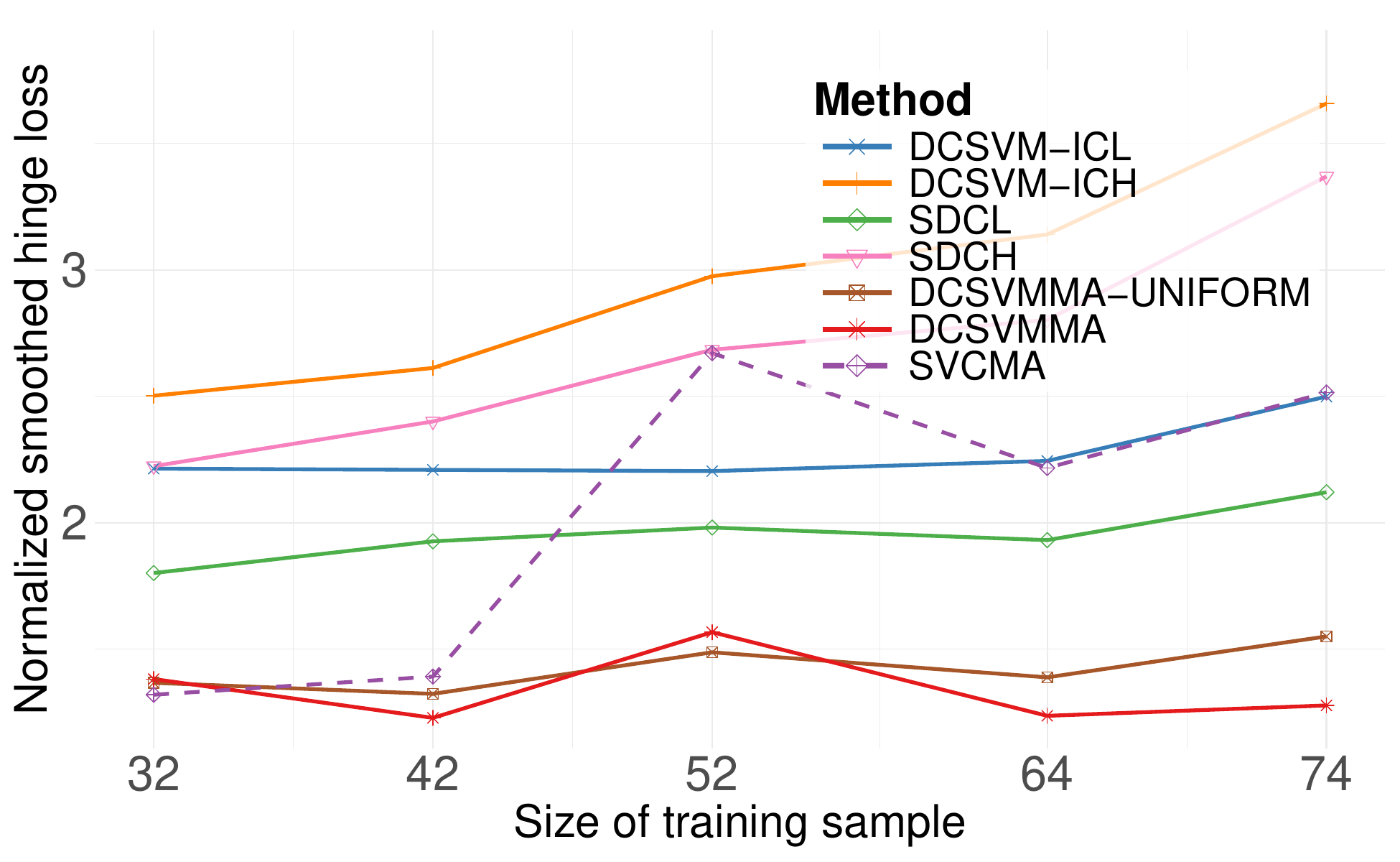}}
\hfill
\subfloat[ER\label{fig:appendix_real_gaussian_c02_chowdary_er}]{\includegraphics[width=0.48\textwidth]{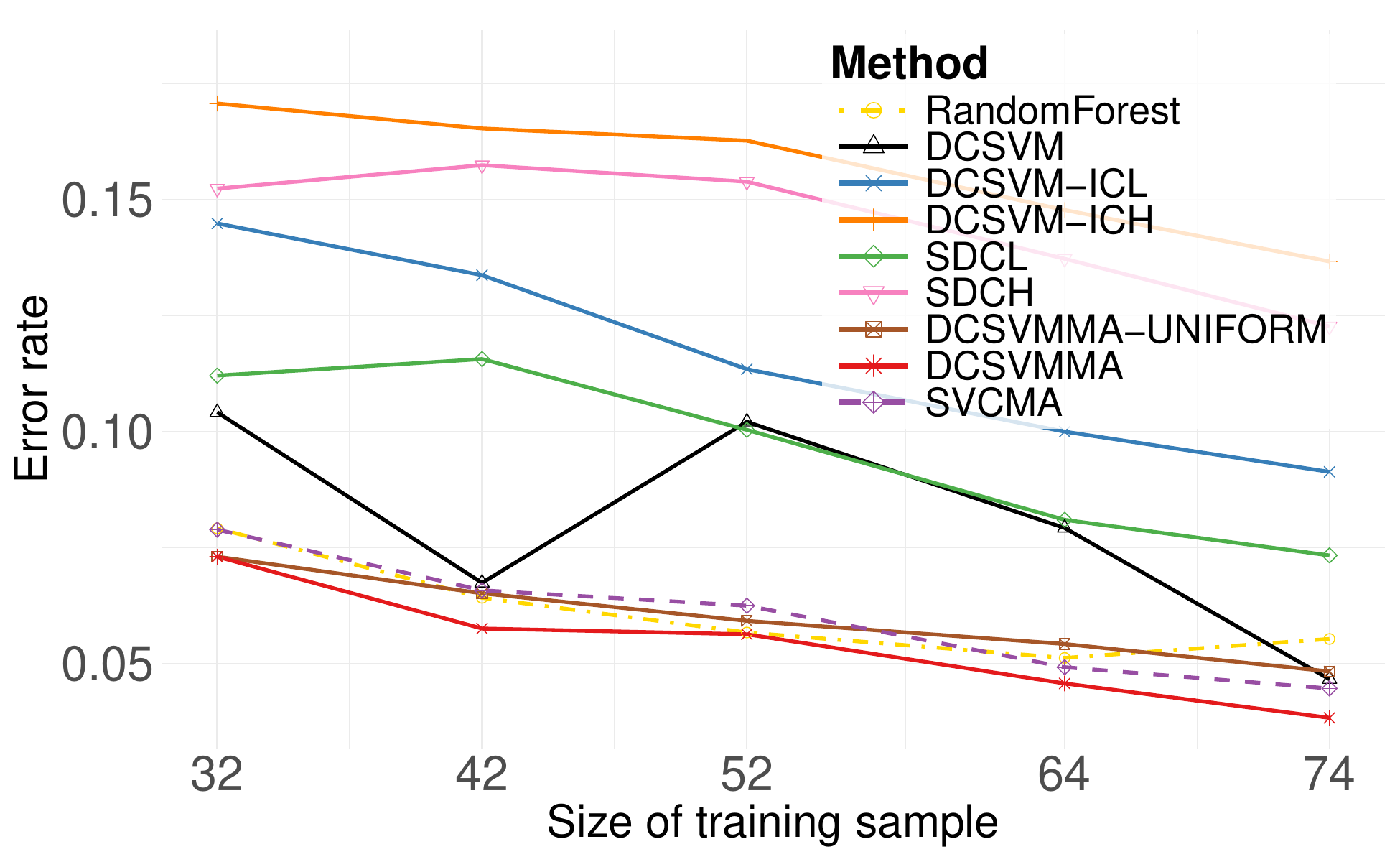}}
\caption{Performance of the different methods on the Chowdary dataset over 100 independent replications, using the Gaussian kernel with $C=0.2$ for DCSVMMA. The left panel shows NSHL for seven methods, and the right panel shows classification ER for all nine methods, including DCSVM.}
\label{fig:appendix_real_gaussian_c02}
\end{figure}

\begin{figure}[!t]
\centering
\subfloat[NSHL\label{fig:appendix_real_gaussian_c05_chowdary_nshl}]{\includegraphics[width=0.48\textwidth]{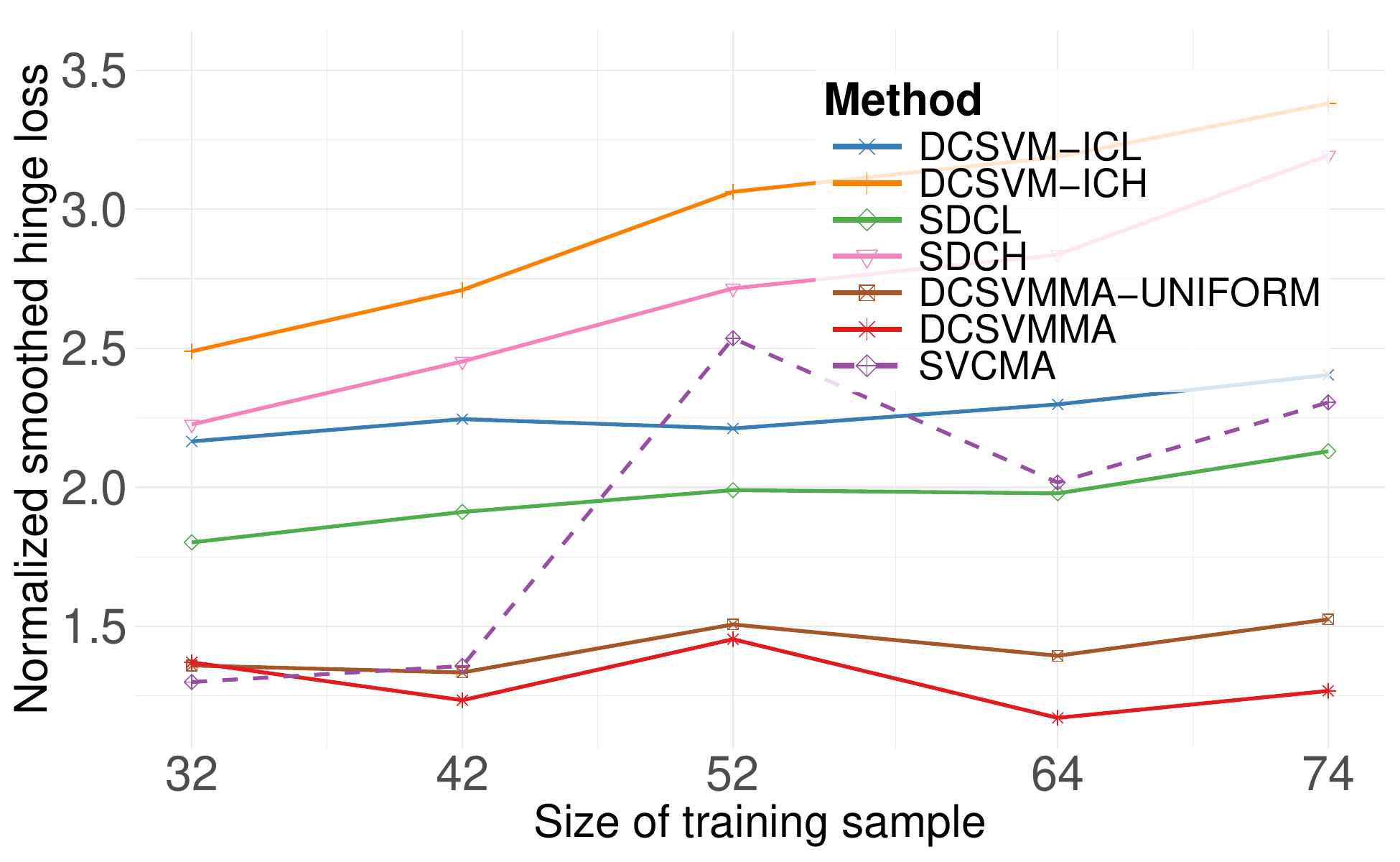}}
\hfill
\subfloat[ER\label{fig:appendix_real_gaussian_c05_chowdary_er}]{\includegraphics[width=0.48\textwidth]{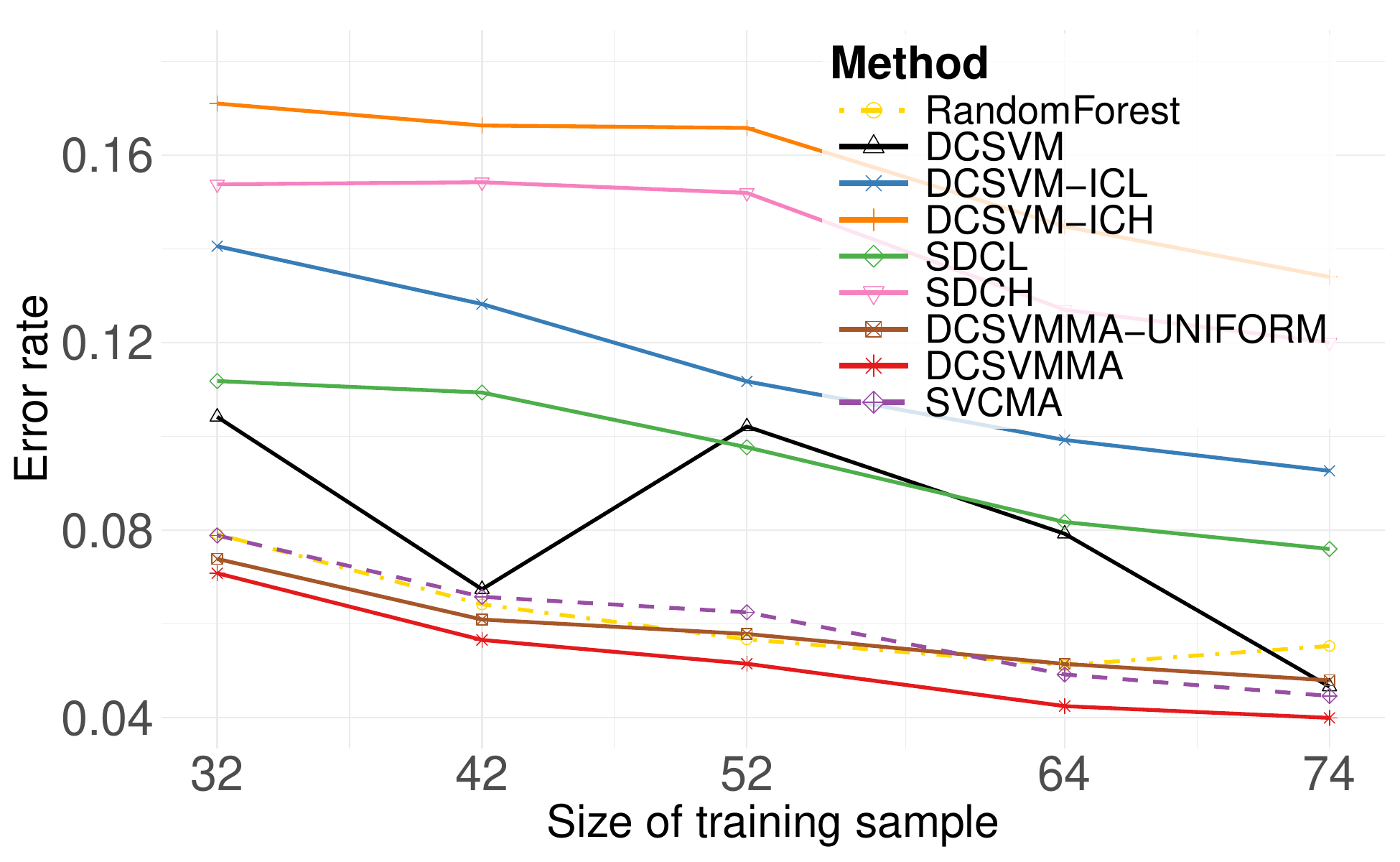}}
\caption{Performance of the different methods on the Chowdary dataset over 100 independent replications, using the Gaussian kernel with $C=0.5$ for DCSVMMA. The left panel shows NSHL for seven methods, and the right panel shows classification ER for all nine methods, including DCSVM.}
\label{fig:appendix_real_gaussian_c05}
\end{figure}

\begin{figure}[!t]
\centering
\subfloat[NSHL\label{fig:appendix_real_gaussian_c1_chowdary_nshl}]{\includegraphics[width=0.48\textwidth]{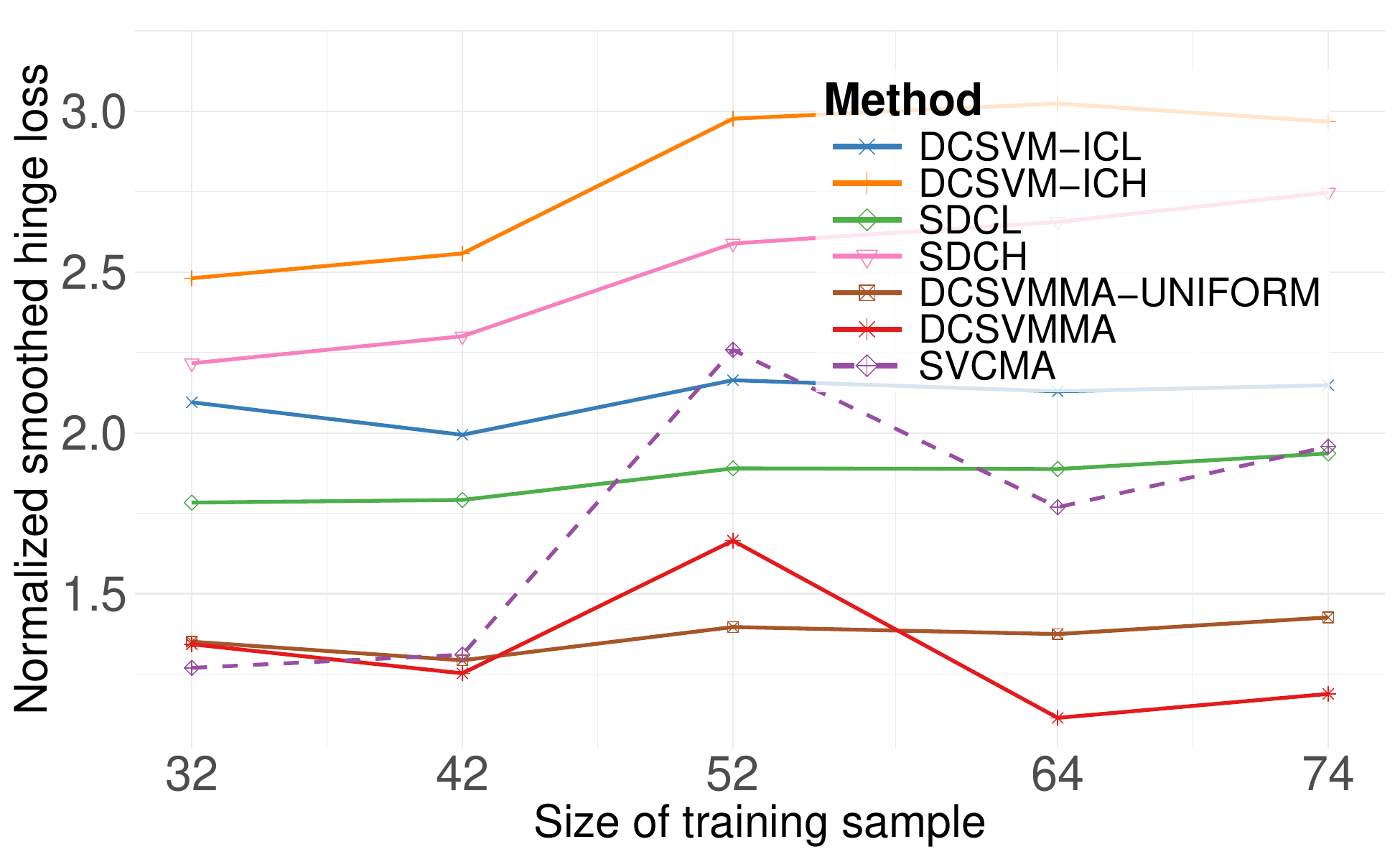}}
\hfill
\subfloat[ER\label{fig:appendix_real_gaussian_c1_chowdary_er}]{\includegraphics[width=0.48\textwidth]{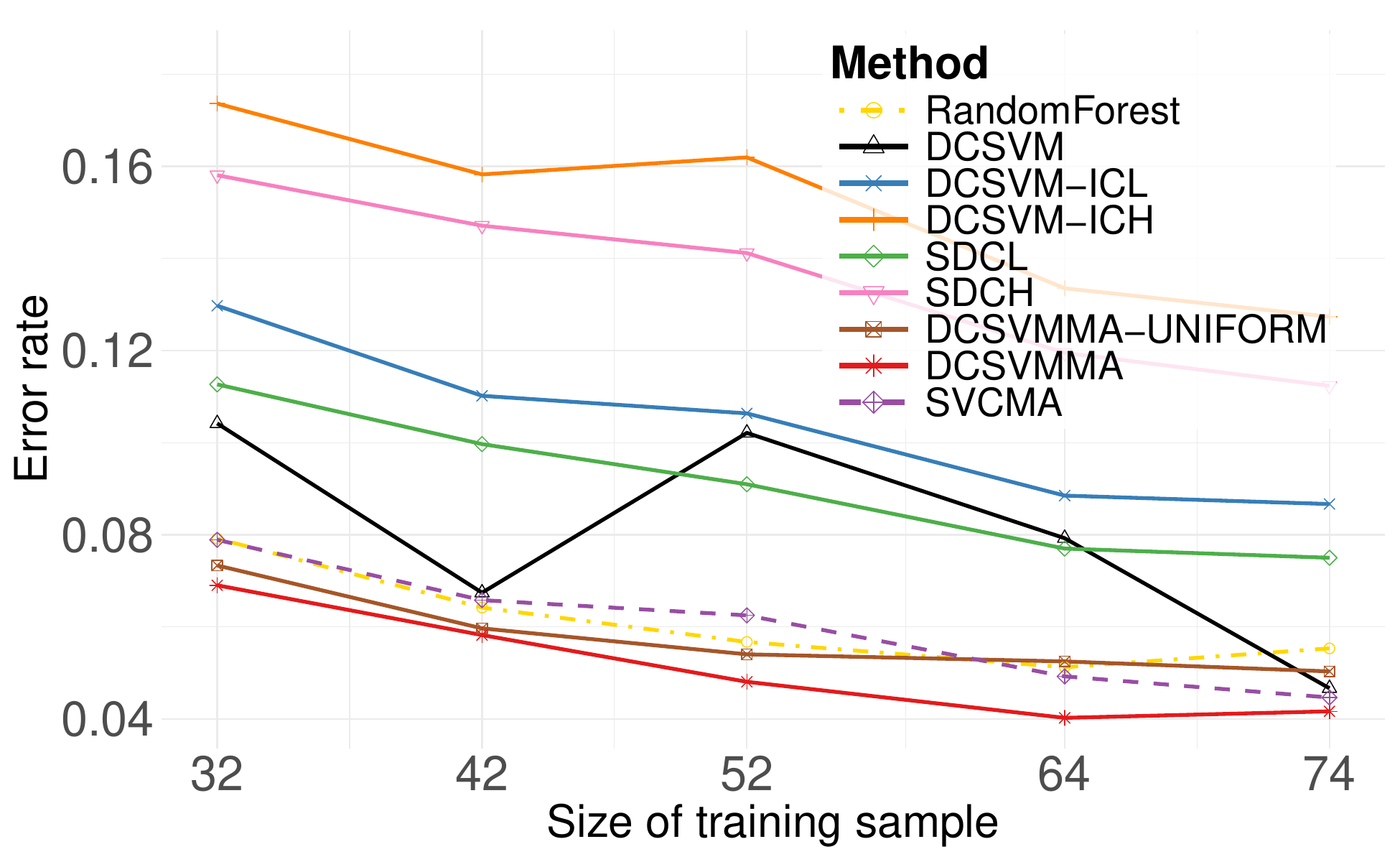}}
\caption{Performance of the different methods on the Chowdary dataset over 100 independent replications, using the Gaussian kernel with $C=1$ for DCSVMMA. The left panel shows NSHL for seven methods, and the right panel shows classification ER for all nine methods, including DCSVM.}
\label{fig:appendix_real_gaussian_c1}
\end{figure}

Figs.~\ref{fig:appendix_real_ep_c02},~\ref{fig:appendix_real_ep_c05},~\ref{fig:appendix_real_gaussian_c02},~\ref{fig:appendix_real_gaussian_c05} and~\ref{fig:appendix_real_gaussian_c1} show the performance of the different methods on the Chowdary dataset across 100 independent replications, where training proportions range from $30\%$ to $70\%$. NSHL is provided for seven methods, while ER is provided for all nine methods, including DCSVM. The comparative performance is broadly similar to that in the main text. DCSVMMA generally achieves the lowest ER and competitive NSHL, particularly at larger training proportions. It also consistently yields lower ER than DCSVM across the additional kernel and bandwidth settings. DCSVMMA-UNIFORM and RandomForest provide competitive ER in some settings, while SVCMA achieves the lowest NSHL at the smallest training proportion. Overall, these results support the predictive effectiveness of DCSVMMA across the settings considered.

Tables~\ref{tab:appendix_real_time_c02} and~\ref{tab:appendix_real_time_c05} report running times for DCSVMMA using the Epanechnikov and Gaussian kernels with $C=0.2$ and $C=0.5$, respectively, and for SVCMA, on the Chowdary dataset under different training proportions. Each entry reports the mean and standard deviation over 100 replications. Under both bandwidth settings, DCSVMMA with either kernel is consistently faster than SVCMA at all training proportions. The Epanechnikov implementation is generally faster than the Gaussian implementation, although the Gaussian implementation is slightly faster at the smallest training proportion. These results show that the computational advantage of DCSVMMA is maintained across the bandwidth settings considered.

\begin{table}[!t]
    \centering

    \small
    \caption{Running times (seconds) for DCSVMMA using the Epanechnikov and Gaussian kernels with $C=0.2$, and for SVCMA, on the Chowdary dataset at different training proportions. Values are reported as mean $\pm$ standard deviation over 100 independent replications.}
    \label{tab:appendix_real_time_c02}

    \resizebox{\textwidth}{!}{%
        \begin{tabular}{l ccccc}
            \toprule
            Method & $n_{\mathrm{train}}=32$ & $n_{\mathrm{train}}=42$ & $n_{\mathrm{train}}=52$ & $n_{\mathrm{train}}=64$ & $n_{\mathrm{train}}=74$ \\
            \midrule
            DCSVMMA (Epanechnikov) & $0.3291 \pm 0.1097$ & $0.3326 \pm 0.1247$ & $0.3820 \pm 0.1322$ & $0.4405 \pm 0.1398$ & $0.2458 \pm 0.0745$ \\
            DCSVMMA (Gaussian) & $0.3236 \pm 0.1136$ & $0.4635 \pm 0.1595$ & $0.5985 \pm 0.2331$ & $0.8054 \pm 0.2810$ & $0.9572 \pm 0.3035$ \\
            SVCMA & $3.1787 \pm 0.4392$ & $3.3452 \pm 0.3980$ & $3.7271 \pm 0.3500$ & $4.1773 \pm 0.4472$ & $4.5690 \pm 0.3918$ \\
            \bottomrule
        \end{tabular}%
    }
\end{table}

\begin{table}[!t]
    \centering

    \small
    \caption{Running times (seconds) for DCSVMMA using the Epanechnikov and Gaussian kernels with $C=0.5$, and for SVCMA, on the Chowdary dataset at different training proportions. Values are reported as mean $\pm$ standard deviation over 100 independent replications.}
    \label{tab:appendix_real_time_c05}

    \resizebox{\textwidth}{!}{%
        \begin{tabular}{l ccccc}
            \toprule
            Method & $n_{\mathrm{train}}=32$ & $n_{\mathrm{train}}=42$ & $n_{\mathrm{train}}=52$ & $n_{\mathrm{train}}=64$ & $n_{\mathrm{train}}=74$ \\
            \midrule
            DCSVMMA (Epanechnikov) & $0.3063 \pm 0.0922$ & $0.3324 \pm 0.1259$ & $0.3598 \pm 0.1217$ & $0.4127 \pm 0.1302$ & $0.2189 \pm 0.0472$ \\
            DCSVMMA (Gaussian) & $0.2896 \pm 0.0933$ & $0.4151 \pm 0.1661$ & $0.5249 \pm 0.2001$ & $0.7365 \pm 0.2787$ & $0.8829 \pm 0.2874$ \\
            SVCMA & $3.1787 \pm 0.4392$ & $3.3452 \pm 0.3980$ & $3.7271 \pm 0.3500$ & $4.1773 \pm 0.4472$ & $4.5690 \pm 0.3918$ \\
            \bottomrule
        \end{tabular}%
    }
\end{table}

\clearpage

\bibliography{refer}

@inproceedings{Akaike1973,
    author    = {Akaike, H.},
    title     = {Information theory and an extension of the maximum likelihood principle},
    booktitle = {2nd International Symposium on Information Theory},
    year      = {1973},
    address   = {Budapest},
    publisher = {Publishing House of the Hungarian Academy of Sciences, 267--281}
}

@article{zhu2018MMMA,
	title={Model averaging for multivariate multiple regression models},
	author={Zhu, Rong and Zou, Guo Hua and Zhang, Xin Yu},
	journal={Statistics},
	volume={52},
	number={1},
	pages={205--227},
	year={2018},
	publisher={Taylor \& Francis}
}

@article{zhu2019mallows,
	title={A \text{M}allows-type model averaging estimator for the varying-coefficient partially linear model},
	author={Zhu, Rong and Wan, Alan T K and Zhang, Xin Yu and Zou, Guo Hua},
	journal={Journal of the American Statistical Association},
	volume={114},
	number={526},
	pages={882--892},
	year={2019},
	publisher={Taylor \& Francis}
}

@article{wang2023jackknife,
	title={Jackknife model averaging for high-dimensional quantile regression},
	author={Wang, Miao Miao and Zhang, Xin Yu and Wan, Alan T K and You, Kang and Zou, Guo Hua},
	journal={Biometrics},
	volume={79},
	number={1},
	pages={178--189},
	year={2023},
	publisher={Wiley Online Library}
}

@article{you2025robust,
    title   = {Robust Jackknife Model Averaging},
    author  = {You, Kang and Wang, Miaomiao and Zou, Guohua},
    journal = {Statistica Sinica},
    year    = {2025},
    note    = {Preprint No. SS-2025-0057},
    doi     = {10.5705/ss.202025.0057}
}

@article{Allen1974,
    author  = {Allen, D. M.},
    title   = {The relationship between variable selection and data augmentation and a method for prediction},
    journal = {Technometrics},
    year    = {1974},
    volume  = {16},
    number  = {1},
    pages   = {125--127}
}

@article{Ando2014,
    author  = {Ando, T. and Li, K.-C.},
    title   = {A model-averaging approach for high-dimensional regression},
    journal = {Journal of the American Statistical Association},
    year    = {2014},
    volume  = {109},
    number  = {505},
    pages   = {254--265}
}

@article{Ando2017,
    author  = {Ando, T. and Li, K.-C.},
    title   = {A weight-relaxed model averaging approach for high-dimensional generalized linear models},
    journal = {The Annals of Statistics},
    year    = {2017},
    volume  = {45},
    number  = {6},
    pages   = {2654--2679}
}

@article{Andrews1991,
    author  = {Andrews, D. W. K.},
    title   = {Asymptotic optimality of generalized {$C_L$}, cross-validation, and generalized cross-validation in regression with heteroskedastic errors},
    journal = {Journal of Econometrics},
    year    = {1991},
    volume  = {47},
    number  = {2-3},
    pages   = {359--377}
}

@article{Hansen2007,
    author  = {Hansen, B. E.},
    title   = {Least squares model averaging},
    journal = {Econometrica},
    year    = {2007},
    volume  = {75},
    number  = {4},
    pages   = {1175--1189}
}

@article{Hansen2012,
    author  = {Hansen, B. E. and Racine, J. S.},
    title   = {Jackknife model averaging},
    journal = {Journal of Econometrics},
    year    = {2012},
    volume  = {167},
    number  = {1},
    pages   = {38--46}
}

@article{Li1987,
    author  = {Li, K.-C.},
    title   = {Asymptotic optimality for {$C_p$}, {$C_L$}, cross-validation and generalized cross-validation: Discrete index set},
    journal = {The Annals of Statistics},
    year    = {1987},
    volume  = {15},
    number  = {3},
    pages   = {958--975}
}

@article{Liu2013,
    author  = {Liu, Q. and Okui, R.},
    title   = {Heteroscedasticity-robust {$C_p$} model averaging},
    journal = {The Econometrics Journal},
    year    = {2013},
    volume  = {16},
    number  = {3},
    pages   = {463--472}
}

@article{Mallows1973,
    author  = {Mallows, C. L.},
    title   = {Some comments on {$C_p$}},
    journal = {Technometrics},
    year    = {1973},
    volume  = {15},
    number  = {4},
    pages   = {661--675}
}

@article{Peng2021,
    author  = {Peng, J. and Yang, Y.},
    title   = {On improvability of model selection by model averaging},
    journal = {Journal of Econometrics},
    year    = {2022},
    volume  = {229},
    number  = {2},
    pages   = {246--262}
}

@article{Schwarz1978,
    author  = {Schwarz, G.},
    title   = {Estimating the dimension of a model},
    journal = {The Annals of Statistics},
    year    = {1978},
    volume  = {6},
    number  = {2},
    pages   = {461--464}
}

@article{Shao1997,
    author  = {Shao, J.},
    title   = {An asymptotic theory for linear model selection},
    journal = {Statistica Sinica},
    year    = {1997},
    volume  = {7},
    number  = {2},
    pages   = {221--242}
}

@article{Shibata1983,
    author  = {Shibata, R.},
    title   = {Asymptotic mean efficiency of a selection of regression variables},
    journal = {Annals of the Institute of Statistical Mathematics},
    year    = {1983},
    volume  = {35},
    number  = {3},
    pages   = {415--423}
}

@article{Stone1974,
    author  = {Stone, M.},
    title   = {Cross-validatory choice and assessment of statistical predictions},
    journal = {Journal of the Royal Statistical Society, Series B},
    year    = {1974},
    volume  = {36},
    number  = {2},
    pages   = {111--147}
}

@article{Wan2010,
    author  = {Wan, A. T. K. and Zhang, X. and Zou, G.},
    title   = {Least squares model averaging by {Mallows} criterion},
    journal = {Journal of Econometrics},
    year    = {2010},
    volume  = {156},
    number  = {2},
    pages   = {277--283}
}

@article{Wang2023,
  author  = {Wang, Boxiang and Zhou, Le and Gu, Yuwen and Zou, Hui},
  title   = {Density-Convoluted Support Vector Machines
             for High-Dimensional Classification},
  journal = {IEEE Transactions on Information Theory},
  year    = {2023},
  volume  = {69},
  number  = {4},
  pages   = {2523--2536},
  doi     = {10.1109/TIT.2022.3222767}
}

@article{Xu2025,
    author  = {Xu, W. and Zhang, X.},
    title   = {From model selection to model averaging: A comparison for nested linear models},
    journal = {Econometric Theory},
    year    = {2025},
    volume  = {41},
    number  = {5},
    pages   = {1163--1195}
}

@article{Zhang2013,
    author  = {Zhang, X. and Wan, A. T. K. and Zou, G.},
    title   = {Model averaging by jackknife criterion in models with dependent data},
    journal = {Journal of Econometrics},
    year    = {2013},
    volume  = {174},
    number  = {2},
    pages   = {82--94}
}

@article{Zhang2021,
    author  = {Zhang, X.},
    title   = {A new study on asymptotic optimality of least squares model averaging},
    journal = {Econometric Theory},
    year    = {2021},
    volume  = {37},
    number  = {2},
    pages   = {388--407}
}

@article{Zou2023,
    author  = {Zou, J. and Yuan, C. and Zhang, X. and Zou, G. and Wan, A. T.},
    title   = {Model averaging for support vector classifier by cross-validation},
    journal = {Statistics and Computing},
    year    = {2023},
    volume  = {33},
    number  = {5},
    pages   = {117}
}

@article{zhang2020,
    author  = {Zhang, X. and Zou, G. and Liang, H. and Carroll, R. J.},
    title   = {Parsimonious model averaging with a diverging number of parameters},
    journal = {Journal of the American Statistical Association},
    year    = {2020},
 volume  = {115},
    number  = {530},
    pages   = {972--984}
}

@article{Zhang2016,
    author  = {Zhang, X. and Wu, Y. and Wang, L. and Li, R.},
    title   = {Variable selection for support vector machines in moderately high dimensions},
    journal = {Journal of the Royal Statistical Society, Series B},
    year    = {2016},
    volume  = {78},
    number  = {1},
    pages   = {53--76}
}

@article{chowdary2006,
    author  = {Chowdary, D. and Lathrop, J. and Skelton, J. and Curtin, K. and Briggs, T. and Zhang, Y. and others},
    title   = {Prognostic gene expression signatures can be measured in tissues collected in {RNAlater} preservative},
    journal = {The Journal of Molecular Diagnostics},
    year    = {2006},
    volume  = {8},
    number  = {1},
    pages   = {31--39}
}

@article{He2023,
  author  = {He, Xuming and Pan, Xiaoou and Tan, Kean Ming and Zhou, Wen-Xin},
  title   = {Smoothed quantile regression with large-scale inference},
  journal = {Journal of Econometrics},
  year    = {2023},
  volume  = {232},
  number  = {2},
  pages   = {367--388},
  doi     = {10.1016/j.jeconom.2021.07.010}
}

@book{Bühlmann2011,
    author    = {Bühlmann, P. and van de Geer, S.},
    title     = {Statistics for High-Dimensional Data: Methods, Theory and Applications},
    publisher = {Springer},
    year      = {2011},
    address   = {New York}
}

@article{Breiman2001,
    author  = {Breiman, L.},
    title   = {Random forests},
    journal = {Machine Learning},
    year    = {2001},
    volume  = {45},
    number  = {1},
    pages   = {5--32}
}

@article{Chen2024,
    author  = {Chen, Xinyu and Yu, Dalei and Zhang, Xinyu},
    title   = {Optimal Weighted Random Forests},
    journal = {Journal of Machine Learning Research},
    year    = {2024},
    volume  = {25},
    number  = {320},
    pages   = {1--81}
}

@article{Lv2026,
    author  = {Lv, Jing and Guo, Chaohui},
    title   = {Ultra-High Dimensional Model Averaging for Multi-Categorical Response},
    journal = {Communications in Mathematics and Statistics},
    year    = {2026},
    volume  = {14},
    number  = {2},
    pages   = {285--312}
}

@article{Li2022,
    author  = {Li, Jialiang and Lv, Jing and Wan, Alan T. K. and Liao, Jun},
    title   = {AdaBoost Semiparametric Model Averaging Prediction for Multiple Categories},
    journal = {Journal of the American Statistical Association},
    year    = {2022},
    volume  = {117},
    number  = {537},
    pages   = {495--509}
}

@article{Bu2025,
    author  = {Bu, Qiushi and Liang, Hua and Zhang, Xinyu and Zou, Jiahui},
    title   = {Improving Tensor Regression by Optimal Model Averaging},
    journal = {Journal of the American Statistical Association},
    year    = {2025},
    volume  = {120},
    number  = {550},
    pages   = {1115--1126},
}

@article{Yuan2005,
    author  = {Yuan, Z. and Yang, Y.},
    title   = {Combining Linear Regression Models: When and How?},
    journal = {Journal of the American Statistical Association},
    year    = {2005},
    volume  = {100},
    number  = {472},
    pages   = {1202--1214}
}

@Manual{datamicroarray,
    author = {Ramey, J. A.},
    title  = {datamicroarray: Collection of Data Sets for Classification},
    year   = {2019},
    note   = {{R} package version 0.2.3},
    url    = {https://github.com/ramhiser/datamicroarray}
}

@book{boucheron2013concentration,
    author    = {St{\'e}phane Boucheron and G{\'a}bor Lugosi and Pascal Massart},
    title     = {Concentration Inequalities: A Nonasymptotic Theory of Independence},
    publisher = {Oxford University Press},
    year      = {2013},
    address   = {Oxford},
    isbn      = {9780199535255},
    doi       = {10.1093/acprof:oso/9780199535255.001.0001}
}

@article{Raftery1997,
  author  = {Raftery, Adrian E. and Madigan, David and Hoeting, Jennifer A.},
  title   = {Bayesian Model Averaging for Linear Regression Models},
  journal = {Journal of the American Statistical Association},
  year    = {1997},
  volume  = {92},
  number  = {437},
  pages   = {179--191},
  doi     = {10.1080/01621459.1997.10473615}
}

@article{Hoeting1999,
  author  = {Hoeting, Jennifer A. and Madigan, David and Raftery, Adrian E. and Volinsky, Chris T.},
  title   = {Bayesian Model Averaging: A Tutorial},
  journal = {Statistical Science},
  year    = {1999},
  volume  = {14},
  number  = {4},
  pages   = {382--401}
}

@article{Cortes1995,
    author  = {Cortes, C. and Vapnik, V.},
    title   = {Support-vector networks},
    journal = {Machine Learning},
    year    = {1995},
    volume  = {20},
    number  = {3},
    pages   = {273--297},
    doi     = {10.1007/BF00994018}
}

@article{Guyon2002,
    author  = {Guyon, I. and Weston, J. and Barnhill, S. and Vapnik, V.},
    title   = {Gene selection for cancer classification using support vector machines},
    journal = {Machine Learning},
    year    = {2002},
    volume  = {46},
    number  = {1--3},
    pages   = {389--422},
    doi     = {10.1023/A:1012487302797}
}

@article{Kim2003,
    author  = {Kim, K.-J.},
    title   = {Financial time series forecasting using support vector machines},
    journal = {Neurocomputing},
    year    = {2003},
    volume  = {55},
    number  = {1--2},
    pages   = {307--319},
    doi     = {10.1016/S0925-2312(03)00372-2}
}


\end{document}